\documentclass{article} 
\usepackage{iclr2025_conference,times}
\iclrfinalcopy

\usepackage{hyperref}
\usepackage{url}
\usepackage{amssymb}
\usepackage{amsmath}
\usepackage{amsfonts}
\usepackage{xcolor}
\usepackage{amsthm}
\usepackage{bbm}
\usepackage{cleveref}
\usepackage{mathrsfs}
\usepackage{comment}
\usepackage{graphicx}
\usepackage{tikz}
\usepackage{wrapfig}
\usetikzlibrary{arrows.meta,calc,decorations.pathmorphing}
\usepackage[most]{tcolorbox}

\newtcolorbox{proofguide}[1]{
    enhanced,
    breakable,
    colback=gray!5,
    colframe=gray!45,
    boxrule=0.5pt,
    arc=1pt,
    left=7pt,
    right=7pt,
    top=6pt,
    bottom=6pt,
    before skip=10pt,
    after skip=10pt,
    fontupper=\small,
    before upper={\textbf{#1.}\enspace}
}

\definecolor{parameterblue}{RGB}{0,63,210}
\definecolor{driftred}{RGB}{245,35,25}
\definecolor{adaptorange}{RGB}{245,92,20}
\definecolor{targetgreen}{RGB}{0,105,35}
\definecolor{panelgreen}{RGB}{0,120,45}

\tikzset{
    axis/.style={black, line width=0.75pt, -{Latex[length=2.2mm]}},
    parameter curve/.style={parameterblue, line width=1.15pt},
    normal noise/.style={adaptorange, line width=0.9pt,
        decorate, decoration={snake, amplitude=0.45mm, segment length=1.5mm}},
    gradient drift/.style={driftred, line width=0.9pt, -{Latex[length=1.8mm]}},
    tangent arrow/.style={parameterblue, line width=1pt, -{Latex[length=2mm]}},
    target curve/.style={targetgreen, line width=1.05pt},
    adaptive curve/.style={adaptorange, line width=1.05pt},
    consequence box/.style={draw=panelgreen, rounded corners=2pt,
        minimum width=1.65cm, minimum height=1.2cm, text width=1.48cm,
        align=center, font=\scriptsize, inner sep=2pt},
    flow arrow/.style={black, line width=0.85pt, -{Latex[length=1.8mm]}},
}

\theoremstyle{plain}
\newtheorem{theorem}{Theorem}[section]

\newtheorem{proposition}{Proposition}[section]
\newtheorem{lemma}{Lemma}[section]
\newtheorem{corollary}{Corollary}[section]

\newtheorem{definition}{Definition}[section]
\newtheorem{assumption}{Assumption}[section]

\newcommand{\bignorm}[1]{\left\| #1\right\|}
\newcommand{\HWupdate}[1]{{\color{orange} #1}}

\usepackage{amsmath,amsfonts,bm}

\newcommand{\haodong}[1]{[{\color{orange}Haodong: #1}]}

\def\floor#1{\lfloor #1 \rfloor}
\def\1{\bm{1}}

\def\vzero{{\bm{0}}}
\def\vone{{\bm{1}}}

\def\vtheta{{\bm{\theta}}}
\def\vdelta{{\bm{\delta}}}

\def\vphi{{\bm{\phi}}}

\def\vzeta{{\bm{\zeta}}}

\def\vX{{\bm{X}}}
\def\vW{{\bm{W}}}
\def\va{{\bm{a}}}
\def\vb{{\bm{b}}}
\def\vc{{\bm{c}}}
\def\vd{{\bm{d}}}

\makeatletter
\newcommand{\ve}{\@ifnextchar\bgroup{\velong}{{\bm{e}}}}
\newcommand{\velong}[1]{{\bm{#1}}}
\makeatother

\def\vf{{\bm{f}}}
\def\vg{{\bm{g}}}
\def\vh{{\bm{h}}}

\def\vm{{\bm{m}}}
\def\vn{{\bm{n}}}

\def\vp{{\bm{p}}}
\def\vq{{\bm{q}}}
\def\vr{{\bm{r}}}

\def\vu{{\bm{u}}}
\def\vv{{\bm{v}}}
\def\vw{{\bm{w}}}
\def\vx{{\bm{x}}}

\def\vy{{\bm{y}}}
\def\vz{{\bm{z}}}

\def\mA{{\bm{A}}}
\def\mB{{\bm{B}}}
\def\mC{{\bm{C}}}

\def\mG{{\bm{G}}}
\def\mH{{\bm{H}}}
\def\mI{{\bm{I}}}
\def\mJ{{\bm{J}}}

\def\mM{{\bm{M}}}

\def\mO{{\bm{O}}}
\def\mP{{\bm{P}}}
\def\mQ{{\bm{Q}}}
\def\mR{{\bm{R}}}
\def\mS{{\bm{S}}}

\def\mW{{\bm{W}}}
\def\mX{{\bm{X}}}
\def\mY{{\bm{Y}}}
\def\mZ{{\bm{Z}}}

\def\mSigma{{\bm{\Sigma}}}

\DeclareMathAlphabet{\mathsfit}{\encodingdefault}{\sfdefault}{m}{sl}
\SetMathAlphabet{\mathsfit}{bold}{\encodingdefault}{\sfdefault}{bx}{n}

\def\sP{{\mathbb{P}}}

\newcommand{\E}{\mathbb{E}}
\newcommand{\R}{\mathbb{R}}

\newcommand{\T}{\top}

\DeclareMathOperator{\Tr}{Tr}

\newcommand{\vgamma}{\bm{\gamma}}

\newcommand{\inp}[2]{\left\langle #1,#2\right\rangle}

\newcommand{\cA}{\mathcal{A}}

\newcommand{\cC}{\mathcal{C}}
\newcommand{\cD}{\mathcal{D}}

\newcommand{\cF}{\mathcal{F}}
\newcommand{\cG}{\mathcal{G}}

\newcommand{\cL}{\mathcal{L}}
\newcommand{\cM}{\mathcal{M}}
\newcommand{\cN}{\mathcal{N}}
\newcommand{\cO}{\mathcal{O}}

\newcommand{\cR}{\mathcal{R}}
\newcommand{\cS}{\mathcal{S}}

\newcommand{\cU}{\mathcal{U}}
\newcommand{\cV}{\mathcal{V}}
\newcommand{\cW}{\mathcal{W}}
\newcommand{\cX}{\mathcal{X}}

\newcommand{\cZ}{\mathcal{Z}}

\renewcommand{\O}{\cO}

\newcommand{\Diag}{\mathrm{Diag}}

\newcommand{\norm}[1]{\left\|#1\right\|}

\newcommand{\lnormtwo}[1]{\left\|#1\right\|_2}

\newcommand{\diag}{\mathrm{diag}}

\newcommand{\dd}{\mathrm{d}}

\title{Fine-Grained Analysis of Adam's Implicit Bias Near the Minimizer Manifold}

\author{
Kaixin Zhang$^{1,*}$,
Haodong Wen$^{1,*}$,
Xinghan Li$^{2,*}$,
Kaifeng Lyu$^{1}$ \\
$^1$Institute for Interdisciplinary Information Sciences, Tsinghua University \\
$^2$Tencent Hunyuan Team \\
\texttt{\{zhang-kx23,whd25\}@mails.tsinghua.edu.cn} \\
\texttt{jasonxinhli@tencent.com, klyu@mail.tsinghua.edu.cn} \\
$^*$Equal contribution.
}

\begin{document}

\maketitle
\lhead{}
\renewcommand{\headrulewidth}{0pt}

\begin{abstract}
The implicit bias of stochastic gradient descent (SGD) has been widely studied. But the implicit bias of Adam, one of the most widely used adaptive gradient methods (AGMs), remains less well understood. A key difficulty is that the model parameters and the adaptive preconditioner evolve on different timescales, depending on how $1-\beta_2$ scales with the learning rate $\eta$, where $\beta_2$ is the second-moment decay coefficient. Under the scaling $1-\beta_2=\Theta(\eta^2)$, termed the \textit{2-scheme}, \citet{li2025adam} characterized Adam's dynamics near a manifold of loss minimizers and showed that Adam implicitly reduces a form of sharpness different from that associated with SGD. In practice, however, $1-\beta_2$ can be much larger than $\eta^2$, motivating the study of the scaling $1-\beta_2=\Theta(\eta^\alpha)$ with $\alpha<2$. In this work, we resolve the case where $1 \leq \alpha < 2$. We derive the limiting dynamics of AGMs, including Adam, over $O(\eta^{-2})$ iterations and characterize the resulting implicit bias with $1\le \alpha <2$, along with the convergence guarantees for approaching and remaining near the minimizer manifold. Under label noise, we recover the sharpness characterization of the 2-scheme for $1<\alpha<2$, while an additional drift arising from third order terms leads to a different implicit bias at $\alpha=1$. To obtain these results, we develop a new framework for analyzing coupled stochastic dynamics with multiple timescales near a manifold. Technically, this framework generalizes the ideas of  \citet{katzenberger1991solutions} and sheds light on the limiting behavior characterization of a broader class of stochastic processes.

\end{abstract}

\section{Introduction}
\label{sec:intro}

Neural network training aims to find models that fit the training data and generalize to unseen examples. In overparameterized models, many parameter configurations can fit the training data equally well, yet the resulting models can generalize differently~\citep{zhang2017understanding, keskar2017on, jiang2020fantastic, saunshi2024inductive}. The optimization algorithm influences which of these solutions is reached. Its preference among solutions is known as its \textit{implicit bias}, and understanding this preference helps explain how optimization affects generalization~\citep{neyshabur2014search, soudry2018implicit, woodworth2020kernel}.

Much of the work on implicit bias has focused on gradient descent~\citep{soudry2018implicit,nacson2019lexicographic,lyu2020gradient} and stochastic gradient descent (SGD). A line of work~\citep{blanc2020implicit,damian2021label,li2021happens,gu2023and} shows that the gradient noise in SGD induces a regularization effect to reduce \textit{sharpness}, a metric that has long been observed to be connected with generalization~\citep{hochreiter1997flat,keskar2017on,jiang2020fantastic,foret2021sharpnessaware}. Specifically, they consider the case when the training loss is already very small, and the parameter is near the \textit{minimizer manifold}, which can be viewed as a smooth set of local loss minimizers that locally resembles Euclidean space~\citep{garipov2018losssurfacesmodeconnectivity,li2021happens}.

To characterize the above behavior of SGD near the minimizer manifold, \citet{li2021happens} build on the framework of \citet{katzenberger1991solutions} for stochastic processes driven toward a manifold by a large drift. They derive a limiting stochastic differential equation (SDE) for SGD's motion along the minimizer manifold as the learning rate $\eta$ tends to zero. \citet{gu2023and} refer to this description as a \textit{slow SDE} and establish quantitative weak approximation guarantees over $\cO(\eta^{-2})$ iterations. Intuitively, gradient noise perturbs the parameters while the gradient drift pulls them back toward the manifold. The slow SDE describes the long term movement of SGD along the manifold driven by the above two effects.

However, the implicit bias of Adam~\citep{kingma2014adam}, one of the most widely used adaptive gradient methods (AGMs), remains less well understood. While SGD updates the parameters simply as $\vtheta_{k+1}:=\vtheta_k-\eta\nabla\ell_k(\vtheta_k)$, Adam additionally maintains a momentum variable $\vm$ and a second moment estimate $\vv$, which complicates the update rule. Adam's update rule can be stated as
\begin{align*}
    \vm_{k+1} &:= \beta_1\vm_k+(1-\beta_1)\nabla\ell_k(\vtheta_k), \\
    \vv_{k+1} &:= \beta_2\vv_k+(1-\beta_2)\bigl(\nabla\ell_k(\vtheta_k)\bigr)^{\odot 2}, \\
    \theta_{k+1,i} &:= \theta_{k,i}-\eta\frac{m_{k+1,i}}{\sqrt{v_{k+1,i}}+\epsilon}, \qquad i=1,\ldots,d.
\end{align*}

\begin{wrapfigure}{r}{0.48\textwidth}\centering\includegraphics[width=\linewidth]{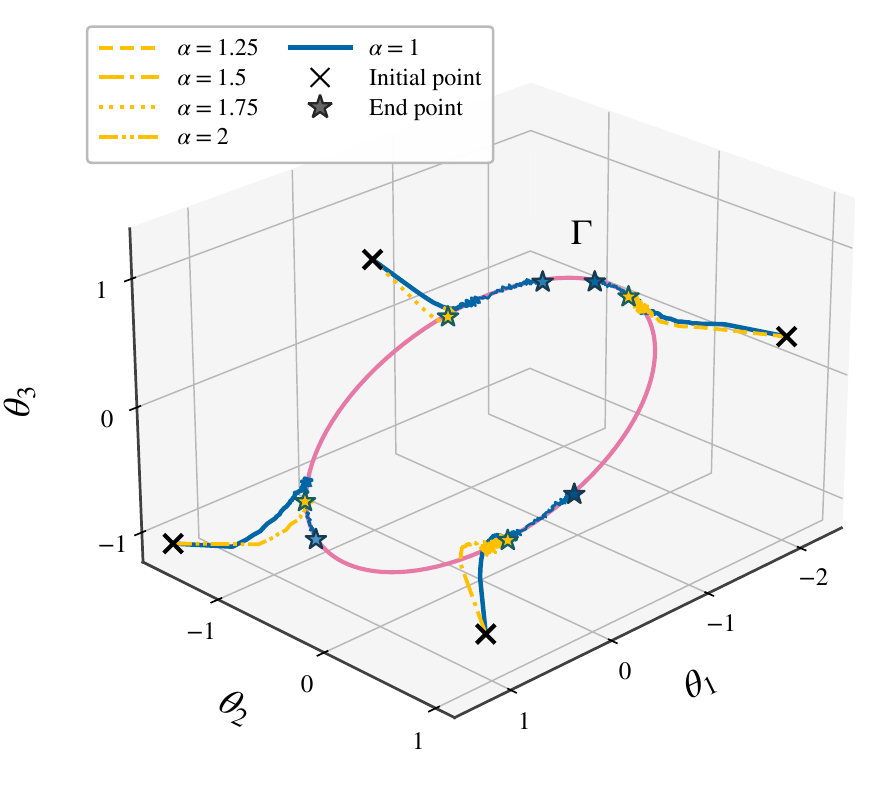}
    \caption{
    \textbf{The $1$-scheme has an additional drift compared with the $2$-scheme, while schemes $(1, 2)$ do not.} In this setting, the loss function $\cL$ is designed such that the pink ellipse $\Gamma$ is the minimizer manifold, and each point on $\Gamma$ has the same $\text{tr}(\text{Diag}(\mH)^{1/2})$. According to \citet{li2025adam}, the $2$-scheme will not induce any drift on manifold after convergence. We observe that schemes $(1, 2)$ behave similarly, but the $1$-scheme continues to drift on manifold after convergence. We will later elaborate on this setting in \Cref{sec:explain-figure-1} and \Cref{fig:figure3}.
    } 
    \label{fig:figure1}
\end{wrapfigure}
Here $\ell_k$ is the loss for the sample drawn at step $k$, $d$ is the parameter dimension, $\odot 2$ denotes elementwise squaring, and $\epsilon>0$ stabilizes the denominator. The main difficulty in analyzing Adam's implicit bias is that, compared with SGD, Adam introduces two additional states $\vm$ and $\vv$, which evolve together with the parameters $\vtheta$. The preconditioner determined by $\vv$ rescales the parameter update driven by $\vm$. In turn, changes in $\vtheta$ affect the gradients used to update $\vm$ and $\vv$. Their relative rates of change depend on how $1-\beta_1$ and $1-\beta_2$ scale with $\eta$. Therefore, it is difficult to determine how these coupled updates add up over many iterations and influence which solutions Adam reaches near the minimizer manifold.

Despite the difficulties in characterizing Adam's implicit bias, several studies have made progress on it. A useful starting point is SGD with momentum, which allows the effect of momentum to be studied separately from Adam's adaptive preconditioner. In this setting, \citet{wang2023marginal} show that, under suitable scalings, adding momentum does not change the implicit bias of SGD. Further, \citet{li2025adam} derive a slow SDE for Adam under the scaling $1-\beta_2=\Theta(\eta^2)$. Under label noise, they identify a sharpness reduction bias different from that of SGD. In practice, however, $1-\beta_2$ can be much larger than $\eta^2$. For example, the default Adam settings in PyTorch are $\beta_2=0.999$ and $\eta=0.001$, so that $1-\beta_2=\eta$. These values motivate studying faster adaptation of the preconditioner, whose effect on Adam's limiting dynamics and implicit bias remains unclear.

\paragraph{Our contributions.} We keep $\beta_1$ bounded away from one and study the scaling $1-\beta_2=c_\beta\eta^\alpha$, where $c_\beta>0$ is fixed. Our main results are as follows.
\begin{itemize}
    \item For $1\leq\alpha<2$, we derive the slow SDE and establish weak approximation guarantees over $\cO(\eta^{-2})$ iterations for AGMs including Adam, along with the convergence guarantee for AGMs to get close to the manifold. (\Cref{sec:main-results})
    \item Under label noise, we show that Adam reduces the sharpness measure identified by \citet{li2025adam} for $1<\alpha<2$. Under the $1$-scheme, third-order terms can preventing Adam from minimizing the sharpness measure above. (\Cref{sec:implicit-bias})
    \item Technically, we extend the framework of \citet{katzenberger1991solutions} to AGMs in which the parameters and the preconditioner change at different timescales. By controlling how repeated stochastic parameter updates affect the preconditioner over $\cO(\eta^{-2})$ iterations, we derive the limiting dynamics for $1<\alpha<2$. These techniques also provide insight into the limiting behavior of a broader class of stochastic processes. 
\end{itemize}

\section{Related Work}


\paragraph{Implicit Bias of Adam.}
Our general AGM formulation encompasses Adam~\citep{kingma2014adam}, RMSprop~\citep{hinton2012neural}, and adaptive variants such as  Adafactor~\citep{shazeer2018adafactor}, AdaSGD~\citep{wang2020adasgd}, Adam-mini~\citep{zhang2025adamminiusefewerlearning}, and Adalayer~\citep{zhao2025deconstructingmakesgoodoptimizer}. Theoretical studies of Adam's implicit bias fall into many different but complementary lines of work, such as:

\begin{itemize}
    \item \emph{Related adaptive methods and small gradient regimes.} Early works characterized AdaGrad on separable data~\citep{qian2019implicit} and AdamW as $\ell_\infty$-constrained optimization~\citep{xie2024implicit}, whose analyses do not extend directly to vanilla Adam. \citet{wang2021implicit} recovered SGD's $\ell_2$ bias for Adam on homogeneous networks, but only when all gradient coordinates stay bounded by $\epsilon$.
    \item \emph{Separable classification and margin maximization.} On linearly separable data with exponentially-tailed losses ($\epsilon=0$), full-batch Adam favors the $\ell_\infty$ max-margin classifier~\citep{zhang2024implicitbiasadamseparable}. Recent works extend this result to various range of perspective such as smooth $L$-homogeneous nonlinear networks and hybrid Muon-Adam~\citep{gronich2026homogeneous}, characterizing the finite-$\epsilon$ transition from $\ell_\infty$ to $\ell_2$ margin bias~\citep{fan2026twofaces}, showing that fast schedules $\eta(t)=(1+t)^\alpha$ freeze the second moment into a  weighted-$\ell_2$ bias depending on the trajectory~\citep{gronich2026watch}, and proving that per-sample cyclic Adam departs from $\ell_\infty$ toward $\ell_2$ or data-adaptive Mahalanobis margins~\citep{baek2026persample}. Unlike our setting, these works study diverging iterates ($\norm{\vtheta_t}\to\infty$) under decaying learning rate schedules and deterministic or cyclic updates, rather than stochastic motion near a minimizer manifold.
    \item \emph{Feature learning, simplicity bias, and basis dependence.} Under deterministic population gradients with linear correlation loss, \citet{vasudeva2025rich} show that SignGD and Adam resist GD's simplicity bias to learn richer nonlinear features, whereas \citet{depavia2025rotations} show this richness bias collapses under generic input rotations unless equivariance is restored via EGOP. In factored models and attention layers, \citet{singh2026basis} further show that coordinate wise Adam breaks $\cO(k)$ gauge equivariance and loses GD's low-rank bias. These works study deterministic feature or symmetry geometry rather than $\cO(\eta^{-2})$ stochastic noise dynamics.
    \item \emph{Sharpness reduction bias near a minimizer manifold induced by noise.} Most closely related to us, \citet{li2025adam} derive a slow SDE for Adam under the $2$-scheme ($1-\beta_2=c_\beta\eta^2$) and show label noise minimization of $\operatorname{tr}\left(\Diag(\mH)^{1/2}\right)$. We extend this analysis to $1\le \alpha < 2$, recovering the same sharpness bias for schemes $(1,2)$ while identifying an extra third moment drift at the $1$-scheme.
\end{itemize}

\paragraph{Comparison with Implicit Gradient Regularization (IGR).}
A prominent complementary line of work uses backward error analysis to derive IGR over finite horizons of $\cO(\eta^{-1})$ iterations. As an example, for SGD, this approach originated in stochastic modified equations~\citep{li2018stochasticmodifiedequationsdynamics} and was formalized as IGR by \citet{barrett2020implicit} and \citet{smith2021originimplicitregularizationstochastic}, showing that finite step sizes add an effective gradient norm penalty to the modified objective. Subsequent works connect explicit gradient norm regularization to small batch generalization~\citep{geiping2022stochastictrainingnecessarygeneralization,novack2022disentanglingmechanismsimplicitregularization} and to Sharpness-Aware Minimization (SAM)~\citep{foret2021sharpnessaware,zhao2022penalizinggradientnormefficiently,karakida2023understandinggradientregularizationdeep}. Recently, \citet{cattaneo2024implicitbiasadam} and \citet{cattaneo2025memoryoptimizationalgorithmsimplicitly} extended backward error analysis and memory removal expansions to full batch Adam and AdamW with fixed $(\beta_1,\beta_2)$, identifying a finite step size correction involving a perturbed $\ell_1$ gradient norm, which acts as sharpness anti regularization when $\beta_1<\beta_2$. \citet{cattaneo2026minibatch} further incorporated mini batch noise into this framework, uncovering a batch size dependent reversal in how $(\beta_1,\beta_2)$ penalize the $\ell_\infty$-sharpness proxy $\norm{\nabla\cL}_1$.

Crucially, IGR and our slow SDE analysis offer complementary perspectives on different training phases and timescales. IGR approximations hold over $\cO(\eta^{-1})$ iterations during the transient phase where gradients remain not vanished, whereas slow SDEs characterize the much longer $\cO(\eta^{-2})$ horizon \emph{after} the iterates enter a neighborhood of a minimizer manifold $\Gamma$, where $\nabla\cL$ vanishes on $\Gamma$ and long term drift is governed by stochastic noise interacting with manifold curvature. Take SGD as an example: over $\cO(\eta^{-1})$ steps, IGR explains SGD's bias with finite step size via a gradient norm penalty~\citep{li2018stochasticmodifiedequationsdynamics,barrett2020implicit,smith2021originimplicitregularizationstochastic}. Once SGD reaches the vicinity of a minimizer manifold $\Gamma$ under label noise, its $\cO(\eta^{-2})$ slow dynamics are driven by a distinct mechanism that implicitly minimizes the Hessian trace sharpness $\operatorname{tr}(\mH)$~\citep{blanc2020implicit,haochen2021shape,woodworth2020kernel,damian2021label,li2021happens,gu2023and,lin2018don,wang2023marginal}. Analogously for Adam, while \citet{cattaneo2024implicitbiasadam,cattaneo2025memoryoptimizationalgorithmsimplicitly,cattaneo2026minibatch} capture $\cO(\eta^{-1})$ memory effects with fixed $(\beta_1,\beta_2)$, our slow SDE framework resolves the $\cO(\eta^{-2})$ near-manifold dynamics under $1-\beta_2=c_\beta\eta^\alpha$ ($1\le\alpha<2$).

\paragraph{SDE Approximations and Slow Dynamics.}
Conventional SDE approximations model the discrete updates of SGD and adaptive methods during the initial $\widetilde{\cO}(\eta^{-1})$ convergence phase~\citep{li2018stochasticmodifiedequationsdynamics,li2021validitymodelingsgdstochastic,malladi2024sdesscalingrulesadaptive}, but their approximation errors typically do not remain controlled over the $\cO(\eta^{-2})$ horizon needed to capture motion along a minimizer manifold. For this longer timescale, \citet{li2021happens} adapted the framework of \citet{katzenberger1991solutions} to derive a projected limiting SDE for SGD near a minimizer manifold. Building on this perspective, \citet{gu2023and} coined the term \emph{slow SDE} and established quantitative weak-approximation guarantees over $\cO(\eta^{-2})$ iterations to compare Local SGD~\citep{lin2018don} and SGD, while \citet{wang2023marginal} showed that adding momentum does not alter SGD's slow SDE. Extending this slow SDE perspective to AGMs under schemes $[1,2)$ first requires ensuring that constant-$\eta$ iterates approach and remain near $\Gamma$. Unlike prior convergence analyses of Adam, which assume convexity~\citep{reddi2018convergence,dereich2024convergence}, rely on decaying $1/\sqrt{t}$ learning rates~\citep{zou2019sufficient,shi2021rmsprop,zhang2022adam}, yield bounds that do not vanish as $\eta\to 0$~\citep{NEURIPS2018_90365351,zhang2022adam,10.1145/3637528.3671718}, or only bounded time averaged gradient norms~\citep{defossez2020simple,guo2025unifiedconvergenceanalysisadaptive,iiduka2022theoreticalanalysisadamusing,wang2024convergenceadamnonuniformsmoothness,zhang2024convergence,hong2023highprobabilityconvergenceadam}.


\paragraph{Comparison with \cite{li2025adam}}
The analysis of AGMs near a minimizer manifold by \citet{li2025adam} is the closest to ours. They study the 2-scheme, and show that the projected parameter $\vzeta$ and adaptive variable $\vv$ converge jointly to a coupled slow SDE over $\cO(\eta^{-2})$ iterations. Our work further refines their results to schemes $[1,2)$, which is a more practical regime. In their work, they used blockwise moment estimates to obtain quantitative weak-approximation bounds. However, we can hardly obtain quantitative weak-approximation bounds in our settings. We instead adapt the framework of \citet{katzenberger1991solutions} to establish asymptotic weak convergence, using normal-space averaging to separate the process of $\vtheta$ from the process of second moment variable $\vv$ under schemes $(1,2)$.

\paragraph{Comparison with \citet{katzenberger1991solutions}.}
\citet{katzenberger1991solutions} studied stochastic processes with a large deterministic drift and a stochastic perturbation, and characterized the limiting dynamics. For the $1$-scheme, we follow this framework using the coupled flow of $(\vtheta,\vv)$. For $1<\alpha<2$, however, the processes of $\vtheta$ and $\vv$ occur on distinct timescales while depending on each other. Our analysis therefore requires additional steps. We show that the accumulated effect of the update of $\vtheta$ on $\vv$ vanishes and then show that the accumulated effect of the update of $\vv$ on the projection $\vzeta:=\Phi_{S(\vv)}(\vtheta)$ vanishes. These estimates allow us to replace $\vv$ with the smoothed local target $U(\vzeta)$ so that we can adopt the framework of \citet{katzenberger1991solutions}.


\section{Preliminaries}\label{sec:prelim}

In this section, we make some concepts in \Cref{sec:intro} rigorous, including the assumptions needed on the loss function, the \textit{minimizer manifold}, the class of \textit{Adaptive Gradient Methods (AGMs)}, and the setting of \textit{schemes} whose difference will let the dynamics of AGMs vary. We start from the notations below.

\paragraph{Notations.} Let $\R_{\ge0}^{d}$ be the set of $d$-dimensional vectors with non-negative entries, and $\mathbb{S}^d_{++}$ be the set of $d \times d$ symmetric positive definite matrices. Given a vector-valued function $F:\R^d\to\R^d$ and a matrix $\mM\in\R^{d\times d}$, we define $\partial^2 F(\vtheta)[\mM]$ as the second-order directional derivative of $F$ at $\vtheta$ in the direction of $\mM$ as $\partial^2 F(\vtheta)[\mM] := \sum_{i \in [d]}\inp{\frac{\partial^2 F_i}{\partial\vtheta^2}}{\mM}\ve_i,$
where $F_i$ denotes the $i$-th coordinate of $F$, and $\ve_i$ denotes the $i$-th vector of the standard basis. For any function $f:\R^d\to \R$, we abbreviate $\partial^2 (\nabla f)(\vtheta)[\mM]$ as $\nabla^3 f(\vtheta)[\mM]$ when the context is clear.
\subsection{The Loss Function and its Minimizer Manifold}
\paragraph{The Loss Function.} 
We now formally define the loss function used in our paper. Let $\cS$ be the training dataset. For a data sample $\xi$, $\xi\sim\cS$ means that the sample is uniformly randomly drawn from $\cS$. Let $\ell(\vtheta;\xi)$ be the loss function for a model with parameters $\vtheta$ and $\cL(\vtheta):=\E_{\xi\sim\cS}[\ell(\vtheta;\xi)]$ be the training loss function. Let $\cZ(\vtheta)$ be the distribution of gradient noise $\nabla\ell(\vtheta;\xi)-\nabla\cL(\vtheta)$ and $\mSigma(\vtheta):=\E_{\vz\sim\cZ(\vtheta)}[\vz\vz^\T]$ be the noise covariance matrix of gradients at $\vtheta$. We make the following assumptions on $\cL(\vtheta)$ and $\nabla\ell(\vtheta;\xi)$.



\begin{assumption}\label{amp:basic}
    The loss function $\cL$ and the matrix square root of the noise covariance $\mSigma^{1/2}$ are $\cC^5$-smooth on $\R^d$, i.e. all their partial derivatives up to any finite order exist and are continuous. Moreover, $\cL$ is bounded below and $\rho$-smooth on $\R^d$, i.e. $\min_{\vtheta\in\R^d}\cL(\vtheta)>-\infty$, and for any $\vtheta_1,\vtheta_2\in\R^d$, $\norm{\nabla\cL(\vtheta_1)-\nabla\cL(\vtheta_2)}_2\le \rho\norm{\vtheta_1-\vtheta_2}_2$. 
    
\end{assumption}

\begin{assumption}\label{amp:gradient-bound}
     The noisy gradients are $\ell_2$-bounded, i.e., there exists some constant $R$ s.t. $\forall \vtheta \in \R^d$, $ \lnormtwo{\nabla \ell(\vtheta; \xi)} \leq R$ almost surely for data sample $\xi \sim \cS$. 
\end{assumption}

\paragraph{Remark.} In fact, it might be possible that we only need the boundedness of the stochastic gradients in a compact neighborhood of the minimizer manifold $\Gamma$ introduced below. However, this will make the paper technically tedious while the restriction is very weakly related with the main topic, implicit bias of Adam. Therefore, we follow \citet{li2025adam} and \citet{li2021happens} to assume the uniform bound over the whole space.

\paragraph{The Manifold Assumption.}The slow SDE only applies when a manifold of minimizers exists. In fact, the manifold provably exists with mild assumptions: For smooth squared-loss, a full-rank Jacobian of the training residuals generates a local minimizer manifold whose Hessian matrix is non-degenerate in the normal direction \citep{li2022zero}. Consequently, we adopt the following manifold assumption saying that a manifold of local minimizers exists, inside whose neighborhood we proceed to study the dynamics of AGMs.


\begin{assumption}
\label{amp:low-rank-manifold}
    Let $\cL^* \in \R$, and $\Gamma$ be a $\cC^{\infty}$-smooth, $(d-m)$-dimensional compact submanifold of $\R^d$ such that, for all $\vzeta \in \Gamma$, $\cL(\vzeta) = \cL^*$ and rank$(\nabla^2 \cL(\vzeta)) = m$. Additionally, there exists an open neighborhood of $\Gamma$, denoted as $U_{\Gamma}$, such that $\Gamma = \arg \min_{\vtheta \in U_{\Gamma}}\cL(\vtheta)$. 
\end{assumption}
\subsection{Adaptive Gradient Methods and their Schemes}
\paragraph{A General Class of Adaptive Gradient Methods.}Motivated by adaptive optimizers such as AdaGrad \citep{duchi2011adaptive} and Adam \citep{kingma2014adam}, we consider a general class of Adaptive Gradient Methods (AGMs) defined as follows:
\begin{align*}
    \vm_{k+1} &:= \beta_1 \vm_{k} + (1-\beta_1) \nabla \ell_{k}(\vtheta_{k}) \\
    \vv_{k+1} &:= \beta_2 \vv_{k} + (1-\beta_2) V\left(\nabla\ell_{k}(\vtheta_{k}) \nabla\ell_{k}(\vtheta_{k})^\T\right) \\
    \vtheta_{k+1} &:= \vtheta_{k} - \eta S(\vv_{k+1}) \vm_{k+1},
\end{align*}
where $\vtheta_k,\vm_k\in\R^d$, $\vv_k\in\R_{\ge 0}^D$, $\ell_k(\vtheta_k):=\ell(\vtheta_k;\xi_k)$ and $\eta$ is the learning rate. $V:\R^{d\times d}\to\R^D$ is linear and satisfies $V(\vg\vg^\T)\in\R_{\ge0}^D$ for all $\vg\in\R^d$. $S: \R_{\ge0}^{D}\rightarrow\mathbb{S}^d_{++}$ is a $C^\infty$-smooth and $\rho_s$-smooth function such that $S(\vv) \succeq \frac{1}{R_0} \mI$ for some $R_0>0$ and any $\vv\in\R_{\ge0}^D$.


\begin{corollary}
\label{cor:R1}
    There exists $R_1>0$ such that for any $\vtheta\in \mathbb R^d$, $\vzero\le V\bigl(\nabla\ell(\vtheta; \xi)\nabla \ell(\vtheta; \xi)^\T\bigr)\le R_1\vone.$
\end{corollary}

\begin{assumption}\label{amp:beta1-bound}
There exists a constant $\bar\beta_1\in(0, 1)$ independent of $\eta$ such that $0 < \beta_1 \le \bar\beta_1$.
\end{assumption}

\Cref{amp:beta1-bound} indicates that $\beta_1$ is bounded at least $\O(1)$-distance away from $1$, a fact that will be used in the convergence theorem to show the concentration of the loss function. In \citet{li2025adam} and most practical settings, $\bar\beta_1 = 0.9$ suffices.

However, the case is different when considering $1 - \beta_2$. Practically this value is too small to be considered a constant, for instance, PyTorch sets $\beta_2 = 0.999$. In addition, the order $\alpha$ of $1-\beta_2=\Theta(\eta^\alpha)$ proves to be a key factor when analyzing the limiting dynamics of AGMs. We therefore give a formal definition of \emph{schemes}, which is referred to as the possible orders of $1-\beta_2$. More precisely, we study schemes $[1,2)$ in this paper.


\begin{definition}[Schemes]
For any $\alpha_0\in \R$, we refer to the regime where there exists constant $c_\beta>0$ such that for any $\eta >0$, $1-\beta_2=c_\beta\eta^{\alpha_0}$ as $\alpha_0$-scheme. For a set $A\subseteq\R$, we refer to the regime where there exists constant $c_\beta>0$ and $\alpha\in A$ such that for any $\eta>0$, $1-\beta_2=c_\beta\eta^\alpha$ as scheme $A$.
\end{definition}

\section{Main Results}
\label{sec:main-results}
In this section, we introduce the slow SDE of AGMs, including Adam, under schemes $[1,2)$.
We first provide an illustration of the stochastic training process of AGMs near the manifold in \Cref{fig:physical-picture-merged}, covering schemes $[1,2]$. Then we formally state the slow SDE of AGMs under the 1-scheme (\Cref{sec:the-1-scheme}) and schemes $(1,2)$ (\Cref{sec:the-1-2-scheme}). These conclusions are significant extensions of the 2-scheme slow SDE solved by \citet{li2025adam}.

\subsection{Convergence Guarantee for AGMs under schemes [0.5, 2]}
Our main goal is to characterize the implicit bias of AGMs near the minimizer manifold. To justify analyzing the dynamics in this region, we first establish a convergence guarantee. Specifically, we show that AGMs reach an $\tilde{O}(\sqrt{\eta})$-neighborhood of the minimizer manifold $\Gamma$ defined in \Cref{amp:low-rank-manifold} as a prerequisite. The convergence result covers $0.5\le \alpha\le 2$. See \Cref{sec:convergence} for the proof.
\begin{theorem}[Convergence of AGMs, Stated Informally]
\label{thm:convergence-informal}
Suppose \Cref{amp:basic}--\ref{amp:beta1-bound} hold and $1-\beta_2=c_\beta\eta^\alpha$, where $c_\beta>0$ is fixed and $0.5\leq\alpha\leq2$. For sufficiently small $\eta$, AGMs initialized sufficiently close to $\Gamma$ with bounded optimizer states satisfy $\cL(\vtheta_{K_\eta})-\cL^*=\widetilde{\cO}(\eta),\operatorname{dist}(\vtheta_{K_\eta},\Gamma)=\widetilde{\cO}(\sqrt{\eta})$
with high probability after $K_\eta=\cO(\eta^{-1}\log(1/\eta))$ iterations. 
\end{theorem}

\Cref{thm:convergence-informal} provides the starting point for analyzing AGM dynamics near $\Gamma$. The proofs of the weak approximation results in \Cref{thm:one-scheme-weak-approximation-prelim,thm:weak-approximation-prelim} require the parameters to remain within a vanishing distance of $\Gamma$ as $\eta\to0$. The theorem establishes this closeness after the initial convergence period, and \Cref{cor:agm-common-working-zone} extends the control to $\cO(\eta^{-2})$ iterations. Additional conditions on $\vv$ are imposed in the corresponding weak approximation results. Although the convergence guarantee covers $0.5\leq\alpha\leq2$, our subsequent analysis focuses on $1\leq\alpha<2$. See Appendix~\ref{sec:convergence} for the formal statement and proof. 
\subsection{An Illustration}
\label{sec:illustration}
\begin{figure}[t]
    \centering
    \resizebox{\textwidth}{!}{
        \input{images/physical_picture_merged}
    }
    \caption{\textbf{An illustration for schemes $[1,2]$.} \textbf{Top:} The dynamics of the parameter $\vtheta$ and its preconditioned flow projection $\vzeta:=\Phi_{S(\vv)}(\vtheta)$ onto the manifold. $\vzeta$ nearly stays still locally, only with a $\cO(\eta^2)$ moving speed in expectation. \textbf{Bottom:} The dynamics of $\vv$, the local target $\bar U(\vtheta)$ and the smoothed local target $U(\vzeta)$. $U$ is a smoothed version of $\bar U$ via short-term EMA. $\bar U$ moves at speed $\cO(\eta)$, $U$ moves at speed $\cO(\eta^2)$ and $\vv$ tracks $\bar U$ at speed $\cO(\eta^\alpha)$.}
    \label{fig:physical-picture-merged}
\end{figure}


Having established that the iterates approach the minimizer manifold, we now examine their subsequent dynamics near it.

As shown in \Cref{fig:figure1}, Adam under schemes $(1, 2)$ seems to behave similarly as the $2$-scheme, while the $1$-scheme does not. In fact, these three regimes all behave differently in dynamics and we offer a heuristic yet intuitive understanding here. 

First, recall that the update of $\vv$ is 
\[
\vv_{k+1} := \beta_2 \vv_{k} + (1-\beta_2)V_k = \vv_{k} + (1 - \beta_2)(V_k - \vv_{k}), 
\]
where we abbreviate $V\left(\nabla\ell_{k}(\vtheta_{k}) \nabla\ell_{k}(\vtheta_{k})^\T\right)$ as $V_k$ here. Thus the process of $\vv$ can be viewed as a stochastic process that moves, in expectation, towards the expectation of $V$. We denote this expectation as $\bar{U}$ in the sequel, terming it as the \emph{local target} tracked by $\vv$.

\begin{definition}
For any $\vtheta\in\R^d$, define the \emph{local target}, $\bar U(\vtheta)$, as
    \[        
    \bar U(\vtheta) := \E_{\xi\sim\mathcal S}\left[V\left(\nabla \ell(\vtheta; \xi)\nabla \ell(\vtheta; \xi)^\T\right)\right] = V\left(\mSigma(\vtheta)+\nabla\cL(\vtheta)\nabla\cL(\vtheta)^\T\right).
    \]
\end{definition}

Notice that $\bar{U}(\vtheta)$ moves at a speed of $\O(\eta)$. This is because $\vtheta_{k+1}-\vtheta_k=-\eta S(\vv_{k+1})\vm_{k+1}=\cO(\eta)$ and $\bar{U}$ is a smooth function. On the other hand, $\vv$ is tracking its local target $\bar U(\vtheta)$ at a speed of $1-\beta_2 = \O(\eta^{\alpha})$. So when $\alpha=1$, $\vv$ keeps track of $\bar{U}$ but cannot catch up with it, as illustrated at the bottom left of \Cref{fig:physical-picture-merged}.

When $\alpha > 1$, $\vv$ can no longer keep track of $\bar U(\vtheta)$. However, if we average $\bar U(\vtheta)$ along a time period, we will actually find it moving much slower at a speed of $\O(\eta^2)$. We make this point clear below.

\begin{definition}[Preconditioned Flow Projection]\label{def:preconditioner-flow}
    Fix a point $\vtheta_{\mathrm{null}}\notin\Gamma$. Given a positive definite matrix $\mS$, for $\vx\in\R^d$ consider the preconditioned gradient flow $\dot{\vx}(t)=-\mS\nabla\cL(\vx(t))$ with $\vx(0)=\vx$. We define $\Phi_{\mS}(\vx):=\lim_{t\to\infty}\vx(t)$ if the limit exists and belongs to $\Gamma$, and set $\Phi_{\mS}(\vx)=\vtheta_{\mathrm{null}}$
    otherwise. We refer to $\Phi_{\mS}(\vx)$ simply as the \emph{preconditioned flow projection} when the choices of $\mS$ and $\cL$ is clear from context.
\end{definition}

Consider first the evolution of $\vtheta$. Each update is based on a stochastic gradient $\nabla\ell(\vtheta;\xi)$, which consists of the full gradient $\nabla\cL(\vtheta)$ and the gradient noise $\nabla\ell(\vtheta;\xi) - \nabla\cL(\vtheta)$. While the gradient noise keeps driving $\vtheta$ away from $\Gamma$, the full-gradient part points towards the minimizer manifold and brings $\vtheta$ back close to $\Gamma$ within $\cO(\eta^{-1})$ iterations. Repeating this process many times, the effect of the zero-mean gradient noise nearly vanishes by concentration, and we focus on the effect driven by the full gradient below.

At each step $k$, the full gradient is preconditioned by $S(\vv_k)$ which gives $-\eta S(\vv_k) \nabla\cL(\vtheta_k)$, of which the momentum is used to update the parameter $\vtheta_k$. Notice that $S(\vv_k) \nabla\cL(\vtheta_k)$ is exactly the direction given by the preconditioned flow, which keeps $\vzeta_k := \Phi_{S(\vv_k)}(\vtheta_k)$ unchanged by \Cref{def:preconditioner-flow}. But here the update is discrete instead of a flow, so by a Taylor's expansion of $\vzeta_k$ we can derive that $\vzeta_k$ moves along $\Gamma$ with a speed of $\O(\eta^2)$, since the first order term is canceled out. 

This suggests we use the smoothed local target $V(\mSigma(\vzeta_k))$, which proves to be an approximation of the short-term Exponential Moving Average (EMA) of $\bar U(\vtheta)$ within $\cO(\eta^{-\alpha})$ iterations, to describe the averaged motion of $\bar U(\vtheta)$.


\begin{definition}
    For any $\vzeta\in\Gamma$, define the smoothed local target $U(\vzeta):=V(\mSigma(\vzeta))$.
\end{definition}

\begin{lemma}
\label{lem:restate-v-fast-tracking-alpha}
    $\bar U(\vzeta)=U(\vzeta)$ since $\nabla\cL(\vzeta)=\vzero$. Under schemes $(1, 2]$, for fixed $T>0$,
    \[
    \sup_{n\le T\eta^{-2}}\bignorm{\sum_{k=0}^{n-1}\beta_2^{n-1-k}(1-\beta_2)(\bar U(\vtheta_k)-U(\vzeta_k))}=o_{\sP}(1).
\]
\end{lemma}
This is a result in the proof of \Cref{lem:v-fast-tracking-alpha}.

Now we revisit the dynamics of $\vv$ where $\alpha > 1$. When $1<\alpha<2$, $\vv$ tracks $\bar U(\vtheta)$ slower, but still more quickly than $U(\vzeta)$ moves away, where $\vzeta=\Phi_{\mS(\vv)}(\vtheta)$ is the preconditioned flow projection of $\vtheta$ onto $\Gamma$, and $U(\vzeta)$ proves to be the short-term Exponential Moving Average (EMA) of $\bar U(\vtheta)$. As a result, $\vv$ nearly keeps up with $U(\vzeta)$, as depicted at the bottom center of \Cref{fig:physical-picture-merged}. When $\alpha=2$, the speed of $\vv$ becomes the same order as $U(\vzeta)$, making it unable to catch up with $U(\vzeta)$, as shown at the bottom right of \Cref{fig:physical-picture-merged}.

To summarize, the key intuition is to compare three speeds: $\cO(\eta^{1}),
    \cO(\eta^{\alpha}),
    \cO(\eta^{2})$, corresponding respectively to how quickly $\vtheta$ returns close to
$\Gamma$, how quickly $\vv$ responds to its target, and how quickly the
projected point $\vzeta$ moves along $\Gamma$. If $\vv$ responds quickly enough, it tracks the local target $\bar{U}(\vtheta)$; if not, it tracks the smoothed local target $U(\vzeta)$.


\subsection{Slow SDE for Adam under different schemes}

For each $\eta > 0$, we describe the AGM training process by a stochastic process
 $\{(\vtheta_\eta(t),\vv_\eta(t))\}$, where $t>0$ is the timestamp. In the sequel, when the context is clear, we omit $t$ and the subscript $\eta$. We now present the formal formulation of our results. The slow SDEs under the $1$-scheme and schemes $(1,2)$ are different as discussed and therefore should be introduced separately.

\subsubsection{The \texorpdfstring{$1$}{1}-Scheme}\label{sec:the-1-scheme}
In this section, we introduce our main results under the $1$-scheme, i.e. $1-\beta_2=c_\beta\eta$ for some constant $c_\beta>0$. In this regime, $\vtheta$ and $\vv$ have the same velocity scale, so we must describe their dynamics together. To establish the slow SDE characterization of AGM process, we first give a rigorous definition of the coupled preconditioned projection of $\vtheta$ and $\vv$, as an extension of the preconditioned flow projection in \citet{li2025adam}.

\begin{definition}[Coupled Preconditioned Flow Projection]\label{def:joint-projection}
Consider the following coupled ODE
\begin{equation}
\label{eq:joint-ODE}
    \dot\vtheta=-S(\vv)\nabla\cL(\vtheta),\qquad \dot\vv=c_\beta\left(\bar U(\vtheta)-\vv\right).
\end{equation}
Fix a $\vzeta_{\mathrm{null}}\in \Gamma$. For a state $\vx=(\vtheta, \vv)\in\R^{d+D}$, let $(\vtheta_\vx(s), \vv_\vx(s))$ denote the solution of the above ODE with initial state $\vx$. Define the coupled preconditioned flow projection $\Pi(\cdot)$ as
\[
\Pi(\vx)=(\pi(\vx), U(\pi(\vx))),
\]
if the coupled solution of the ODE exists for all $s\ge0$ and converges to $(\vzeta,U(\vzeta))$ for some $\vzeta=\pi(\vx)\in\Gamma$. Otherwise, let $\pi(\vx) =\vzeta_{\mathrm{null}}$ and $\Pi(\vx) :=(\vzeta_{\mathrm{null}}, U(\vzeta_{\mathrm{null}}))$.
\end{definition}

To see why we refer the mapping $\Pi(\cdot)$ as a projection, we define the coupled manifold $\cM:=\{(\vzeta,U(\vzeta)): \vzeta\in\Gamma\}$. One could notice that, by definition,  $\Pi(\cdot)$ is the projection function that projects the coupled state $(\vtheta, \vv)$ to $\cM$ following the ODE \eqref{eq:joint-ODE}. The local existence and smoothness of this projection are established in \Cref{sec:one-scheme-joint-geometry}. 

If the ODE \eqref{eq:joint-ODE} starts with some point $(\vzeta, U(\vzeta))\in\cM$, both updates of $\vtheta$ and $\vv$ vanish since $\nabla\cL(\vzeta)=\vzero$ and $U(\vzeta)=\bar U(\vzeta)$. However, stochastic updates can still move the state away from $\cM$, which leads to the slow SDE we study. Now we give the formulation of the slow SDE of the $1$-scheme.

\begin{definition}
\label{def:coupled-projection-operator}
Following the notation of \citet[Definition~4.2]{li2025adam}, we introduce an It\^o projection operator $\mP_\vzeta$ associated with the coupled flow. For any $\vzeta\in\Gamma$ and any differential form $\mA \dd \mW_t + \va \dd t$ in Itô calculus, where $\mA \in \R^{(d+D) \times (d+D)}$, and $\va \in \R^{d+D}$, we use $P_\vzeta\left(\mA\dd\vW_t+\va\dd t\right)$ as a shorthand for the differential form $\partial\pi(\iota(\vzeta))\mA\dd\vW_t+\left(\partial\pi(\iota(\vzeta))\va+\frac12\partial^2\pi(\iota(\vzeta))[\mA\mA^\T]\right)\dd t$, where $\iota(\vzeta):=(\vzeta,U(\vzeta))$.
\end{definition}

\begin{definition}[Slow SDE under the \texorpdfstring{$1$}{1}-scheme]\label{def:one-scheme-sde-prelim}
Given an initial state $\vzeta_0\in\Gamma$, we define the slow SDE under the $1$-scheme as
\begin{equation}
\dd\vzeta(t)=P_{\vzeta(t)}\left(\mC_{\vzeta(t)}^{1/2}\dd\vW_t+\vb_{\vzeta(t)}\dd t\right).
\label{eq:one-scheme-sde-prelim}
\end{equation}
where $\vzeta(0)=\vzeta_0$. The diffusion term $\mC_{\vzeta}^{1/2}$ and the drift term $\vb_{\vzeta}$ are defined with $\mS_*(\vzeta):=S(U(\vzeta))$ and $\vh(\vtheta,\xi):=V\left(\nabla\ell(\vtheta;\xi)\nabla\ell(\vtheta;\xi)^\T\right)$ as below:
\[
\mC_\vzeta:=\E_{\xi\sim\cS}\left[\vq(\vzeta,\xi)\vq(\vzeta,\xi)^\T\right],\qquad \vq(\vzeta,\xi):=\begin{pmatrix}-\mS_*(\vzeta)\nabla\ell(\vzeta;\xi)\\ c_\beta\left(\vh(\vzeta,\xi)-U(\vzeta)\right)\end{pmatrix},
\]
\[
\vb_\vzeta:=\begin{pmatrix}-c_\beta\E_{\xi\sim\cS}\left[\partial S(U(\vzeta))[\vh(\vzeta,\xi)-U(\vzeta)]\nabla\ell(\vzeta;\xi)\right]\\ \vzero_D\end{pmatrix}\in\R^{d+D}.
\]
\end{definition}

The matrix $\mC_\vzeta$ is the coupled covariance of $\vtheta$ and $\vv$ update generated by the sampled gradient at $\iota(\vzeta)$. It records the variability of each update and their correlations. Through the curvature of the coupled projection $\Pi$, it contribute the drift $\frac12\partial^2\pi[\mC_\vzeta]$. The vector $\vb_\vzeta$ is the mean second order correction caused by updating the preconditioner with the sampled gradient at $\iota(\vzeta)$ whose contribution to the slow SDE is $\partial\pi\vb_\vzeta$.  The following theorem makes this description precise by comparing expectations of smooth observables over a fixed interval of slow time.

\begin{theorem}[Weak approximation for the $1$-scheme]\label{thm:one-scheme-weak-approximation-prelim}
Let $T>0$ and suppose \Cref{amp:basic}--\ref{amp:beta1-bound} hold. Additionally, assume that there exists an open neighborhood $\cN$ of $\Gamma$ such that for every $\xi$, the sample loss $\ell(\cdot;\xi)$ is $\cC^3$-smooth on $\cN$. There exists $\epsilon_0, C, M>0$ such that the following statements hold:

Define step $K_0 := \lfloor C\eta^{-1}\log(1/\eta)\rfloor$ and $K_\eta := \lfloor T\eta^{-2}\rfloor$. Assume that the initialization $(\vtheta_0, \vm_0, \vv_0)$ satisfies that $\operatorname{dist}((\vtheta_0,\vv_0),\cM)\le\epsilon_0$, $\vv_0\in[0,R_1]^D$ and $\norm{\vm_0}\le M$. Run AGM for $K_0+K_\eta$ iterations and obtain $\{(\vtheta_k, \vv_k)\}_{k=0}^{K_0+K_\eta}$. Let $\vzeta(t)$ be the solution to \eqref{eq:one-scheme-sde-prelim} on $t\in[0, T]$ with initial condition $\vzeta(0)=\vzeta_0:=\pi(\vtheta_{K_0}, \vv_{K_0})$, and let $\mX(t)=\iota(\vzeta(t)):=(\vzeta(t), U(\vzeta(t)))$. For any $k\in\{0, 1, \cdots, K_\eta\}$, let $\bar\mX_k=\Pi(\vtheta_{K_0+k}, \vv_{K_0+k})$ be the AGM state at step $K_0+k$ projected onto $\cM$. Then for any $C^3$ function $g:\R^{d+D}\to\R$,
\[
    \max_{0\leq k\leq K_\eta}\left|\E\left[g(\bar\vX_k)\right]-\E\left[g(\vX(k\eta^2))\right]\right|\to0 \quad \text{as } \eta\to 0.
\]

\end{theorem}

\Cref{thm:one-scheme-weak-approximation-prelim} shows that with sufficiently small $\eta$, the long-horizon behavior within $\cO(\eta^{-2})$ iterations of AGM after approaching the minimizer manifold is described by the slow SDE in \Cref{eq:one-scheme-sde-prelim}. The detailed proof of \Cref{thm:one-scheme-weak-approximation-prelim} is provided in \Cref{sec:one-scheme} and the proof sketch can be found in \Cref{sec:proof-sketch}.

\subsubsection{Schemes \texorpdfstring{$(1,2)$}{(1,2)}}\label{sec:the-1-2-scheme}

In this subsubsection, we consider schemes $(1,2)$. In this regime, $\vtheta$ fluctuates around the manifold $\Gamma$ so fast that the normal displacement of $\vtheta$ cancels out when $\vv$ tracks its target. Therefore, the preconditioner $S(\vv)$ is approximately frozen during the recovery of each normal displacement over slow time. The relevant flow can therefore be viewed as a deterministic flow $\Phi_{\mS_*(\vzeta)}$. We now give the formulation of the slow SDE under schemes $(1,2)$.

\begin{definition}
    Similar to \Cref{def:coupled-projection-operator}, we define the Itô preconditioned projection operator $\mP_{\vzeta,\mS}$. For any $\vzeta \in \Gamma$, a fixed positive definite matrix $\mS\in\mathbb{S}_{++}^d$ and any differential form $\mA \dd \mW_t + \va \dd t$ in Itô calculus, where $\mA \in \R^{d \times d}$, and $\va \in \R^{d}$, we use $\mP_{\vzeta,\mS}(\mA\dd \mW_t + \va \dd t)$ as a shorthand for the differential form $\partial \Phi_{\mS}(\vzeta)\mA\dd \mW_t + \left(\partial \Phi_{\mS}(\vzeta)\va + \frac{1}{2}\partial^2 \Phi_{\mS}(\vzeta)[\mA\mA^\top]\right)\dd t$.
\end{definition}

\begin{definition}[Slow SDE under schemes \texorpdfstring{$(1,2)$}{(1,2)}]
\label{def:slow-sde-prelim}
 Given an initial state $\vzeta_0\in\Gamma$, we define the slow SDE under schemes $(1,2)$ as:
\begin{equation}
\label{eq:AGMs-SDE}
\dd\vzeta(t)=P_{\vzeta(t),\mS_*(\vzeta(t))}\left(\mS_*(\vzeta(t))\sigma(\vzeta(t))\dd\vW_t\right).
\end{equation}
\end{definition}

The drift supplied to $\mP_{\vzeta,\mS_*(\vzeta)}$ vanishes since the contribution of the update of $S(\vv)$ is $\cO(\eta(1-\beta_2))=o(\eta^2)$ per iteration while for a fixed preconditioner $\mS$, invariance of $\Phi_\mS$ along the preconditioned flow generated by $\mS\nabla\cL$ gives $\partial\Phi_\mS(\vtheta)\mS\nabla\cL(\vtheta)=\vzero$.


\begin{theorem}[Weak approximation under schemes \texorpdfstring{$(1,2)$}{(1,2)}]
\label{thm:weak-approximation-prelim}
Let $T>0$ and suppose \Cref{amp:basic}--\ref{amp:beta1-bound} hold. There exist constants $\epsilon_0,C, M>0$ such that the following statement holds: Define step $K_0 := \lfloor C\eta^{-\alpha}\log(1/\eta)\rfloor$ and $K_\eta := \lfloor T\eta^{-2}\rfloor$. Run an AGM for $K_0+K_\eta$ iterations and obtain $\{(\vtheta_k, \vv_k)\}_{k=0}^{K_0+K_\eta}$, where the initial parameters satisfy $\operatorname{dist}(\vtheta_0,\Gamma)\le \epsilon_0$, $\vv_0 \in [0,R_1]^D$ and $\norm{\vm_0}\le M$. Let $\vzeta(t)$ be the solution to \eqref{eq:AGMs-SDE} on $t\in[0,T]$ with initial condition $\vzeta(0) = \vzeta_0 := \Phi_{\mS(\vv_{K_0})}(\vtheta_{K_0})$. For any $k \in \{0, 1, \dots, K_\eta\}$,
let $\bar\mX_{k} := \left(\Phi_{\mS(\vv_{K_0 + k})}(\vtheta_{K_0+k}),\vv_{K_0+k}\right)$ be the AGM state at step $K_0 + k$ projected onto $\Gamma$. Let $\mX(t) := (\vzeta(t),U(\vzeta(t)))$ be the state of the SDE \eqref{eq:AGMs-SDE} at time $t$. Then for any $C^3$ function $g:\R^{d+D}\to\R$,
\begin{align*}
\max_{0\le k\le K_\eta}
\left|
\E\left[g\left(\bar\mX_{k}\right)\right]
-\E\left[g\left(\mX(k\eta^2)\right)\right]\right| 
\rightarrow 0 \quad \text{as } \eta\to 0.
\end{align*}
\end{theorem}

\Cref{thm:weak-approximation-prelim} extends the results of \Cref{thm:one-scheme-weak-approximation-prelim} to schemes $(1,2)$, as it describes the long horizon behavior of AGMs within $\cO(\eta^{-2})$ iterations near the minimizer manifold with small $\eta$ by the slow SDE given in \Cref{eq:AGMs-SDE}. The two theorems, together with the results under the $2$-scheme given in \citet{li2025adam} provide a fine-grained analysis of the slow SDE of AGMs within $\cO(\eta^{-2})$ iterations near the minimizer manifold under schemes $[1,2]$. The detailed proof of \Cref{thm:weak-approximation-prelim} is provided in \Cref{sec:alpha-scheme} and the proof sketch can also be found in \Cref{sec:proof-sketch}.

\section{Implicit Biases for Different Schemes under Label Noise Condition}
\label{sec:implicit-bias}
In this section, we present Adam's implicit bias under the label noise conditions. The main result is that the $1$-scheme has an extra third-order term, while schemes $(1,2)$ have the same implicit bias as the $2$-scheme studied by \citet{li2025adam}. We first recall the definition of the \emph{label noise} condition in \citet{blanc2020implicit}.

\paragraph{Label Noise Condition.} \emph{label noise} represents the condition that for all $\vtheta\in \Gamma$, the covariance matrix $\mSigma$ satisfies $\mSigma(\vtheta) = \tau \nabla^2\cL(\vtheta)$ for some constant $\tau>0$. This condition typically occurs when training an overparameterized model that can fit the training data perfectly, but where each step of training introduces new noise into the target labels. 
See \citet[Section 5.1]{li2025adam} for a quick derivation where introducing zero-mean noise to the label in a simple regression task can lead to this condition.
This condition greatly simplifies the analysis of the implicit bias of SGD and related optimizers as adopted by \citet{blanc2020implicit}, \citet{damian2021label}, \citet{li2021happens}, \citet{gu2023and} and \citet{li2025adam}.

Under the label noise condition, \citet{li2025adam} introduce the implicit bias of Adam under the $2$-scheme. Before we introduce the implicit bias under schemes $[1,2)$, we first recall some notations.
For any point $\vzeta\in\Gamma$, the hessian matrix of it is defined as $\mH_{\vzeta}:= \nabla^2\cL(\vzeta)$. 
Recall the Sharpness Regularizer in the $2$-scheme~\citep{li2025adam}, which is denoted as
    \[
    \cR_{\epsilon,\tau}(\vzeta):=\begin{cases}
    \operatorname{tr}\!\left(\Diag(\mH_{\vzeta})^{1/2}-\frac{\epsilon}{\sqrt\tau}\log\!\left(\frac{\sqrt\tau}{\epsilon}\Diag(\mH_{\vzeta})^{1/2}+\mI\right)\right), &\epsilon>0,\\
    \operatorname{tr}\!\left(\Diag(\mH_{\vzeta})^{1/2}\right), &\epsilon = 0,
    \end{cases}
    \]
where $\epsilon\ge 0$ is the $\epsilon$ term in Adam~\citep{kingma2014adam}. We now give the informal version of the implicit bias of $1$-scheme and scheme $(1,2)$.

\begin{theorem}[Implicit Bias of Adam under Schemes $[1,2)$, Stated Informally]\label{thm:implicit-bias-1-2}
Under the label noise condition, Adam's limiting dynamics have the following properties:
\begin{itemize}
    \item For $1<\alpha<2$, every fixed point $\vzeta^*$ satisfies
    $\nabla_\Gamma\cR_{\epsilon,\tau}(\vzeta^*)=\vzero$.
    \item For $\alpha =1$, every fixed point $\vzeta^*$ satisfies $\nabla_\Gamma \cR_{\epsilon,\tau}(\vzeta^*) = \vd_{\epsilon,\tau}(\vzeta^*)$, where $\vd_{\epsilon,\tau}(\vzeta^*)\not\equiv \vzero$ is an additional drift induced by third moments of gradients that is not necessarily $\vzero$. (See the formal definition of $\vd(\vzeta^*)$ in \Cref{lem:one-scheme-label-noise}).
\end{itemize}
See \Cref{sec:label-noise-implicit-bias} for the formal statements and proofs.
\end{theorem}

We now give an intuitive interpretation of the theorem in terms of the loss minimizers selected by Adam. In particular, we explain how the additional drift in the $1$-scheme can change where the limiting dynamics stop.

\textbf{For $1<\alpha<2$, Adam's limiting dynamics reduce sharpness under label noise.} They decrease $\cR_{\epsilon,\tau}$ along $\Gamma$, favoring loss minimizers with smaller values of this sharpness measure. When $\epsilon=0$, it takes the simpler form $\operatorname{tr}(\Diag(\mH_{\vzeta})^{1/2})$. If these dynamics converge to a point $\vzeta^*$, it must satisfy $\nabla_\Gamma\cR_{\epsilon,\tau}(\vzeta^*)=\vzero$. This is the same fixed point condition as in the $2$-scheme.


\textbf{Under the $1$-scheme, third order terms can drive Adam away from sharpness minima.} At a local minimum of sharpness along $\Gamma$, the sharpness gradient vanishes, but the additional drift $\vd_{\epsilon,\tau}(\vzeta^*)$ under the $1$-scheme can still move the parameters. The dynamics may instead settle at another loss minimizer where this drift is canceled by the update toward lower sharpness. To understand why this additional drift appears, recall that Adam uses the second moment variable $\vv$ to rescale the parameter update. Since the same stochastic gradient enters the parameter update and contributes its squared coordinates to $\vv$, this rescaling produces terms whose expectations involve third moments. The second moment update changes $\vv$ by order $1-\beta_2$, which also changes the preconditioner by this order. This change contributes $-\eta\bigl(S(\vv_{k+1})-S(\vv_k)\bigr)\vm_{k+1}$ to the parameter update, giving a correction of order $\eta(1-\beta_2)$. Over $\cO(\eta^{-2})$ iterations, their accumulated scale is $\eta^{-2}\eta(1-\beta_2)=c_\beta\eta^{\alpha-1}$. They can therefore contribute to the limiting dynamics when $\alpha=1$, whereas their contribution vanishes when $\alpha>1$.
\subsection{Illustration on a Constant-Sharpness Manifold}\label{sec:explain-figure-1}
\begin{wrapfigure}{r}{0.48\textwidth}
    \centering
    \includegraphics[width=\linewidth]{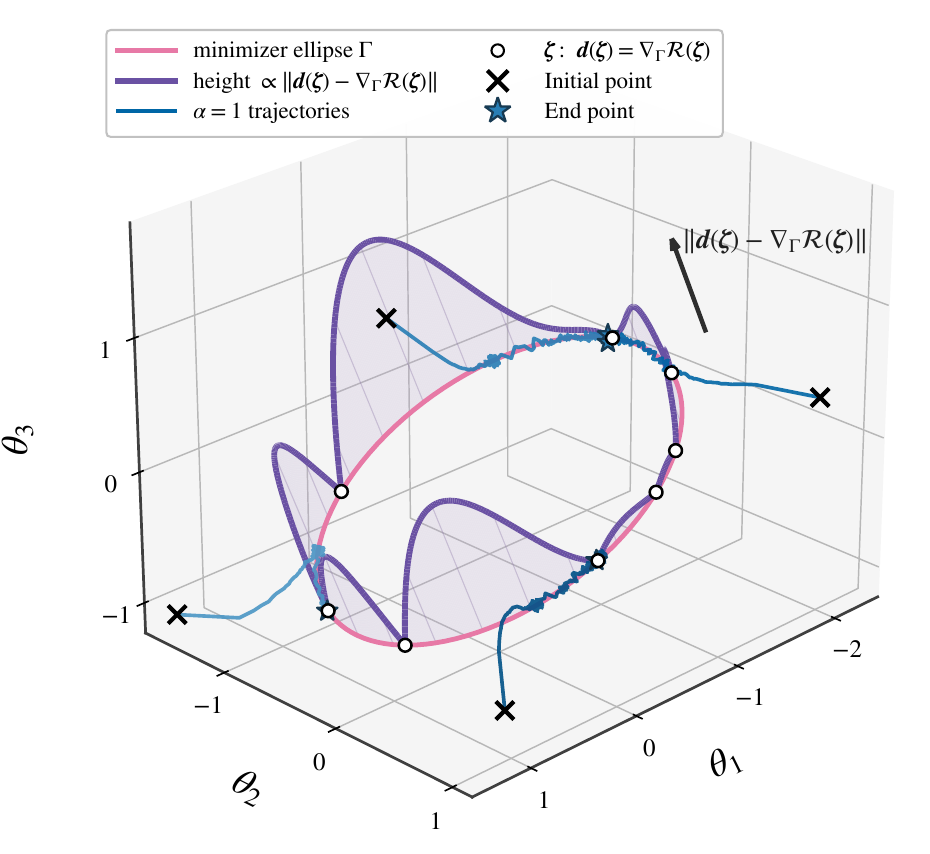}
    \caption{In \Cref{fig:figure1} 's setting, we display $\norm{\vd(\vzeta)-\nabla_\Gamma\cR(\vzeta)}$ by purple curves. Its zeros (white circles) satisfy the $1$-scheme fixed-point condition in \Cref{thm:implicit-bias-1-2}, and the blue trajectories drift toward these points.}
     
    \label{fig:figure3}
\end{wrapfigure}

We revisit \Cref{fig:figure1} as a demonstration of the distinction between schemes $(1, 2)$ and the $1$-scheme indicated by \Cref{thm:implicit-bias-1-2}. Our loss construction starts from two constraints, $g_1=0$ defining an elliptic cylinder and $g_2=0$ defining a plane, whose intersection is the minimizer ellipse $\Gamma$. We then multiply both $g_1$ and $g_2$ by a smooth, strictly positive weight function $w(\vtheta)$, obtaining the weighted least-squares term $\cL_w(\vtheta)=\frac12[(w(\vtheta)g_1(\vtheta))^2+(w(\vtheta)g_2(\vtheta))^2]$. This preserves $\Gamma$ as the minimizer manifold.

Now consider the Hessian matrix on $\Gamma$. Since $g_1=g_2=0$ on $\Gamma$, any derivative of $w$ will vanish in Hessian, giving $H_{ii}=w^2[(\partial_i g_1)^2+(\partial_i g_2)^2]$. Choosing $w=(\sum_i\sqrt{(\partial_i g_1)^2+(\partial_i g_2)^2})^{-1}$ therefore makes $\cR_{0,\tau}=\sum_i\sqrt{H_{ii}}=1$ along $\Gamma$. Thus $\nabla_\Gamma\cR_{0,\tau}=\vzero$, and the limiting dynamics for schemes $(1,2]$ are stationary on $\Gamma$, consistent with the yellow trajectories in \Cref{fig:figure1}. In contrast, the additional drift $\vd_{0,\tau}$ of the $1$-scheme need not vanish on $\Gamma$. Its limiting dynamics stop only where $\vd_{0,\tau}=\nabla_\Gamma\cR_{0,\tau}=\vzero$. \Cref{fig:figure3} displays the magnitude of this difference and marks its zeros, toward which the blue trajectories drift.

\section{Conclusion}

\vspace{-0.1in}In this work, we derive the fine-grained analysis of the AGM's slow SDE and Adam's implicit bias near the minimizer manifold under schemes $[1,2)$. We show that the $1$-scheme has an additional drift that leads to a different implicit bias while schemes $(1,2)$ recover the sharpness characterization of \citet{li2025adam}. Despite these results, several questions remain for future work. Although our local convergence guarantees also cover schemes $[0.5, 1)$, characterizing the limiting dynamics under these schemes remains an open problem for future work. Another direction is to analyze different hyperparameter scaling. For example, the regime where $1-\beta_1$ decreases with $\eta$, rather than keeping $\beta_1$ bounded away from one. Finally, our analysis cannot cover optimizers such as Muon \citep{jordan2024muon}, which approximately orthogonalizes the update matrix. Characterizing how this transformation alters the limiting dynamics and whether it induces a different effective sharpness regularizer is an important direction for future work.

\subsection*{AI use statement}
In this work, we used generative AI tools to assist with checking mathematical claims, theoretical derivations, and proofs, and with analyzing and interpreting experimental results.
We did not use generative AI tools to design experiments or implement methods.
Additionally, we used these tools for manuscript drafting and editing, figure preparation, literature searches, and \LaTeX{} formatting.
We reviewed all AI-assisted work, checking the text for accuracy, comparing experimental analyses with the original results, and examining theoretical derivations and proofs for correctness.
We take responsibility for the final content of this work, including text, claims, and artifacts produced with the aid of generative AI.

\bibliography{references}

@inproceedings{li2025adam,
  title = {Adam Reduces a Unique Form of Sharpness: Theoretical Insights Near the Minimizer Manifold},
  author = {Li, Xinghan and Wen, Haodong and Lyu, Kaifeng},
  booktitle = {Advances in Neural Information Processing Systems},
  year = {2025}
}

@article{katzenberger1991solutions,
  title = {Solutions of Stochastic Differential Equations Forced onto a Manifold by a Large Drift},
  author = {Katzenberger, Gary S.},
  journal = {The Annals of Probability},
  volume = {19},
  number = {4},
  pages = {1587--1628},
  year = {1991},
  doi = {10.1214/aop/1176990225}
}

@inproceedings{li2022zero,
  title = {What Happens after {SGD} Reaches Zero Loss? A Mathematical Framework},
  author = {Li, Zhiyuan and Wang, Tianhao and Arora, Sanjeev},
  booktitle = {International Conference on Learning Representations},
  year = {2022}
}

@article{defossez2020simple,
  title={A simple convergence proof of adam and adagrad},
  author={D{\'e}fossez, Alexandre and Bottou, L{\'e}on and Bach, Francis and Usunier, Nicolas},
  journal={arXiv preprint arXiv:2003.02395},
  year={2020}
}

@InProceedings{blanc2020implicit,
  title = 	 {Implicit regularization for deep neural networks driven by an Ornstein-Uhlenbeck like process},
  author =       {Blanc, Guy and Gupta, Neha and Valiant, Gregory and Valiant, Paul},
  booktitle = 	 {Proceedings of Thirty Third Conference on Learning Theory},
  pages = 	 {483--513},
  year = 	 {2020},
  editor = 	 {Abernethy, Jacob and Agarwal, Shivani},
  volume = 	 {125},
  series = 	 {Proceedings of Machine Learning Research},
  month = 	 {09--12 Jul},
  publisher =    {PMLR},
  url = 	 {https://proceedings.mlr.press/v125/blanc20a.html},
}

@article{gu2023and,
  title={Why (and when) does local sgd generalize better than sgd?},
  author={Gu, Xinran and Lyu, Kaifeng and Huang, Longbo and Arora, Sanjeev},
  journal={arXiv preprint arXiv:2303.01215},
  year={2023}
}

@inproceedings{woodworth2020kernel,
  title={Kernel and rich regimes in overparametrized models},
  author={Woodworth, Blake and Gunasekar, Suriya and Lee, Jason D and Moroshko, Edward and Savarese, Pedro and Golan, Itay and Soudry, Daniel and Srebro, Nathan},
  booktitle={Conference on Learning Theory},
  pages={3635--3673},
  year={2020},
  organization={PMLR}
}

@article{kingma2014adam,
  title={Adam: A method for stochastic optimization},
  author={Kingma, Diederik P and Ba, Jimmy},
  journal={arXiv preprint arXiv:1412.6980},
  year={2014}
}

@misc{zhang2025adamminiusefewerlearning,
      title={Adam-mini: Use Fewer Learning Rates To Gain More}, 
      author={Yushun Zhang and Congliang Chen and Ziniu Li and Tian Ding and Chenwei Wu and Diederik P. Kingma and Yinyu Ye and Zhi-Quan Luo and Ruoyu Sun},
      year={2025},
      eprint={2406.16793},
      archivePrefix={arXiv},
      primaryClass={cs.LG},
      url={https://arxiv.org/abs/2406.16793}, 
}

@misc{zhao2025deconstructingmakesgoodoptimizer,
      title={Deconstructing What Makes a Good Optimizer for Language Models}, 
      author={Rosie Zhao and Depen Morwani and David Brandfonbrener and Nikhil Vyas and Sham Kakade},
      year={2025},
      eprint={2407.07972},
      archivePrefix={arXiv},
      primaryClass={cs.LG},
      url={https://arxiv.org/abs/2407.07972}, 
}

@article{wang2020adasgd,
  title={AdaSGD: Bridging the gap between SGD and Adam},
  author={Wang, Jiaxuan and Wiens, Jenna},
  journal={arXiv preprint arXiv:2006.16541},
  year={2020}
}

@article{neyshabur2014search,
  title={In search of the real inductive bias: On the role of implicit regularization in deep learning},
  author={Neyshabur, Behnam and Tomioka, Ryota and Srebro, Nathan},
  journal={arXiv preprint arXiv:1412.6614},
  year={2014}
}

@article{qian2019implicit,
  title={The implicit bias of adagrad on separable data},
  author={Qian, Qian and Qian, Xiaoyuan},
  journal={Advances in Neural Information Processing Systems},
  volume={32},
  year={2019}
}

@InProceedings{xie2024implicit,
  title = 	 {Implicit Bias of {A}dam{W}: $\ell_{\infty}$-Norm Constrained Optimization},
  author =       {Xie, Shuo and Li, Zhiyuan},
  booktitle = 	 {Proceedings of the 41st International Conference on Machine Learning},
  pages = 	 {54488--54510},
  year = 	 {2024},
  editor = 	 {Salakhutdinov, Ruslan and Kolter, Zico and Heller, Katherine and Weller, Adrian and Oliver, Nuria and Scarlett, Jonathan and Berkenkamp, Felix},
  volume = 	 {235},
  series = 	 {Proceedings of Machine Learning Research},
  month = 	 {21--27 Jul},
  publisher =    {PMLR},
}

@inproceedings{wang2021implicit,
  title={The implicit bias for adaptive optimization algorithms on homogeneous neural networks},
  author={Wang, Bohan and Meng, Qi and Chen, Wei and Liu, Tie-Yan},
  booktitle={International Conference on Machine Learning},
  pages={10849--10858},
  year={2021},
  organization={PMLR}
}

@inproceedings{reddi2018convergence,
  title={On the Convergence of Adam and Beyond},
  author={Reddi, Sashank J and Kale, Satyen and Kumar, Sanjiv},
  booktitle={International Conference on Learning Representations},
  year={2018}
}

@article{dereich2024convergence,
  title={Convergence rates for the Adam optimizer},
  author={Dereich, Steffen and Jentzen, Arnulf},
  journal={arXiv preprint arXiv:2407.21078},
  year={2024}
}

@inproceedings{shazeer2018adafactor,
  title={Adafactor: Adaptive learning rates with sublinear memory cost},
  author={Shazeer, Noam and Stern, Mitchell},
  booktitle={International Conference on Machine Learning},
  pages={4596--4604},
  year={2018},
  organization={PMLR}
}

@misc{zhang2024implicitbiasadamseparable,
      title={The Implicit Bias of Adam on Separable Data}, 
      author={Chenyang Zhang and Difan Zou and Yuan Cao},
      year={2024},
      eprint={2406.10650},
      archivePrefix={arXiv},
      primaryClass={stat.ML},
      url={https://arxiv.org/abs/2406.10650}, 
}

@misc{cattaneo2024implicitbiasadam,
      title={On the Implicit Bias of Adam}, 
      author={Matias D. Cattaneo and Jason M. Klusowski and Boris Shigida},
      year={2024},
      eprint={2309.00079},
      archivePrefix={arXiv},
      primaryClass={cs.LG},
      url={https://arxiv.org/abs/2309.00079}, 
}

@misc{cattaneo2025memoryoptimizationalgorithmsimplicitly,
      title={How Memory in Optimization Algorithms Implicitly Modifies the Loss}, 
      author={Matias D. Cattaneo and Boris Shigida},
      year={2025},
      eprint={2502.02132},
      archivePrefix={arXiv},
      primaryClass={cs.LG},
      url={https://arxiv.org/abs/2502.02132}, 
}

@article{barrett2020implicit,
  title={Implicit gradient regularization},
  author={Barrett, David GT and Dherin, Benoit},
  journal={arXiv preprint arXiv:2009.11162},
  year={2020}
}

@article{lin2018don,
  title={Don't use large mini-batches, use local SGD},
  author={Lin, Tao and Stich, Sebastian U and Patel, Kumar Kshitij and Jaggi, Martin},
  journal={arXiv preprint arXiv:1808.07217},
  year={2018}
}

@misc{li2018stochasticmodifiedequationsdynamics,
      title={Stochastic Modified Equations and Dynamics of Stochastic Gradient Algorithms I: Mathematical Foundations}, 
      author={Qianxiao Li and Cheng Tai and Weinan E},
      year={2018},
      eprint={1811.01558},
      archivePrefix={arXiv},
      primaryClass={cs.LG},
      url={https://arxiv.org/abs/1811.01558}, 
}

@inproceedings{li2021validitymodelingsgdstochastic,
 author = {Li, Zhiyuan and Malladi, Sadhika and Arora, Sanjeev},
 booktitle = {Advances in Neural Information Processing Systems},
 editor = {M. Ranzato and A. Beygelzimer and Y. Dauphin and P.S. Liang and J. Wortman Vaughan},
 pages = {12712--12725},
 publisher = {Curran Associates, Inc.},
 title = {On the Validity of Modeling SGD with Stochastic Differential Equations (SDEs)},
 url = {https://proceedings.neurips.cc/paper_files/paper/2021/file/69f62956429865909921fa916d61c1f8-Paper.pdf},
 volume = {34},
 year = {2021}
}

@misc{malladi2024sdesscalingrulesadaptive,
      title={On the SDEs and Scaling Rules for Adaptive Gradient Algorithms}, 
      author={Sadhika Malladi and Kaifeng Lyu and Abhishek Panigrahi and Sanjeev Arora},
      year={2024},
      eprint={2205.10287},
      archivePrefix={arXiv},
      primaryClass={cs.LG},
      url={https://arxiv.org/abs/2205.10287}, 
}

@inproceedings{damian2021label,
 author = {Damian, Alex and Ma, Tengyu and Lee, Jason D},
 booktitle = {Advances in Neural Information Processing Systems},
 editor = {M. Ranzato and A. Beygelzimer and Y. Dauphin and P.S. Liang and J. Wortman Vaughan},
 pages = {27449--27461},
 publisher = {Curran Associates, Inc.},
 title = {Label Noise SGD Provably Prefers Flat Global Minimizers},
 url = {https://proceedings.neurips.cc/paper_files/paper/2021/file/e6af401c28c1790eaef7d55c92ab6ab6-Paper.pdf},
 volume = {34},
 year = {2021}
}

@article{soudry2018implicit,
  title={The implicit bias of gradient descent on separable data},
  author={Soudry, Daniel and Hoffer, Elad and Nacson, Mor Shpigel and Gunasekar, Suriya and Srebro, Nathan},
  journal={Journal of Machine Learning Research},
  volume={19},
  number={70},
  pages={1--57},
  year={2018}
}

@misc{garipov2018losssurfacesmodeconnectivity,
      title={Loss Surfaces, Mode Connectivity, and Fast Ensembling of DNNs}, 
      author={Timur Garipov and Pavel Izmailov and Dmitrii Podoprikhin and Dmitry Vetrov and Andrew Gordon Wilson},
      year={2018},
      eprint={1802.10026},
      archivePrefix={arXiv},
      primaryClass={stat.ML},
      url={https://arxiv.org/abs/1802.10026}, 
}

@inproceedings{zhang2017understanding,
title={Understanding deep learning requires rethinking generalization},
author={Chiyuan Zhang and Samy Bengio and Moritz Hardt and Benjamin Recht and Oriol Vinyals},
booktitle={International Conference on Learning Representations},
year={2017},
url={https://openreview.net/forum?id=Sy8gdB9xx}
}

@inproceedings{saunshi2024inductive,
 author = {Saunshi, Nikunj and Karp, Stefani and Krishnan, Shankar and Miryoosefi, Sobhan and Reddi, Sashank J. and Kumar, Sanjiv},
 booktitle = {Advances in Neural Information Processing Systems},
 editor = {A. Globerson and L. Mackey and D. Belgrave and A. Fan and U. Paquet and J. Tomczak and C. Zhang},
 pages = {71437--71464},
 publisher = {Curran Associates, Inc.},
 title = {On the Inductive Bias of Stacking Towards Improving Reasoning},
 url = {https://proceedings.neurips.cc/paper_files/paper/2024/file/837bc5db12f3d394d220815a7687340c-Paper-Conference.pdf},
 volume = {37},
 year = {2024}
}

@inproceedings{keskar2017on,
title={On Large-Batch Training for Deep Learning: Generalization Gap and Sharp Minima},
author={Nitish Shirish Keskar and Dheevatsa Mudigere and Jorge Nocedal and Mikhail Smelyanskiy and Ping Tak Peter Tang},
booktitle={International Conference on Learning Representations},
year={2017},
url={https://openreview.net/forum?id=H1oyRlYgg}
}

@inproceedings{lyu2020gradient,
title={Gradient Descent Maximizes the Margin of Homogeneous Neural Networks},
author={Kaifeng Lyu and Jian Li},
booktitle={International Conference on Learning Representations},
year={2020},
url={https://openreview.net/forum?id=SJeLIgBKPS}
}

@InProceedings{nacson2019lexicographic,
  title = 	 {Lexicographic and Depth-Sensitive Margins in Homogeneous and Non-Homogeneous Deep Models},
  author =       {Nacson, Mor Shpigel and Gunasekar, Suriya and Lee, Jason and Srebro, Nathan and Soudry, Daniel},
  booktitle = 	 {Proceedings of the 36th International Conference on Machine Learning},
  pages = 	 {4683--4692},
  year = 	 {2019},
  editor = 	 {Chaudhuri, Kamalika and Salakhutdinov, Ruslan},
  volume = 	 {97},
  series = 	 {Proceedings of Machine Learning Research},
  month = 	 {09--15 Jun},
  publisher =    {PMLR},
}

@article{hochreiter1997flat,
    author = {Hochreiter, Sepp and Schmidhuber, Jürgen},
    title = {Flat Minima},
    journal = {Neural Computation},
    volume = {9},
    number = {1},
    pages = {1-42},
    year = {1997},
    month = {01},
    issn = {0899-7667},
    doi = {10.1162/neco.1997.9.1.1},
    url = {https://doi.org/10.1162/neco.1997.9.1.1},
    eprint = {https://direct.mit.edu/neco/article-pdf/9/1/1/813385/neco.1997.9.1.1.pdf},
}

@inproceedings{jiang2020fantastic,
title={Fantastic Generalization Measures and Where to Find Them},
author={Yiding Jiang and Behnam Neyshabur and Hossein Mobahi and Dilip Krishnan and Samy Bengio},
booktitle={International Conference on Learning Representations},
year={2020},
url={https://openreview.net/forum?id=SJgIPJBFvH}
}

@inproceedings{foret2021sharpnessaware,
title={Sharpness-aware Minimization for Efficiently Improving Generalization},
author={Pierre Foret and Ariel Kleiner and Hossein Mobahi and Behnam Neyshabur},
booktitle={International Conference on Learning Representations},
year={2021},
url={https://openreview.net/forum?id=6Tm1mposlrM}
}

@article{wang2023marginal,
  title={The marginal value of momentum for small learning rate sgd},
  author={Wang, Runzhe and Malladi, Sadhika and Wang, Tianhao and Lyu, Kaifeng and Li, Zhiyuan},
  journal={arXiv preprint arXiv:2307.15196},
  year={2023}
}

@article{hinton2012neural,
  title={Neural networks for machine learning lecture 6a overview of mini-batch gradient descent},
  author={Hinton, Geoffrey and Srivastava, Nitish and Swersky, Kevin},
  journal={Cited on},
  volume={14},
  number={8},
  pages={2},
  year={2012}
}

@inproceedings{haochen2021shape,
  title={Shape matters: Understanding the implicit bias of the noise covariance},
  author={HaoChen, Jeff Z and Wei, Colin and Lee, Jason and Ma, Tengyu},
  booktitle={Conference on Learning Theory},
  pages={2315--2357},
  year={2021},
  organization={PMLR}
}

@inproceedings{zou2019sufficient,
  title={A sufficient condition for convergences of adam and rmsprop},
  author={Zou, Fangyu and Shen, Li and Jie, Zequn and Zhang, Weizhong and Liu, Wei},
  booktitle={Proceedings of the IEEE/CVF Conference on computer vision and pattern recognition},
  pages={11127--11135},
  year={2019}
}

@inproceedings{shi2021rmsprop,
  title={Rmsprop converges with proper hyperparameter},
  author={Shi, Naichen and Li, Dawei},
  booktitle={International conference on learning representation},
  year={2021}
}

@article{zhang2022adam,
  title={Adam can converge without any modification on update rules},
  author={Zhang, Yushun and Chen, Congliang and Shi, Naichen and Sun, Ruoyu and Luo, Zhi-Quan},
  journal={Advances in neural information processing systems},
  volume={35},
  pages={28386--28399},
  year={2022}
}

@inproceedings{NEURIPS2018_90365351,
 author = {Zaheer, Manzil and Reddi, Sashank and Sachan, Devendra and Kale, Satyen and Kumar, Sanjiv},
 booktitle = {Advances in Neural Information Processing Systems},
 editor = {S. Bengio and H. Wallach and H. Larochelle and K. Grauman and N. Cesa-Bianchi and R. Garnett},
 pages = {},
 publisher = {Curran Associates, Inc.},
 title = {Adaptive Methods for Nonconvex Optimization},
 url = {https://proceedings.neurips.cc/paper_files/paper/2018/file/90365351ccc7437a1309dc64e4db32a3-Paper.pdf},
 volume = {31},
 year = {2018}
}

@inproceedings{10.1145/3637528.3671718,
author = {Wang, Bohan and Zhang, Yushun and Zhang, Huishuai and Meng, Qi and Sun, Ruoyu and Ma, Zhi-Ming and Liu, Tie-Yan and Luo, Zhi-Quan and Chen, Wei},
title = {Provable Adaptivity of Adam under Non-uniform Smoothness},
year = {2024},
isbn = {9798400704901},
publisher = {Association for Computing Machinery},
address = {New York, NY, USA},
url = {https://doi.org/10.1145/3637528.3671718},
doi = {10.1145/3637528.3671718},
booktitle = {Proceedings of the 30th ACM SIGKDD Conference on Knowledge Discovery and Data Mining},
pages = {2960–2969},
numpages = {10},
location = {Barcelona, Spain},
series = {KDD '24}
}

@misc{guo2025unifiedconvergenceanalysisadaptive,
      title={Unified Convergence Analysis for Adaptive Optimization with Moving Average Estimator}, 
      author={Zhishuai Guo and Yi Xu and Wotao Yin and Rong Jin and Tianbao Yang},
      year={2025},
      eprint={2104.14840},
      archivePrefix={arXiv},
      primaryClass={math.OC},
      url={https://arxiv.org/abs/2104.14840}, 
}

@misc{iiduka2022theoreticalanalysisadamusing,
      title={Theoretical analysis of Adam using hyperparameters close to one without Lipschitz smoothness}, 
      author={Hideaki Iiduka},
      year={2022},
      eprint={2206.13290},
      archivePrefix={arXiv},
      primaryClass={cs.LG},
      url={https://arxiv.org/abs/2206.13290}, 
}

@misc{wang2024convergenceadamnonuniformsmoothness,
      title={On the Convergence of Adam under Non-uniform Smoothness: Separability from SGDM and Beyond}, 
      author={Bohan Wang and Huishuai Zhang and Qi Meng and Ruoyu Sun and Zhi-Ming Ma and Wei Chen},
      year={2024},
      eprint={2403.15146},
      archivePrefix={arXiv},
      primaryClass={cs.LG},
      url={https://arxiv.org/abs/2403.15146}, 
}

@article{zhang2024convergence,
  title={Convergence guarantees for rmsprop and adam in generalized-smooth non-convex optimization with affine noise variance},
  author={Zhang, Qi and Zhou, Yi and Zou, Shaofeng},
  journal={arXiv preprint arXiv:2404.01436},
  year={2024}
}

@misc{hong2023highprobabilityconvergenceadam,
      title={High Probability Convergence of Adam Under Unbounded Gradients and Affine Variance Noise}, 
      author={Yusu Hong and Junhong Lin},
      year={2023},
      eprint={2311.02000},
      archivePrefix={arXiv},
      primaryClass={math.OC},
      url={https://arxiv.org/abs/2311.02000}, 
}

@misc{smith2021originimplicitregularizationstochastic,
      title={On the Origin of Implicit Regularization in Stochastic Gradient Descent}, 
      author={Samuel L. Smith and Benoit Dherin and David G. T. Barrett and Soham De},
      year={2021},
      eprint={2101.12176},
      archivePrefix={arXiv},
      primaryClass={cs.LG},
      url={https://arxiv.org/abs/2101.12176}, 
}

@misc{geiping2022stochastictrainingnecessarygeneralization,
      title={Stochastic Training is Not Necessary for Generalization}, 
      author={Jonas Geiping and Micah Goldblum and Phillip E. Pope and Michael Moeller and Tom Goldstein},
      year={2022},
      eprint={2109.14119},
      archivePrefix={arXiv},
      primaryClass={cs.LG},
      url={https://arxiv.org/abs/2109.14119}, 
}

@misc{novack2022disentanglingmechanismsimplicitregularization,
      title={Disentangling the Mechanisms Behind Implicit Regularization in SGD}, 
      author={Zachary Novack and Simran Kaur and Tanya Marwah and Saurabh Garg and Zachary C. Lipton},
      year={2022},
      eprint={2211.15853},
      archivePrefix={arXiv},
      primaryClass={cs.LG},
      url={https://arxiv.org/abs/2211.15853}, 
}

@misc{zhao2022penalizinggradientnormefficiently,
      title={Penalizing Gradient Norm for Efficiently Improving Generalization in Deep Learning}, 
      author={Yang Zhao and Hao Zhang and Xiuyuan Hu},
      year={2022},
      eprint={2202.03599},
      archivePrefix={arXiv},
      primaryClass={cs.LG},
      url={https://arxiv.org/abs/2202.03599}, 
}

@misc{karakida2023understandinggradientregularizationdeep,
      title={Understanding Gradient Regularization in Deep Learning: Efficient Finite-Difference Computation and Implicit Bias}, 
      author={Ryo Karakida and Tomoumi Takase and Tomohiro Hayase and Kazuki Osawa},
      year={2023},
      eprint={2210.02720},
      archivePrefix={arXiv},
      primaryClass={cs.LG},
      url={https://arxiv.org/abs/2210.02720}, 
}

@article{li2021happens,
  title={What Happens after SGD Reaches Zero Loss?--A Mathematical Framework},
  author={Li, Zhiyuan and Wang, Tianhao and Arora, Sanjeev},
  journal={arXiv preprint arXiv:2110.06914},
  year={2021}
}

@book{hirsch1977invariant,
  author = {Hirsch, Morris W. and Pugh, Charles C. and Shub, Michael},
  title = {Invariant Manifolds},
  series = {Lecture Notes in Mathematics},
  volume = {583},
  publisher = {Springer},
  address = {Berlin, Heidelberg},
  year = {1977},
  doi = {10.1007/BFb0092042}
}

@article{duchi2011adaptive,
  author = {Duchi, John and Hazan, Elad and Singer, Yoram},
  journal = {Journal of Machine Learning Research},
  number = {Jul},
  pages = {2121--2159},
  title = {Adaptive subgradient methods for online learning and stochastic optimization},
  volume = 12,
  year = 2011
}

@misc{jordan2024muon,
  author       = {Keller Jordan and Yuchen Jin and Vlado Boza and Jiacheng You and
                  Franz Cesista and Laker Newhouse and Jeremy Bernstein},
  title        = {Muon: An optimizer for hidden layers in neural networks},
  year         = {2024},
  url          = {https://kellerjordan.github.io/posts/muon/}
}

@article{eldering2018,
   title={Global linearization and fiber bundle structure of invariant manifolds},
   volume={31},
   ISSN={1361-6544},
   url={http://dx.doi.org/10.1088/1361-6544/aaca8d},
   DOI={10.1088/1361-6544/aaca8d},
   number={9},
   journal={Nonlinearity},
   publisher={IOP Publishing},
   author={Eldering, Jaap and Kvalheim, Matthew and Revzen, Shai},
   year={2018},
   month=Aug, pages={4202–4245} }

@misc{cattaneo2026minibatch,
  title = {The Effect of Mini-Batch Noise on the Implicit Bias of {Adam}},
  author = {Cattaneo, Matias D. and Shigida, Boris},
  year = {2026},
  eprint = {2602.01642},
  archivePrefix = {arXiv},
  primaryClass = {cs.LG},
  url = {https://arxiv.org/abs/2602.01642}
}

@inproceedings{baek2026persample,
  title = {Implicit Bias of Per-sample {Adam} on Separable Data: Departure from the Full-batch Regime},
  author = {Baek, Beomhan and Song, Minhak and Yun, Chulhee},
  booktitle = {International Conference on Learning Representations},
  year = {2026},
  url = {https://arxiv.org/abs/2510.26303}
}

@inproceedings{gronich2026homogeneous,
  title = {The Implicit Bias of {Adam} and {Muon} on Smooth Homogeneous Neural Networks},
  author = {Gronich, Eitan and Vardi, Gal},
  booktitle = {International Conference on Machine Learning},
  year = {2026},
  url = {https://arxiv.org/abs/2602.16340}
}

@misc{fan2026twofaces,
  title = {On the Two Faces of {Adam} in Separable Linear Classification},
  author = {Fan, Chen and Szepesv{\'a}ri, Csaba},
  year = {2026},
  eprint = {2609.33904},
  archivePrefix = {arXiv},
  primaryClass = {cs.LG},
  url = {https://arxiv.org/abs/2609.33904}
}

@misc{singh2026basis,
  title = {The Loss Does Not See the Basis, but {Adam} Does},
  author = {Singh, Devender},
  year = {2026},
  eprint = {2608.05136},
  archivePrefix = {arXiv},
  primaryClass = {cs.LG},
  url = {https://arxiv.org/abs/2608.05136}
}

@inproceedings{vasudeva2025rich,
  title = {The Rich and the Simple: On the Implicit Bias of {Adam} and {SGD}},
  author = {Vasudeva, Bhavya and Lee, Jung Whan and Sharan, Vatsal and Soltanolkotabi, Mahdi},
  booktitle = {Advances in Neural Information Processing Systems},
  year = {2025},
  url = {https://arxiv.org/abs/2505.24022}
}

@misc{gronich2026watch,
  title = {Watch Your Step: {Adam}'s Margin Maximization Bias Depends on the Learning Rate Schedule},
  author = {Gronich, Eitan and Vardi, Gal},
  year = {2026},
  eprint = {2611.01929},
  archivePrefix = {arXiv},
  primaryClass = {cs.LG},
  url = {https://arxiv.org/abs/2611.01929}
}

@misc{depavia2025rotations,
  title = {How do simple rotations affect the implicit bias of {Adam}?},
  author = {DePavia, Adela and Charisopoulos, Vasileios and Willett, Rebecca},
  year = {2025},
  eprint = {2510.23804},
  archivePrefix = {arXiv},
  primaryClass = {cs.LG},
  url = {https://arxiv.org/abs/2510.23804}
}
\bibliographystyle{iclr2025_conference}

\newpage

\tableofcontents

\newpage

\appendix
\crefalias{section}{appendix}
\crefalias{subsection}{subappendix}
\crefalias{subsubsection}{subsubappendix}

\section{Detailed Background of Katzenberger's Theorem}\label{app:kat-detail}

\subsection{Intuition of Limiting Flow Near Manifold From \texorpdfstring{\citet{katzenberger1991solutions}}{Katzenberger (1991)}}
\label{sec:kat-intuition}

Intuitively, \citet{katzenberger1991solutions} studied a sequence of stochastic processes $\{\mX_n(t)\}_{n=1}^\infty$ whose dynamics are determined by two effects: a deterministic drift and a stochastic perturbation. The deterministic drift drives the state toward an asymptotically stable manifold of equilibria of the flow, denoted by $\Gamma$, while the stochastic perturbation keeps pushing the state away from it. As $n$ increases, the drift becomes increasingly strong. As a result, whenever the noise moves the state away from $\Gamma$, the drift quickly pulls it back. In the limit $n\to\infty$, the process is therefore confined to $\Gamma$. 

However, the repeated effect of the stochastic perturbation and the deterministic drift does not disappear. Instead, it gives rise to a nontrivial stochastic motion along $\Gamma$, which is similar to the motion of $\vtheta$ in \Cref{fig:physical-picture-merged} discussed in \Cref{sec:illustration}. 
Katzenberger characterized this limiting process with $n\to\infty$ on the manifold and derive the corresponding SDE. 

\subsection{Mathematical formulation of \citet{katzenberger1991solutions}}

We now formulate the stochastic processes and the proof ideas behind \citet{katzenberger1991solutions} mathematically. \citet{katzenberger1991solutions} studies the limiting behavior of a sequence of stochastic processes $\{\mX_n\}$ satisfying
\begin{equation}
\label{eq:katzenberger}
\mX_n(t)
=
\mX_0
+
\int_0^t \sigma(\mX_n(s-))\,\dd \mZ_n(s)
+
\int_0^t F(\mX_n(s-))\,\dd A_n(s).
\end{equation}

The equation decomposes the evolution of $\mX_n(t)$ into two parts. 
The first integral represents the accumulated stochastic perturbation, while the second describes the motion generated by a deterministic vector field $F$. 
Here $\sigma:\mathbb R^d\to\mathbb R^{d\times e},$ and $\mZ_n$ is an $\mathbb R^e$-valued stochastic process. Thus, the term $\sigma(\mX_n(s-))\,\dd\mZ_n(s)$
describes how the noise changes the state at time $s$. Here $\mX_n(s-)$ denotes the state immediately before time $s$, which is needed because the stochastic process may have jumps. To understand the second term, first ignore the noise and consider the ODE $\frac{\dd \vx(u)}{\dd u}=F(\vx(u)).$ For an initial point $\vx\in\mathbb R^d$, let $\vphi_F(\vx,u)$ denote its solution at time $u$, so that
\[
\partial_u\vphi_F(\vx,u)
=
F(\vphi_F(\vx,u)),
\qquad
\vphi_F(\vx,0)=\vx.
\]
The map $u\mapsto\vphi_F(\vx,u)$ describes the trajectory obtained by following the vector field $F$ from $\vx$.

The manifold $\Gamma$ consists of the equilibrium points of this flow. 
Equivalently,
\[
\Gamma
=
\{\vx\in\mathbb R^d:F(\vx)=0\}
=
\left\{
\vx\in\mathbb R^d:
\vphi_F(\vx,u)=\vx
\text{ for all }u\geq 0
\right\}.
\]
We assume that $\Gamma$ is asymptotically stable, so trajectories starting near $\Gamma$ are driven toward it by the flow of $F$. The process $A_n$ controls how quickly this deterministic flow acts and for which we will call it as a \textit{clock}. It is nondecreasing with $A_n(0)=0$, and for every fixed $T>\varepsilon>0$,
\[
\inf_{0\leq s\leq T-\varepsilon}
\left(
A_n(s+\varepsilon)-A_n(s)
\right)
\longrightarrow\infty.
\]
The clock condition means that the time elapsed along the flow of $F$ during any fixed interval of length $\varepsilon$ grows without bound as $n\to\infty$. Since this flow drives nearby states toward $\Gamma$, the drift pulls the process back toward the manifold on an increasingly short timescale.

Now suppose that the initial state $\mX_n(0)$ is already close to the manifold $\Gamma$. Recall that $\mZ_n$ controls the accumulation of stochastic perturbations over time. We are interested in the limiting dynamics of $\mX_n$ when $\mZ_n$ converges in distribution to a Brownian motion $\mW$ as $n\to\infty$.

Since the drift vanishes on $\Gamma$, one might naively expect that the limiting dynamics are determined only by the noise projected onto the manifold. 
The key observation of \citet{katzenberger1991solutions} is that this \textbf{is not quite correct}. A stochastic perturbation first moves the state slightly away from $\Gamma$, after which the strong drift almost instantaneously pulls it back. 
The combination of these two effects can produce an additional deterministic motion along the manifold.

To describe this effect, define
\[
\Phi_F(\vx)
=
\lim_{u\to\infty}\vphi_F(\vx,u),
\]
which is the point on $\Gamma$ reached by following the flow generated by $F$ from $\vx$. 
Thus, $\Phi_F$ maps a point near $\Gamma$ to the equilibrium point toward which the deterministic flow drives it.

Consider a state $\mX_n(t)$ close to $\Gamma$. 
During an infinitesimal time interval $\dd t$, the stochastic perturbation changes the state by
\[
\delta
=
\sigma(\mX_n(t))\,\dd\mW_t.
\]
The strong drift then rapidly sends the perturbed state $\mX_n(t)+\delta$ to $\Phi_F(\mX_n(t)+\delta).$ Expanding $\Phi_F$ around $\mX_n(t)$ gives
\begin{align*}
\Phi_F(\mX_n(t)+\delta)
-
\Phi_F(\mX_n(t))
&\approx
\partial\Phi_F(\mX_n(t))\,\delta
+
\frac12
\partial^2\Phi_F(\mX_n(t))[\delta,\delta].
\end{align*}
Since $\delta$ is of order $\sqrt{\dd t}$, the first term is of order $\sqrt{\dd t}$ while the second term is of order $\dd t$. Using $\delta=\sigma(\mX_n(t))\,\dd\mW_t$ and the It\^o relation $\dd\mW_t\,\dd\mW_t^\top = \mI\,\dd t,$ we obtain
\begin{align*}
\Phi_F(\mX_n(t)+\delta)
-
\Phi_F(\mX_n(t))
&\approx
\partial\Phi_F(\mX_n(t))
\sigma(\mX_n(t))\,\dd\mW_t
\\
&\quad+
\frac12
\partial^2\Phi_F(\mX_n(t))
\left[
\sigma(\mX_n(t))
\sigma(\mX_n(t))^\top
\right]
\dd t.
\end{align*}
Here, for a matrix $\mC$,
\[
\partial^2\Phi_F(\vx)[\mC]
:=
\sum_{i,j}
C_{ij}\,
\partial_{ij}\Phi_F(\vx)
\]
denotes the concentration of the second derivative of $\Phi_F$ with $\mC$.

This expansion shows the two effects that remain in the limit. 
The first order term gives the stochastic motion along $\Gamma$, while the second order term produces an additional deterministic drift. 
Although each stochastic perturbation has zero mean, its second order effect does not vanish because a Brownian increment has size $\sqrt{\dd t}$ and hence its square has size $\dd t$. Under the convergence assumptions of \citet{katzenberger1991solutions}, if $\mZ_n \Rightarrow \mW,$ where $\mW$ is Brownian motion, the limiting process $\mX$ remains on $\Gamma$ and satisfies
\begin{equation}
\label{eq:katzenberger-SDE}
\dd\mX
=
\partial\Phi_F(\mX)
\sigma(\mX)\,\dd\mW_t
+
\frac12
\partial^2\Phi_F(\mX)
\left[
\sigma(\mX)\sigma(\mX)^\top
\right]
\dd t,
\qquad
\mX\in\Gamma,
\quad
t\leq\lambda.
\end{equation}
Here $\lambda$ is a localization time that keeps the process inside the neighborhood where the assumptions on the flow and the projection $\Phi_F$ hold.

\section{Our approach: multiscale manifold reduction
}
\label{sec:proof-sketch}

In this section, we explain how we derive the slow SDEs in \Cref{sec:main-results}, focusing on the case $1\le \alpha<2$.
The picture in \Cref{sec:illustration} suggests using the relative timescales of $\vtheta$ and $\vv$ to analyze their coupled updates. The main difficulty is to justify this analysis over $\cO(\eta^{-2})$ iterations, since small errors in individual updates may accumulate. 
Recall that in \Cref{sec:illustration}, we introduced three speeds: $\cO(\eta^{1}), \cO(\eta^{\alpha}), \cO(\eta^{2})$, corresponding respectively to how quickly $\vtheta$ returns close to $\Gamma$, how quickly $\vv$ responds to its target, and how quickly the projected point $\vzeta$ moves along $\Gamma$. We therefore consider $1$-scheme $(\alpha=1)$ and schemes $(1,2)$ $(1<\alpha<2)$ separately. For the $1$-scheme, $\vtheta$ and $\vv$ have the same speed scale, so we project their coupled
flow onto its equilibrium manifold. For schemes $(1,2)$, we use \emph{multiscale manifold reduction}: we first project the parameter $\vtheta$ to $\vzeta\in\Gamma$ with $\vv$ held fixed, then show that the $\vv$ tracks its target $U(\vzeta)$. We now proceed to the proof of the main theorems \Cref{thm:one-scheme-weak-approximation-prelim,thm:weak-approximation-prelim} in detail.

\paragraph{Momentum reduction.}
 The first key observation is that the first momentum $\vm_k$ has little contribution on iteration $k+N$ with large $N$ and therefore can be removed. Therefore we want to remove $\vm_k$ from the leading term of the parameter increment. Rearranging the first recursion of AGM gives 
 \[
 \vm_{k+1}=\vg_k-\frac{\beta_1}{1-\beta_1}(\vm_{k+1}-\vm_k).
 \]
 

Therefore
\[
\vtheta_{k+1}-\vtheta_k=-\eta S(\vv_{k+1})\vm_{k+1}=-\eta S(\vv_{k+1})\left(\vg_k-\frac{\beta_1}{1-\beta_1}(\vm_{k+1}-\vm_k)\right).
\]
Upon observing this structure, we introduce the adjusted parameter
\[
\widehat\vtheta_k:=\vtheta_k-\eta\frac{\beta_1}{1-\beta_1}S(\vv_k)\vm_k
\]
and prove that $\sup_k\norm{\widehat\vtheta_{k}-\vtheta_k}=\O(\eta)$ almost surely in \Cref{lem:momentum-corrector}. The recursion of $\widehat\vtheta_k$ can be written as
\[
\widehat\vtheta_{k+1}-\widehat\vtheta_k=-\eta S(\vv_k)\vg_k+e_{\eta,k+1},
\]
where
\[
e_{\eta,k+1}=-\frac{\eta}{1-\beta_1}\left(S(\vv_{k+1})-S(\vv_k)\right)\vm_{k+1}.
\]
Therefore we only need to bound the sum of the error $\sum\norm{e_{\eta,k+1}}$ and analyze the adjusted parameter without the first momentum $\vm_k$. Since $\norm{S(\vv_{k+1})-S(\vv_k)}\le C\eta^{\alpha}$, the error satisfies
\[
\sum_{k<N_\eta(T)}\norm{e_{\eta,k+1}}\le C N_\eta(T)\eta^{\alpha+1}\le C_T\eta^{\alpha-1}.
\]
This bound tends to zero for $\alpha>1$. At $\alpha=1$, \Cref{eq:one-scheme-one-step-generator-error} gives the desired bound for the accumulated error. This allows us to analyze the adjusted parameter $\widehat\vtheta_k$ with a recursion without the momentum $\vm_k$ in the leading term.




\paragraph{Convergence to the minimizer manifold.}
As a preliminary of the main proof, we need to prove that the parameter moves toward $\Gamma$ and stays near the manifold. Let $F(\vtheta):=\cL(\vtheta)-\cL^*$. Inside a neighborhood $\cU$ of $\Gamma$, \Cref{lem:agm-convergence-geometry} gives that $F(\vtheta)\asymp\operatorname{dist}(\vtheta, \Gamma)^2$.
The descent lemma \Cref{lem:agm-convergence-descent} further gives that inside $\cU$, we have 
\[
\E[F(\widehat\vtheta_{k+1})\mid\cF_k]\le(1-c\eta)F(\widehat\vtheta_k)+C\eta^2
\]
for some constant $c>0$. Note that $1-c\eta<1$ makes $F$ tend to decrease. We use this estimation to prove that
\[
\sP\left(\max_{k_{\mathrm b}\le k\le N}F(\vtheta_k)>C\eta\log(1/\eta)\right)\le\eta+(N+1)e^{-c_*/\eta}\to0,
\]
where $k_{\mathrm b}:=\Theta(\eta^{-1}\log(1/\eta))$ and $N=\Theta(\eta^{-2})$. Therefore $\max_{k_{\mathrm b}\le k\le N}\operatorname{dist}(\vtheta_k, \Gamma)=o_\sP(1)$. Furthermore, \Cref{lem:one-scheme-exit-probability} and \Cref{cor:vanishing-exit-probability-alpha} prove that the parameters will stay near the manifold $\Gamma$ with probability tending to $1$ as $\eta\to0$. These results give the convergence guarantee of the proof. From now on, the index stands for the number of iterations after the approaching-manifold period of $K_0:=\lfloor C\eta^{-\alpha}\log(1/\eta)\rfloor$ iterations, as stated in the main theorems.

\paragraph{Projection onto the minimizer manifold.}
Recall that the SDEs \eqref{eq:one-scheme-sde-prelim} and \eqref{eq:AGMs-SDE} are about the projection $\vzeta$. We study the dynamics of the projection instead of the original parameters. The previous step places the iterates near $\Gamma$. We now determine their motion along $\Gamma$ by replacing $\vtheta_k$ with its projection $\vzeta_k$. This step identifies the projected drift and covariance.

\subparagraph{The $1$-scheme.}
For the $1$-scheme, we use the coupled flow in \eqref{def:joint-flow} with the vector field $\vf$ and the equilibrium manifold $\cM=\{\iota(\vzeta):\vzeta\in\Gamma\}$, where $\iota(\vzeta):=(\vzeta, U(\vzeta))$. \Cref{cor:one-scheme-projection-derivatives-1} gives that $\partial\pi(\vx)\vf(\vx)=\vzero$. Therefore the first order deterministic drift vanishes.

Let $\widehat{\mX}_k:=(\widehat{\vtheta}_k,\vv_k)$. Using \eqref{eq:one-scheme-joint-expansion}, we expand $\pi(\widehat{\mX}_{k+1})-\pi(\widehat{\mX}_k)$ through second order. The order $\eta$ projected noise remains and determines the diffusion coefficient. At order $\eta^2$, the conditional mean contains the projected correction $\partial\pi(\iota(\vzeta))\vb_{\vzeta}$ and the curvature term $\frac12\partial^2\pi(\iota(\vzeta))[\mC_{\vzeta}]$. The remaining momentum contributions are controlled after projection by \eqref{eq:one-scheme-projected-vanishing}. These calculations give \eqref{eq:one-scheme-sde-prelim}:
\[
\dd\vzeta=\partial\pi(\iota(\vzeta))\mC_\vzeta^{1/2}\dd\vW_t+\left(\partial\pi(\iota(\vzeta))\vb_\vzeta+\frac12\partial^2\pi(\iota(\vzeta))[\mC_\vzeta]\right)\dd t.
\]
It remains to justify accumulating the expansion over $\cO(\eta^{-2})$ steps. \Cref{lem:one-scheme-exit-probability} gives $\sup_k\operatorname{dist}(\widehat\vX_k,\cM)=o_{\sP}(1)$ and Lemma~\ref{lem:one-scheme-projected-moments} bounds its conditional expectation errors using \eqref{eq:one-scheme-projected-vanishing}. We therefore prove that
\[
\sum_k\eta^2\left(\operatorname{dist}(\widehat\vX_k,\cM)+\operatorname{dist}(\widehat\vX_k,\cM)^2+\eta\right)=o_{\sP}(1).
\]
Therefore the projections have a vanishing error with the generator of the SDE \eqref{eq:one-scheme-sde-prelim}, as stated in \eqref{eq:one-scheme-generator-error}.

\subparagraph{Schemes $(1,2)$: Multiscale Manifold Reduction.}
For schemes $(1,2)$, our goal is to prove that $\vv_k$ can be replaced by $U(\vzeta_k)$. We first show that the projection $\vzeta$ moves slowly. Define
\[
\Psi(\vtheta,\vv):=\Phi_{S(\vv)}(\vtheta),\qquad \widehat\vzeta_k:=\Psi(\widehat\vtheta_k,\vv_k),\qquad \vr_k:=\widehat\vtheta_k-\widehat\vzeta_k,\qquad \ve_k:=\vv_k-U(\widehat\vzeta_k).
\]
Equations~\eqref{eq:projection-kills-drift-alpha} and~\eqref{eq:DvPhi-small-alpha} give
\[
\partial_\vtheta\Psi(\vtheta,\vv)S(\vv)\nabla\cL(\vtheta)=\vzero,\qquad \norm{\partial_\vv\Psi(\widehat\vtheta_k,\vv_k)}\le C\norm{\vr_k}.
\]
The first identity removes the parameter drift. The second makes changes in $\vv$ have little effect on the projection near $\Gamma$, but their accumulation over the full interval still needs a bound. To control the bound, \eqref{eq:corrected-normal-energy-alpha} and \Cref{lem:adaptive-error-energy-alpha} first prove that
\[
\sup_k\norm{\vr_k}=o_{\sP}(1),\qquad \sum_k\eta\norm{\vr_k}^2=\cO_{\sP}(1),\qquad \sum_k\lambda_\eta\norm{\ve_k}^2=\cO_{\sP}(1).
\]
Since $\E[\Delta\vv_{k+1}\mid\cF_k]=\lambda_\eta(\bar U(\vtheta_k)-\vv_k)$ and $\norm{\bar U(\vtheta_k)-\vv_k}\le\norm{\ve_k}+C\norm{\vr_k}+C\eta$, the main product in the projected mean is controlled by
\[
\sum_k\lambda_\eta\norm{\vr_k}\norm{\ve_k}\le\left(\frac{\lambda_\eta}{\eta}\sum_k\eta\norm{\vr_k}^2\right)^{1/2}\left(\sum_k\lambda_\eta\norm{\ve_k}^2\right)^{1/2}=o_{\sP}(1).
\]
\Cref{lem:DvPhi-Dv-vanishes-alpha}, \Cref{lem:mixed-v-terms-vanish-alpha} and \Cref{lem:zeta-reduced-increment-alpha} control the rest terms. Combining all the estimations, the projected parameter moves little over intervals containing $o(\eta^{-2})$ steps. More precisely, \Cref{lem:zeta-small-window-proof-alpha} proves, for $R_\eta:=\lceil\lambda_\eta^{-1}\log(1/\eta)\rceil$,
\[
\eta^2R_\eta=\cO(\eta^{2-\alpha}\log(1/\eta))\to0,\qquad \sup_{\substack{0\le k\le n\le N_\eta(\tau_\eta)\\n-k\le R_\eta}}\norm{\vzeta_n-\vzeta_k}=o_{\sP}(1).
\]

We then show that $\vv_k$ tracks $U(\vzeta_k)$. By \eqref{eq:momentum-corrected-coordinate-close-alpha}, $\norm{\vtheta_k-\vzeta_k}\le\|\vr_k\|+C\eta.$
Since the nonnegative weights sum to at most one, the Lipschitz continuity of $\bar U$ and $\bar U|_\Gamma=U$ give
\[
\sup_{n\le N_\eta(\tau_\eta)}\left\|\lambda_\eta\sum_{k<n}\beta_2^{n-1-k}\left(\bar U(\vtheta_k)-U(\vzeta_k)\right)\right\|\le C\sup_{k\le N_\eta(\tau_\eta)}\|\vr_k\|+C\eta=o_{\mathbb P}(1).
\]
Replacing $\bar U(\vtheta_k)$ by $U(\vzeta_k)$ costs at most $C\sup_k\norm{\vtheta_k-\vzeta_k}=o_{\sP}(1)$. Old samples with $n-k>R_\eta$ have total weight at most $\beta_2^{R_\eta}\le\eta$, while the displayed window bound controls recent changes in $U(\vzeta_k)$. The same split also controls $\beta_2^n(U(\vzeta_0)-U(\vzeta_n))$. Since $\|\vv_0-U(\vzeta_0)\|=o_{\mathbb P}(1)$ by \eqref{eq:burn-in-v-matching-alpha}, \Cref{lem:v-fast-tracking-alpha} therefore gives
\[
\sup_{n\le N_\eta(\tau_\eta)}\norm{\vv_n-U(\vzeta_n)}=o_{\sP}(1),
\]
as desired. The two steps can be summarized as follows:
\[
(\vtheta_k,\vv_k)
\xrightarrow{\ \Phi_{S(\vv_k)}\ }(\vzeta_k,\vv_k)
\xrightarrow{\ \vv_k\approx U(\vzeta_k)\ }(\vzeta_k,U(\vzeta_k)),
\]
where the arrows show that we can reduce the dynamics on the left side to the dynamics on the right, which we also discussed in \Cref{sec:illustration} with \Cref{fig:physical-picture-merged}. The first arrow projects $\vtheta_k$ to $\vzeta_k$ with fixed $\vv_k$ and the second replaces $\vv_k$ with $U(\vzeta_k)$. This is what we call \emph{Multiscale manifold reduction.}

\paragraph{Identifying the limiting SDE.}
Finally, we derive the limiting equation for the projected position. Let $\cA$ be the generator in \eqref{eq:one-scheme-generator} or \eqref{eq:two-variable-generator-alpha} with $\vv=U(\vzeta)$. \Cref{lem:one-scheme-stopped-limit} and~\ref{lem:zeta-tightness-alpha} give tightness with continuous limits. Boundedness on $\Gamma$ and \eqref{eq:one-scheme-martingale-error}, \eqref{eq:asymptotic-martingale-test-alpha} yield the following identity for each limit $\vzeta$, by the argument in \Cref{prop:identify-limit-alpha}: For $h\in C^3(\R^d)$ and $0\le s\le t\le T$,
\[
\E\left[h(\vzeta(t))-h(\vzeta(s))-\int_s^t\cA h(\vzeta(u))\dd u\,\middle|\,\sigma(\vzeta(u):0\le u\le s)\right]=0.
\]
Uniqueness of this martingale problem gives that if the initial laws of $\vzeta_{\eta_n}$ converge weakly to the law of $\vzeta(0)$, then these processes converge in distribution in $D([0,T],\Gamma)$ to the solution of the limiting SDE with initial law of $\vzeta(0)$. Continuity in the initial law then yields the weak approximation in the main theorems \Cref{thm:one-scheme-weak-approximation-prelim} and~\ref{thm:weak-approximation-prelim} uniformly, as proved in \Cref{sec:one-scheme-weak-convergence} and~\ref{sec:alpha-completion}.

\section{Proof of the convergence result}
\label{sec:convergence}
In this section, we state our convergence results \Cref{thm:convergence-informal} formally and give the proof. The following \Cref{thm:convergence} is the formal version of the convergence results.

\begin{theorem}[Convergence to a near–manifold neighborhood]
\label{thm:convergence}
    Suppose \Cref{amp:basic}--\ref{amp:beta1-bound} hold. Assume that $1-\beta_2=c_\beta\eta^\alpha$ for some constant $c_\beta>0$ and $0.5\le \alpha\le 2$. Fix $T, M>0$.
There exist $\epsilon_0,C_0,C>0$ such that, for every $\delta\in(0,1)$, there exists $\eta_0(\delta)>0$ with the following property for every $0<\eta<\eta_0(\delta)$.
Initialize the AGM i.i.d. uniformly with
    \[
    \operatorname{dist}(\vtheta, \Gamma)\le\epsilon_0,\qquad \norm{\vm_0}\le M,\qquad \vv_0\in[0,R_1]^D.
    \]
    Let $K_\eta:=\lceil C_0\eta^{-1}\log(1/\eta)\rceil$. With probability at least $1-\delta$, $\Phi_{S(\vv_{K_\eta})}(\vtheta_{K_\eta})\in\Gamma$ and the following holds:
    \[
    \cL(\vtheta_{K_\eta})-\cL^*=\cO\left(\eta\log\frac 2{\delta}\right),
    \]
    \[
    \norm{\vtheta_{K_\eta}-\Phi_{S(\vv_{K_\eta})}(\vtheta_{K_\eta})}_2=\cO\left(\sqrt{\eta\log\frac 2{\delta}}\right).
    \]
\end{theorem}

We first give some notations we need for the proof.

\begin{definition}
\label{def:agm-convergence-setup}
Define
\[
F(\vtheta):=\cL(\vtheta)-\cL^*,\qquad\lambda_\eta:=1-\beta_2=c_\beta\eta^\alpha,\qquad \vg_k:=\nabla\ell(\vtheta_k;\xi_k),
\]
\[
\mS_k:=S(\vv_k),\qquad c_1:=\frac{\beta_1}{1-\beta_1},\qquad \widehat\vtheta_k:=\vtheta_k-\eta c_1\mS_k\vm_k.
\]
Moreover, we define increment $\Delta\widehat\vtheta_k:=\widehat\vtheta_{k+1}-\widehat\vtheta_k$ and centered corrected increment $\ve_k:=\eta^{-1}\bigl(\Delta\widehat\vtheta_k-\E[\Delta\widehat\vtheta_k\mid\cF_k]\bigr)$, where $\cF_k:=\sigma(\vtheta_0,\vm_0,\vv_0,\xi_0,\ldots,\xi_{k-1})$ is the natural filtration generated by the initial state and the noise sequence.
\end{definition}

\begin{proofguide}{From distance to loss}
Our goal is to control the distance of the AGM iterates to the
minimizer manifold $\Gamma$. Rather than analyzing this distance
directly, we use the excess loss $F = \mathcal{L} - \mathcal{L}^*$
as a Lyapunov function. Because the Hessian is non-degenerate in the normal directions, within a sufficiently small tubular neighborhood of $\Gamma$ we have
\[
    F(\vtheta) \asymp \operatorname{dist}(\vtheta,\Gamma)^2,
    \qquad
    \|\nabla F(\vtheta)\|^2 \gtrsim F(\vtheta).
\]
The first relation allows us to convert the loss bounds into
distance bounds, while the second turns turns one-step preconditioned descent into a contraction of the excess loss $F$.
\end{proofguide}

\begin{lemma}
\label{lem:agm-convergence-geometry} There exist $r,a_1,a_2,a_3>0$ such that the tube
$\cU:=\{\vy:\operatorname{dist}(\vy,\Gamma)<r\}$ is bounded and for every $\vy\in\cU$,
\[
    a_1\operatorname{dist}(\vy,\Gamma)^2\le F(\vy)\le a_2\operatorname{dist}(\vy,\Gamma)^2,\qquad \|\nabla F(\vy)\|^2\ge a_3F(\vy).
\]
\end{lemma}

\begin{proof}
By \Cref{amp:low-rank-manifold}, every $\vzeta\in\Gamma$ is a local minimizer of $\cL$ and therefore a local minimizer of $F$, so $\nabla F(\vzeta)=\vzero$ and $\nabla^2F(\vzeta)$ is positive semidefinite. Differentiating the identity $\nabla F=\vzero$ along curves in $\Gamma$ gives $T_{\vzeta}\Gamma\subseteq\ker\nabla^2F(\vzeta)$. Both spaces have dimension $d-m$ by the rank assumption, hence $\ker\nabla^2F(\vzeta)=T_{\vzeta}\Gamma$. Consequently, the Hessian is positive definite on $N_{\vzeta}\Gamma$. Compactness of $\Gamma$ and continuity of the Hessian imply that there exist $\mu,\Lambda>0$ such that, for every $\vzeta\in\Gamma$ and $\vn\in N_{\vzeta}\Gamma$,
\[
    \mu\|\vn\|^2\le\vn^\T\nabla^2F(\vzeta)\vn\le\Lambda\|\vn\|^2,\qquad \|\nabla^2F(\vzeta)\vn\|\ge\mu\|\vn\|.
\]

Tubular neighborhood theorem implies that there exists $r_0>0$ such that every $\vy\in\R^d$ with $\operatorname{dist}(\vy,\Gamma)<r_0$ has a unique nearest point $\vzeta\in\Gamma$. Then $\vy=\vzeta+\vn$ with $\vn\in N_{\vzeta}\Gamma$ and $\|\vn\|=\operatorname{dist}(\vy,\Gamma)$. Since $F$ is smooth and the closed tube of radius $r_0$ is compact, its third derivatives are uniformly bounded there. Taylor's expansion therefore gives a constant $C>0$ independent of $\vzeta$ and $\vn$, such that
\[
    \left|F(\vzeta+\vn)-\tfrac12\vn^\T\nabla^2F(\vzeta)\vn\right|\le C\|\vn\|^3,\qquad \|\nabla F(\vzeta+\vn)-\nabla^2F(\vzeta)\vn\|\le C\|\vn\|^2.
\]

Let $r = \min(r_0/2,\mu/4C)$. The preceding estimates imply that for every $\vy$ such that $\operatorname{dist}(\vy,\Gamma)<r$,
\[
    \frac\mu4\|\vn\|^2\le F(\vy)\le\left(\frac\Lambda2+\frac\mu4\right)\|\vn\|^2,\qquad \|\nabla F(\vy)\|\ge\frac\mu2\|\vn\|.
\]
Let $a_1:=\mu/4$ and $a_2:=\Lambda/2+\mu/4$. Using $\|\vn\|=\operatorname{dist}(\vy,\Gamma)$ proves the desired two bounds on $F$. Moreover,
\[
    \|\nabla F(\vy)\|^2\ge\frac{\mu^2}{4}\|\vn\|^2\ge\frac{\mu^2}{4a_2}F(\vy).
\]
Thus $a_3:=\mu^2/(4a_2)$ yields the last inequality. Finally, the tube $\cU:=\{\vy:\operatorname{dist}(\vy,\Gamma)<r\}$ is bounded since $\Gamma$ is compact.
\end{proof}

\begin{proofguide}{Removing momentum from the leading-order update}
A direct descent analysis of $\vtheta_k$ is complicated by the
momentum $\vm_{k+1}$, which accumulates past stochastic gradients
and need not align with the current full gradient. Rearranging the momentum recursion gives
\[
    \vm_{k+1}
    =
    \vg_k-\frac{\beta_1}{1-\beta_1}(\vm_{k+1}-\vm_k).
\]
This motivates the corrected iterate $\widehat{\vtheta}_k$
in Definition~C.1, which absorbs the leading momentum contribution
into an $\mathcal{O}(\eta)$ shift. Its increment satisfies
\[
    \Delta\widehat{\vtheta}_k
    =
    -\eta \mS_k \vg_k
    -\frac{\eta}{1-\beta_1}(\mS_{k+1}-\mS_k)\vm_{k+1}.
\]
The leading term now depends only on the current stochastic gradient and the $\mathcal{F}_k$-measurable preconditioner $\mS_k$,
while momentum appears only in the remainder of order
$\cO(\eta\lambda_\eta)$.
This allows us to establish a descent lemma analogous to that
of preconditioned SGD without directly tracking the alignment
between momentum and the full gradient.
\end{proofguide}

\begin{lemma}
\label{lem:agm-convergence-correction} There exist $s_-,s_+,B,C,\eta_1>0$ such that, for every $\eta<\eta_1$, the following bounds hold almost surely for every $k\ge0$:
\[
\|\vm_k\|\le M+R,\qquad \vv_k\in[0,R_1]^D,\qquad \|\vv_{k+1}-\vv_k\|\le C\lambda_\eta.
\]
Moreover,
\[
    s_-\mI\preceq\mS_k\preceq s_+\mI,\qquad \|\mS_{k+1}-\mS_k\|\le C\lambda_\eta,
\]
and there exists an $\cF_k$-measurable vector $\vr_k$ such that
\[
    \E[\Delta\widehat\vtheta_k\mid\cF_k]=-\eta\mS_k\nabla F(\widehat\vtheta_k)+\eta\vr_k,\qquad \|\vr_k\|\le C(\lambda_\eta+\eta).
\]
\end{lemma}

\begin{proof}
Choose $\eta_1>0$ so that $0<\lambda_\eta<1$ whenever $0<\eta<\eta_1$. The momentum recursion and \Cref{amp:gradient-bound} give
\[
    \norm{\vm_k}\le\beta_1^k\norm{\vm_0}+(1-\beta_1)\sum_{j=0}^{k-1}\beta_1^{k-1-j}\norm{\vg_j}\le M+R.
\]
The second moment recursion is a convex combination of $\vv_k$ and $V(\vg_k\vg_k^\T)$, both of which lie in $[0,R_1]^D$ by induction and definition of $R_1$ (\Cref{cor:R1}). Hence $\vv_k\in[0,R_1]^D$ for every $k$, and
\[
    \vv_{k+1}-\vv_k=\lambda_\eta\bigl(V(\vg_k\vg_k^\T)-\vv_k\bigr),\qquad \norm{\vv_{k+1}-\vv_k}\le\sqrt D R_1\lambda_\eta.
\]
These bounds hold almost surely for all $k$ since the gradient bounds fail only on a countable union of null events (\Cref{amp:gradient-bound}).

On the compact box $[0,R_1]^D$, both $S$ and its derivative are bounded. The assumed lower bound on $S$ therefore gives constants $s_-,s_+>0$ such that $s_-\mI\preceq\mS_k\preceq s_+\mI$. Applying the mean value estimate to $S$ on this box yields $\|\mS_{k+1}-\mS_k\|\le C\lambda_\eta$.

We next compute the corrected increment. Since $1+c_1=(1-\beta_1)^{-1}$, substituting the momentum recursion into the definition of $\widehat\vtheta_k$ gives
\[
    \Delta\widehat\vtheta_k=-\eta(1+c_1)\mS_{k+1}\vm_{k+1}+\eta c_1\mS_k\vm_k=-\eta\mS_k\vg_k-\frac{\eta}{1-\beta_1}(\mS_{k+1}-\mS_k)\vm_{k+1}.
\]
By \Cref{amp:beta1-bound}, $(1-\beta_1)^{-1}\le(1-\bar\beta_1)^{-1}$. The preceding bounds thus imply $\|\Delta\widehat\vtheta_k\|\le C\eta$. By the definition of $\ve_k$, this also gives $\E[\ve_k\mid\cF_k]=\vzero$ and $\|\ve_k\|\le B$ for a fixed constant $B>0$.

Moreover, $\E[\vg_k\mid\cF_k]=\nabla F(\vtheta_k)$ since $\vtheta_k,\widehat\vtheta_k$ and $\mS_k$ are $\cF_k$-measurable while $\xi_k$ is independent of $\cF_k$. Taking conditional expectations in $\Delta\widehat\vtheta_k$ and defining
\[
    \vr_k:=\mS_k\bigl(\nabla F(\widehat\vtheta_k)-\nabla F(\vtheta_k)\bigr)-\frac{1}{1-\beta_1}\E\bigl[(\mS_{k+1}-\mS_k)\vm_{k+1}\mid\cF_k\bigr]
\]
proves the stated conditional identity for $\E[\Delta\widehat\vtheta_k\mid\cF_k]$, with $\vr_k$ measurable with respect to $\cF_k$.

Finally, the definition of $\widehat\vtheta_k$ gives $\|\widehat\vtheta_k-\vtheta_k\|\le\eta c_1s_+(M+R)\le C\eta$. Global Lipschitz continuity of $\nabla F$ bounds the first term in $\vr_k$ by $C\eta$. The bounds on $\mS_{k+1}-\mS_k$, $\vm_{k+1}$ and $(1-\beta_1)^{-1}$ bound the second term by $C\lambda_\eta$. Consequently, $\|\vr_k\|\le C(\lambda_\eta+\eta)$ after enlarging $C$ to cover all the estimates above.
\end{proof}

\begin{lemma}
\label{lem:agm-convergence-projection}
Let $r,a_1,a_2,a_3$ be as in \Cref{lem:agm-convergence-geometry} and $s_-,s_+$ as in \Cref{lem:agm-convergence-correction}.
There exist $r_\Phi\in(0,r)$ and $C_\Phi>0$ such that, for every fixed matrix $s_-\mI\preceq\mS\preceq s_+\mI$
and every $\vx$ with $\operatorname{dist}(\vx,\Gamma)<r_\Phi$, the flow $\dot{\vx}(t)=-\mS\nabla F(\vx(t))$, $\vx(0)=\vx$,
converges to $\Phi_{\mS}(\vx)\in\Gamma$ and satisfies
\[
    \operatorname{dist}(\vx,\Gamma)\le\norm{\vx-\Phi_{\mS}(\vx)}\le C_\Phi\sqrt{F(\vx)}.
\]
\end{lemma}

\begin{proof}
By \Cref{amp:basic}, the vector field $-\mS\nabla F=-\mS\nabla\cL$ is globally Lipschitz, so the flow exists uniquely for all $t\ge0$. We first estimate its length while it stays in $\cU$. Whenever $\vx(t)\in\cU$ and $F(\vx(t))>0$, \Cref{lem:agm-convergence-geometry} gives
\[
    -\frac{\mathrm d}{\mathrm dt}\sqrt{F(\vx(t))}=\frac{\nabla F(\vx(t))^\T\mS\nabla F(\vx(t))}{2\sqrt{F(\vx(t))}}\ge\frac{s_-\sqrt{a_3}}{2}\norm{\nabla F(\vx(t))}.
\]
Let $C_\Phi:=2s_+/(s_-\sqrt{a_3})$. Then $\norm{\dot{\vx}(t)}\le s_+\norm{\nabla F(\vx(t))}\le -C_\Phi\frac{\mathrm d}{\mathrm dt}\sqrt{F(\vx(t))}$. Therefore for $0\le u\le t$ before the first exit from $\cU$,
\begin{equation}
\label{eq:agm-gradient-flow-length}
    \int_u^t\norm{\dot{\vx}(q)}\,\mathrm dq\le C_\Phi\bigl(\sqrt{F(\vx(u))}-\sqrt{F(\vx(t))}\bigr)\le C_\Phi\sqrt{F(\vx(u))}.
\end{equation}
If the loss reaches zero inside $\cU$, then the flow has reached $\Gamma$ and will stay constant. Thus the length estimate also holds in this case.

Choose $r_\Phi\in(0,r)$ such that $(1+C_\Phi\sqrt{a_2})r_\Phi<r$. For $\vx\in\R^d$ such that $\operatorname{dist}(\vx,\Gamma)<r_\Phi$, if the flow had a finite first exit time $\tau$, the length estimate with $u=0$ and the upper quadratic bound would give, for every $t<\tau$,
\[
    \operatorname{dist}(\vx(t),\Gamma)\le\operatorname{dist}(\vx,\Gamma)+\norm{\vx(t)-\vx}\le\operatorname{dist}(\vx,\Gamma)+C_\Phi\sqrt{F(\vx)}<(1+C_\Phi\sqrt{a_2})r_\Phi<r.
\]
Continuity gives the same strict upper bound at $\tau$, contradicting exit from $\cU$. Hence the flow stays in $\cU$ for all $t\ge0$. Along this trajectory, the gradient inequality yields
\[
    \frac{\mathrm d}{\mathrm dt}F(\vx(t))=-\nabla F(\vx(t))^\T\mS\nabla F(\vx(t))\le-s_-a_3F(\vx(t)),\qquad F(\vx(t))\le e^{-s_-a_3t}F(\vx).
\]
The length estimate now holds for all $0\le u\le t$. Its upper bound tends to zero as $u\to\infty$, so $\vx(t)$ is Cauchy and converges to a limit. Moreover, $\operatorname{dist}(\vx(t),\Gamma)^2\le F(\vx(t))/a_1\to0$ by \Cref{lem:agm-convergence-geometry}. Since $\Gamma$ is closed, the limit belongs to $\Gamma$ and $\Phi_{\mS}(\vx)$ is well defined. Taking $u=0$ and $t\to\infty$ in the length estimate proves $\norm{\vx-\Phi_{\mS}(\vx)}\le C_\Phi\sqrt{F(\vx)}$. The lower bound follows from $\Phi_{\mS}(\vx)\in\Gamma$. Both $r_\Phi$ and $C_\Phi$ depend only on the uniform bounds in the statement, so they apply to every $\mS$ that satisfies the condition.
\end{proof}

\begin{proofguide}{The key descent inequality}
With the corrected iterate, 
\Cref{lem:agm-convergence-correction}
decomposes each update into a preconditioned gradient step, a small predictable bias, and a bounded, conditionally centered noise:
\[
    \Delta\widehat{\vtheta}_k
    =
    -\eta \mS_k\nabla F(\widehat{\vtheta}_k)
    +\eta \vr_k+\eta \ve_k,
    \qquad
    \|\vr_k\|=O(\lambda_\eta+\eta).
\]
The key observation is that Young's inequality allows us to
absorb the term $\langle \nabla F(\widehat{\vtheta}_k), \vr_k \rangle$ into
the descent term $-\eta \nabla F(\widehat{\vtheta}_k)^\top \mS_k \nabla F(\widehat{\vtheta}_k)$ , leaving an error quadratic in $\lambda_\eta$.
Consequently, the conditional loss contracts at the rate
\[
    \mathbb{E}[F(\widehat{\vtheta}_{k+1})\mid\mathcal F_k]
    \leq
    (1-c\eta)F(\widehat{\vtheta}_k)
    +C\eta(\lambda_\eta^2+\eta).
\]
In particular, $\alpha\geq 1/2$ ensures that
$\lambda_\eta^2=\cO(\eta)$, so the adaptive bias does not enlarge
the $\cO(\eta)$ loss scale suggested by this recursion.
The following lemma also retains the stochastic term $\eta\langle \vh_k, \ve_k \rangle$ explicitly,
which will be essential for the subsequent concentration analysis.
\end{proofguide}

\begin{lemma}
\label{lem:agm-convergence-descent}
There exist $b,c,C>0$ such that, for every $\eta<\eta_1$, $\widehat\vtheta_k\in\cU$ and $\vh_k:=\nabla F(\widehat\vtheta_k)$,
\begin{equation}
    F(\widehat\vtheta_{k+1})\le F(\widehat\vtheta_k)-b\eta\norm{\vh_k}^2+C\eta(\lambda_\eta^2+\eta)+\eta\langle\vh_k,\ve_k\rangle.
    \label{eq:agm-convergence-pathwise-descent}
\end{equation}
Consequently, 
\[
    \E[F(\widehat\vtheta_{k+1})\mid\cF_k]\le(1-c\eta)F(\widehat\vtheta_k)+C\eta(\lambda_\eta^2+\eta).
\]
\end{lemma}

\begin{proof}
By the definition of $\ve_k$ and \Cref{lem:agm-convergence-correction}, we have
\[
    \Delta\widehat\vtheta_k=-\eta\mS_k\vh_k+\eta\vr_k+\eta\ve_k,\qquad \norm{\vr_k}\le C(\lambda_\eta+\eta),\qquad \norm{\Delta\widehat\vtheta_k}\le C\eta.
\]
Global $\rho$-smoothness of $F$ therefore gives
\[
    F(\widehat\vtheta_{k+1})\le F(\widehat\vtheta_k)+\langle\vh_k,\Delta\widehat\vtheta_k\rangle+\frac\rho2\norm{\Delta\widehat\vtheta_k}^2\le F(\widehat\vtheta_k)-\eta\vh_k^\T\mS_k\vh_k+\eta\langle\vh_k,\vr_k\rangle+\eta\langle\vh_k,\ve_k\rangle+C\eta^2.
\]
Definition of $s_-$ gives $\vh_k^\T\mS_k\vh_k\ge s_-\norm{\vh_k}^2$. To control the error term, Young's inequality yields
\[
    \langle\vh_k,\vr_k\rangle\le\frac{s_-}{2}\norm{\vh_k}^2+\frac{1}{2s_-}\norm{\vr_k}^2\le\frac{s_-}{2}\norm{\vh_k}^2+C(\lambda_\eta^2+\eta^2).
\]
Substituting these estimates with $b:=s_-/2$ proves \eqref{eq:agm-convergence-pathwise-descent}. Here the terms $C\eta^3$ and $C\eta^2$ are bounded by $C\eta^2$ after enlarging $C$ since $\eta<\eta_1$.

Finally, $\vh_k$ is $\cF_k$-measurable and $\E[\ve_k\mid\cF_k]=\vzero$, so $\E[\langle\vh_k,\ve_k\rangle\mid\cF_k]=0$. Taking conditional expectations in \eqref{eq:agm-convergence-pathwise-descent} and using $\norm{\vh_k}^2\ge a_3F(\widehat\vtheta_k)$ from \Cref{lem:agm-convergence-geometry} gives
\[
    \E[F(\widehat\vtheta_{k+1})\mid\cF_k]\le F(\widehat\vtheta_k)-b\eta\norm{\vh_k}^2+C\eta(\lambda_\eta^2+\eta)\le(1-ba_3\eta)F(\widehat\vtheta_k)+C\eta(\lambda_\eta^2+\eta).
\]
This is the claimed conditional bound with $c:=ba_3$.
\end{proof}

\begin{proofguide}{Keeping the iterates in the working region}
Because the contraction in \Cref{lem:agm-convergence-descent} holds only inside the tubular neighborhood $\mathcal{U}$ of \Cref{lem:agm-convergence-geometry}, we must first bound the probability that the trajectory exits this neighborhood over many iterations.  
Our strategy is to introduce two fixed loss levels, $a$ and $2a$.
Starting from $F(\widehat{\vtheta}_0) \le a/2$, exiting the working region requires crossing the buffer $[a, 2a)$, where the excess loss $F$ experiences a uniformly negative conditional drift of order $\eta$ while each step changes the loss by at most $\O(\eta)$.
The next two lemmas formalize this argument and show that the exit probability over $N$ iterations is at most
\[
    (N+1)\exp(-c_*/\eta),
\]
which remains negligible even on the slow timescale $N=\O(\eta^{-2})$.
\end{proofguide}

\begin{lemma}[Upcrossing against a negative drift]
\label{lem:agm-convergence-upcrossing}
Let $Z_k$ be a real process with integrable increments adapted to a filtration $\cG_k$, and set $\sigma:=\inf\{k\ge0:Z_k\ge2a\}$.
Suppose $a,d,J>0$, $Z_0\le a/2$, $2J\eta<a$, and $|Z_{k+1}-Z_k|\le J\eta$ on $\{k<\sigma\}$.
Assume also that
\[
    \E[Z_{k+1}-Z_k\mid\cG_k]\le-d\eta\quad\text{on }\{k<\sigma,\ a\le Z_k<2a\}.
\]
Then, for every integer $N\ge0$,
\[
    \sP(\sigma\le N)\le(N+1)\exp\!\left(-\frac{da}{2J^2\eta}\right).
\]
\end{lemma}

\begin{proof}
Since $Z_0\le a/2<2a$, the claim is immediate when $N=0$. Fix $N\ge1$ and set $r_u:=d/(J^2\eta)$. On $\{k<\sigma,\ a\le Z_k<2a\}$, the increment lies in $[-J\eta,J\eta]$ and has conditional mean at most $-d\eta$. Conditional Hoeffding's lemma therefore gives
\[
    \E\bigl[e^{r_u(Z_{k+1}-Z_k)}\mid\cG_k\bigr]\le\exp\!\left(-r_ud\eta+\tfrac12r_u^2J^2\eta^2\right)=\exp\!\left(-\frac{d^2}{2J^2}\right)\le1.
\]

For each $s\in\{1,\ldots,N\}$, define the $\cG_s$-measurable event $E_s:=\{s<\sigma,\ Z_{s-1}<a\le Z_s\}$ and the bounded stopping time
\[
    T_s:=\inf\{k\ge s:Z_k<a\text{ or }Z_k\ge2a\}\wedge N.
\]
On $E_s$, the increment bound gives $a\le Z_s<a+J\eta<2a$. For $s\le k<T_s$, this event also implies $k<\sigma$ and $a\le Z_k<2a$, so the exponential estimate above applies. Consequently, $\mathbf{1}_{E_s}e^{r_uZ_{k\wedge T_s}}$, $s\le k\le N$, is a supermartingale. It is integrable because, on $E_s$, the stopped values satisfy $a-J\eta\le Z_{k\wedge T_s}\le2a+J\eta$. Optional stopping thus yields
\[
    \E\bigl[\mathbf{1}_{E_s}e^{r_uZ_{T_s}}\mid\cG_s\bigr]\le\mathbf{1}_{E_s}e^{r_uZ_s}.
\]
Define $A_s:=E_s\cap\{Z_{T_s}\ge2a\}$, the event that this entry is followed by reaching $2a$ before returning below $a$ and no later than $N$. Since the exponential is at least $e^{2r_ua}$ on $A_s$, we obtain
\[
    \sP(A_s\mid\cG_s)\le\mathbf{1}_{E_s}e^{r_u(Z_s-2a)}\le\mathbf{1}_{E_s}e^{-r_u(a-J\eta)}\le\mathbf{1}_{E_s}\exp\!\left(-\frac{da}{2J^2\eta}\right),
\]
where the last step uses $2J\eta<a$. Taking expectations gives the same upper bound for $\sP(A_s)$.

It remains to show that every path with $\sigma\le N$ belongs to some $A_s$. Because $Z_0<a$ and $J\eta<a$, the process cannot reach $2a$ in a single step from below $a$. Hence such a path has an entry from below $a$ before $\sigma$. Let $s$ be its last such entry before $\sigma$. Then $1\le s<\sigma\le N$, and the process remains in $[a,2a)$ from $s$ until $\sigma$. Thus $E_s$ holds and $T_s=\sigma$, which implies $A_s$. A union bound now gives
\[
    \sP(\sigma\le N)\le\sum_{s=1}^N\sP(A_s)\le N\exp\!\left(-\frac{da}{2J^2\eta}\right)\le(N+1)\exp\!\left(-\frac{da}{2J^2\eta}\right).
\]
\end{proof}

\begin{definition}[Working region and exit time]
\label{def:agm-convergence-localization}
Fix $0<r_0<r_\Phi/2$ and $0<a<a_1r_0^2/2$.
Define
\[
    \cU_0:=\{\vy:\operatorname{dist}(\vy,\Gamma)<r_0\},\qquad \cD:=\{\vy\in\cU_0:F(\vy)<2a\},\qquad \tau:=\inf\{k\ge0:\widehat\vtheta_k\notin\cD\}.
\]
\end{definition}

\begin{lemma}
\label{lem:agm-convergence-localization}
There exist constants $\epsilon_0,c_*,J,\eta_2>0$ such that the following holds for every $\eta\le\eta_2$. If $\operatorname{dist}(\vtheta_0,\Gamma)\le\epsilon_0$, then $\widehat\vtheta_0\in\cD$ and $F(\widehat\vtheta_0)\le a/2$ almost surely. For $k<\tau$, we have $\widehat\vtheta_{k+1}\in\cU_0$, $\operatorname{dist}(\vtheta_k,\Gamma)<r_\Phi$, and $|F(\widehat\vtheta_{k+1})-F(\widehat\vtheta_k)|\le J\eta$. On $\{\tau<\infty\}$, $F(\widehat\vtheta_\tau)\ge2a$. For every integer $N\ge0$,
\[
    \sP(\tau\le N)\le(N+1)e^{-c_*/\eta}.
\]
\end{lemma}

\begin{proof}
By the definition of $\widehat\vtheta_k$ and \Cref{lem:agm-convergence-correction}, there is a constant $C>0$ such that, almost surely for every $k$ and $\eta<\eta_1$,
\[
    \norm{\vtheta_k-\widehat\vtheta_k}\le C\eta,\qquad \norm{\Delta\widehat\vtheta_k}\le C\eta.
\]
Choose $\epsilon_0>0$ such that $\epsilon_0\le\min\{r_0/4,\sqrt{a/(8a_2)}\}$. Since $2a<a_1r_0^2$ and $r_0<r_\Phi$, we can choose $\eta_2\in(0,\eta_1)$ small enough that
\[
    C\eta_2\le\epsilon_0,\qquad \sqrt{2a/a_1}+C\eta_2<r_0,\qquad r_0+C\eta_2<r_\Phi.
\]
If $\operatorname{dist}(\vtheta_0,\Gamma)\le\epsilon_0$, the triangle inequality gives $\operatorname{dist}(\widehat\vtheta_0,\Gamma)\le2\epsilon_0\le r_0/2$. The upper quadratic bound in \Cref{lem:agm-convergence-geometry} then yields $F(\widehat\vtheta_0)\le4a_2\epsilon_0^2\le a/2$, so $\widehat\vtheta_0\in\cD$ and $\tau\ge1$.

For $k<\tau$, we have $\widehat\vtheta_k\in\cD\subset\cU$ and $F(\widehat\vtheta_k)<2a$. The lower quadratic bound therefore gives $\operatorname{dist}(\widehat\vtheta_k,\Gamma)<\sqrt{2a/a_1}$. Consequently,
\[
    \operatorname{dist}(\widehat\vtheta_{k+1},\Gamma)\le\operatorname{dist}(\widehat\vtheta_k,\Gamma)+\norm{\Delta\widehat\vtheta_k}<\sqrt{2a/a_1}+C\eta_2<r_0,
\]
\[
    \operatorname{dist}(\vtheta_k,\Gamma)\le\operatorname{dist}(\widehat\vtheta_k,\Gamma)+\norm{\vtheta_k-\widehat\vtheta_k}<r_0+C\eta_2<r_\Phi.
\]
Thus every step before $\tau$, including the step at which exit occurs, ends in $\cU_0$. On $\{\tau<\infty\}$, the condition $\widehat\vtheta_\tau\notin\cD$ must therefore mean $F(\widehat\vtheta_\tau)\ge2a$.

By \Cref{amp:gradient-bound}, $\norm{\nabla F(\vy)}=\norm{\E[\nabla\ell(\vy;\xi)]}\le R$ for every $\vy$. Integrating the gradient along the segment between consecutive iterates gives
\[
    |F(\widehat\vtheta_{k+1})-F(\widehat\vtheta_k)|\le R\norm{\Delta\widehat\vtheta_k}\le RC\eta\le J\eta,
\]
where we choose a fixed $J>0$ with $J\ge RC$. This bound also ensures integrability of the increments of the stopped loss process.

Decrease $\eta_2$ such that $2J\eta_2<a$ and $C(\lambda_\eta^2+\eta)\le ca/2$ for every $0<\eta\le\eta_2$. On $\{k<\tau,\ a\le F(\widehat\vtheta_k)<2a\}$, \Cref{lem:agm-convergence-descent} gives
\[
    \E[F(\widehat\vtheta_{k+1})-F(\widehat\vtheta_k)\mid\cF_k]\le-c\eta F(\widehat\vtheta_k)+C\eta(\lambda_\eta^2+\eta)\le-\frac{ca}{2}\eta.
\]
Apply \Cref{lem:agm-convergence-upcrossing} to the adapted process $Z_k:=F(\widehat\vtheta_{k\wedge\tau})$ with $d:=ca/2$. Its initial value is at most $a/2$, its increments before $\tau$ are bounded by $J\eta$, and it satisfies the required negative drift on $[a,2a)$. Since $F(\widehat\vtheta_k)<2a$ for $k<\tau$ and $F(\widehat\vtheta_\tau)\ge2a$ on $\{\tau<\infty\}$, its first hitting time of $[2a,\infty)$ equals $\tau$. The lemma therefore yields
\[
    \sP(\tau\le N)\le(N+1)\exp\!\left(-\frac{da}{2J^2\eta}\right)
\]
for every integer $N\ge0$. Taking $c_*:=da/(2J^2)$ completes the proof.
\end{proof}

 \begin{proofguide}{From expected descent to exponential concentration}
While the conditional descent inequality points to an $\O(\eta)$ loss scale, an expectation bound alone is too weak to control the trajectory uniformly over $\O(\eta^{-2})$ iterations.
To obtain exponential tails, we track the exponential moment of the rescaled excess loss, $\exp(s F(\widehat{\vtheta}_k)/\eta)$, restricted to paths that have not exited the working region.
The crucial feature of the stochastic term in (7) is that
$\langle h_k,e_k\rangle$ is conditionally centered and bounded
in absolute value by $B\|h_k\|$.
Conditional Hoeffding's lemma therefore gives
\[
    \mathbb{E}\big[
        \exp(s\langle h_k,e_k\rangle)
        \mid\mathcal F_k
    \big]
    \leq
    \exp\left(\frac{s^2B^2}{2}\|h_k\|^2\right).
\]
Since the negative drift contributes
$-sb\|h_k\|^2$ to the exponent, choosing a sufficiently small
constant $s>0$ allows the descent term to dominate the noise.
\Cref{lem:agm-convergence-exponential} turns this into a contractive recursion for the stopped exponential moment, and \Cref{lem:agm-convergence-single-time} shows that after $K_\eta = \O(\eta^{-1}\log(1/\eta))$ iterations the moment is uniformly $\O(1)$, yielding exponential tail bounds.
\end{proofguide}

\begin{definition}
\label{def:agm-convergence-exponential}
For $s>0$ and the exit time $\tau$ in \Cref{def:agm-convergence-localization}, define
\[
    W_k^{(s)}:=e^{sF(\widehat\vtheta_k)/\eta}\mathbf{1}_{\{\tau>k\}},\qquad A_k^{(s)}:=\E[W_k^{(s)}].
\]
\end{definition}

\begin{lemma}
\label{lem:agm-convergence-exponential}
Following the hypotheses and initialization of \Cref{lem:agm-convergence-localization}, there exist constants $s,c_e,C_e,\eta_3>0$ such that, for every $\eta\le\eta_3$, we have $q:=1-c_e\eta\in(0,1)$ and that on $\{k<\tau\}$,
\[
    \E[e^{sF(\widehat\vtheta_{k+1})/\eta}\mid\cF_k]\le\exp\left(\frac{sqF(\widehat\vtheta_k)}{\eta}+C_e\eta\right).
\]
For the moments in \Cref{def:agm-convergence-exponential}, it follows that
\begin{equation}
    A_{k+1}^{(s)}\le e^{C_e\eta}(A_k^{(s)})^q,\qquad A_k^{(s)}\le\exp\!\left(q^k\frac{sa}{2\eta}+\frac{C_e}{c_e}\right),\qquad k\ge0.
    \label{eq:agm-convergence-exponential-moment}
\end{equation}
\end{lemma}

\begin{proof}
Recall $b,C$ in \Cref{lem:agm-convergence-descent} and $B>0$ in \Cref{lem:agm-convergence-correction}. The vector $\vh_k=\nabla F(\widehat\vtheta_k)$ is $\cF_k$-measurable, and $\langle\vh_k,\ve_k\rangle$ has conditional mean zero and lies in $[-B\norm{\vh_k},B\norm{\vh_k}]$. Hence, for every $s>0$, the conditional Hoeffding lemma gives
\[
    \E\bigl[e^{s\langle\vh_k,\ve_k\rangle}\mid\cF_k\bigr]\le\exp\!\left(\tfrac12s^2B^2\norm{\vh_k}^2\right).
\]
Combining this inequality with \eqref{eq:agm-convergence-pathwise-descent} therefore yields that on $\{k<\tau\}$,
\[
    \E\bigl[e^{sF(\widehat\vtheta_{k+1})/\eta}\mid\cF_k\bigr]\le\exp\!\left(\frac{sF(\widehat\vtheta_k)}{\eta}-\bigl(sb-\tfrac12s^2B^2\bigr)\norm{\vh_k}^2+Cs(\lambda_\eta^2+\eta)\right).
\]

Let $s:=b/B^2$ and $c_e:=ba_3/2$. Since $\widehat\vtheta_k\in\cD\subset\cU$ on $\{k<\tau\}$, \Cref{lem:agm-convergence-geometry} implies
\[
    \bigl(sb-\tfrac12s^2B^2\bigr)\norm{\vh_k}^2=\tfrac12sb\norm{\vh_k}^2\ge sc_eF(\widehat\vtheta_k).
\]
Moreover, $\alpha\ge1/2$ gives $\lambda_\eta^2=c_\beta^2\eta^{2\alpha}\le c_\beta^2\eta$ whenever $\eta\le1$. Let $C_e:=Cs(1+c_\beta^2)$ and $\eta_3>0$ with $\eta_3\le\min\{1,\eta_2,1/(2c_e)\}$. Then $q=1-c_e\eta\in(0,1)$ for every $0<\eta\le\eta_3$, and the preceding estimates prove the claimed conditional exponential bound.

We next pass to the moments restricted to paths that have not exited. Since $\{\tau>k+1\}\subseteq\{\tau>k\}$ and $\{\tau>k\}$ is $\cF_k$-measurable, positivity of the exponential gives
\[
    \E[W_{k+1}^{(s)}\mid\cF_k]\le\mathbf{1}_{\{\tau>k\}}\E\bigl[e^{sF(\widehat\vtheta_{k+1})/\eta}\mid\cF_k\bigr]\le e^{C_e\eta}\mathbf{1}_{\{\tau>k\}}e^{sqF(\widehat\vtheta_k)/\eta}=e^{C_e\eta}(W_k^{(s)})^q.
\]
Here the last equality also holds on $\{\tau\le k\}$ because $q>0$. The variables $W_k^{(s)}$ are bounded by $e^{2sa/\eta}$, so all their moments used below are finite. Taking expectations and applying Jensen's inequality to the concave function $x\mapsto x^q$ on $[0,\infty)$ gives
\[
    A_{k+1}^{(s)}\le e^{C_e\eta}\E[(W_k^{(s)})^q]\le e^{C_e\eta}(A_k^{(s)})^q.
\]

By \Cref{lem:agm-convergence-localization}, $\tau>0$ and $F(\widehat\vtheta_0)\le a/2$ almost surely, hence $A_0^{(s)}\le e^{sa/(2\eta)}$. Iterating the preceding inequality gives
\[
    A_k^{(s)}\le\exp\!\left(q^k\frac{sa}{2\eta}+C_e\eta\sum_{j=0}^{k-1}q^j\right)\le\exp\!\left(q^k\frac{sa}{2\eta}+\frac{C_e}{c_e}\right),
\]
which proves both bounds in \eqref{eq:agm-convergence-exponential-moment}.
\end{proof}

\begin{lemma}
\label{lem:agm-convergence-single-time}
Following the hypotheses and initialization of \Cref{lem:agm-convergence-localization}, let $C_0=c_e^{-1}$ and $A_*=\exp(sa/2+C_e/c_e)$. Recall that $K_\eta:=\lceil C_0\eta^{-1}\log(1/\eta)\rceil$, we have $A_{K_\eta}^{(s)}\le A_*$ for $\eta\le\eta_3$. For every $u>0$,
\begin{equation}
    \sP\!\left(\tau\le K_\eta\ \text{or}\ F(\widehat\vtheta_{K_\eta})>u\right)\le(K_\eta+1)e^{-c_*/\eta}+A_*e^{-su/\eta},
    \label{eq:agm-convergence-single-time-tail}
\end{equation}
\end{lemma}

\begin{proof}
Fix $0<\eta\le\eta_3$ and $u>0$. By the choice of $\eta_3$ in \Cref{lem:agm-convergence-exponential}, we have $\eta\le1$ and $q=1-c_e\eta\in(0,1)$. Since $C_0=c_e^{-1}$ and $K_\eta\ge C_0\eta^{-1}\log(1/\eta)$,
\[
    q^{K_\eta}\le e^{-c_e\eta K_\eta}\le e^{-\log(1/\eta)}=\eta.
\]
Thus the moment bound in \Cref{lem:agm-convergence-exponential} gives
\[
    A_{K_\eta}^{(s)}\le\exp\!\left(q^{K_\eta}\frac{sa}{2\eta}+\frac{C_e}{c_e}\right)\le\exp\!\left(\frac{sa}{2}+\frac{C_e}{c_e}\right)=A_*.
\]

On $\{\tau>K_\eta\}$, the definition of $W_{K_\eta}^{(s)}$ gives $W_{K_\eta}^{(s)}=e^{sF(\widehat\vtheta_{K_\eta})/\eta}$. On the complementary event $\{\tau\le K_\eta\}$, $W_{K_\eta}^{(s)}=0$. Consequently, Markov's inequality yields
\[
    \sP\bigl(\tau>K_\eta,\ F(\widehat\vtheta_{K_\eta})>u\bigr)=\sP\bigl(W_{K_\eta}^{(s)}>e^{su/\eta}\bigr)\le e^{-su/\eta}A_{K_\eta}^{(s)}\le A_*e^{-su/\eta}.
\]

Finally, the event in \eqref{eq:agm-convergence-single-time-tail} is the disjoint union of $\{\tau\le K_\eta\}$ and $\{\tau>K_\eta,\ F(\widehat\vtheta_{K_\eta})>u\}$. Adding the preceding tail bound to the bound from \Cref{lem:agm-convergence-localization} proves the desired claim.
\end{proof}

\subsection{Proof of the convergence theorem}

Now we are ready to prove \Cref{thm:convergence}.

\begin{proof}[Proof of \Cref{thm:convergence}]
Choose $\epsilon_0$ from \Cref{lem:agm-convergence-localization} and $C_0=c_e^{-1}$ from \Cref{lem:agm-convergence-single-time}. Fix $\delta\in(0,1)$ and let $u:=(\eta/s)\log(2A_*/\delta)$. Since $K_\eta=\cO(\eta^{-1}\log(1/\eta))$,
\[
    \lim_{\eta\to0^+}(K_\eta+1)e^{-c_*/\eta}=0.
\]
We can therefore choose $\eta_0(\delta)>0$ with $\eta_0(\delta)\le\min\{1,\eta_2,\eta_3\}$ so that $(K_\eta+1)e^{-c_*/\eta}\le\delta/2$ whenever $0<\eta<\eta_0(\delta)$. For such $\eta$, \Cref{lem:agm-convergence-single-time} gives $\sP(\cA_\eta)\ge1-\delta$ where $\cA_\eta:=\{\tau>K_\eta,F(\widehat\vtheta_{K_\eta})\le u\}$. On $\cA_\eta$, \Cref{lem:agm-convergence-localization} gives $\operatorname{dist}(\vtheta_{K_\eta},\Gamma)<r_\Phi<r$, so \Cref{lem:agm-convergence-geometry} holds for both $\vtheta_{K_\eta}$ and $\widehat\vtheta_{K_\eta}$. The definition of $\widehat\vtheta_k$ and \Cref{lem:agm-convergence-correction} also give $\norm{\vtheta_k-\widehat\vtheta_k}\le C\eta$. Hence the triangle inequality and quadratic bounds yield
\[
    0\le F(\vtheta_{K_\eta})\le a_2\bigl(\operatorname{dist}(\widehat\vtheta_{K_\eta},\Gamma)+C\eta\bigr)^2\le\frac{2a_2}{a_1}F(\widehat\vtheta_{K_\eta})+C\eta^2\le\frac{2a_2}{a_1}u+C\eta^2.
\]
Since $A_*\ge1$, we have $\log(2A_*/\delta)\le(1+\log A_*/\log2)\log(2/\delta)$. Together with $\eta\le1$, this implies $F(\vtheta_{K_\eta})\le C\eta\log(2/\delta)$, with $C$ independent of $\eta$ and $\delta$.

Finally, \Cref{lem:agm-convergence-correction} gives the spectral bounds $s_-,s_+$ required to apply \Cref{lem:agm-convergence-projection} with the fixed matrix $S(\vv_{K_\eta})$ at each realization. On $\cA_\eta$, the projection $\Phi_{S(\vv_{K_\eta})}(\vtheta_{K_\eta})$ belongs to $\Gamma$ and satisfies
\[
    \norm{\vtheta_{K_\eta}-\Phi_{S(\vv_{K_\eta})}(\vtheta_{K_\eta})}\le C_\Phi\sqrt{F(\vtheta_{K_\eta})}\le C\sqrt{\eta\log\frac{2}{\delta}}.
\]
Both claimed bounds thus hold on the same event of probability at least $1-\delta$.
\end{proof}

\begin{proofguide}{Remaining close to the manifold}
\Cref{lem:agm-convergence-geometry} guarantees proximity to $\Gamma$ at a single post-convergence iterate $K_\eta$, whereas the slow SDE analysis requires the entire subsequent trajectory to stay within a vanishing distance of $\Gamma$.

Because the exponential moment bound in \Cref{lem:agm-convergence-exponential} holds at every iteration, taking a union bound over $N = \mathcal{O}(\eta^{-2})$ steps incurs only a logarithmic factor. Combining this with the exit bound in \Cref{lem:agm-convergence-localization} yields
\[
    \max_{k_b\leq k\leq N}F(\theta_k)
    =\O_{\mathbb P}(\eta\log(1/\eta)),
    \max_{k_b\leq k\leq N}
    \operatorname{dist}(\theta_k,\Gamma)
    =
    \O_{\mathbb P}\left(\sqrt{\eta\log(1/\eta)}\right)
    =o_{\mathbb P}(1),
\]
where $k_b=\O(\eta^{-1}\log(1/\eta))$ is the burn-in period. \Cref{cor:agm-common-working-zone} formalizes this uniform parameter localization guarantee for the slow SDE proofs in Appendices D and E.
\end{proofguide}

\begin{corollary}
\label{cor:agm-common-working-zone}
Assume \Cref{amp:basic}--\ref{amp:beta1-bound}, and fix $M,c_\beta>0$, $1\le\alpha<2$, and $\varrho\in(0,r_\Phi)$. In \Cref{def:agm-convergence-localization}, take $r_0:=\varrho/2$ and $a:=a_1\varrho^2/64$.
There exist constants $\epsilon_0,c_*,c_e,C,C_y,\eta_*>0$ that satisfy the following properties:
Suppose the initial state is independent of subsequent samples with
\[
\operatorname{dist}(\vtheta_0,\Gamma)\le\epsilon_0,\qquad \norm{\vm_0}\le M,\qquad \vv_0\in[0,R_1]^D.
\]
\begin{enumerate}
    \item For every $0<\eta<\eta_*$, integer $N\ge1$, and $\delta\in(0,1)$, let $q:=1-c_e\eta\in(0,1)$. Then
    \[
    \sP\left(\tau>N,\ F(\vtheta_k)\le C\left(q^ka+\eta\log\frac{C(N+1)}{\delta}\right)\text{ for all }k\le N\right)
    \ge1-\delta-(N+1)e^{-c_*/\eta}.
    \]
    \item $\norm{\vtheta_k-\widehat\vtheta_k}\le C_y\eta$ for every $k$, and on $\{\tau>N\}$, $\max_{k\le N}\operatorname{dist}(\widehat\vtheta_k,\Gamma)<\varrho/4, \max_{k\le N}\operatorname{dist}(\vtheta_k,\Gamma)<\varrho/2$.
    \item For every fixed $C_T>0$, $C_{\mathrm b}\ge c_e^{-1}$, and integer sequence $k_{\mathrm b}\le N\le C_T\eta^{-2}$, where $k_{\mathrm b}:=\lceil C_{\mathrm b}\eta^{-1}\log(1/\eta)\rceil$, we have
    \begin{equation}
    \label{eq:agm-common-post-burn-in}
    \max_{k_{\mathrm b}\le k\le N}F(\vtheta_k)=\cO_{\sP}(\eta\log(1/\eta)),\qquad
    \max_{k_{\mathrm b}\le k\le N}\operatorname{dist}(\vtheta_k,\Gamma)=\cO_{\sP}(\sqrt{\eta\log(1/\eta)}).
    \end{equation}
\end{enumerate}
\end{corollary}

\begin{proof}
Apply \Cref{lem:agm-convergence-localization,lem:agm-convergence-exponential} with $r_0=\varrho/2$ and $a=a_1\varrho^2/64$, and take $\epsilon_0,c_*,c_e$ from these lemmas. We first establish the distance bounds in assertion (2). By the definition of $\widehat\vtheta_k$ and \Cref{lem:agm-convergence-correction}, almost surely for every $k$,
\[
    \norm{\vtheta_k-\widehat\vtheta_k}=\eta\frac{\beta_1}{1-\beta_1}\norm{S(\vv_k)\vm_k}\le C_y\eta,\qquad C_y:=\frac{\bar\beta_1}{1-\bar\beta_1}s_+(M+R).
\]
For $\vy\in\cD$, we have $\vy\in\cU$ and $F(\vy)<2a$. The lower quadratic bound in \Cref{lem:agm-convergence-geometry} therefore gives $\operatorname{dist}(\vy,\Gamma)<\sqrt{2a/a_1}=\varrho/4\sqrt2<\varrho/4.$ Choose $\eta_*:=\min\{1,\eta_2,\eta_3,\varrho/(4C_y)\}$. On $\{\tau>N\}$, every $\widehat\vtheta_k$ with $k\le N$ belongs to $\cD$. Taking the infimum over $\vzeta\in\Gamma$ in $\norm{\vtheta_k-\vzeta}\le\norm{\vtheta_k-\widehat\vtheta_k}+\norm{\widehat\vtheta_k-\vzeta}$ yields
\[
    \max_{k\le N}\operatorname{dist}(\widehat\vtheta_k,\Gamma)<\frac\varrho4,\qquad \max_{k\le N}\operatorname{dist}(\vtheta_k,\Gamma)\le C_y\eta+\max_{k\le N}\operatorname{dist}(\widehat\vtheta_k,\Gamma)<\frac\varrho2.
\]
This proves assertion (2). In particular, $\vtheta_k\in\cU$ whenever $k<\tau$.

For assertion (1), fix $0<\eta<\eta_*$, $N\ge1$, and $\delta\in(0,1)$. Markov's inequality and \eqref{eq:agm-convergence-exponential-moment} give, for every $k\le N$ and $u>0$,
\[
    \sP\bigl(\tau>k,\ F(\widehat\vtheta_k)>q^ka/2+u\bigr)\le e^{-s(q^ka/2+u)/\eta}A_k^{(s)}\le\exp\!\left(\frac{C_e}{c_e}-\frac{su}{\eta}\right).
\]
Take $u:=(\eta/s)\log((N+1)e^{C_e/c_e}/\delta)$. Each of these probabilities is at most $\delta/(N+1)$. A union bound over $k=0,\ldots,N$, followed by the exit bound in \Cref{lem:agm-convergence-localization}, shows that
\[
    \sP\bigl(\tau>N,\ F(\widehat\vtheta_k)\le q^ka/2+u\text{ for all }k\le N\bigr)\ge1-\delta-(N+1)e^{-c_*/\eta}.
\]
On this event, the distance correction and the quadratic bounds give, for every $k\le N$,
\[
    F(\vtheta_k)\le a_2\left(\sqrt{F(\widehat\vtheta_k)/a_1}+C_y\eta\right)^2\le\frac{2a_2}{a_1}F(\widehat\vtheta_k)+2a_2C_y^2\eta^2\le\frac{a_2}{a_1}q^ka+\frac{2a_2}{a_1}u+2a_2C_y^2\eta^2.
\]
Choose a fixed $C\ge\max\{e,e^{C_e/c_e}\}$ large enough to absorb the coefficients above. Since $\eta<1$ and $\log(C(N+1)/\delta)\ge1$, the last expression is at most $C(q^ka+\eta\log(C(N+1)/\delta))$. This proves assertion (1) with $C$ independent of $\eta,N$ and $\delta$.

For assertion (3), fix $C_T>0$ and $C_{\mathrm b}\ge c_e^{-1}$, and apply assertion (1) with $\delta=\eta$. For $\eta<\min\{\eta_*,e^{-1}\}$ and $k\ge k_{\mathrm b}$,
\[
    q^k\le q^{k_{\mathrm b}}\le e^{-c_e\eta k_{\mathrm b}}\le\eta,\qquad \log\frac{C(N+1)}{\eta}\le\log\bigl(C(C_T+1)\bigr)+3\log(1/\eta).
\]
Thus there is a constant $C'_T>0$, independent of $\eta$ and the admissible sequence $N$, such that on an event of probability at least $1-\eta-(C_T\eta^{-2}+1)e^{-c_*/\eta}$,
\[
    0\le\max_{k_{\mathrm b}\le k\le N}F(\vtheta_k)\le C'_T\eta\log(1/\eta),\qquad \max_{k_{\mathrm b}\le k\le N}\operatorname{dist}(\vtheta_k,\Gamma)\le\sqrt{\frac{C'_T}{a_1}\eta\log(1/\eta)}.
\]
The distance estimate follows from assertion (2) and the lower quadratic bound in \Cref{lem:agm-convergence-geometry}. Since $\eta+(C_T\eta^{-2}+1)e^{-c_*/\eta}\to0$, this event has probability tending to one. The two estimates therefore imply the bounds in \eqref{eq:agm-common-post-burn-in}.
\end{proof}

\section{The \texorpdfstring{$1$}{1}-scheme}
\label{sec:one-scheme}

In this appendix, we derive the slow SDE approximation for the case $1-\beta_2=c_\beta\eta$ and prove \Cref{thm:one-scheme-weak-approximation-prelim}. At this scaling, the parameter and the adaptive variable update with the same speed scale. We therefore study their coupled dynamics near $\cM=\{(\vzeta,U(\vzeta)):\vzeta\in\Gamma\}$ and study their coupled dynamics.

The proof proceeds in three parts. In \Cref{sec:one-scheme-joint-geometry}, we identify the equilibrium manifold of the coupled flow, prove local exponential attraction, and establish the smoothness and derivative formulas of $\Pi$. In \Cref{sec:one-scheme-momentum}, we remove the leading momentum contribution by correcting the parameter variable, expand the coupled increment through second order, and control the remaining momentum terms. Finally, in \Cref{sec:one-scheme-weak-convergence}, we show that the iterates approach $\cM$ during the initial relaxation and remain in the neighborhood where these estimates apply over a fixed interval of slow time. We then identify the limiting drift and covariance after projection and prove that the resulting martingale problem is well posed. Removing the stopping and the momentum correction yields the slow SDE in \eqref{eq:one-scheme-sde-prelim}, and the final argument establishes the comparison of smooth observables uniformly over the time grid $[0, T]$ required by the theorem.

\subsection{Joint flow and projection}
\label{sec:one-scheme-joint-geometry}

We first study the deterministic flow that describes the joint relaxation of the parameter and the adaptive variable. Recall that $\bar U(\vzeta)=U(\vzeta)$ on $\Gamma$ and that $\iota(\vzeta):=(\vzeta,U(\vzeta))$ embeds $\Gamma$ into the equilibrium manifold $\cM$. The results below establish local attraction to $\cM$ and the projection identities used in the weak convergence argument. When an open neighborhood in $\R^{d+D}$ is needed, we use a smooth local extension of $S$ near the compact set $U(\Gamma)$. Such an extension is available by the assumed smoothness of $S$ on $\R_{\ge0}^D$ and remains positive definite after the neighborhood is decreased.

\begin{definition}
\label{def:joint-flow}
For $\vx=(\vtheta,\vv)$, define
\[
    \vf(\vtheta,\vv):=\begin{pmatrix}-S(\vv)\nabla\cL(\vtheta)\\c_\beta\bigl(\bar U(\vtheta)-\vv\bigr)\end{pmatrix},\qquad \frac{\dd}{\dd s}\varphi(\vx,s)=\vf(\varphi(\vx,s)),\qquad \varphi(\vx,0)=\vx.
\]
Wherever the ODE solution exists, $\varphi(\vx,s)$ denotes that solution. Otherwise, set $\varphi(\vx,s):=\iota(\vzeta_{\mathrm{null}})=(\vzeta_{\mathrm{null}},U(\vzeta_{\mathrm{null}}))$, using the fixed point $\vzeta_{\mathrm{null}}\in\Gamma$ from \Cref{def:joint-projection}. A point $\vx$ is an equilibrium if $\vf(\vx)=\vzero$, in which case $\varphi(\vx,s)=\vx$ for all $s\ge0$.
\end{definition}

\begin{lemma}
\label{lem:one-scheme-equilibrium-manifold}
Let $r>0$ be as in \Cref{lem:agm-convergence-geometry}. There exists $r_v>0$ such that the smooth extension of $S$ is defined and satisfies $S(\vv)\succeq(2R_0)^{-1}\mI_d$ on $\cV$ below. Define
\[
    \cO:=\{\vtheta\in\R^d:\operatorname{dist}(\vtheta,\Gamma)<r\},\qquad \cV:=\{\vv\in\R^D:\operatorname{dist}(\vv,U(\Gamma))<r_v\}.
\]
The equilibrium set of $\varphi$ in $\cO\times\cV$ is exactly $\cM$. For every $\vzeta\in\Gamma$,
\begin{equation}
    T_{\iota(\vzeta)}\cM=\{(\vu,\partial U(\vzeta)\vu):\vu\in T_{\vzeta}\Gamma\}.
    \label{eq:one-scheme-tangent-joint-manifold}
\end{equation}
\end{lemma}

\begin{proof}
On the compact set $U(\Gamma)$, we have $S\succeq R_0^{-1}\mI_d$. Continuity of its smooth extension and compactness therefore give $r_v>0$ with the stated domain and positivity properties. Let $\cC:=\{\vtheta:\nabla\cL(\vtheta)=\vzero\}$. Since $\nabla F=\nabla\cL$, the bounds in \Cref{lem:agm-convergence-geometry} imply that a critical point in $\cO$ has $F=0$ and belongs to $\Gamma$. Conversely, every point of $\Gamma$ is a local minimizer and hence a critical point. Thus $\Gamma\subset\cO$ and $\cC\cap\cO=\Gamma$. Therefore for $(\vtheta,\vv)\in\cO\times\cV$, the identity $\vf(\vtheta,\vv)=\vzero$ is equivalent to $\nabla\cL(\vtheta)=\vzero$ and $\vv=\bar U(\vtheta)$, and also equivalent to $(\vtheta,\vv)\in\cM$.

Finally, $\iota$ is a smooth embedding because its first component is the identity on $\Gamma$. Differentiating this embedding gives $\partial\iota(\vzeta)\vu=(\vu,\partial U(\vzeta)\vu)$ for $\vu\in T_{\vzeta}\Gamma$, which proves \eqref{eq:one-scheme-tangent-joint-manifold}.
\end{proof}

\begin{lemma}
\label{lem:one-scheme-linearization}
For every $\vzeta\in\Gamma$, the linearization at $\iota(\vzeta)$ is
\[
    \mA_\vzeta:=\partial\vf(\iota(\vzeta))=\begin{pmatrix}-\mS_*(\vzeta)\nabla^2\cL(\vzeta)&\mO\\c_\beta\partial\bar U(\vzeta)&-c_\beta\mI_D\end{pmatrix}.
\]
Its kernel is $T_{\iota(\vzeta)}\cM$, and its zero eigenvalue is semisimple with multiplicity $d-m$. All other eigenvalues are real and at most $-\gamma$ for some $\gamma>0$ independent of $\vzeta$.
\end{lemma}

\begin{proof}
Differentiating $\vf$ gives $\mA_\vzeta$. Its upper right block vanishes because $\nabla\cL(\vzeta)=\vzero$. Write $\mH_\vzeta:=\nabla^2\cL(\vzeta)$. As in the proof of \Cref{lem:agm-convergence-geometry}, $\mH_\vzeta$ is positive semidefinite with kernel $T_{\vzeta}\Gamma$ and rank $m$. The matrix $\mS_*(\vzeta)\mH_\vzeta$ is similar to $\mS_*(\vzeta)^{1/2}\mH_\vzeta\mS_*(\vzeta)^{1/2}$, which is symmetric positive semidefinite of rank $m$. Thus it is diagonalizable, with $m$ positive eigenvalues and $d-m$ zero eigenvalues. Continuity and compactness of $\Gamma$ give a uniform positive lower bound $\gamma_0$ on the positive eigenvalues.

Since $\mA_\vzeta$ is block lower triangular, for $z\in\mathbb C$,
\[
    \det(z\mI_{d+D}-\mA_\vzeta)=\det\bigl(z\mI_d+\mS_*(\vzeta)\mH_\vzeta\bigr)(z+c_\beta)^D.
\]
Its nonzero eigenvalues are therefore the negatives of the positive eigenvalues just described, together with $-c_\beta$ of multiplicity $D$. $\gamma:=\min(\gamma_0, c_\beta)$ therefore satisfies the statement.

Finally, we prove that zero is semisimple. Solving $\mA_\vzeta(\vu,\vw)=\vzero$ gives $\vu\in\ker\mH_\vzeta=T_{\vzeta}\Gamma$ and $\vw=\partial\bar U(\vzeta)\vu$. Because $\bar U=U$ on $\Gamma$, their derivatives agree in tangent directions. Hence $\vw=\partial U(\vzeta)\vu$, and \Cref{lem:one-scheme-equilibrium-manifold} identifies the kernel with $T_{\iota(\vzeta)}\cM$. Its dimension equals the algebraic multiplicity $d-m$ of zero, so zero is semisimple.
\end{proof}

The uniform contraction in the remaining directions gives the local existence and smoothness of the joint projection introduced in \Cref{def:joint-projection}.

The following consequence of the stable foliation theorem records the local result we use. It follows from \citet[Section~2.1,Corollary~2]{eldering2018} and \citet[Theorem~4.1]{hirsch1977invariant}.

\begin{lemma}
\label{lem:stable-equilibrium-projection}
Let $\vf$ be a $C^4$ vector field on an open set $\cO\subset\R^n$, with local flow $\varphi$, and let $\cM\subset\cO$ be a compact $C^4$ manifold of equilibria. Suppose there is a continuous splitting
\[
    \R^n=T_\vp\cM\oplus E^s_\vp,\qquad \vp\in\cM,
\]
where $E^s_\vp$ is invariant under $\partial\vf(\vp)$, and there exist constants $C_0,a_0>0$ such that
\[
    \norm{e^{s\partial\vf(\vp)}|_{E^s_\vp}}\le C_0e^{-a_0s},\qquad \vp\in\cM,\quad s\ge0.
\]
Then for every open neighborhood $\cV\subset\cO$ of $\cM$, there is an open neighborhood $\cU$ of $\cM$ with compact closure in $\bar\cU\subset\cV$ such that the flow $\varphi$ exists for all $s\ge0$ on $\cU$ and remains in $\cU$. Its limit $P(\vx):=\lim_{s\to\infty}\varphi(\vx,s)$ belongs to $\cM$, defines a $C^3$ map on $\cU$, and satisfies, for some $C,a>0$,
\[
    P(\varphi(\vx,s))=P(\vx),\qquad \norm{\varphi(\vx,s)-P(\vx)}\le Ce^{-as}\norm{\vx-P(\vx)},\qquad \vx\in\cU,\quad s\ge0.
\]
\end{lemma}

\begin{lemma}
\label{prop:one-scheme-joint-attraction}
There exist a neighborhood $\cU_\cM$ of $\cM$ and constants $C,a>0$ such that for every $\vx\in\cU_\cM$, the following statements hold:
\begin{enumerate}
    \item For every $s>0$, $\varphi(\vx, s)\in\cU_\cM$.
    \item The limit $\Pi(\vx):=\lim_{s\to\infty}\varphi(\vx, s)$ exists and belongs to $\cM$. The map $\Pi$ is $C^3$ and is constant along trajectories of the flow.
    \item For every $s\ge 0$, 
    \begin{equation}
    \norm{\varphi(\vx,s)-\Pi(\vx)}\le Ce^{-as}\norm{\vx-\Pi(\vx)}.
    \label{eq:one-scheme-exponential-attraction}
\end{equation}
\end{enumerate}
\end{lemma}

\begin{proof}
By \Cref{lem:one-scheme-equilibrium-manifold,lem:one-scheme-linearization}, $\cM$ is a compact smooth manifold of equilibria and
\[
    \R^{d+D}=T_{\iota(\vzeta)}\cM\oplus E^s_\vzeta,\qquad \partial_\vx\varphi(\iota(\vzeta),s)|_{T_{\iota(\vzeta)}\cM}=\mI,\qquad \norm{\partial_\vx\varphi(\iota(\vzeta),s)|_{E^s_\vzeta}}\le C_0e^{-a_0s},
\]
where $E^s_\vzeta$ is the stable spectral subspace and $C_0,a_0>0$ are uniform in $\vzeta\in\Gamma$. The last estimate follows from the uniform spectral gap, with $a_0<\gamma$ to allow stable Jordan blocks. The vector field $\vf$ is smooth, and a smooth cutoff gives a complete flow agreeing with $\varphi$ near $\cM$.

Apply \Cref{lem:stable-equilibrium-projection} to this cutoff flow, taking $\cV$ inside the region where the original and cutoff vector fields agree. It gives an open neighborhood $\cU_\cM$ with compact closure in $\cV$ on which the cutoff flow exists for all $s\ge0$ and remains in $\cU_\cM$. Uniqueness of ODE solutions identifies these trajectories with the original flow, proving assertion (1).

 \Cref{lem:stable-equilibrium-projection} also gives a $C^3$ limit map $P:\cU_\cM\mapsto\cM$ constant along trajectories that satisfies the uniform exponential attraction estimate. Since this map is the trajectory limit, it agrees with $\Pi$ from \Cref{def:joint-projection}. These conclusions prove assertions (2) and (3).
\end{proof}

\begin{corollary}
\label{cor:one-scheme-projection-derivatives-1}
For every $\vx\in\cU_\cM$ and $s\ge0$,
\[
    \Pi(\varphi(\vx,s))=\Pi(\vx),\qquad \partial\pi(\vx)\vf(\vx)=\vzero.
\]
\end{corollary}

\begin{proof}
The first identity follows from \Cref{prop:one-scheme-joint-attraction}. Taking its parameter $\vtheta$ component gives $\pi(\varphi(\vx,s))=\pi(\vx)$. Differentiating at $s=0$ proves the second identity.
\end{proof}

\begin{corollary}
\label{cor:one-scheme-projection-derivatives-2}
For $\vzeta\in\Gamma$, define the spectral projection onto $T_{\vzeta}\Gamma$
\[
    \mJ_\vzeta:=\lim_{s\to\infty}e^{-s\mS_*(\vzeta)\nabla^2\cL(\vzeta)},
\]
Then for every $(\vu,\vw)\in\R^{d+D}$,
\[
    \partial\pi(\iota(\vzeta))[\vu,\vw]=\mJ_\vzeta\vu,\qquad \partial\Pi(\iota(\vzeta))[\vu,\vw]=\bigl(\mJ_\vzeta\vu,\partial U(\vzeta)\mJ_\vzeta\vu\bigr).
\]
In particular, $\partial_\vv\pi(\iota(\vzeta))=\mO$, $\mJ_\vzeta^2=\mJ_\vzeta$, and $\operatorname{Ran}(\mJ_\vzeta)=T_{\vzeta}\Gamma$.
\end{corollary}

\begin{proof}
Recall that $\mH_\vzeta=\nabla^2\cL(\vzeta)$ and $\mS_*(\vzeta)\mH_\vzeta$ is diagonalizable with nonnegative eigenvalues proved in \Cref{lem:one-scheme-linearization}. Its exponential therefore converges to the spectral projection $\mJ_\vzeta$ onto $\ker\mH_\vzeta=T_{\vzeta}\Gamma$, proving that $\mJ_\vzeta^2=\mJ_\vzeta$ and $\operatorname{Ran}(\mJ_\vzeta)=T_{\vzeta}\Gamma$.

To compute the projection derivative, apply the linearized flow to $(\vu,\vw)$ and denote its components by $(\vu(s),\vw(s))$. The block form of $\mA_\vzeta$ gives
\[
    \vu(s)=e^{-s\mS_*(\vzeta)\mH_\vzeta}\vu,\qquad \vw(s)=e^{-c_\beta s}\vw+c_\beta\int_0^s e^{-c_\beta(s-q)}\partial\bar U(\vzeta)\vu(q)\,\dd q.
\]
Since $\vu(s)\to\mJ_\vzeta\vu$, the convolution converges to $\partial\bar U(\vzeta)\mJ_\vzeta\vu$. This equals $\partial U(\vzeta)\mJ_\vzeta\vu$ because $\mJ_\vzeta\vu$ is tangent to $\Gamma$. Consequently,
\[
    e^{s\mA_\vzeta}(\vu,\vw)\longrightarrow\bigl(\mJ_\vzeta\vu,\partial U(\vzeta)\mJ_\vzeta\vu\bigr)\in T_{\iota(\vzeta)}\cM.
\]
Differentiating the flow invariance of $\Pi$ at the equilibrium gives $\partial\Pi(\iota(\vzeta))e^{s\mA_\vzeta}=\partial\Pi(\iota(\vzeta))$. Also, $\Pi$ is the identity on $\cM$, so its derivative is the identity on $T_{\iota(\vzeta)}\cM$. Taking $s\to\infty$ in the differentiated invariance identity proves the formula for $\partial\Pi$. Taking its parameter component gives the formula for $\partial\pi$ and hence $\partial_\vv\pi(\iota(\vzeta))=\mO$.
\end{proof}

\subsection{Momentum reduction}
\label{sec:one-scheme-momentum}

We first remove the leading momentum contribution by correcting the parameter variable. Recall that $\cF_k:=\sigma(\vtheta_0,\vv_0,\vm_0,\xi_0,\ldots,\xi_{k-1})$ is the filtration generated by the initial state and the noise sequence,
where the samples $\xi_i$ are independent with distribution $\cS$. Recall that $\lambda_\eta:=1-\beta_2$ and $0\leq\beta_1\leq\bar\beta_1<1$. The following reduction of the first moment variable also covers schemes $(1,2)$.

\paragraph{Notations} We first introduce or recall some notations for the momentum reduction:
\[
\mS_k:=S(\vv_k),\qquad \vg_k:=\nabla\ell(\vtheta_k;\xi_k),\qquad c_1:=\frac{\beta_1}{1-\beta_1},
\]
\[
\mQ_{\eta,k}:=\eta c_1\mS_k\vm_k,\qquad
    e_{\eta,k+1}:=-\frac{\eta}{1-\beta_1}(\mS_{k+1}-\mS_k)\vm_{k+1}.
\]
\begin{lemma}
\label{lem:momentum-corrector}
For every $k\geq0$,
\begin{equation}
    \vtheta_{k+1}-\vtheta_k=-\eta \mS_k\vg_k+(\mQ_{\eta,k+1}-\mQ_{\eta,k})+e_{\eta,k+1}.
    \label{eq:momentum-reduction}
\end{equation}
Equivalently, let $\widehat\vtheta_k:=\vtheta_k-\mQ_{\eta,k}$,
\begin{equation}
    \widehat\vtheta_{k+1}-\widehat\vtheta_k=-\eta \mS_{k+1}\vg_k-\eta c_1(\mS_{k+1}-\mS_k)\vm_k.
\label{eq:corrected-increment}
\end{equation}
For trajectories in a fixed compact neighborhood of $\cM$,
\[
\norm{\vm_k}\leq\norm{\vm_0}+R,\qquad\sup_{k\leq N}\norm{\mQ_{\eta,k}}\le C\eta(1+\norm{\vm_0}),
\]
where $R$ is the upper bound of $\norm{\nabla\ell(\vtheta;\xi)}_2$ defined in \Cref{amp:gradient-bound}. Moreover, assume that $\sup_{0\le k\le N}\norm{\vm_k}=\cO_{\sP}(1)$, then
\begin{equation}
\label{eq:momentum-corrector-range}
    \sup_{k\le N}\norm{\mQ_{\eta,k}}=\cO_{\sP}(\eta),
    \qquad \sup_{k<N}\norm{e_{\eta,k+1}}=\cO_{\sP}(\eta\lambda_\eta),
    \qquad \sum_{k=0}^{N-1}\norm{e_{\eta,k+1}}=\cO_{\sP}(N\eta\lambda_\eta).
\end{equation}
\end{lemma}

\begin{proof}
The momentum recursion gives $\vg_k=\vm_{k+1}+c_1(\vm_{k+1}-\vm_k)$. Therefore
\[
\begin{aligned}
    -\eta \mS_{k+1}\vm_{k+1}
    &=-\eta \mS_k\vg_k+\eta c_1\mS_k(\vm_{k+1}-\vm_k)
    -\eta(\mS_{k+1}-\mS_k)\vm_{k+1}\\
    &=-\eta \mS_k\vg_k+(\mQ_{\eta,k+1}-\mQ_{\eta,k})
    +e_{\eta,k+1},
\end{aligned}
\]
which proves \eqref{eq:momentum-reduction}, and subtracting $\mQ_{\eta,k+1}-\mQ_{\eta,k}$ proves \eqref{eq:corrected-increment}.

Iterating the recursion for $\vm_k$ gives
\[
    \norm{\vm_k}\le\beta_1^k\norm{\vm_0}+(1-\beta_1)\sum_{j=0}^{k-1}\beta_1^{k-1-j}R\le\norm{\vm_0}+R.
\]
The second moment recursion gives $\norm{\vv_{k+1}-\vv_k}\leq C\lambda_\eta$. The Lipschitz continuity of $S$ therefore yields $\norm{\mS_{k+1}-\mS_k}\leq C\lambda_\eta$. Together with $c_1\leq\bar\beta_1/(1-\bar\beta_1)$, these estimates prove the rest of the lemma.
\end{proof}

We now specialize to $\lambda_\eta=c_\beta\eta$ and write $\widehat\vX_k:=(\widehat\vtheta_k,\vv_k)$. Recall $\vh(\vtheta;\xi):=V(\nabla\ell(\vtheta;\xi)\nabla\ell(\vtheta;\xi)^\T)$. For a joint state $\vx=(\vtheta,\vv)$, define
\[
    \vq(\vx,\xi):=\begin{pmatrix}-S(\vv)(\nabla\ell(\vtheta;\xi)-\nabla\cL(\vtheta))\\c_\beta(\vh(\vtheta;\xi)-\bar U(\vtheta))\end{pmatrix}.
\]
\[
    \vb^0(\vx):=\begin{pmatrix}-c_\beta\E_{\xi\sim\cS}[\partial S(\vv)[\vh(\vtheta;\xi)-\vv]\nabla\ell(\vtheta;\xi)]\\\vzero\end{pmatrix}.
\]
The vector $\vq$ is centered, whereas $\vb^0$ is the mean correction caused by updating the preconditioner with the current sample. Use the neighborhood $\cU_\cM$ from \Cref{prop:one-scheme-joint-attraction}. Its closure is compact and lies in the region where the local coefficients are smooth. For the local Taylor estimates below, assume that the sample loss derivatives through order three are uniformly bounded on a compact neighborhood containing the parameter projection of $\overline{\cU_\cM}$ and the segments used in the expansions. For a finite training dataset, these bounds follow from the sample smoothness assumption in \Cref{thm:one-scheme-weak-approximation-prelim}.

\begin{lemma}
Assume that $(\vtheta_k,\vv_k)$ and $\widehat\vX_k$ remain in $\cU_\cM$. Then
\begin{equation}
\widehat\vX_{k+1}-\widehat\vX_k=\eta\vf(\widehat\vX_k)+\eta\vq(\widehat\vX_k,\xi_k)+\eta^2\vb^0(\widehat\vX_k)+\eta^2\vr^{\mathrm{cen}}_{\eta,k}+\eta^2\vr^{\mathrm{mom}}_{\eta,k}+\mR_{\eta,k},
\label{eq:one-scheme-joint-expansion}
\end{equation}
where $\E[\vq(\widehat\vX_k,\xi_k)\mid\cF_k]=\vzero$,
\[
\vr^{\mathrm{cen}}_{\eta,k}:=\begin{pmatrix}
    -c_\beta\bigl(\partial S(\vv_k)[\vh(\widehat\vtheta_k;\xi_k)-\vv_k]\nabla\ell(\widehat\vtheta_k;\xi_k)-\E[\partial S(\vv_k)[\vh(\widehat\vtheta_k;\xi)-\vv_k]\nabla\ell(\widehat\vtheta_k;\xi)]\bigr)\\\vzero
    \end{pmatrix},
\]
and
\[
\vr^{\mathrm{mom}}_{\eta,k}:=
    \begin{pmatrix}
        -c_1 S(\vv_k)\partial_\vtheta\nabla\ell(\widehat\vtheta_k;\xi_k)[S(\vv_k)\vm_k]-c_\beta c_1\partial S(\vv_k)[\vh(\widehat\vtheta_k;\xi_k)-\vv_k]\vm_k\\
        c_\beta c_1\partial_\vtheta\vh(\widehat\vtheta_k;\xi_k)[S(\vv_k)\vm_k]
    \end{pmatrix},
\]
where
\[
\E[\vr^{\mathrm{cen}}_{\eta,k}\mid\cF_k]=\vzero, \qquad \norm{\vr^{\mathrm{cen}}_{\eta,k}}\leq C,\qquad \norm{\mR_{\eta,k}}\leq C\eta^3(1+\norm{\vm_k}^2).
\]
\end{lemma}

\begin{proof}
Taylor expansion gives
\[
\nabla\ell(\vtheta_k;\xi_k)=\nabla\ell(\widehat\vtheta_k;\xi_k)+\eta\partial_\vtheta\nabla\ell(\widehat\vtheta_k;\xi_k)[c_1S(\vv_k)\vm_k]+\cO(\eta^2\norm{\vm_k}^2),
\]
\[
\vh(\vtheta_k;\xi_k)=\vh(\widehat\vtheta_k;\xi_k)+\eta\partial_\vtheta\vh(\widehat\vtheta_k;\xi_k)[c_1S(\vv_k)\vm_k]+\cO(\eta^2\norm{\vm_k}^2).
\]
Therefore
\[
\begin{aligned}
    \vv_{k+1}-\vv_k&=c_\beta\eta\left(\vh(\vtheta_k;\xi_k)-\vv_k\right)\\
    &=c_\beta\eta\bigl(\vh(\widehat\vtheta_k;\xi_k)-\vv_k\bigr)+c_\beta c_1\eta^2\partial_\vtheta\vh(\widehat\vtheta_k;\xi_k)[S(\vv_k)\vm_k]+\cO(\eta^3\norm{\vm_k}^2).
\end{aligned}
\]
Expanding $S(\vv_{k+1})$ in \eqref{eq:corrected-increment} gives
\[
\begin{aligned}
    \widehat\vtheta_{k+1}-\widehat\vtheta_k
    &=-\eta S(\vv_k)\nabla\ell(\widehat\vtheta_k;\xi_k)
    -\eta^2c_1S(\vv_k)\partial_\vtheta\nabla\ell(\widehat\vtheta_k;\xi_k)
    [S(\vv_k)\vm_k]\\
    &\quad-c_\beta\eta^2\partial S(\vv_k)
    [\vh(\widehat\vtheta_k;\xi_k)-\vv_k]\nabla\ell(\widehat\vtheta_k;\xi_k)\\
    &\quad-c_\beta c_1\eta^2\partial S(\vv_k)
    [\vh(\widehat\vtheta_k;\xi_k)-\vv_k]\vm_k
    +\cO(\eta^3(1+\norm{\vm_k}^2)).
\end{aligned}
\]
The first order terms in the two components equal $\eta\vf(\widehat\vX_k)+\eta\vq(\widehat\vX_k,\xi_k)$. Split the preconditioner term not containing $\vm_k$ into its conditional mean and centered part, which give $\eta^2\vb^0$ and $\eta^2\vr^{\mathrm{cen}}_{\eta,k}$. The remaining second order terms are exactly $\eta^2\vr^{\mathrm{mom}}_{\eta,k}$. Since $\xi_k$ is independent of $\cF_k$, taking conditional expectations in the definitions gives $\E[\vq(\widehat\vX_k,\xi_k)\mid\cF_k]=\vzero$ and $\E[\vr^{\mathrm{cen}}_{\eta,k}\mid\cF_k]=\vzero$. The uniform sample derivative bounds and smoothness of $S$ give $\norm{\vr^{\mathrm{cen}}_{\eta,k}}\le C$ and $\norm{\mR_{\eta,k}}\le C\eta^3(1+\norm{\vm_k}^2)$, proving the claim.
\end{proof}

At $\vx=\iota(\vzeta)$, these coefficients agree with those in \Cref{def:one-scheme-sde-prelim}: $\vq(\iota(\vzeta),\xi)=\vq(\vzeta;\xi)$ and $\vb^0(\iota(\vzeta))=\vb_\vzeta$. In particular, $\mC_\vzeta=\E[\vq(\iota(\vzeta),\xi)\vq(\iota(\vzeta),\xi)^\T]$ has the block form
\[
\begin{aligned}
    \mC_\vzeta
    =\begin{pmatrix}
        \mS_*(\vzeta)\mSigma(\vzeta)\mS_*(\vzeta)&
        -c_\beta\mS_*(\vzeta)\E[\nabla\ell(\vzeta;\xi)(\vh(\vzeta;\xi)-U(\vzeta))^\T]\\
        -c_\beta\E[(\vh(\vzeta;\xi)-U(\vzeta))\nabla\ell(\vzeta;\xi)^\T]\mS_*(\vzeta)&
        c_\beta^2\E[(\vh(\vzeta;\xi)-U(\vzeta))(\vh(\vzeta;\xi)-U(\vzeta))^\T]
    \end{pmatrix},
\end{aligned}
\]

\subsection{Weak convergence}
\label{sec:one-scheme-weak-convergence}

We first control the coupled state through the initial relaxation period and restart it near $\cM$. We compute the conditional moments after projection and show that every limiting path solves the martingale problem for the stated diffusion. Uniqueness of this diffusion gives the comparison in \Cref{thm:one-scheme-weak-approximation-prelim}, uniformly over the time grid. Throughout this subsection, we use the local sample derivative bounds specified before \eqref{eq:one-scheme-joint-expansion}.

\begin{lemma}
\label{lem:one-scheme-working-zone}
There exist bounded open neighborhoods, independent of $\eta$, such that
\[
\cM\subset\cW_0\Subset\cW_1\Subset\cW_2\Subset\cU_\cM.
\]
On $\overline{\cW}_2$, the projection $\Pi$ has bounded derivatives through order three, and the local estimates in \eqref{eq:one-scheme-joint-expansion} hold uniformly. There is a smooth cutoff supported in $\cU_\cM$ and equal to one in $\overline{\cW}_2$.
\end{lemma}

\begin{proof}
Since $\cM$ is compact and $\cU_\cM$ is open, choose fixed radii $0<r_0<r_1<r_2$ such that $\{\vx:\operatorname{dist}(\vx,\cM)\le r_2\}\subset\cU_\cM$. Let $\cW_i:=\{\vx:\operatorname{dist}(\vx,\cM)<r_i\}$ for $i=0,1,2$. These sets have the required inclusions. In particular,
\[
d_1:=\operatorname{dist}(\overline{\cW}_1,\cW_2^c)>0,\qquad d_{\cM}:=\operatorname{dist}(\cM,\cW_1^c)>0.
\]
By \Cref{prop:one-scheme-joint-attraction}, $\Pi\in C^3(\cU_\cM)$. The sample derivative assumptions and compactness therefore give
\[
\sup_{\vx\in\overline{\cW}_2}\sum_{j=0}^3\norm{\partial^j\Pi(\vx)}<\infty,\qquad
\sup_{\vx\in\overline{\cW}_2}\sum_{j=0}^2\left(\norm{\partial^j\vf(\vx)}+\norm{\partial^j\vb^0(\vx)}+\max_{\xi\in\cS}\norm{\partial^j\vq(\vx,\xi)}\right)<\infty.
\]
In particular, the constants in \eqref{eq:one-scheme-joint-expansion} are uniform on this set. Since $\overline{\cW}_2$ is compactly contained in $\cU_\cM$, the smooth cutoff theorem gives a function $\chi:\cU_\cM\mapsto[0, 1]$ such that $\chi\in C_c^\infty(\cU_\cM)$ and $\chi=1\text{ on a neighborhood of }\overline{\cW}_2$. Multiplying a local coefficient by $\chi$ and setting it to zero outside $\cU_\cM$ gives the required extension.
\end{proof}

The parameter localization is supplied by \Cref{cor:agm-common-working-zone}. The additional estimate below controls the adaptive coordinate in the coupled working zone.

\begin{lemma}
\label{lem:one-scheme-burn-in}
Assume \Cref{amp:basic}--\ref{amp:beta1-bound}. Fix $T,M>0$, assume $\norm{\vm_0}\le M$ and $\vv_0\in[0,R_1]^D$, and let $1-\beta_2=c_\beta\eta$. There exist $\epsilon_0,C>0$ such that, if $\operatorname{dist}((\vtheta_0,\vv_0),\cM)\le\epsilon_0$, then with
\[
K_0:=\lfloor C\eta^{-1}\log(1/\eta)\rfloor,\qquad N:=K_0+\lfloor T\eta^{-2}\rfloor,\qquad \widehat\vX_k:=(\vy_k,\vv_k),
\]
we have
\begin{equation}
\label{eq:one-scheme-burn-in-localization}
\sP(\widehat\vX_k\in\cW_1\text{ for all }k\le N)\to1,\qquad
\sup_{K_0\le k\le N}\operatorname{dist}(\widehat\vX_k,\cM)=\cO_{\sP}(\sqrt{\eta\log(1/\eta)}).
\end{equation}
The same distance bound holds for the original state $(\vtheta_k,\vv_k)$, and $K_0\eta^2\to0$.
\end{lemma}

\begin{proof}
Recall from \Cref{def:agm-convergence-setup} that $F:=\cL-\cL^*$, $\mS_k:=S(\vv_k)$, and $\vy_k:=\vtheta_k-\eta c_1\mS_k\vm_k$ with $c_1:=\beta_1/(1-\beta_1)$. Let $r_\Phi$ be the uniform parameter tube radius in \Cref{lem:agm-convergence-projection}, and recall that $s_+$ in \Cref{lem:agm-convergence-correction} satisfies $\mS_k\preceq s_+\mI$. Choose constants $L_U,G<\infty$ such that on the closed tube $\{\vy:\operatorname{dist}(\vy,\Gamma)\le r_\Phi\}$, we have $\norm{\partial\bar U(\vy)}\le L_U$ and $\norm{\nabla F(\vy)}\le G\operatorname{dist}(\vy,\Gamma)$. Let $A:=1+L_U+L_Us_+G/c_\beta$ and choose
\[
0<\varrho<\min\{r_\Phi/2,d_{\cM}/(8A)\},\qquad 0<\epsilon_0\le\min\{\epsilon_{\mathrm{loc}}(\varrho,M),r_\Phi/8,d_{\cM}/(8(1+L_U))\},
\]
where $\epsilon_{\mathrm{loc}}(\varrho,M)$ is the initial radius in \Cref{cor:agm-common-working-zone} for the indicated $\varrho$ and $M$. Take $r_{\mathrm{par}}:=\varrho/2$ and $a:=a_1\varrho^2/64$ as in \Cref{cor:agm-common-working-zone}, where $a_1$ is the quadratic growth constant from \Cref{lem:agm-convergence-geometry}. Recall from \Cref{def:agm-convergence-localization} that $\cD:=\{\vy:\operatorname{dist}(\vy,\Gamma)<r_{\mathrm{par}},\ F(\vy)<2a\}$ and $\tau:=\inf\{k\ge0:\vy_k\notin\cD\}$. We use the constants $c_*,c_e,C_y$ supplied by \Cref{cor:agm-common-working-zone}, which control the exit probability, the exponential decay rate, and the correction bound $\norm{\vtheta_k-\vy_k}\le C_y\eta$, respectively. In particular, \Cref{cor:agm-common-working-zone} gives
\begin{equation}
\sP(\tau\le N)\le(N+1)e^{-c_*/\eta},\qquad
\max_{k<\tau}\operatorname{dist}(\vy_k,\Gamma)\le\varrho/4,\qquad
\norm{\vtheta_k-\vy_k}\le C_y\eta.
\label{eq:one-scheme-parameter-localization}
\end{equation}
The corrected parameter satisfies $\vy_k=\widehat\vtheta_k$. Define $\vu_k:=\vv_k-\bar U(\vy_k)$ and $\vg_k:=\nabla\ell(\vtheta_k;\xi_k)$. The increment decomposition in \Cref{def:agm-convergence-setup,lem:agm-convergence-correction} gives
\[
\Delta\vy_k=-\eta\mS_k\nabla F(\vy_k)+\eta\ve_k+\eta\vr_k,\qquad
\E[\ve_k\mid\cF_k]=\vzero,\qquad \norm{\vr_k}\le C_M\eta,\qquad \norm{\Delta\vy_k}\le C_\Delta\eta.
\]
For $k<\tau$ and $t\in[0,1]$, \eqref{eq:one-scheme-parameter-localization} gives $\operatorname{dist}(\vy_k+t\Delta\vy_k,\Gamma)\le\varrho/4+C_\Delta\eta<r_\Phi/2$. Let
\[
\vr^v_{k+1}:=c_\beta\eta\bigl(\bar U(\vtheta_k)-\bar U(\vy_k)\bigr)-\eta\partial\bar U(\vy_k)\vr_k-\int_0^1(1-t)\partial^2\bar U(\vy_k+t\Delta\vy_k)[\Delta\vy_k,\Delta\vy_k]\dd t.
\]
Taylor expansion and \Cref{lem:agm-convergence-correction} give
\begin{align*}
\vu_{k+1}&=\beta_2\vu_k+\eta\partial\bar U(\vy_k)\mS_k\nabla F(\vy_k)+\eta\vw_{k+1}+\vr^v_{k+1},\\
\vw_{k+1}&:=c_\beta\bigl(V(\vg_k\vg_k^\T)-\bar U(\vtheta_k)\bigr)-\partial\bar U(\vy_k)\ve_k,\qquad
\E[\vw_{k+1}\mid\cF_k]=\vzero,\\
\norm{\vr^v_{k+1}}&\le c_\beta\eta\norm{\bar U(\vtheta_k)-\bar U(\vy_k)}
+\eta\norm{\partial\bar U(\vy_k)\vr_k}+C\norm{\Delta\vy_k}^2\le C_M\eta^2.
\end{align*}
Define $\vz^{\mathrm{av}}_n:=\eta\sum_{j<n}\beta_2^{n-1-j}\mathbf{1}_{\{j<\tau\}}\vw_{j+1}$ and $Z_{k+1,i}:=\mathbf{1}_{\{k<\tau\}}(\vw_{k+1})_i$. The bounds on the fixed tube give a constant $B_w$ independent of $\varrho$ such that
\[
\E[Z_{k+1,i}\mid\cF_k]=0,\qquad |Z_{k+1,i}|\le B_w,\qquad
\E[e^{tZ_{k+1,i}}\mid\cF_k]\le e^{t^2B_w^2/2}\quad\forall t\in\R.
\]
For each fixed $n$, iterating conditional expectations with weights $\eta\beta_2^{n-1-j}$ gives
\[
\E e^{t(\vz^{\mathrm{av}}_n)_i}\le\exp\left(\frac{t^2B_w^2\eta^2}{2}\sum_{j<n}\beta_2^{2(n-1-j)}\right)\le e^{Ct^2\eta/2},\qquad
\eta^2\sum_{j<n}\beta_2^{2(n-1-j)}\le\frac{\eta^2}{1-\beta_2^2}\le C\eta.
\]
Applying Markov's inequality to $e^{\pm t(\vz^{\mathrm{av}}_n)_i}$ and choosing $t=x/(C\eta)$ yields $\sP(|(\vz^{\mathrm{av}}_n)_i|>x)\le2e^{-x^2/(2C\eta)}$. If a vector has norm greater than $x$, some coordinate has absolute value greater than $x/\sqrt D$. Hence
\begin{equation}
\sP\left(\max_{n\le N}\norm{\vz^{\mathrm{av}}_n}>x\right)\le C_D(N+1)e^{-cx^2/\eta}.
\label{eq:one-scheme-adaptive-noise-tail}
\end{equation}
Since $N+1\le C_T\eta^{-2}$ for small $\eta$, choosing $x=B\sqrt{\eta\log(1/\eta)}$ gives
\[
\sP\left(\max_{n\le N}\norm{\vz^{\mathrm{av}}_n}>B\sqrt{\eta\log(1/\eta)}\right)\le C_T\eta^{cB^2-2}\to0\quad\text{if }cB^2>2.
\]
On $\{\tau>N\}$, iterating the recursion for $\vu_k$ gives the exact formula
\begin{equation}
\vu_n=\beta_2^n\vu_0+\eta\sum_{j<n}\beta_2^{n-1-j}\partial\bar U(\vy_j)\mS_j\nabla F(\vy_j)+\vz^{\mathrm{av}}_n+\sum_{j<n}\beta_2^{n-1-j}\vr^v_{j+1}.
\label{eq:one-scheme-adaptive-iteration}
\end{equation}
Using $\eta\sum_{j<n}\beta_2^{n-1-j}\le c_\beta^{-1}$ and $\norm{\nabla F(\vy_j)}\le G\operatorname{dist}(\vy_j,\Gamma)$ in \eqref{eq:one-scheme-adaptive-iteration}, we obtain
\[
\max_{n\le N}\norm{\vu_n}\le\norm{\vu_0}+\frac{L_Us_+G}{c_\beta}\max_{j<N}\operatorname{dist}(\vy_j,\Gamma)
+\max_{n\le N}\norm{\vz^{\mathrm{av}}_n}+C_M\eta.
\]
For a nearest point $\vzeta\in\Gamma$ to $\vy$, $U(\vzeta)=\bar U(\vzeta)$ gives
\begin{equation}
\operatorname{dist}((\vy,\vv),\cM)\le\norm{\vy-\vzeta}+\norm{\vv-U(\vzeta)}\le(1+L_U)\operatorname{dist}(\vy,\Gamma)+\norm{\vv-\bar U(\vy)}.
\label{eq:one-scheme-joint-distance}
\end{equation}
Choose $\vzeta\in\Gamma$ with $\norm{(\vtheta_0,\vv_0)-\iota(\vzeta)}\le\epsilon_0$. Then
\[
\norm{\vu_0}\le\norm{\vv_0-U(\vzeta)}+L_U\norm{\vzeta-\vtheta_0}+L_U\norm{\vtheta_0-\vy_0}\le(1+L_U)\epsilon_0+L_UC_y\eta.
\]
On $\{\tau>N\}$, the preceding estimates and the explicit radius choices give
\[
\max_{n\le N}\operatorname{dist}(\widehat\vX_n,\cM)
\le A\varrho+(1+L_U)\epsilon_0+\max_{n\le N}\norm{\vz^{\mathrm{av}}_n}+C_M\eta
\le d_{\cM}/4+\max_{n\le N}\norm{\vz^{\mathrm{av}}_n}+C_M\eta.
\]
For $C_M\eta\le d_{\cM}/4$, equations \eqref{eq:one-scheme-parameter-localization} and \eqref{eq:one-scheme-adaptive-noise-tail} imply
\[
\sP\left(\exists n\le N:\widehat\vX_n\notin\cW_1\right)
\le(N+1)e^{-c_*/\eta}+C_D(N+1)e^{-c d_{\cM}^2/(4\eta)}\to0.
\]
For the sharper estimate, fix a constant $C_{\mathrm b}\ge c_e^{-1}$ and let $k_{\mathrm b}=\lceil C_{\mathrm b}\eta^{-1}\log(1/\eta)\rceil$. Take $C=C_{\mathrm b}+2/c_\beta$ in $K_0$. For $\eta\le\min\{e^{-1},(2c_\beta)^{-1}\}$, we have $\beta_2^{K_0-k_{\mathrm b}}\le e^{-c_\beta\eta(K_0-k_{\mathrm b})}\le\eta$. Restarting the same recursion at $k_{\mathrm b}$ gives, for $K_0\le n\le N$ on $\{\tau>N\}$,
\[
\norm{\vu_n}\le\beta_2^{n-k_{\mathrm b}}\norm{\vu_{k_{\mathrm b}}}
+C\sup_{k_{\mathrm b}\le j\le N}\operatorname{dist}(\vy_j,\Gamma) +\norm{\vz^{\mathrm{av}}_n-\beta_2^{n-k_{\mathrm b}}\vz^{\mathrm{av}}_{k_{\mathrm b}}}+C_M\eta =\cO_{\sP}(\sqrt{\eta\log(1/\eta)}),
\]
uniformly in $n$. Here $\norm{\vu_{k_{\mathrm b}}}\le C_M$ before parameter exit, and \eqref{eq:agm-common-post-burn-in} gives
\[
\sup_{k_{\mathrm b}\le j\le N}\operatorname{dist}(\vy_j,\Gamma)\le\sup_{k_{\mathrm b}\le j\le N}\operatorname{dist}(\vtheta_j,\Gamma)+C_y\eta=\cO_{\sP}(\sqrt{\eta\log(1/\eta)}).
\]
Combining these bounds with \eqref{eq:one-scheme-joint-distance} and $\sP(\tau\le N)\to0$ proves \eqref{eq:one-scheme-burn-in-localization}. For the original state and the elapsed time, respectively,
\[
\begin{gathered}
\sup_{K_0\le k\le N}\operatorname{dist}((\vtheta_k,\vv_k),\cM)\le C_M\eta+\sup_{K_0\le k\le N}\operatorname{dist}(\widehat\vX_k,\cM)=\cO_{\sP}(\sqrt{\eta\log(1/\eta)}),\\
K_0\eta^2\le C\eta\log(1/\eta)\to0.
\end{gathered}
\]
\end{proof}

For each $\eta$, define the restarted variables and filtration by
\[
(\vtheta'_k,\vm'_k,\vv'_k):=(\vtheta_{K_0+k},\vm_{K_0+k},\vv_{K_0+k}),\qquad
\cF'_k:=\cF_{K_0+k},\qquad \xi'_k:=\xi_{K_0+k}.
\]
Then $\xi'_k$ is independent of $\cF'_k$, and the restarted variables satisfy the same AGM recursions, with $\norm{\vm'_0}\le M+R$. Write $\widehat\vX'_k:=(\vtheta'_k-\eta c_1S(\vv'_k)\vm'_k,\vv'_k)$ and $d_{\cM,0}:=\operatorname{dist}(\cM,\cW_0^c)>0$. Lemma~\ref{lem:one-scheme-burn-in} implies
\[
\operatorname{dist}(\widehat\vX'_0,\cM)=o_{\sP}(1),\qquad
\sP(\widehat\vX'_0\notin\cW_0)\le\sP(\operatorname{dist}(\widehat\vX'_0,\cM)\ge d_{\cM,0})=o(1).
\]
In the remainder of this subsection, omit the primes from these restarted variables and their filtration.

With the restarted corrected state $\widehat\vX_k=(\vtheta_k-\mQ_{\eta,k},\vv_k)$, define
\[
\begin{gathered}
N_\eta(t):=\lfloor t/\eta^2\rfloor,\qquad \widehat\vX_\eta(t):=\widehat\vX_{N_\eta(t)},\\
\tau_\eta:=\inf\{t\ge0:\widehat\vX_\eta(t)\notin\cW_1\}.
\end{gathered}
\]
We retain the state at the first exit and hold it constant thereafter. Thus each stopped sum at time $t$ ends at $N_\eta(t\wedge\tau_\eta)-1$. The bounded restarted momentum gives $\norm{\vtheta_k-\widehat\vtheta_k}\le C_M\eta$ and $\norm{\widehat\vX_{k+1}-\widehat\vX_k}\le C_M\eta$ before exit. On $\{\widehat\vX_0\in\cW_0\}$ and for $C_M\eta<d_1$, any point on a correction segment or an increment segment before exit has distance at most $C_M\eta$ from $\overline{\cW}_1$, so it belongs to $\cW_2$. This also includes the retained exit state. In particular,
\begin{equation}
\sup_{t\le T}\operatorname{dist}(\widehat\vX_\eta(t\wedge\tau_\eta),\cM)\le\sup_{\vx\in\overline{\cW}_2}\operatorname{dist}(\vx,\cM)<\infty.
\label{eq:one-scheme-stopped-distance-bound}
\end{equation}

All subsequent local calculations may be made conditional on the $\cF_0$ measurable event $\{\widehat\vX_0\in\cW_0\}$. Its probability tends to one, and conditioning preserves the independence of future samples. We use the smooth cutoff from \Cref{lem:one-scheme-working-zone} to extend local coefficients when needed. For any bounded random variable $Y$, the effect of this conditioning is bounded by
\[
\left|\E Y-\E[Y\mid\widehat\vX_0\in\cW_0]\right|\le2\norm Y_\infty\sP(\widehat\vX_0\notin\cW_0)\to0.
\]
This applies to bounded functions of projected paths, since the projections in \Cref{def:joint-projection} take values in $\cM$.

\begin{lemma}
\label{lem:one-scheme-exit-probability}
For every fixed $T<\infty$,
\begin{equation}
\sup_{0\leq t\leq T}\operatorname{dist}(\widehat\vX_\eta(t\wedge\tau_\eta),\cM)=o_{\sP}(1).
\label{eq:one-scheme-stopped-collapse}
\end{equation}
Moreover, $\mathbb P(\tau_\eta\leq T)\to0$ as $\eta\to 0^+$.
\end{lemma}

\begin{proof}
Recall that the processes in this subsection are restarted at $K_0$. By \eqref{eq:one-scheme-burn-in-localization},
\[
\sup_{0\le t\le T}\operatorname{dist}(\widehat\vX_\eta(t\wedge\tau_\eta),\cM)
\le\sup_{0\le t\le T}\operatorname{dist}(\widehat\vX_\eta(t),\cM)
=\cO_{\sP}(\sqrt{\eta\log(1/\eta)})=o_{\sP}(1).
\]

By definition, on $\{\tau_\eta\le T\}$ the retained exit state belongs to $\cW_1^c$, and therefore has distance at least $d_\cM$ from $\cM$. Consequently,
\[
\sP(\tau_\eta\le T)\le\sP\left(\sup_{t\le T}\operatorname{dist}(\widehat\vX_\eta(t\wedge\tau_\eta),\cM)\ge d_\cM\right)\to0.
\]
\end{proof}

Let $n_\eta:=\inf\{k\ge0:\widehat\vX_k\notin\cW_1\}$, then $\tau_\eta=\eta^2n_\eta$. For $k\ge0$, define $\vzeta_k:=\pi(\widehat\vX_{k\wedge n_\eta})$. Define $\vzeta_\eta(t):=\vzeta_{N_\eta(t)}$ and $\mC^0(\vx):=\E_\xi[\vq(\vx,\xi)\vq(\vx,\xi)^\T]$. 

Recall that $\vb^0(\iota(\vzeta))=\vb_\vzeta$ and $\mC^0(\iota(\vzeta))=\mC_\vzeta$ by \Cref{def:one-scheme-sde-prelim} and \eqref{eq:one-scheme-joint-expansion}. For $h\in C^3(\R^d)$, define the operator
\begin{equation}
\cA_1h(\vzeta):=\partial(h\circ\pi)(\iota(\vzeta))\vb_\vzeta+\tfrac12\partial^2(h\circ\pi)(\iota(\vzeta))[\mC_\vzeta],\qquad \vzeta\in\Gamma.
\label{eq:one-scheme-generator}
\end{equation}

\begin{lemma}
\label{lem:one-scheme-projected-moments}
For every $h\in C^3(\R^d)$ and fixed $T<\infty$,
\begin{equation}
\E\sup_{t\le T}\left|\sum_{k<N_\eta(t)\wedge n_\eta}\left(\E[h(\vzeta_{k+1})-h(\vzeta_k)\mid\cF_k]-\eta^2\cA_1h(\vzeta_k)\right)\right|\to0.
\label{eq:one-scheme-generator-error}
\end{equation}
\end{lemma}

\begin{proof}
Let $\widetilde h:=h\circ\pi$. We first identify the terms that vanish after projection. For $\vx=(\vtheta,\vv)$, define the linear map
\[
\mA(\vx)\vm=\begin{pmatrix}
-c_1S(\vv)\nabla^2\cL(\vtheta)[S(\vv)\vm]-c_\beta c_1\partial S(\vv)[\bar U(\vtheta)-\vv]\vm\\
c_\beta c_1\partial\bar U(\vtheta)[S(\vv)\vm]
\end{pmatrix}.
\]
By \Cref{cor:one-scheme-projection-derivatives-1}, $\partial\widetilde h\vf=0$. Differentiating this identity in a direction $\vu$ and evaluating at $\vx_*:=\iota(\vzeta)\in\cM$ gives
\[
0=\partial^2\widetilde h(\vx_*)[\vu,\vf(\vx_*)]+\partial\widetilde h(\vx_*)\partial\vf(\vx_*)\vu
=\partial\widetilde h(\vx_*)\partial\vf(\vx_*)\vu.
\]
Applying the formula for $\partial\vf$ in \Cref{lem:one-scheme-linearization} therefore give
\[
\mA(\vx_*)\vm=\partial\vf(\vx_*)\begin{pmatrix}c_1\mS_*(\vzeta)\vm\\\vzero\end{pmatrix},\qquad
\partial\widetilde h(\vx_*)\mA(\vx_*)=0.
\]
Both $\partial\widetilde h\mA$ and $\vf$ therefore vanish on $\cM$. Their bounded derivatives on the working neighborhood imply
\begin{equation}
\norm{\partial\widetilde h(\vx)\mA(\vx)}+\norm{\vf(\vx)}\le C_h\operatorname{dist}(\vx,\cM),\qquad \vx\in\overline{\cW}_1.
\label{eq:one-scheme-projected-vanishing}
\end{equation}

We next compute the two conditional moments. For $k<n_\eta$, write $\Delta\vx_k:=\widehat\vX_{k+1}-\widehat\vX_k$, $\vf_k:=\vf(\widehat\vX_k)$, $\vq_k:=\vq(\widehat\vX_k,\xi_k)$, and $\mA_k:=\mA(\widehat\vX_k)$. Taking the conditional expectation of every term in \eqref{eq:one-scheme-joint-expansion} yields
\begin{equation}
\begin{aligned}
\E[\Delta\vx_k\mid\cF_k]
&=\eta\vf_k+\eta\E[\vq_k\mid\cF_k]+\eta^2\vb^0(\widehat\vX_k)+\eta^2\E[\vr^{\mathrm{cen}}_{\eta,k}\mid\cF_k]\\
&\quad+\eta^2\E[\vr^{\mathrm{mom}}_{\eta,k}\mid\cF_k]+\E[\mR_{\eta,k}\mid\cF_k]\\
&=\eta\vf_k+\eta^2\bigl(\vb^0(\widehat\vX_k)+\mA_k\vm_k\bigr)+\cO_M(\eta^3).
\end{aligned}
\label{eq:one-scheme-first-conditional-moment}
\end{equation}
Independence of $\xi_k$ from $\cF_k$ and the definition of $\mA$ give $\E[\vq_k\mid\cF_k]=\vzero$, $\E[\vr^{\mathrm{cen}}_{\eta,k}\mid\cF_k]=\vzero$ and $\E[\vr^{\mathrm{mom}}_{\eta,k}\mid\cF_k]=\mA_k\vm_k$.
The remainder is bounded uniformly since $\norm{\vm_k}\le M+R$.

For the second moment, let $\ve_{\eta,k}:=\Delta\vx_k-\eta(\vf_k+\vq_k)$, so $\norm{\ve_{\eta,k}}\le C_M\eta^2$. Expanding the outer product gives
\[
\Delta\vx_k\Delta\vx_k^\T
=\eta^2(\vf_k+\vq_k)(\vf_k+\vq_k)^\T+\eta\bigl((\vf_k+\vq_k)\ve_{\eta,k}^\T+\ve_{\eta,k}(\vf_k+\vq_k)^\T\bigr)+\ve_{\eta,k}\ve_{\eta,k}^\T.
\]
Since $\vf_k$ is $\cF_k$ measurable and $\E[\vq_k\mid\cF_k]=\vzero$,
\[
\begin{aligned}
\E[(\vf_k+\vq_k)(\vf_k+\vq_k)^\T\mid\cF_k]
&=\vf_k\vf_k^\T+\vf_k\E[\vq_k\mid\cF_k]^\T+\E[\vq_k\mid\cF_k]\vf_k^\T+\mC^0(\widehat\vX_k)\\
&=\vf_k\vf_k^\T+\mC^0(\widehat\vX_k).
\end{aligned}
\]
The rest terms has norm at most $C_M\eta^3$. Consequently,
\begin{equation}
\E[\Delta\vx_k\Delta\vx_k^\T\mid\cF_k]=\eta^2\bigl(\vf_k\vf_k^\T+\mC^0(\widehat\vX_k)\bigr)+\cO_M(\eta^3),\qquad
\E[\norm{\Delta\vx_k}^3\mid\cF_k]\le C_M\eta^3.
\label{eq:one-scheme-second-conditional-moment}
\end{equation}

Recall that $\partial\widetilde h\vf=0$. Taylor's formula for $\widetilde h$, followed by \eqref{eq:one-scheme-first-conditional-moment} and \eqref{eq:one-scheme-second-conditional-moment}, now gives
\[
\begin{aligned}
\E[h(\vzeta_{k+1})-h(\vzeta_k)\mid\cF_k]
&=\eta^2\left(\partial\widetilde h\vb^0+\tfrac12\partial^2\widetilde h[\mC^0]\right)(\widehat\vX_k)\\
&\quad+\eta^2\left(\partial\widetilde h\mA\vm_k+\tfrac12\partial^2\widetilde h[\vf,\vf]\right)(\widehat\vX_k)+\cO_{h,M}(\eta^3).
\end{aligned}
\]
For a nearest point $\vx_*\in\cM$ to $\vx\in\overline{\cW}_1$, $\Pi(\vx_*)=\vx_*$ and the bounded derivative of $\Pi$ give
\[
\norm{\vx-\Pi(\vx)}\le\norm{\vx-\vx_*}+\norm{\Pi(\vx_*)-\Pi(\vx)}\le C\operatorname{dist}(\vx,\cM).
\]
Use this bound to replace $\widehat\vX_k$ by $\iota(\vzeta_k)$ in the first two terms. Bound the other two by \eqref{eq:one-scheme-projected-vanishing}. We obtain
\begin{equation}
\left|\E[h(\vzeta_{k+1})-h(\vzeta_k)\mid\cF_k]-\eta^2\cA_1h(\vzeta_k)\right|
\le C_{h,M}\eta^2\left(\operatorname{dist}(\widehat\vX_k,\cM)+\operatorname{dist}(\widehat\vX_k,\cM)^2+\eta\right).
\label{eq:one-scheme-one-step-generator-error}
\end{equation}

To sum these errors, let $d_\eta:=\sup_{t\le T}\operatorname{dist}(\widehat\vX_\eta(t\wedge\tau_\eta),\cM)$. Equations \eqref{eq:one-scheme-stopped-distance-bound} and \eqref{eq:one-scheme-stopped-collapse} give $d_\eta\to0$ in probability and the deterministic bound $0\le d_\eta\le D_*:=\sup_{\vx\in\overline{\cW}_2}\operatorname{dist}(\vx,\cM)<\infty$. In particular, this implies that for every $a>0$, $\E d_\eta+\E d_\eta^2\to0$. Summing \eqref{eq:one-scheme-one-step-generator-error} over at most $T\eta^{-2}$ increments bounds the left side of \eqref{eq:one-scheme-generator-error} by $C_{h,M,T}(\E d_\eta+\E d_\eta^2+\eta)\to0$.
\end{proof}

We shall also record the coordinate estimates used below. Applying the same Taylor calculation to $h(\vzeta)=\vzeta_i$ and using bounded coefficients gives
\begin{equation}
\norm{\E[\vzeta_{k+1}-\vzeta_k\mid\cF_k]}\le C_M\eta^2,\qquad
\E[\norm{\vzeta_{k+1}-\vzeta_k}^2\mid\cF_k]\le C_M\eta^2,\qquad
\norm{\vzeta_{k+1}-\vzeta_k}\le C_M\eta.
\label{eq:one-scheme-projected-increment-bounds}
\end{equation}
For $k\ge n_\eta$, all three increments are zero by definition.

The martingale problem for \eqref{eq:one-scheme-generator}, with initial law $\mu$, asks for a continuous $\Gamma$ valued process $\vzeta$ such that $\operatorname{Law}(\vzeta(0))=\mu$ and, for every $h\in C^3(\R^d)$,
\begin{equation}
\begin{gathered}
M^h(t):=h(\vzeta(t))-h(\vzeta(0))-\int_0^t\cA_1h(\vzeta(s))\dd s,\\
\E[M^h(t)-M^h(s)\mid\sigma(\vzeta(u):u\le s)]=0,\qquad 0\le s\le t.
\end{gathered}
\label{eq:one-scheme-martingale-problem}
\end{equation}

\begin{lemma}
\label{lem:one-scheme-generator-uniqueness}
For every initial distribution on $\Gamma$, \eqref{eq:one-scheme-martingale-problem} has a unique solution law, namely \eqref{eq:one-scheme-sde-prelim}.
\end{lemma}

\begin{proof}
Define
\[
\vb^{\mathrm{lim}}_\vzeta:=\partial\pi(\iota(\vzeta))\vb_\vzeta+\tfrac12\partial^2\pi(\iota(\vzeta))[\mC_\vzeta],\qquad
\mA^{\mathrm{diff}}_\vzeta:=\mJ_\vzeta\mS_*(\vzeta)\mSigma^{1/2}(\vzeta).
\]
By \Cref{cor:one-scheme-projection-derivatives-2} and the parameter block of $\mC_\vzeta$ in \Cref{def:one-scheme-sde-prelim},
\begin{equation}
\partial\pi(\iota(\vzeta))\mC_\vzeta\partial\pi(\iota(\vzeta))^\T
=\mJ_\vzeta\mS_*(\vzeta)\mSigma(\vzeta)\mS_*(\vzeta)\mJ_\vzeta^\T
=\mA^{\mathrm{diff}}_\vzeta(\mA^{\mathrm{diff}}_\vzeta)^\T.
\label{eq:one-scheme-diffusion-covariance}
\end{equation}
We first solve the equation
\begin{equation}
\dd\vzeta(t)=\vb^{\mathrm{lim}}_{\vzeta(t)}\dd t+\mA^{\mathrm{diff}}_{\vzeta(t)}\dd\vW_t.
\label{eq:one-scheme-smooth-factor-sde}
\end{equation}
The $C^3$ regularity of $\pi$, the sample derivative bounds, and the smoothness of $\mSigma^{1/2}$ in \Cref{amp:basic} make both coefficients $C^1$ on $\Gamma$. Extend them as $C^1$ functions to a neighborhood and use the same symbols for these extensions. Then for a fixed $L<\infty$,
\begin{equation}
\norm{\vb^{\mathrm{lim}}_\vx-\vb^{\mathrm{lim}}_\vy}+\norm{\mA^{\mathrm{diff}}_\vx-\mA^{\mathrm{diff}}_\vy}_{\mathrm F}\le L\norm{\vx-\vy},\qquad \vx,\vy\in\R^d.
\label{eq:one-scheme-lipschitz-coefficients}
\end{equation}
Here $\norm{\cdot}_{\mathrm F}$ is the Frobenius norm. The existence and pathwise uniqueness theorem for Lipschitz SDEs gives a unique global solution of \eqref{eq:one-scheme-smooth-factor-sde} for an initial variable independent of $\vW$.

We check that an initial point on $\Gamma$ stays on $\Gamma$. In a coordinate neighborhood $O\subset \R^d$ of a fixed $\vzeta_0\in\Gamma$ and a smooth diffeomorphism $\chi=(\vu,\vw)$ with
\[
\vu:O\to\R^{d-m},\qquad \vw:O\to\R^m,\qquad
\Gamma\cap O=\{\vx\in O:\vw(\vx)=\vzero\}.
\]
Shrink the neighborhood so that $\vw\circ\pi$ is defined near $\iota(\Gamma\cap O)$. Since $\pi$ takes values in $\Gamma$, differentiating $\vw\circ\pi=\vzero$ gives, at $\iota(\vzeta_0)$,
\begin{equation}
\begin{aligned}
\partial\vw(\vzeta_0)\partial\pi(\iota(\vzeta_0))&=\mO,\\
\partial\vw(\vzeta_0)\partial^2\pi(\iota(\vzeta_0))[\mC_{\vzeta_0}]
+\partial^2\vw(\vzeta_0)[\partial\pi(\iota(\vzeta_0))\mC_{\vzeta_0}\partial\pi(\iota(\vzeta_0))^\T]&=\vzero.
\end{aligned}
\label{eq:one-scheme-normal-coordinate-derivatives}
\end{equation}
The second line follows by applying the second derivative chain rule to each pair of coordinates and summing with weights $(\mC_{\vzeta_0})_{ij}$. Equations \eqref{eq:one-scheme-diffusion-covariance} and \eqref{eq:one-scheme-normal-coordinate-derivatives} imply
\[
\begin{aligned}
\norm{\partial\vw(\vzeta_0)\mA^{\mathrm{diff}}_{\vzeta_0}}_{\mathrm F}^2
&=\operatorname{tr}\bigl(\partial\vw\partial\pi\mC_{\vzeta_0}\partial\pi^\T\partial\vw^\T\bigr)=0,\\
\partial\vw(\vzeta_0)\vb^{\mathrm{lim}}_{\vzeta_0}+\tfrac12\partial^2\vw(\vzeta_0)[\mA^{\mathrm{diff}}_{\vzeta_0}(\mA^{\mathrm{diff}}_{\vzeta_0})^\T]&=\vzero.
\end{aligned}
\]

To apply these equalities to a solution that might leave $\Gamma$, define the coefficients of its normal coordinates by
\[
\va:=\partial\vw\vb^{\mathrm{lim}}+\tfrac12\partial^2\vw[\mA^{\mathrm{diff}}(\mA^{\mathrm{diff}})^\T],\qquad
\mB:=\partial\vw\mA^{\mathrm{diff}}.
\]
The preceding calculation gives that $\va=\vzero$ and $\mB=\mO$ on $\Gamma$. On a smaller coordinate neighborhood, $\vx_\Gamma:=\chi^{-1}(\vu(\vx),\vzero)$ is well defined, and local Lipschitz bounds give
\[
\norm{\vx-\vx_\Gamma}\le C\norm{\vw(\vx)},\qquad
\norm{\va(\vx)}+\norm{\mB(\vx)}_{\mathrm F}\le C\norm{\vx-\vx_\Gamma}\le C\norm{\vw(\vx)}.
\]
Take an initial point $\vzeta(0)$ in this smaller neighborhood and let $\sigma$ be its exit time. It\^o's formula gives
\begin{equation}
\begin{aligned}
\dd\vw(\vzeta(t))&=\va(\vzeta(t))\dd t+\mB(\vzeta(t))\dd\vW_t,\qquad t<\sigma,\\
\E\norm{\vw(\vzeta(t\wedge\sigma))}^2
&=\E\norm{\vw(\vzeta(0))}^2+\E\int_0^{t\wedge\sigma}\left(2\langle\vw(\vzeta(s)),\va(\vzeta(s))\rangle+\norm{\mB(\vzeta(s))}_{\mathrm F}^2\right)\dd s\\
&\le\E\norm{\vw(\vzeta(0))}^2+C\int_0^t\E\norm{\vw(\vzeta(s\wedge\sigma))}^2\dd s.
\end{aligned}
\label{eq:one-scheme-normal-coordinate-estimate}
\end{equation}
The stopped stochastic integral has mean zero because its integrand is bounded. For $\vzeta(0)\in\Gamma$, Gronwall's inequality in \eqref{eq:one-scheme-normal-coordinate-estimate} gives
\[
0\le\E\norm{\vw(\vzeta(t\wedge\sigma))}^2\le e^{Ct}\E\norm{\vw(\vzeta(0))}^2=0.
\]
Thus $\vw(\vzeta(t\wedge\sigma))=\vzero$ almost surely for each $t$. Intersecting these probability one events over rational $t$ and using path continuity yields that almost surely, $\vzeta(t\wedge\sigma)\in\Gamma$ for every $t\le T$ . 

Now by compactness choose finitely many pairs of coordinate neighborhoods such that the preceding estimates hold on each $O_i$ and there exists $V_i\Subset O_i$ such that $\Gamma\subset\bigcup_{i=1}^q V_i$. Let $\delta:=\min_{1\le i\le q}\operatorname{dist}(\overline V_i,O_i^c)>0$. At each starting time, choose $V_i$ containing the current point and apply \eqref{eq:one-scheme-normal-coordinate-estimate} until exit from $O_i$. Each such exit requires a path displacement of at least $\delta$. Uniform continuity on $[0,T]$ precludes infinitely many such exits, so almost surely, $\vzeta(t)\in\Gamma$ for every $t\le T$.

It remains to relate this SDE to \eqref{eq:one-scheme-martingale-problem}. The chain rule and \eqref{eq:one-scheme-diffusion-covariance} give
\[
\cA_1h(\vzeta)=\partial h(\vzeta)\vb^{\mathrm{lim}}_\vzeta+\tfrac12\partial^2h(\vzeta)[\mA^{\mathrm{diff}}_\vzeta(\mA^{\mathrm{diff}}_\vzeta)^\T].
\]
For the solution of \eqref{eq:one-scheme-smooth-factor-sde}, It\^o's formula therefore yields
\[
M^h(t)=\int_0^t\partial h(\vzeta(s))\mA^{\mathrm{diff}}_{\vzeta(s)}\dd\vW_s,\qquad
\E|M^h(t)|^2=\E\int_0^t\norm{\partial h(\vzeta(s))\mA^{\mathrm{diff}}_{\vzeta(s)}}^2\dd s\le C_hT.
\]
Thus $M^h$ is a square integrable martingale for every $h$, which proves existence in \eqref{eq:one-scheme-martingale-problem}.

Conversely, suppose $\vzeta$ solves \eqref{eq:one-scheme-martingale-problem}. Taking $h(\vzeta)=\vzeta_i$ shows that $\vn(t):=\vzeta(t)-\vzeta(0)-\int_0^t\vb^{\mathrm{lim}}_{\vzeta(s)}\dd s$ is a continuous martingale. Compactness gives that $\norm{\vn(t)}<\infty$. It is therefore square integrable. Taking $h(\vzeta)=\vzeta_i\vzeta_j$ gives
\begin{equation}
[\vn]_t=\int_0^t\partial\pi(\iota(\vzeta(s)))\mC_{\vzeta(s)}\partial\pi(\iota(\vzeta(s)))^\T\dd s
=\int_0^t\mA^{\mathrm{diff}}_{\vzeta(s)}(\mA^{\mathrm{diff}}_{\vzeta(s)})^\T\dd s.
\label{eq:one-scheme-martingale-covariation}
\end{equation}
Indeed, the two expressions for $\dd(\vzeta_i\vzeta_j)$ have the same drift terms $\vzeta_i b_j^{\mathrm{lim}}+\vzeta_j b_i^{\mathrm{lim}}$. Their difference shows that $[\vn_i,\vn_j]_t-\int_0^t(\mA^{\mathrm{diff}}(\mA^{\mathrm{diff}})^\T)_{ij}(\vzeta(s))\dd s$ is a continuous local martingale of finite variation starting at zero, and hence is identically zero.

The representation theorem for continuous martingales with the quadratic covariation \eqref{eq:one-scheme-martingale-covariation} supplies, on an enlarged probability space if necessary, a Brownian motion $\vW$ with
\[
\vn(t)=\int_0^t\mA^{\mathrm{diff}}_{\vzeta(s)}\dd\vW_s,\qquad
\vzeta(t)=\vzeta(0)+\int_0^t\vb^{\mathrm{lim}}_{\vzeta(s)}\dd s+\int_0^t\mA^{\mathrm{diff}}_{\vzeta(s)}\dd\vW_s.
\]
Every solution of the martingale problem therefore has the unique law of \eqref{eq:one-scheme-smooth-factor-sde}. Using the first covariance factor in \eqref{eq:one-scheme-martingale-covariation} in the same representation gives
\[
\vn(t)=\int_0^t\partial\pi(\iota(\vzeta(s)))\mC_{\vzeta(s)}^{1/2}\dd\widetilde\vW_s.
\]
This is the stochastic integral in \eqref{eq:one-scheme-sde-prelim}. Conversely, It\^o's formula shows that every solution of that SDE satisfies \eqref{eq:one-scheme-martingale-problem}. Hence their solution laws coincide, proving the lemma.
\end{proof}

We will use the following standard tightness criterion in our following proof.

\begin{theorem}[Aldous' tightness criterion]
\label{thm:aldous-tightness-criterion}
Let $E$ be a Polish space with metric $d_E$, and let $\{X_n\}$ be a sequence of $E$-valued adapted c\`adl\`ag processes on $[0,T]$. Assume the compact-containment condition: for every $\varepsilon>0$, there is a compact set $K_\varepsilon\subset E$ such that
\[
    \inf_n\sP\bigl(X_n(t)\in K_\varepsilon\text{ for all }0\le t\le T\bigr)\ge1-\varepsilon.
\]
Assume also that, for every $\varepsilon>0$,
\[
    \lim_{\delta\downarrow0}\limsup_{n\to\infty}\sup_{\sigma_n\le\tau_n\le(\sigma_n+\delta)\wedge T}
    \sP\bigl(d_E(X_n(\tau_n),X_n(\sigma_n))>\varepsilon\bigr)=0,
\]
where the supremum is over stopping times $\sigma_n$ and $\tau_n$. Then $\{X_n\}$ is tight in $D([0,T],E)$. If, in addition, the maximum jump size converges to zero in probability, then the sequence is $C$-tight, meaning that every weak limit is supported on $C([0,T],E)$. For grid-based step processes, it is enough to verify the stopping-time condition for grid-valued stopping times.
\end{theorem}

\begin{lemma}
\label{lem:one-scheme-stopped-limit}
The processes $\vzeta_\eta$ are tight in $D([0,T],\Gamma)$ with the Skorokhod $J_1$ topology. Every subsequential limit is continuous and has the law of \eqref{eq:one-scheme-sde-prelim}, with the corresponding limiting initial distribution.
\end{lemma}

\begin{proof}
We first prove tightness from \eqref{eq:one-scheme-projected-increment-bounds}. For $0\le\delta\le1$, take stopping times $\sigma\le\tau\le(\sigma+\delta)\wedge T$ in the filtration $\cF_{N_\eta(t)}$, and let $i:=N_\eta(\sigma)$ and $j:=N_\eta(\tau)$. These are discrete stopping times, so $\mathbf1_{\{i\le k<j\}}$ is $\cF_k$ measurable. Write $\Delta\vzeta_k:=\vzeta_{k+1}-\vzeta_k$. Conditional orthogonality and $j-i\le\lfloor\delta/\eta^2\rfloor+1$ give
\[
\begin{aligned}
\E\left\|\sum_{k=i}^{j-1}\bigl(\Delta\vzeta_k-\E[\Delta\vzeta_k\mid\cF_k]\bigr)\right\|^2
&=\sum_{k<N_\eta(T)}\E\left[\mathbf1_{\{i\le k<j\}}\norm{\Delta\vzeta_k-\E[\Delta\vzeta_k\mid\cF_k]}^2\right]\\
&\le C_M\eta^2\E(j-i)\le C_M(\delta+\eta^2).
\end{aligned}
\]
Adding it to the centered sum gives
\[
\begin{aligned}
\E\norm{\vzeta_\eta(\tau)-\vzeta_\eta(\sigma)}^2
&\le2C_M^2(\delta+\eta^2)^2+2C_M(\delta+\eta^2)\le C_M(\delta+\eta^2),\\
\sup_{t\le T}\norm{\Delta\vzeta_\eta(t)}&\le C_M\eta\to0.
\end{aligned}
\]
For every $\varepsilon>0$, Chebyshev's inequality therefore gives
\[
\sup_{\sigma\le\tau\le(\sigma+\delta)\wedge T}\sP\left(\norm{\vzeta_\eta(\tau)-\vzeta_\eta(\sigma)}>\varepsilon\right)\le\frac{C_M(\delta+\eta^2)}{\varepsilon^2}.
\]
Taking $\eta\downarrow0$ and then $\delta\downarrow0$ verifies the stopping time condition in \Cref{thm:aldous-tightness-criterion}. Since $\vzeta_\eta(t)\in\Gamma$ and $\Gamma$ is compact, its compact containment condition also holds. Together with the vanishing jump bound, the theorem gives tightness and continuity of every limit.

Fix $h\in C^3(\R^d)$. Subtracting conditional means gives the martingale
\[
M_\eta^h(t):=h(\vzeta_\eta(t))-h(\vzeta_\eta(0))-\sum_{k<N_\eta(t)}\E[h(\vzeta_{k+1})-h(\vzeta_k)\mid\cF_k].
\]
The summands vanish for $k\ge n_\eta$. By \Cref{lem:one-scheme-projected-moments}, their sum differs in expected supremum by $o(1)$ from $\eta^2\sum_{k<N_\eta(t)\wedge n_\eta}\cA_1h(\vzeta_k)$. The error in replacing this last sum by the time integral is bounded by
\[
\sup_{t\le T}\left|\eta^2\sum_{k<N_\eta(t)\wedge n_\eta}\cA_1h(\vzeta_k)-\int_0^t\cA_1h(\vzeta_\eta(s))\dd s\right|
\le\norm{\cA_1h}_\infty\bigl(\eta^2+T\mathbf1_{\{\tau_\eta\le T\}}\bigr),
\]
Here and below, $\norm h_\infty$ and $\norm{\cA_1h}_\infty$ denote suprema over $\Gamma$. The $\eta^2$ term accounts for the final incomplete time step, and the second term accounts for the interval after stopping. Its expectation tends to zero by \Cref{lem:one-scheme-exit-probability}. Therefore the process
\[
N_\eta^h(t):=h(\vzeta_\eta(t))-h(\vzeta_\eta(0))-\int_0^t\cA_1h(\vzeta_\eta(s))\dd s
\]
satisfies
\begin{equation}
\E\sup_{t\le T}|N_\eta^h(t)-M_\eta^h(t)|\to0.
\label{eq:one-scheme-martingale-error}
\end{equation}

Consider a convergent subsequence $\vzeta_{\eta_n}\Rightarrow\vzeta$. Where $\Rightarrow$ denotes the weak convergence of probability laws. Its limit is continuous. For $0\le t_1<\cdots<t_r\le s<t\le T$ and any bounded continuous $H:\Gamma^r\to\R$, the martingale identity and \eqref{eq:one-scheme-martingale-error} give
\[
\left|\E\left[(N_{\eta_n}^h(t)-N_{\eta_n}^h(s))H(\vzeta_{\eta_n}(t_1),\ldots,\vzeta_{\eta_n}(t_r))\right]\right|
\le2\norm H_\infty\E\sup_{u\le T}|N_{\eta_n}^h(u)-M_{\eta_n}^h(u)|\to0.
\]
Evaluation at a fixed time and integration of the continuous function $\cA_1h$ are continuous at continuous paths in the $J_1$ topology. Also $|N_\eta^h(t)|\le2\norm h_\infty+T\norm{\cA_1h}_\infty$. Weak convergence therefore gives
\[
\E\left[\left(h(\vzeta(t))-h(\vzeta(s))-\int_s^t\cA_1h(\vzeta(u))\dd u\right)H(\vzeta(t_1),\ldots,\vzeta(t_r))\right]=0.
\]
The monotone class theorem extends this identity to every bounded random variable measurable with respect to $\sigma(\vzeta(u):u\le s)$. This is precisely \eqref{eq:one-scheme-martingale-problem}. Evaluation at time zero also gives $\operatorname{Law}(\vzeta_{\eta_n}(0))\Rightarrow\operatorname{Law}(\vzeta(0))$, so \Cref{lem:one-scheme-generator-uniqueness} identifies the limiting law.
\end{proof}

We are now ready to prove \Cref{thm:one-scheme-weak-approximation-prelim}.

\begin{proof}[Proof of \Cref{thm:one-scheme-weak-approximation-prelim}]
\emph{Step 1: compare the corrected and original projected states.} Fix an initial momentum bound $M$ and choose $\epsilon_0,C$ using \Cref{lem:one-scheme-burn-in}. Throughout this proof, index zero denotes step $K_0$ of the original recursion. Write
\[
\vzeta_0^\eta:=\pi(\vtheta_0,\vv_0),\qquad
\bar\vX_\eta(t):=\Pi(\vtheta_{N_\eta(t)},\vv_{N_\eta(t)}),\qquad N_\eta(t):=\lfloor t/\eta^2\rfloor.
\]
Let $\vzeta^\eta$ solve \eqref{eq:one-scheme-sde-prelim} with $\vzeta^\eta(0)=\vzeta_0^\eta$, fix the Brownian motion independent of the initial point, and set $\vX^\eta:=\iota(\vzeta^\eta)$. For the event
\[
E_\eta:=\{\widehat\vX_0\in\cW_0,\ \widehat\vX_k\in\cW_1\text{ for }0\le k\le K_\eta\},
\]
\Cref{lem:one-scheme-burn-in} gives $\sP(E_\eta^c)\to0$. On $E_\eta$, $\tau_\eta>T$, and \eqref{eq:momentum-corrector-range} and the bounded derivative of $\Pi$ give
\[
\sup_{k\le K_\eta}\norm{\vtheta_k-\widehat\vtheta_k}\le C_M\eta,\qquad
\sup_{t\le T}\norm{\bar\vX_\eta(t)-\iota(\vzeta_\eta(t))}\le C_M\eta.
\]
Consequently, for every $a>0$ and $\eta<a/C_M$,
\begin{equation}
\sP\left(\sup_{t\le T}\norm{\bar\vX_\eta(t)-\iota(\vzeta_\eta(t))}>a\right)\le\sP(E_\eta^c)\to0.
\label{eq:one-scheme-original-projected-comparison}
\end{equation}
At time zero, the original and corrected projected points are $\vzeta_0^\eta=\pi(\vtheta_0,\vv_0)$ and $\vzeta_\eta(0)=\pi(\widehat\vtheta_0,\vv_0)$. For any bounded Lipschitz $\psi:\Gamma\to\R$,
\[
\left|\E\psi(\vzeta_0^\eta)-\E\psi(\vzeta_\eta(0))\right|\le C_M\operatorname{Lip}(\psi)\eta+2\norm{\psi}_\infty\sP(E_\eta^c)\to0.
\]
Since bounded Lipschitz functions determine weak convergence, this proves if $\operatorname{Law}(\vzeta_0^{\eta_n})\Rightarrow\mu$, then $\operatorname{Law}(\vzeta_{\eta_n}(0))\Rightarrow\mu$.

\emph{Step 2: prove that both processes have the same limit.} Take any sequence $\eta_n\to0$. Compactness of $\Gamma$ gives a subsequence on which $\operatorname{Law}(\vzeta_0^{\eta_n})\Rightarrow\mu$, and therefore $\operatorname{Law}(\vzeta_{\eta_n}(0))\Rightarrow\mu$. Let $\vzeta^\mu$ solve the limiting SDE with initial law $\mu$, and let $\vX^\mu:=\iota(\vzeta^\mu)$.

For the discrete process, \Cref{lem:one-scheme-stopped-limit} gives tightness, and every convergent subsequence has the law of $\vzeta^\mu$. Uniqueness and \eqref{eq:one-scheme-original-projected-comparison} therefore imply
\begin{equation}
\vzeta_{\eta_n}\Rightarrow\vzeta^\mu\text{ in }D([0,T],\Gamma),\qquad
\bar\vX_{\eta_n}\Rightarrow\vX^\mu\text{ in }D([0,T],\cM).
\label{eq:one-scheme-discrete-path-limit}
\end{equation}

For the comparison SDE, we first show continuity with respect to its starting point. For $\vx,\vy\in\Gamma$, let $\vzeta^{\vx}$ and $\vzeta^{\vy}$ solve \eqref{eq:one-scheme-smooth-factor-sde} with the same Brownian motion and initial points $\vx,\vy$. Subtracting their integral equations gives
\[
\vzeta^{\vx}(u)-\vzeta^{\vy}(u)=\vx-\vy+\int_0^u\bigl(\vb^{\mathrm{lim}}_{\vzeta^{\vx}(s)}-\vb^{\mathrm{lim}}_{\vzeta^{\vy}(s)}\bigr)\dd s+\int_0^u\bigl(\mA^{\mathrm{diff}}_{\vzeta^{\vx}(s)}-\mA^{\mathrm{diff}}_{\vzeta^{\vy}(s)}\bigr)\dd\vW_s.
\]
For three vectors, $\norm{\va+\vb+\vc}^2\le3(\norm\va^2+\norm\vb^2+\norm\vc^2)$. The Cauchy Schwarz inequality for the time integral, and Doob's inequality followed by It\^o's isometry for the stochastic integral, give, for $t\le T$,
\[
\begin{aligned}
\E\sup_{u\le t}\norm{\vzeta^{\vx}(u)-\vzeta^{\vy}(u)}^2
&\le3\norm{\vx-\vy}^2+3t\int_0^t\E\norm{\vb^{\mathrm{lim}}_{\vzeta^{\vx}(s)}-\vb^{\mathrm{lim}}_{\vzeta^{\vy}(s)}}^2\dd s\\
&\quad+12\int_0^t\E\norm{\mA^{\mathrm{diff}}_{\vzeta^{\vx}(s)}-\mA^{\mathrm{diff}}_{\vzeta^{\vy}(s)}}_{\mathrm F}^2\dd s\\
&\le3\norm{\vx-\vy}^2+3L^2(T+4)\int_0^t\E\sup_{u\le s}\norm{\vzeta^{\vx}(u)-\vzeta^{\vy}(u)}^2\dd s.
\end{aligned}
\]
The factor $12$ is $3$ times the factor $4$ in Doob's inequality, and the last line uses \eqref{eq:one-scheme-lipschitz-coefficients}. Gronwall's inequality yields
\[
\E\sup_{u\le T}\norm{\vzeta^{\vx}(u)-\vzeta^{\vy}(u)}^2\le3e^{3L^2(T+4)T}\norm{\vx-\vy}^2.
\]
Since $\iota(\vzeta)=(\vzeta,U(\vzeta))$ is Lipschitz on compact $\Gamma$, we obtain
\begin{equation}
\E\sup_{t\le T}\norm{\iota(\vzeta^{\vx}(t))-\iota(\vzeta^{\vy}(t))}^2\le C_T\norm{\vx-\vy}^2.
\label{eq:one-scheme-sde-initial-stability}
\end{equation}

For any bounded Lipschitz function $H$ on $C([0,T],\cM)$ with the uniform path metric, \eqref{eq:one-scheme-sde-initial-stability} and the Cauchy Schwarz inequality give
\[
\begin{aligned}
\left|\E H(\iota(\vzeta^{\vx}))-\E H(\iota(\vzeta^{\vy}))\right|
&\le\operatorname{Lip}(H)\left(\E\sup_{t\le T}\norm{\iota(\vzeta^{\vx}(t))-\iota(\vzeta^{\vy}(t))}^2\right)^{1/2}\\
&\le\operatorname{Lip}(H)\sqrt{C_T}\norm{\vx-\vy}.
\end{aligned}
\]
Thus $\vx\mapsto\E H(\iota(\vzeta^{\vx}))$ is bounded and continuous. Conditioning on the initial point therefore gives
\[
\E H(\vX^{\eta_n})=\int_\Gamma\E H(\iota(\vzeta^{\vx}))\operatorname{Law}(\vzeta_0^{\eta_n})(\dd\vx)
\xrightarrow[]{\eta_n\to\eta}\int_\Gamma\E H(\iota(\vzeta^{\vx}))\mu(\dd\vx)=\E H(\vX^\mu).
\]
Bounded Lipschitz test functions determine weak convergence, so
\begin{equation}
\vX^{\eta_n}\Rightarrow\vX^\mu\quad\text{in }C([0,T],\cM).
\label{eq:one-scheme-comparison-path-limit}
\end{equation}
Equations \eqref{eq:one-scheme-discrete-path-limit} and \eqref{eq:one-scheme-comparison-path-limit} identify the same continuous limit for both processes.

\emph{Step 3: make the comparison uniform over the time grid.} If the conclusion failed for the observable $g$ in the theorem, there would be $\varepsilon>0$, a sequence $\eta_n\to0$, and integers $0\le k_n\le K_{\eta_n}$ such that, for $t_n:=k_n\eta_n^2$,
\begin{equation}
\left|\E g(\bar\vX_{\eta_n}(t_n))-\E g(\vX^{\eta_n}(t_n))\right|\ge\varepsilon.
\label{eq:one-scheme-contradictory-grid-bound}
\end{equation}
Compactness of $\Gamma$ and $[0,T]$ gives a subsequence with $\operatorname{Law}(\vzeta_0^{\eta_n})\Rightarrow\mu$, and $t_n\to t\in[0,T]$. Step 2 implies that $\bar \mX_{\eta_n}$ and $\mX^{\eta_n}$ converges to a same limit. To evaluate its limit at the changing times $t_n$, take deterministic paths $\vx_n\to\vx$ in the Skorokhod $J_1$ topology with $\vx$ continuous. Convergence to a continuous path in this topology is uniform, so
\[
\norm{\vx_n(t_n)-\vx(t)}\le\sup_{s\le T}\norm{\vx_n(s)-\vx(s)}+\norm{\vx(t_n)-\vx(t)}\to0.
\]
Applying the continuous mapping theorem to \eqref{eq:one-scheme-discrete-path-limit} and \eqref{eq:one-scheme-comparison-path-limit} therefore gives
\[
\bar\vX_{\eta_n}(t_n)\Rightarrow\vX^\mu(t),\qquad \vX^{\eta_n}(t_n)\Rightarrow\vX^\mu(t).
\]
The restriction of $g$ to compact $\cM$ is bounded and continuous. Hence
\[
\begin{aligned}
\E g(\bar\vX_{\eta_n}(t_n))&\to\E g(\vX^\mu(t)),\qquad \E g(\vX^{\eta_n}(t_n))\to\E g(\vX^\mu(t)),\\
\left|\E g(\bar\vX_{\eta_n}(t_n))-\E g(\vX^{\eta_n}(t_n))\right|
&\le\left|\E g(\bar\vX_{\eta_n}(t_n))-\E g(\vX^\mu(t))\right|\\
&\quad+\left|\E g(\vX^{\eta_n}(t_n))-\E g(\vX^\mu(t))\right|\to0.
\end{aligned}
\]
This contradicts \eqref{eq:one-scheme-contradictory-grid-bound}. Restoring the original index gives
\[
\max_{0\le k\le K_\eta}\left|\E g(\Pi(\vtheta_{K_0+k},\vv_{K_0+k}))-\E g(\vX^\eta(k\eta^2))\right|\to0.
\]
\end{proof}

\section{Schemes \texorpdfstring{$(1,2)$}{(1,2)}}
\label{sec:alpha-scheme}

In this section, we will study schemes $(1,2)$ and give a detailed proof for \Cref{thm:weak-approximation-prelim}.

\subsection{Working zone and adaptive projection}
\label{sec:working-zone}

We construct neighborhoods of $\Gamma$ on which \eqref{eq:local-PL-alpha} and the projection bounds in \Cref{lem:smooth-adaptive-projection-alpha} hold. These bounds will be used to expand the projected stochastic updates. We first recall Lemma~C.2 of \citet{li2025adam}.

\begin{definition}[Manifold neighborhood]\label{def:neighborhood-of-manifold}
For a manifold $\Gamma$ and $\epsilon>0$, define its $\epsilon$-neighborhood by $\Gamma^\epsilon:=\{\vtheta:\operatorname{dist}(\vtheta,\Gamma)\le\epsilon\}$. Define $\cX^\epsilon:=\Gamma^\epsilon\times[0,R_1]^D$.
\end{definition}

\begin{lemma}[Lemma~C.2 of \citet{li2025adam}]\label{lem:boundedness}
Assume that $\vv_0\in\R_{\ge0}^D$ is uniformly bounded.  There exist constants $R_1,R_2>0$ such that, almost surely, $\vzero\le\vv_k\le R_1\vone$ holds for every $k\ge 0$ and $S(\vv)\preceq R_2\mI$ for every $\vv\in[0,R_1]^D$. Moreover, $S$ is Lipschitz on $[0,R_1]^D$.
\end{lemma}

\begin{definition}[Choice of $\epsilon_4$]\label{def:choice-of-epsilon4}
Let $U$ be the open neighborhood in \Cref{amp:low-rank-manifold} on which $\Gamma=\arg\min_{\vtheta\in U}\cL(\vtheta)$ and let $\epsilon_4>0$ such that $\Gamma^{\epsilon_4}\subset U$.
\end{definition}

Such $\epsilon_4$ exists since $\Gamma$ is compact and $U$ is open. The assumed smoothness of $S$ gives a smooth extension to an open neighborhood of $[0,R_1]^D$. By decreasing that neighborhood, the extension remains positive definite.

\begin{definition}[Adaptive gradient-flow projection]\label{def:adaptive-gradient-flow-projection}
Using the definition of $\Phi$ in \Cref{def:preconditioner-flow}, define for every $(\vtheta,\vv)$ with $\vv\in[0,R_1]^D$
    \[
        \Psi(\vtheta,\vv):=\Phi_{S(\vv)}(\vtheta).
    \]
\end{definition}
The value is $\vtheta_{\mathrm{null}}$ when the flow does not converge to a point of $\Gamma$. \Cref{lem:working-zone} shows that $\Psi(\cX^{\epsilon_2})\subseteq\Gamma$ for some $\epsilon_2>0$.

\begin{definition}[Slow interpolation and projected coordinates]\label{def:slow-interpolation-projected-coordinates}
For $\eta>0$ and $t\ge0$, define $\vtheta_\eta(t):=\vtheta_{\floor{t/\eta^2}}$, $\vv_\eta(t):=\vv_{\floor{t/\eta^2}}$ and $\vzeta_\eta(t):=\Psi(\vtheta_\eta(t),\vv_\eta(t))$. Let $\vr_\eta(t):=\vtheta_\eta(t)-\vzeta_\eta(t)$.
\end{definition}

\begin{definition}[Working-zone exit time]\label{def:working-zone-exit-time}
For $\epsilon>0$ and a fixed horizon $T>0$, define
    \[
        \tau_\eta^\epsilon:=\inf\left\{t\ge0:(\vtheta_\eta(t),\vv_\eta(t))\notin\cX^\epsilon\right\}\wedge T.
    \]
For the inner radius $\epsilon_1$ chosen in \Cref{lem:smooth-adaptive-projection-alpha} below, we abbreviate $\tau_\eta:=\tau_\eta^{\epsilon_1}$.
\end{definition}

\Cref{cor:vanishing-exit-probability-alpha} will show that $\mathbb P(\tau_\eta<T)\to0$ for every fixed $T>0$.

The defining bound $S(\vv)\succeq R_0^{-1}\mI$ and \Cref{lem:boundedness} give $R_0^{-1}\mI\preceq S(\vv)\preceq R_2\mI$ on $[0,R_1]^D$. \Cref{lem:working-zone} chooses $\epsilon_2,\epsilon_3$ so that flows starting in $\Gamma^{\epsilon_2}$ remain in $\Gamma^{\epsilon_3}$ and converge to $\Gamma$. \Cref{lem:smooth-adaptive-projection-alpha} then chooses the smaller stopping radius $\epsilon_1$.

\begin{lemma}[Working Zone Lemma]\label{lem:working-zone}
Under \Cref{amp:basic}--\ref{amp:low-rank-manifold}, there exist positive constants $\epsilon_2,\epsilon_3,\mu$ such that $\epsilon_2<\epsilon_3<\epsilon_4$ and the following properties hold:
\begin{enumerate}
    \item The loss is $\mu$-PL on $\Gamma^{\epsilon_3}$:
    \begin{equation}
    \label{eq:local-PL-alpha}
        2\mu\bigl(\cL(\vtheta)-\cL^*\bigr)\le\norm{\nabla\cL(\vtheta)}^2,\qquad \vtheta\in\Gamma^{\epsilon_3}.
    \end{equation}

    \item For every constant matrix $\mS$ satisfying $R_0^{-1}\mI\preceq\mS\preceq R_2\mI$, the $\mS$-preconditioned gradient flow starting from any $\vtheta_0\in\Gamma^{\epsilon_2}$ remains in $\Gamma^{\epsilon_3}$ and converges to a point of $\Gamma$.
Consequently, $\Psi$ is well-defined on $\cX^{\epsilon_2}$ and takes values in $\Gamma$.
\end{enumerate}
\end{lemma}

\begin{proof}
Apply \Cref{lem:agm-convergence-geometry,lem:agm-convergence-projection} with $s_-=R_0^{-1}$ and $s_+=R_2$. Let
\[
\epsilon_3:=\tfrac12\min\{r,\epsilon_4\},\qquad \mu:=a_3/2,\qquad
\epsilon_2:=\tfrac12\min\{r_\Phi,\epsilon_3/(1+C_\Phi\sqrt{a_2})\}.
\]
Then $0<\epsilon_2<\epsilon_3<\epsilon_4$ and $(1+C_\Phi\sqrt{a_2})\epsilon_2\le\epsilon_3/2$. Since $F=\cL-\cL^*$, the inequality $\norm{\nabla F}^2\ge a_3F$ in \Cref{lem:agm-convergence-geometry} proves \eqref{eq:local-PL-alpha}. For the flow with constant matrix $\mS$, equation~\eqref{eq:agm-gradient-flow-length} with $u=0$ gives
\[
\norm{\vtheta(t)-\vtheta_0}\le\int_0^t\norm{\dot{\vtheta}(s)}\,\dd s\le C_\Phi\sqrt{F(\vtheta_0)}.
\]
Using $F(\vtheta_0)\le a_2\operatorname{dist}(\vtheta_0,\Gamma)^2$ from \Cref{lem:agm-convergence-geometry}, we obtain
\[
\operatorname{dist}(\vtheta(t),\Gamma)\le\operatorname{dist}(\vtheta_0,\Gamma)+\norm{\vtheta(t)-\vtheta_0}\le(1+C_\Phi\sqrt{a_2})\epsilon_2<\epsilon_3.
\]
Finally, $\epsilon_2<r_\Phi$ allows us to apply \Cref{lem:agm-convergence-projection}, which gives $\lim_{t\to\infty}\vtheta(t)=\Phi_\mS(\vtheta_0)\in\Gamma$.
\end{proof}

\begin{lemma}[Smooth adaptive projection]
\label{lem:smooth-adaptive-projection-alpha}
Under the assumptions of \Cref{lem:working-zone}, there exist $\epsilon_1>0$ and an open neighborhood $\cU_\Psi$ of $\cX^{2\epsilon_1}$ such that
\[
    2\epsilon_1<\epsilon_2,\qquad 4\epsilon_1<\operatorname{dist}(\vtheta_{\mathrm{null}},\Gamma),\qquad \Psi\in C^4(\cU_\Psi;\Gamma).
\]
There is a constant $C_\Phi<\infty$ such that
\begin{equation}\label{eq:projection-derivative-bounds-alpha}
    \max_{1\le j\le4}\sup_{(\vtheta,\vv)\in\cX^{2\epsilon_1}}\norm{\partial^j\Psi(\vtheta,\vv)}\le C_\Phi.
\end{equation}
Moreover, the adaptive projection satisfies
\begin{equation}
\label{eq:projection-kills-drift-alpha}
    \partial_\vtheta\Psi(\vtheta,\vv)S(\vv)\nabla\cL(\vtheta)=\vzero,
    \qquad (\vtheta,\vv)\in\cX^{2\epsilon_1},
\end{equation}
and for $\vzeta\in\Gamma$ and $\vv\in[0,R_1]^D$,
\begin{equation}\label{eq:projection-on-manifold-alpha}
    \Psi(\vzeta,\vv)=\vzeta,\qquad \partial_\vv\Psi(\vzeta,\vv)=0.
\end{equation}
Consequently, there exists $C_\Phi<\infty$ such that
\begin{equation}
\label{eq:DvPhi-small-alpha}
    \norm{\partial_\vv\Psi(\vtheta,\vv)}
    \le C_\Phi\operatorname{dist}(\vtheta,\Gamma),
    \qquad (\vtheta,\vv)\in\cX^{2\epsilon_1}.
\end{equation}
Finally, writing $\vr(\vtheta,\vv):=\vtheta-\Psi(\vtheta,\vv)$, there exist constants $0<c_r<C_r<\infty$ such that
\begin{equation}
\label{eq:r-dist-equivalent-alpha}
    c_r\operatorname{dist}(\vtheta,\Gamma)\le\norm{\vr(\vtheta,\vv)}
    \le C_r\operatorname{dist}(\vtheta,\Gamma),
    \qquad (\vtheta,\vv)\in\cX^{2\epsilon_1}.
\end{equation}
\end{lemma}

\begin{proof}
Consider the $C^\infty$ vector field $\mathcal F(\vtheta,\vv):=\bigl(-S(\vv)\nabla\cL(\vtheta),\vzero\bigr)$ on an open neighborhood $O$ of $\Gamma\times[0,R_1]^D$. At $(\vzeta,\vv)\in\Gamma\times[0,R_1]^D$, its linearization in the $\vtheta$ coordinate is $-S(\vv)\mH_{\vzeta}$, where $\mH_{\vzeta}:=\nabla^2\cL(\vzeta)$. \Cref{lem:agm-convergence-geometry} gives $\ker(\mH_{\vzeta})=T_{\vzeta}\Gamma$ and $\vn^\T\mH_{\vzeta}\vn\ge c\norm{\vn}^2$ for $\vn\in N_{\vzeta}\Gamma$, with $c>0$ independent of $\vzeta$. Since $\mH_{\vzeta}^{1/2}S(\vv)\mH_{\vzeta}^{1/2}\succeq R_0^{-1}\mH_{\vzeta}$ and this matrix has the same nonzero eigenvalues as $S(\vv)\mH_{\vzeta}$,
\[
    \ker(S(\vv)\mH_{\vzeta})=T_{\vzeta}\Gamma,\qquad \operatorname{spec}(-S(\vv)\mH_{\vzeta})\setminus\{0\}\subset(-\infty,-c/R_0].
\]
Thus the contraction rate transverse to $\Gamma$ is bounded below uniformly in $(\vzeta,\vv)$.

Lemma~C.3 of \citet{li2025adam} applies to this uniformly attracting family and gives a $C^4$ flow projection on an open neighborhood $\cU_\Psi$ of $\Gamma\times[0,R_1]^D$. Apply the construction with the positive definite extension of $S$ on an open neighborhood of the box. Compactness of $\Gamma\times[0,R_1]^D$ allows us to choose
\[
    0<\epsilon_1<\tfrac14\min\bigl\{\epsilon_2,\operatorname{dist}(\vtheta_{\mathrm{null}},\Gamma),\operatorname{dist}(\Gamma\times[0,R_1]^D,\cU_\Psi^c)\bigr\}.
\]
The two distances in the minimum are positive because $\vtheta_{\mathrm{null}}\notin\Gamma$ and $\Gamma\times[0,R_1]^D$ is a compact subset of $\cU_\Psi$. Then $2\epsilon_1<\epsilon_2$, $4\epsilon_1<\operatorname{dist}(\vtheta_{\mathrm{null}},\Gamma)$, and $\cX^{2\epsilon_1}\subset\cU_\Psi$. Compactness of $\cX^{2\epsilon_1}$ and continuity of $\partial^j\Psi$ for $1\le j\le4$ give \eqref{eq:projection-derivative-bounds-alpha}.

The gap between $\epsilon_1$ and $2\epsilon_1$ will allow us to evaluate $\Psi$ at the first exit point and at the corrected parameter. Indeed, if $(\vtheta,\vv)\in\cX^{\epsilon_1}$, $\widetilde\vv\in[0,R_1]^D$, and $\norm{\widetilde\vtheta-\vtheta}\le C\eta<\epsilon_1$, then
\begin{equation}\label{eq:working-zone-buffer-alpha}
    \operatorname{dist}(\widetilde\vtheta,\Gamma)\le\operatorname{dist}(\vtheta,\Gamma)+\norm{\widetilde\vtheta-\vtheta}\le\epsilon_1+C\eta<2\epsilon_1.
\end{equation}
Thus $(\widetilde\vtheta,\widetilde\vv)\in\cX^{2\epsilon_1}\subset\cU_\Psi$.

Let $\vtheta(t)$ be the $S(\vv)$-preconditioned flow from $\vtheta$. Its limiting point is unchanged by a time shift, so $\Psi(\vtheta(t),\vv)=\Psi(\vtheta,\vv)$. Differentiating this equality and substituting $\dot{\vtheta}(0)=-S(\vv)\nabla\cL(\vtheta)$ gives $0=-\partial_\vtheta\Psi(\vtheta,\vv)S(\vv)\nabla\cL(\vtheta)$, proving \eqref{eq:projection-kills-drift-alpha}. For $\vzeta\in\Gamma$, $\nabla\cL(\vzeta)=0$, so the flow is constant and \eqref{eq:projection-on-manifold-alpha} follows. Let $\vzeta^*\in\Gamma$ be a nearest point to $\vtheta$. The segment from $\vzeta^*$ to $\vtheta$ stays in $\Gamma^{2\epsilon_1}$. By \eqref{eq:projection-on-manifold-alpha} and \eqref{eq:projection-derivative-bounds-alpha},
\[
    \partial_\vv\Psi(\vtheta,\vv)=\int_0^1\partial_\vtheta\partial_\vv\Psi(\vzeta^*+s(\vtheta-\vzeta^*),\vv)[\vtheta-\vzeta^*]\,\dd s,
\]
and hence $\norm{\partial_\vv\Psi(\vtheta,\vv)}\le C_\Phi\norm{\vtheta-\vzeta^*}=C_\Phi\operatorname{dist}(\vtheta,\Gamma)$, as asserted in \eqref{eq:DvPhi-small-alpha}.

Finally, since $\Psi(\vtheta,\vv)\in\Gamma$,
\[
    \operatorname{dist}(\vtheta,\Gamma)
    \le\norm{\vtheta-\Psi(\vtheta,\vv)}.
\]
Equations~\eqref{eq:projection-derivative-bounds-alpha} and \eqref{eq:projection-on-manifold-alpha} also imply
\[
    \norm{\vtheta-\Psi(\vtheta,\vv)}
    \le\norm{\vtheta-\vzeta^*}
    +\norm{\Psi(\vtheta,\vv)-\Psi(\vzeta^*,\vv)}
    \le C_r\operatorname{dist}(\vtheta,\Gamma).
\]
This proves \eqref{eq:r-dist-equivalent-alpha}.
\end{proof}

\Cref{lem:projection-tangent-normal-alpha} records the derivatives along $T_{\vzeta}\Gamma$ and $S(\vv)N_{\vzeta}\Gamma$ that follow from \eqref{eq:projection-on-manifold-alpha} and \eqref{eq:projection-kills-drift-alpha}.

\begin{lemma}
\label{lem:projection-tangent-normal-alpha}
For every $\vzeta\in\Gamma$, $\vv\in[0,R_1]^D$, $\vu\in T_{\vzeta}\Gamma$ and $\vw\in N_{\vzeta}\Gamma$, the following identities hold:
\[
    \partial_\vtheta\Psi(\vzeta,\vv)\vu=\vu,
    \qquad \partial_\vtheta\Psi(\vzeta,\vv)S(\vv)\vw=\vzero.
\]
Consequently,
\begin{equation}
\label{eq:projection-hessian-annihilation-alpha}
    \partial_\vtheta\Psi(\vzeta,\vv)S(\vv)\nabla\cL^2(\vzeta)=\vzero.
\end{equation}
\end{lemma}

\begin{proof}
Write $\mH_\vzeta:= \nabla\cL^2(\vzeta)$. If $\vgamma$ is a smooth curve in $\Gamma$ with $\vgamma(0)=\vzeta$ and $\dot{\vgamma}(0)=\vu$, differentiating $\Psi(\vgamma(t),\vv)=\vgamma(t)$ gives $\partial_\vtheta\Psi(\vzeta,\vv)\vu=\vu$. Differentiating \eqref{eq:projection-kills-drift-alpha} at $\vtheta=\vzeta$ and using $\nabla\cL(\vzeta)=0$ gives
\[
    \partial_\vtheta\Psi(\vzeta,\vv)S(\vv)\mH_{\vzeta}=0.
\]
By the Hessian calculation in \Cref{lem:agm-convergence-geometry}, $\operatorname{range}(\mH_{\vzeta})=N_{\vzeta}\Gamma$. Thus, for every $\vw\in N_{\vzeta}\Gamma$, there is $\va\in\R^d$ with $\vw=\mH_{\vzeta}\va$, and $\partial_\vtheta\Psi(\vzeta,\vv)S(\vv)\vw=\partial_\vtheta\Psi(\vzeta,\vv)S(\vv)\mH_{\vzeta}\va=0$.
\end{proof}

\begin{lemma}[Second-order Taylor expansion of the adaptive projection]
\label{lem:projection-taylor-formula-alpha}
Let
\[
    \vzeta_k:=\Psi(\vtheta_k,\vv_k),\qquad
    \Delta\vtheta_{k+1}:=\vtheta_{k+1}-\vtheta_k,
    \qquad
    \Delta\vv_{k+1}:=\vv_{k+1}-\vv_k,
\]
and use the shorthand $\partial^j\Psi_k:=\partial^j\Psi(\vtheta_k,\vv_k)$. Whenever the line segment joining $(\vtheta_k,\vv_k)$ and $(\vtheta_{k+1},\vv_{k+1})$ lies in the smooth extension neighborhood $\cU_\Psi$,
\begin{align}
    \vzeta_{k+1}-\vzeta_k
    &=\partial_\vtheta\Psi_k[\Delta\vtheta_{k+1}]
      +\partial_\vv\Psi_k[\Delta\vv_{k+1}]
      +\frac12\partial^2_{\vtheta\vtheta}\Psi_k
       [\Delta\vtheta_{k+1},\Delta\vtheta_{k+1}]\notag\\
    &\quad+\partial^2_{\vtheta\vv}\Psi_k
       [\Delta\vtheta_{k+1},\Delta\vv_{k+1}]
      +\frac12\partial^2_{\vv\vv}\Psi_k
       [\Delta\vv_{k+1},\Delta\vv_{k+1}]
      +\mathcal R^\Psi_{\eta,k+1}.
    \label{eq:zeta-taylor-alpha}
\end{align}
Moreover, uniformly on every compact subset of $O$,
\begin{equation}
\label{eq:zeta-taylor-remainder-alpha}
    \norm{\mathcal R^\Psi_{\eta,k+1}}
    \le C\bigl(\norm{\Delta\vtheta_{k+1}}+
                    \norm{\Delta\vv_{k+1}}\bigr)^3.
\end{equation}
\end{lemma}

\begin{proof}
Write $\Delta\vx:=(\Delta\vtheta_{k+1},\Delta\vv_{k+1})$. Taylor's formula along the segment gives \eqref{eq:zeta-taylor-alpha} with
\[
\mathcal R^\Psi_{\eta,k+1}=\frac12\int_0^1(1-s)^2\partial^3\Psi\bigl((\vtheta_k,\vv_k)+s\Delta\vx\bigr)[\Delta\vx,\Delta\vx,\Delta\vx]\,\dd s.
\]
If the segment lies in a fixed compact subset $K\subset\cU_\Psi$, then
\[
\norm{\mathcal R^\Psi_{\eta,k+1}}\le\frac16\sup_{\vx\in K}\norm{\partial^3\Psi(\vx)}\norm{\Delta\vx}^3\le C\bigl(\norm{\Delta\vtheta_{k+1}}+\norm{\Delta\vv_{k+1}}\bigr)^3.
\]
\end{proof}

\subsection{Preliminaries for the proof}
\label{sec:alpha-preliminaries}

\begin{definition}
Throughout the whole proof, write $\lambda_\eta:=1-\beta_2=c_\beta\eta^\alpha$ where $1<\alpha<2$ and $c_\beta>0$ are constants. For $t\in[0,T]$, define $N_\eta(t):=\left\lfloor\frac{t}{\eta^2}\right\rfloor$. We work on the slow time scale $t=k\eta^2$ and define the two increasing clocks
\begin{equation*}
    A_\eta(t):=\eta N_\eta(t), \qquad B_\eta(t):=\lambda_\eta N_\eta(t)=c_\beta\eta^\alpha N_\eta(t).
\end{equation*}
\end{definition}

Clock $A_\eta$ corresponds to the gradient drift in the $\vtheta$-equation and $B_\eta$ corresponds to the preconditioner drift in the $\vv$-equation. Recall that in this section we study the case where $1<\alpha<2$, therefore as $t\to\infty$,
\[
    A_\eta(t)\to\infty, \qquad B_\eta(t)\to\infty,
    \qquad \frac{B_\eta(t)}{A_\eta(t)} = \frac{\lambda_\eta}{\eta} = c_\beta\eta^{\alpha-1}\to0\quad \text{as }\eta\downarrow 0.
\]

For any predictable sequence $\vf_k$, we use the shorthand
\begin{equation}
\label{eq:alpha-clock-sums}
    \int_0^t\vf_\eta(s-)\dd A_\eta(s):=\sum_{k=0}^{N_\eta(t)-1}\eta\vf_k, \qquad \int_0^t\vf_\eta(s-)\dd B_\eta(s):=\sum_{k=0}^{N_\eta(t)-1}\lambda_\eta\vf_k.
\end{equation}
The first moment correction is independent of the scaling of $1-\beta_2$. Recall the definition of $\mS_k$, $c_1$, $\mQ_{\eta,k}$, $e_{\eta,k+1}$, and $\widehat\vtheta_k$ from \Cref{lem:momentum-corrector}. In the present scheme, $\lambda_\eta=c_\beta\eta^\alpha$ and $N_\eta(T)\leq T\eta^{-2}$. Thus \eqref{eq:momentum-corrector-range} gives
\begin{equation*}
\begin{aligned}
    \sup_{k\leq N_\eta(T)}\norm{\mQ_{\eta,k}}&=\cO_{\sP}(\eta),
    &\sup_{k<N_\eta(T)}\norm{e_{\eta,k+1}}&=\cO_{\sP}(\eta^{1+\alpha}),\\
    \sum_{k<N_\eta(T)}\norm{e_{\eta,k+1}}&=\cO_{\sP}(\eta^{\alpha-1})=o_{\sP}(1).
\end{aligned}
\end{equation*}

\begin{lemma}[Burn-in localization and adaptive matching]
\label{lem:burn-in-matching-alpha}
Assume \Cref{amp:basic}--\ref{amp:beta1-bound}, fix $M,c_\beta>0$ and $1<\alpha<2$. There exist constants $\epsilon_0>0$ and $C>0$ such that the following holds. Suppose the initial state is independent of subsequent samples and satisfies $\operatorname{dist}(\vtheta_0,\Gamma)\le\epsilon_0$, $\vv_0\in[0,R_1]^D$ and $\norm{\vm_0}\le M$. Let
\[
    K_0:=\left\lfloor C\eta^{-\alpha}\log(1/\eta)\right\rfloor,
    \qquad \vzeta_k:=\Psi(\vtheta_k,\vv_k)
\]
with the value $\vtheta_{\mathrm{null}}$ prescribed in \Cref{def:preconditioner-flow} when necessary. Set $U(\vtheta_{\mathrm{null}}):=V(\mSigma(\vtheta_{\mathrm{null}}))$. Then, as $\eta\to0$,
\begin{align}
    \sP\left((\vtheta_k,\vv_k)\in\cX^{\epsilon_1}\text{ for every }0\le k\le K_0\right)&\to1,
    \label{eq:burn-in-localization-alpha}\\
    \cL(\vtheta_{K_0})-\cL^*&=\cO_{\sP}\bigl(\eta\log(1/\eta)\bigr),
    \label{eq:burn-in-loss-alpha}\\
    \operatorname{dist}(\vtheta_{K_0},\Gamma)&=\cO_{\sP}\bigl(\sqrt{\eta\log(1/\eta)}\bigr),
    \label{eq:burn-in-distance-alpha}\\
    \vv_{K_0}-U(\vzeta_{K_0})&=o_{\sP}(1).
    \label{eq:burn-in-v-matching-alpha}
\end{align}
Moreover, $\beta_1^{K_0}\norm{\vm_0}=o(1)$.
\end{lemma}

\begin{proof}
Apply \Cref{cor:agm-common-working-zone} with $\varrho:=\min\{\epsilon_1/2,r_\Phi/2\}$, and take its initial radius as $\epsilon_0$. Use $\cD,\tau$ from \Cref{def:agm-convergence-localization}, with $r_0=\varrho/2$ and $a=a_1\varrho^2/64$ as specified in \Cref{cor:agm-common-working-zone}. For $\eta<\eta_*$, \Cref{lem:boundedness} and assertion (2) of \Cref{cor:agm-common-working-zone} give
\[
\vv_k\in[0,R_1]^D\quad(k\ge0),\qquad
\{\tau>K_0\}\subseteq\left\{\max_{k\le K_0}\operatorname{dist}(\vtheta_k,\Gamma)<\varrho/2<\epsilon_1\right\}.
\]
The exit bound in \Cref{lem:agm-convergence-localization} therefore gives
\begin{equation}
\label{eq:burn-in-exit-bound-alpha}
\sP\left(\exists k\le K_0:(\vtheta_k,\vv_k)\notin\cX^{\epsilon_1}\right)\le\sP(\tau\le K_0)\le(K_0+1)e^{-c_*/\eta}=o(1).
\end{equation}
Let $k_{\mathrm b}=\lceil C_{\mathrm b}\eta^{-1}\log(1/\eta)\rceil$ be as in \Cref{cor:agm-common-working-zone}. Since $1<\alpha<2$, $k_{\mathrm b}=o(K_0)$ and $K_0=o(\eta^{-2})$. Equation~\eqref{eq:agm-common-post-burn-in} therefore gives
\begin{equation}
\label{eq:burn-in-uniform-normal-alpha}
\sup_{k_{\mathrm b}\le k\le K_0}F(\vtheta_k)=\cO_{\sP}(\eta\log(1/\eta)),\qquad
\sup_{k_{\mathrm b}\le k\le K_0}\operatorname{dist}(\vtheta_k,\Gamma)=\cO_{\sP}(\sqrt{\eta\log(1/\eta)}).
\end{equation}
Equations~\eqref{eq:burn-in-exit-bound-alpha} and \eqref{eq:burn-in-uniform-normal-alpha} prove \eqref{eq:burn-in-localization-alpha}--\eqref{eq:burn-in-distance-alpha}.

We next bound the projected motion between $k_{\mathrm b}$ and $K_0$. Let $\widehat\vtheta_k:=\vtheta_k-\mQ_{\eta,k}$ and $\widehat\vzeta_k:=\Psi(\widehat\vtheta_k,\vv_k)$. \Cref{lem:momentum-corrector,lem:smooth-adaptive-projection-alpha} give, for $k<\tau$,
\[
\norm{\widehat\vtheta_k-\vtheta_k}+\norm{\widehat\vzeta_k-\vzeta_k}\le C\eta,\qquad \norm{e_{\eta,k+1}}\le C\eta\lambda_\eta.
\]
Writing $\vz_k:=\nabla\ell(\vtheta_k;\xi_k)-\nabla\cL(\vtheta_k)$, equation~\eqref{eq:momentum-reduction} gives
\[
\widehat\vtheta_{k+1}-\widehat\vtheta_k = -\eta S(\vv_k)\bigl(\nabla\cL(\widehat\vtheta_k)+\vz_k\bigr)+e_{\eta,k+1}-\eta S(\vv_k)\bigl(\nabla\cL(\vtheta_k)-\nabla\cL(\widehat\vtheta_k)\bigr).
\]
The last two terms satisfy
\[
\norm{\eta S(\vv_k)\bigl(\nabla\cL(\vtheta_k)-\nabla\cL(\widehat\vtheta_k)\bigr)}+\norm{e_{\eta,k+1}}\le C(\eta^2+\eta\lambda_\eta)\le C\eta^2.
\]
Apply \eqref{eq:zeta-taylor-alpha} at $(\widehat\vtheta_k,\vv_k)$. Since $\norm{\Delta\widehat\vtheta_{k+1}}\le C\eta$, $\norm{\Delta\vv_{k+1}}\le C\lambda_\eta$, and \eqref{eq:projection-kills-drift-alpha} gives $\partial_\vtheta\Psi S\nabla\cL=\vzero$, we obtain that
\begin{equation}
\widehat\vzeta_{k+1}-\widehat\vzeta_k=-\eta\partial_\vtheta\Psi(\widehat\vtheta_k,\vv_k)[S(\vv_k)\vz_k]+\partial_\vv\Psi(\widehat\vtheta_k,\vv_k)[\Delta\vv_{k+1}]+\cO(\eta^2).
\label{eq:burn-in-zeta-expanded-alpha}
\end{equation}
The constant in the remainder is uniform up to exit. Independence of $\xi_k$ from $\cF_k$ gives $\E[\vz_k\mid\cF_k]=\vzero$. Because $\mathbf1_{\{k<\tau\}}\partial_\vtheta\Psi(\widehat\vtheta_k,\vv_k)S(\vv_k)$ is $\cF_k$ measurable, Doob's inequality and orthogonality of martingale increments give
\[
\begin{aligned}
&\E\sup_{k_{\mathrm b}\le n\le K_0}\bignorm{\eta\sum_{k=k_{\mathrm b}}^{n-1}\mathbf1_{\{k<\tau\}}\partial_\vtheta\Psi(\widehat\vtheta_k,\vv_k)[S(\vv_k)\vz_k]}^2\\
&\qquad\le4\eta^2\sum_{k=k_{\mathrm b}}^{K_0-1}\E\left[\mathbf1_{\{k<\tau\}}\norm{\partial_\vtheta\Psi(\widehat\vtheta_k,\vv_k)[S(\vv_k)\vz_k]}^2\right]\le CK_0\eta^2.
\end{aligned}
\]
Each summand is set to zero on $\{k\ge\tau\}$. For the second term in \eqref{eq:burn-in-zeta-expanded-alpha}, equation~\eqref{eq:DvPhi-small-alpha} gives
\[
\sum_{k=k_{\mathrm b}}^{K_0-1}\norm{\partial_\vv\Psi(\widehat\vtheta_k,\vv_k)[\Delta\vv_{k+1}]}\le CK_0\lambda_\eta\left(\sup_{k_{\mathrm b}\le k\le K_0}\operatorname{dist}(\vtheta_k,\Gamma)+\eta\right)
\]
on $\{\tau>K_0\}$. Summing \eqref{eq:burn-in-zeta-expanded-alpha}, using \eqref{eq:burn-in-uniform-normal-alpha}, and returning to $\vzeta_k$ therefore yields
\begin{equation}
\sup_{k_{\mathrm b}\le n\le K_0}\norm{\vzeta_n-\vzeta_{k_{\mathrm b}}}=\cO_{\sP}\left(\eta\sqrt{K_0}+K_0\eta^2+\eta+K_0\lambda_\eta\sqrt{\eta\log(1/\eta)}\right)=o_{\sP}(1).
\label{eq:burn-in-projected-motion-alpha}
\end{equation}
Indeed,
\[
\begin{gathered}
\eta\sqrt{K_0}=\cO(\eta^{1-\alpha/2}\sqrt{\log(1/\eta)}),\qquad K_0\eta^2=\cO(\eta^{2-\alpha}\log(1/\eta)),\\
K_0\lambda_\eta\sqrt{\eta\log(1/\eta)}=\cO(\sqrt\eta\log(1/\eta)^{3/2}),
\end{gathered}
\]
and each expression tends to zero because $1<\alpha<2$.

It remains to prove \eqref{eq:burn-in-v-matching-alpha}. Iterating $\vv_{k+1}=\beta_2\vv_k+\lambda_\eta V(\vg_k\vg_k^\T)$ gives
\begin{equation}
\label{eq:burn-in-v-decomposition-alpha}
\begin{aligned}
    \vv_{K_0}-U(\vzeta_{K_0})
    &=\beta_2^{K_0}\bigl(\vv_0-U(\vzeta_{K_0})\bigr)+\lambda_\eta\sum_{j=0}^{K_0-1}\beta_2^{K_0-1-j}
    \left\{V(\vg_j\vg_j^\T)-\bar U(\vtheta_j)\right\} \\
    &\quad+\lambda_\eta\sum_{j=0}^{K_0-1}\beta_2^{K_0-1-j}
    \left\{\bar U(\vtheta_j)-U(\vzeta_{K_0})\right\}.
\end{aligned}
\end{equation}
For the first term in \eqref{eq:burn-in-v-decomposition-alpha}, boundedness of $\vv_0$ and $U$ gives
\[
\norm{\beta_2^{K_0}(\vv_0-U(\vzeta_{K_0}))}\le C e^{-\lambda_\eta K_0}\to0.
\]
For the second term in \eqref{eq:burn-in-v-decomposition-alpha}, linearity of $V$ gives $\E[V(\vg_j\vg_j^\T)\mid\cF_j]=\bar U(\vtheta_j)$. Insert $\mathbf1_{\{j<\tau\}}$ inside the sum. Orthogonality of the centered increments and the bounded sample gradients give
\[
\E\bignorm{\lambda_\eta\sum_{j=0}^{K_0-1}\beta_2^{K_0-1-j}\mathbf1_{\{j<\tau\}}\bigl(V(\vg_j\vg_j^\T)-\bar U(\vtheta_j)\bigr)}^2 \le C\lambda_\eta^2\sum_{r\ge0}\beta_2^{2r}=\frac{C\lambda_\eta^2}{1-\beta_2^2}\le C\lambda_\eta.
\]
The stopped sum agrees with the original sum on $\{\tau>K_0\}$, whose probability tends to one by \eqref{eq:burn-in-exit-bound-alpha}. Therefore the second term is $\cO_{\sP}(\eta^{\alpha/2})$. For the last term in \eqref{eq:burn-in-v-decomposition-alpha}, the indices $j<k_{\mathrm b}$ have total weight at most $\lambda_\eta k_{\mathrm b}=\cO\bigl(\eta^{\alpha-1}\log(1/\eta)\bigr)=o(1)$. For $j\ge k_{\mathrm b}$, use $\bar U(\vzeta_j)=U(\vzeta_j)$ and let $L_U$ be a Lipschitz constant for $U(\vtheta)=V(\mSigma(\vtheta))$ on a compact set containing the segments between points of $\Gamma$. Equations~\eqref{eq:r-dist-equivalent-alpha}, \eqref{eq:burn-in-uniform-normal-alpha}, and \eqref{eq:burn-in-projected-motion-alpha} give
\[
\sup_{k_{\mathrm b}\le j\le K_0}\norm{\bar U(\vtheta_j)-U(\vzeta_{K_0})}\le C\sup_{k_{\mathrm b}\le j\le K_0}\operatorname{dist}(\vtheta_j,\Gamma)+2L_U\sup_{k_{\mathrm b}\le j\le K_0}\norm{\vzeta_j-\vzeta_{k_{\mathrm b}}}=o_{\sP}(1).
\]
Since $\lambda_\eta\sum_{r\ge0}\beta_2^r=1$, the last term in \eqref{eq:burn-in-v-decomposition-alpha} is $o_{\sP}(1)$. This proves \eqref{eq:burn-in-v-matching-alpha}. Finally, $0\le\beta_1^{K_0}\norm{\vm_0}\le M\bar\beta_1^{K_0}\to0$.
\end{proof}

Define $(\vtheta'_k,\vm'_k,\vv'_k):=(\vtheta_{K_0+k},\vm_{K_0+k},\vv_{K_0+k})$, $\cF'_k:=\cF_{K_0+k}$, and $\xi'_k:=\xi_{K_0+k}$. The future samples $\xi'_k$ are independent of $\cF'_k$, and these variables satisfy the same AGM recursions. With $\vzeta'_0:=\vzeta_{K_0}$, \Cref{lem:burn-in-matching-alpha,lem:momentum-corrector} give
\begin{equation}
\label{eq:alpha-restarted-initial-state}
F(\vtheta'_0)=o_{\sP}(1),\qquad \vv'_0-U(\vzeta'_0)=o_{\sP}(1),\qquad
\norm{\vm'_0}\le M+R,\qquad \sP((\vtheta'_0,\vv'_0)\in\cX^{\epsilon_1})\to1.
\end{equation}
For subsequent estimates, omit the primes and define $\tau_\eta$ by \Cref{def:working-zone-exit-time} using the restarted variables. All local stopped calculations are made under conditioning on the initial event
\begin{equation}
\label{eq:alpha-initial-event}
E_\eta:=\{(\vtheta_0,\vv_0)\in\cX^{\epsilon_1}\}\in\cF_0,\qquad \sP(E_\eta^c)\to0.
\end{equation}
This conditioning preserves the independence of future samples. It also preserves convergence in probability in both directions: for every event $A_\eta$,
\begin{equation}
\label{eq:alpha-conditioning-comparison}
\sP(A_\eta\mid E_\eta)\le\frac{\sP(A_\eta)}{\sP(E_\eta)},\qquad \sP(A_\eta)\le\sP(A_\eta\mid E_\eta)+\sP(E_\eta^c).
\end{equation}
We continue to write $\sP$ and $\E$ for this conditional law in local estimates. The bounds $\norm{\Delta\vtheta_{k+1}}\le C\eta$ and $\norm{\mQ_{\eta,k}}\le C\eta$ from \Cref{lem:agm-convergence-correction,lem:momentum-corrector} imply that, for sufficiently small $\eta$, the retained exit point, the corrected points, and the segments used in Taylor expansions all lie in the larger neighborhood of \Cref{lem:smooth-adaptive-projection-alpha}. In particular,
\begin{equation}
\label{eq:alpha-stopped-neighborhood}
\operatorname{dist}(\vtheta_{N_\eta(\tau_\eta)},\Gamma)\le\epsilon_1+C\eta<2\epsilon_1,\qquad
\operatorname{dist}(\widehat\vtheta_k,\Gamma)\le\operatorname{dist}(\vtheta_k,\Gamma)+C\eta.
\end{equation}

\subsection{Semimartingale decomposition}
\label{sec:alpha-semimartingale}

Write $N_\eta^\tau:=N_\eta(\tau_\eta)$. We derive the stopped semimartingale decompositions \eqref{eq:theta-semimartingale-alpha} and \eqref{eq:v-semimartingale-alpha} from the discrete AGM updates. We continue to use the right-continuous step interpolations $\vtheta_\eta(t):=\vtheta_{N_\eta(t)}$ and $\vv_\eta(t):=\vv_{N_\eta(t)}$. At the update time $(k+1)\eta^2$, their left limits are $\vtheta_k$ and $\vv_k$, while the clocks jump by $\eta$ and $\lambda_\eta$, respectively. Thus \eqref{eq:alpha-clock-sums} reproduces the discrete drift sums exactly. We first collect the momentum-corrector increment and the coefficient-lag error into the remainder.

\begin{corollary}
\label{lem:momentum-remainder-alpha}
With $\mQ_{\eta,k}$ and $e_{\eta,k+1}$ defined in \Cref{lem:momentum-corrector}, define
\[
    \Delta R^\theta_{\eta,k+1} := \mQ_{\eta,k+1}-\mQ_{\eta,k}+e_{\eta,k+1}.
\]
Then
\[
    \sup_{n\le N_\eta^\tau}
    \bignorm{\sum_{k=0}^{n-1}\Delta R^\theta_{\eta,k+1}}
    = \cO_{\sP}(\eta+\eta^{\alpha-1}) = o_{\sP}(1).
\]
\end{corollary}

\begin{proof}
By \Cref{lem:momentum-corrector} and the deterministic bound on $\norm{\vm_0}$ in \eqref{eq:alpha-restarted-initial-state}, $\norm{\mQ_{\eta,k}}\le C\eta$ and $\norm{e_{\eta,k+1}}\le C\eta\lambda_\eta$. Hence
\[
\sup_{n\le N_\eta^\tau}\bignorm{\sum_{k<n}\Delta R^\theta_{\eta,k+1}}\le2\sup_{k\le N_\eta^\tau}\norm{\mQ_{\eta,k}}+\sum_{k<N_\eta^\tau}\norm{e_{\eta,k+1}}\le C\eta+CT\eta^{-1}\lambda_\eta=o(1).
\]
\end{proof}

Equation~\eqref{eq:momentum-reduction} gives $\vtheta_{k+1}-\vtheta_k = -\eta S(\vv_k)\vg_k + \Delta R^\theta_{\eta,k+1}$, where \Cref{lem:momentum-remainder-alpha} bounds the partial sums of the remainder uniformly up to $N_\eta^\tau$. The corrector increments $\mQ_{\eta,k+1}-\mQ_{\eta,k}$ need not have vanishing total variation. Therefore \eqref{eq:momentum-reduction} cannot be substituted into a Taylor expansion while discarding $\mQ_{\eta,k+1}-\mQ_{\eta,k}$ term by term. Instead, subtracting $\mQ_{\eta,k+1}-\mQ_{\eta,k}$ from \eqref{eq:momentum-reduction} gives
\begin{equation}
\label{eq:theta-corrected-increment-alpha}
\widehat\vtheta_{k+1}-\widehat\vtheta_k=-\eta S(\vv_k)\bigl(\nabla\cL(\vtheta_k)+\vz_k\bigr)+e_{\eta,k+1},\qquad
\sum_{k<N_\eta^\tau}\norm{e_{\eta,k+1}}\le CT\eta^{\alpha-1}\to0,
\end{equation}
where $\vz_k:=\nabla\ell(\vtheta_k;\xi_k)-\nabla\cL(\vtheta_k)$. Define the $\vtheta$-martingale increment $\Delta M^\theta_{\eta,k+1} := -\eta S(\vv_k)\vz_k$ where $\E_k[\cdot]:=\E[\cdot\mid\cF_k]$. Independence of $\xi_k$ from $\cF_k$ gives
\begin{equation}
\label{eq:theta-noise-moments-alpha}
\E_k\vz_k=\vzero,\qquad \E_k[\vz_k\vz_k^\T]=\mSigma(\vtheta_k),\qquad \E_k[\Delta M^\theta_{\eta,k+1}]=\vzero.
\end{equation}
Let
\[
M^\theta_\eta(t) := \sum_{k=0}^{N_\eta(t\wedge\tau_\eta)-1} \Delta M^\theta_{\eta,k+1},
\quad R^\theta_\eta(t) := \sum_{k=0}^{N_\eta(t\wedge\tau_\eta)-1} \Delta R^\theta_{\eta,k+1}.
\]
Thus $M^\theta_\eta$ is the stopped martingale.  The stopped
$\vtheta$-equation admits the decomposition
\begin{equation}
\label{eq:theta-semimartingale-alpha}
    \vtheta_\eta(t\wedge\tau_\eta) 
    = \vtheta_\eta(0) - \int_0^{t\wedge\tau_\eta}S(\vv_\eta(s-)) \nabla \cL(\vtheta_\eta(s-)) \dd A_\eta(s)
    + M^\theta_\eta(t) + R^\theta_\eta(t).
\end{equation}
Equation~\eqref{eq:alpha-clock-sums} makes \eqref{eq:theta-semimartingale-alpha} exact at every $t$. By \Cref{lem:momentum-remainder-alpha}, $\sup_{0\le t\le T}\norm{R^\theta_\eta(t)} = o_{\sP}(1)$. By \eqref{eq:theta-noise-moments-alpha}, the predictable quadratic variation is
\begin{equation}
\label{eq:theta-martingale-covariance-alpha}
\begin{aligned}
\langle M^\theta_\eta\rangle_t
&=\sum_{k=0}^{N_\eta(t\wedge\tau_\eta)-1}\eta^2S(\vv_k)\mSigma(\vtheta_k)S(\vv_k)\\
&=\int_0^{t\wedge\tau_\eta}S(\vv_\eta(s-))\mSigma(\vtheta_\eta(s-))S(\vv_\eta(s-))\dd s+\cO(\eta^2).
\end{aligned}
\end{equation}
The integral and the sum in \eqref{eq:theta-martingale-covariance-alpha} differ only on an interval of length less than $\eta^2$, where the integrand is bounded by \Cref{lem:boundedness} and \Cref{amp:basic}. In particular, $\langle M^\theta_\eta\rangle_T = \cO_{\sP}(1)$. 

Next consider the $\vv$-equation. Define
\[
    \Delta M^v_{\eta,k+1} := \lambda_\eta\left(V(\vg_k\vg_k^\T) - \bar U(\vtheta_k)\right).
\]
Linearity of $V$ and \eqref{eq:theta-noise-moments-alpha} give
\begin{equation}
\label{eq:adaptive-noise-mean-alpha}
\E_k[V(\vg_k\vg_k^\T)]=V\bigl(\mSigma(\vtheta_k)+\nabla\cL(\vtheta_k)\nabla\cL(\vtheta_k)^\T\bigr)=\bar U(\vtheta_k),\qquad \E_k[\Delta M^v_{\eta,k+1}]=\vzero.
\end{equation}
Let
\[
    M^v_\eta(t) := \sum_{k=0}^{N_\eta(t\wedge\tau_\eta)-1}\Delta M^v_{\eta,k+1}.
\]
Since
\[
    \vv_{k+1}-\vv_k = \lambda_\eta\left(\bar U(\vtheta_k)-\vv_k\right) + \Delta M^v_{\eta,k+1},
\]
the stopped $\vv$-equation is
\begin{equation}
\label{eq:v-semimartingale-alpha}
    \vv_\eta(t\wedge\tau_\eta)
    = \vv_\eta(0) + \int_0^{t\wedge\tau_\eta}
    \Big(\bar U(\vtheta_\eta(s-)) - \vv_\eta(s-)\Big)
    \dd B_\eta(s) + M^v_\eta(t).
\end{equation}
By \Cref{amp:gradient-bound}, $\norm{\Delta M^v_{\eta,k+1}}\le C\lambda_\eta$. Since $\{k<N_\eta^\tau\}\in\cF_k$, equation~\eqref{eq:adaptive-noise-mean-alpha} and Doob's inequality give
\[
\E\sup_{t\le T}\norm{M^v_\eta(t)}^2\le4\sum_{k<N_\eta(T)}\E\bigl[\mathbf1_{\{k<N_\eta^\tau\}}\norm{\Delta M^v_{\eta,k+1}}^2\bigr]\le CT\eta^{-2}\lambda_\eta^2=C_T\eta^{2\alpha-2}.
\]
Since $\alpha>1$, this proves
\begin{equation}
\label{eq:v-martingale-vanishes-alpha}
    \sup_{0\le t\le T}\norm{M^v_\eta(t)} = o_{\sP}(1).
\end{equation}
Equation~\eqref{eq:v-martingale-vanishes-alpha} will control the martingale error in the proof that $\vv_\eta$ approaches $U(\vzeta_\eta)$.

Combining \eqref{eq:theta-semimartingale-alpha} and
\eqref{eq:v-semimartingale-alpha}, the stopped $1<\alpha<2$ scheme has the
two-clock form
\begin{align}
    \dd\vtheta_\eta &=- S(\vv_\eta)\nabla\cL(\vtheta_\eta)\dd A_\eta + \dd M^\theta_\eta + \dd R^\theta_\eta,
    \notag
    \\
    \dd\vv_\eta &= \Big(\bar U(\vtheta_\eta) - \vv_\eta\Big)\dd B_\eta + \dd M^v_\eta.
    \label{eq:two-clock-v-alpha}
\end{align}
where all processes in this display are evaluated at $t\wedge\tau_\eta$.

We next use \eqref{eq:agm-common-post-burn-in} to control the distance from $\vtheta_\eta$ to $\Gamma$. We then combine \eqref{eq:theta-corrected-increment-alpha} with \eqref{eq:two-clock-v-alpha} to prove $\sup_{t\le T}\norm{\vv_\eta(t\wedge\tau_\eta)-U(\vzeta_\eta(t\wedge\tau_\eta))}=o_{\sP}(1)$.

\subsection{Collapse to the minimizer manifold}
\label{sec:alpha-A-collapse}

We use \eqref{eq:agm-common-post-burn-in} to control the distance to $\Gamma$ after the approaching-manifold period. Recall that $F(\vtheta):=\cL(\vtheta)-\cL^*$ and that \Cref{lem:agm-convergence-geometry} gives
\[
a_1\operatorname{dist}(\vtheta,\Gamma)^2\le F(\vtheta)\le a_2\operatorname{dist}(\vtheta,\Gamma)^2
\]
on the working region.

\begin{lemma}
\label{lem:A-clock-collapse-alpha}
For the restarted initial state in \eqref{eq:alpha-restarted-initial-state},
\begin{equation}
\sup_{0\le t\le\tau_\eta}\operatorname{dist}(\vtheta_\eta(t),\Gamma)=o_{\sP}(1),
\label{eq:sup-dist-to-Gamma-alpha}
\end{equation}
and
\begin{equation}
\int_0^{\tau_\eta}\norm{\vr_\eta(s-)}^2\dd A_\eta(s)=\cO_{\sP}(1).
\label{eq:A-integral-r-alpha}
\end{equation}
\end{lemma}

\begin{proof}
First work under the original law before conditioning on $E_\eta$ from \eqref{eq:alpha-initial-event}. In this proof only, restore the notation $\vtheta'_k=\vtheta_{K_0+k}$ and $\vr'_k=\vtheta'_k-\Psi(\vtheta'_k,\vv_{K_0+k})$ for the restarted process. Set $\varrho:=\min\{\epsilon_1/2,r_\Phi/2\}$, and use the corrected process $\vy_j$ from \Cref{def:agm-convergence-setup} and the exit time $\tau$ from \Cref{def:agm-convergence-localization}, with $r_0=\varrho/2$ and $a=a_1\varrho^2/64$ as in \Cref{cor:agm-common-working-zone}. Let $N:=K_0+N_\eta(T)\le(T+1)\eta^{-2}$ for sufficiently small $\eta<\eta_0$. Since $k_{\mathrm b}\le K_0$, equation~\eqref{eq:agm-common-post-burn-in} gives
\[
\sup_{0\le t\le\tau_\eta}\operatorname{dist}(\vtheta'_\eta(t),\Gamma)
\le\max_{K_0\le j\le N}\operatorname{dist}(\vtheta_j,\Gamma)
=\cO_{\sP}\bigl(\sqrt{\eta\log(1/\eta)}\bigr)=o_{\sP}(1).
\]
This includes the retained exit point and proves \eqref{eq:sup-dist-to-Gamma-alpha}.

To prove \eqref{eq:A-integral-r-alpha}, let $\sigma:=N\wedge\tau$ and sum the conditional loss decrease in \Cref{lem:agm-convergence-descent}. For every $j<N$,
\[
\E\bigl[F(\vy_{(j+1)\wedge\sigma})-F(\vy_{j\wedge\sigma})\mid\cF_j\bigr]
\le\mathbf1_{\{j<\sigma\}}\bigl(-c\eta F(\vy_j)+C\eta^2\bigr),
\]
where $\eta\lambda_\eta^2\le C\eta^2$ because $\alpha>1$. By \Cref{lem:agm-convergence-localization}, $F(\vy_0)\le a/2$ and $\vy_\sigma\in\cU_0$, so \Cref{lem:agm-convergence-geometry} gives $F(\vy_\sigma)\ge0$. Summing and taking expectations gives
\[
c\E\sum_{j<\sigma}\eta F(\vy_j)\le\E\bigl[F(\vy_0)-F(\vy_\sigma)\bigr]+CN\eta^2\le a/2+C(T+1).
\]
Assertion (2) of \Cref{cor:agm-common-working-zone} and \Cref{lem:agm-convergence-geometry} yield
\[
\operatorname{dist}(\vtheta_j,\Gamma)^2\le2\operatorname{dist}(\vy_j,\Gamma)^2+2C_y^2\eta^2\le\frac2{a_1}F(\vy_j)+2C_y^2\eta^2,\qquad j<\tau.
\]
Consequently,
\[
\E\sum_{j<\sigma}\eta\operatorname{dist}(\vtheta_j,\Gamma)^2\le\frac{2(a/2+C(T+1))}{a_1c}+2C_y^2N\eta^3\le C_T.
\]
On $\{\tau>N\}$, equation~\eqref{eq:r-dist-equivalent-alpha} implies
\[
\int_0^{\tau_\eta}\norm{\vr'_\eta(s-)}^2\dd A_\eta(s)
\le C_r^2\sum_{j=K_0}^{N-1}\eta\operatorname{dist}(\vtheta_j,\Gamma)^2
\le C_r^2\sum_{j<\sigma}\eta\operatorname{dist}(\vtheta_j,\Gamma)^2.
\]
Thus Markov's inequality and the exit estimate in \Cref{lem:agm-convergence-localization} give, for every $L>0$,
\[
\sP\left(\int_0^{\tau_\eta}\norm{\vr'_\eta(s-)}^2\dd A_\eta(s)>L\right)
\le(N+1)e^{-c_*/\eta}+\frac{C_T}{L}.
\]
Taking $\limsup_{\eta\downarrow0}$ and then $L\to\infty$ proves \eqref{eq:A-integral-r-alpha}. Equations~\eqref{eq:alpha-initial-event} and \eqref{eq:alpha-conditioning-comparison} transfer \eqref{eq:sup-dist-to-Gamma-alpha} and \eqref{eq:A-integral-r-alpha} to the law conditioned on $E_\eta$. We now omit the primes again.
\end{proof}

\begin{corollary}
\label{cor:B-small-normal-energy-alpha}
Under the assumptions of \Cref{lem:A-clock-collapse-alpha},
\begin{equation*}
\int_0^{\tau_\eta}\norm{\vr_\eta(s-)}^2\dd B_\eta(s)=o_{\sP}(1).
\end{equation*}
\end{corollary}

\begin{proof}
By \eqref{eq:alpha-clock-sums} and \eqref{eq:A-integral-r-alpha},
\[
\int_0^{\tau_\eta}\norm{\vr_\eta(s-)}^2\dd B_\eta(s)
=\frac{\lambda_\eta}{\eta}\int_0^{\tau_\eta}\norm{\vr_\eta(s-)}^2\dd A_\eta(s)
=c_\beta\eta^{\alpha-1}\cO_{\sP}(1)=o_{\sP}(1).
\]
\end{proof}

\begin{corollary}
\label{cor:vanishing-exit-probability-alpha}
For every fixed $T>0$, $\sP(\tau_\eta<T)=o(1)$.
\end{corollary}

\begin{proof}
The adaptive variable stays in $[0,R_1]^D$ by \Cref{lem:boundedness}. Therefore \eqref{eq:sup-dist-to-Gamma-alpha} gives
\[
\sP(\tau_\eta<T)\le\sP\left(\sup_{0\le t\le\tau_\eta}\operatorname{dist}(\vtheta_\eta(t),\Gamma)\ge\epsilon_1\right)\to0.
\]
\end{proof}

\subsection{Normal-space averaging}
\label{sec:normal-space-averaging}

We estimate the squared error $\norm{\vv_k-U(\vzeta_k)}^2$. Equation~\eqref{eq:A-integral-r-alpha} will control the linear $\vv$-term in the projected recursion together with \Cref{lem:adaptive-error-energy-alpha} through the inequality
\[
    \sum_k\lambda_\eta\norm{\vr_k}\norm{\vv_k-U(\vzeta_k)}\le\left(\sum_k\lambda_\eta\norm{\vr_k}^2\right)^{1/2}\left(\sum_k\lambda_\eta\norm{\vv_k-U(\vzeta_k)}^2\right)^{1/2}.
\]

We first specify the coordinates used in this section and the next. Write $\vtheta_k^\circ$ for the original parameter, and set
\begin{equation}
\label{eq:corrected-coordinate-definitions-alpha}
    \vtheta_k:=\vtheta_k^\circ-\mQ_{\eta,k},\qquad \vzeta_k:=\Psi(\vtheta_k,\vv_k),\qquad \vr_k:=\vtheta_k-\vzeta_k,
\end{equation}
where $\mQ_{\eta,k}$ is defined in \Cref{lem:momentum-corrector}. Define $\vzeta_k^\circ:=\Psi(\vtheta_k^\circ,\vv_k)$ and $\vr_k^\circ:=\vtheta_k^\circ-\vzeta_k^\circ$. All estimates below are conditional on the event $E_\eta$ in \eqref{eq:alpha-initial-event}, which is $\cF_0$-measurable and has probability tending to one by \Cref{lem:burn-in-matching-alpha}. \Cref{lem:momentum-corrector} gives $\sup_k\norm{\vm_k}\le\norm{\vm_0}+R\le M+2R$ up to the exit. On the compact neighborhood in \eqref{eq:alpha-stopped-neighborhood}, \Cref{lem:momentum-corrector} and \eqref{eq:projection-derivative-bounds-alpha} therefore give
\begin{equation}
\label{eq:momentum-corrected-coordinate-close-alpha}
    \sup_{k\le N_\eta(\tau_\eta)}\bigl(\norm{\vtheta_k-\vtheta_k^\circ}+\norm{\vzeta_k-\vzeta_k^\circ}+\norm{\vr_k-\vr_k^\circ}\bigr)\le C\eta.
\end{equation}
Combining \eqref{eq:momentum-corrected-coordinate-close-alpha} with \eqref{eq:A-integral-r-alpha}, \eqref{eq:sup-dist-to-Gamma-alpha}, and \eqref{eq:r-dist-equivalent-alpha} gives
\begin{equation}
\label{eq:corrected-normal-energy-alpha}
\begin{aligned}
    \sum_{k<N_\eta(\tau_\eta)}\eta\norm{\vr_k}^2&\le2\sum_{k<N_\eta(\tau_\eta)}\eta\norm{\vr_k^\circ}^2+CT\eta=\cO_{\sP}(1),\\
    \sum_{k<N_\eta(\tau_\eta)}\lambda_\eta\norm{\vr_k}^2&=\frac{\lambda_\eta}{\eta}\sum_{k<N_\eta(\tau_\eta)}\eta\norm{\vr_k}^2=o_{\sP}(1),\qquad \sup_{k\le N_\eta(\tau_\eta)}\norm{\vr_k}=o_{\sP}(1).
\end{aligned}
\end{equation}

Let $\E_k[\cdot]:=\E[\cdot\mid\cF_k]$, and evaluate the sample noise at the original parameter, so that $\vz_k:=\nabla\ell_k(\vtheta_k^\circ)-\nabla\cL(\vtheta_k^\circ)$ and $\E_k\vz_k=\vzero$. Subtracting $\mQ_{\eta,k+1}-\mQ_{\eta,k}$ in \eqref{eq:momentum-reduction} gives
\begin{equation}
\label{eq:corrected-increment-alpha}
\begin{aligned}
    \Delta\vtheta_{k+1}&=-\eta S(\vv_k)\bigl(\nabla\cL(\vtheta_k)+\vz_k\bigr)+d^m_{\eta,k+1},\\
    d^m_{\eta,k+1}&:=-\eta S(\vv_k)\bigl(\nabla\cL(\vtheta_k^\circ)-\nabla\cL(\vtheta_k)\bigr)+e_{\eta,k+1}.
\end{aligned}
\end{equation}
The bound $\norm{e_{\eta,k+1}}\le C\eta\lambda_\eta$ in \Cref{lem:momentum-corrector} and \eqref{eq:momentum-corrected-coordinate-close-alpha} give
\begin{equation}
\label{eq:momentum-mismatch-bound-alpha}
    \norm{d^m_{\eta,k+1}}\le C(\eta^2+\eta\lambda_\eta)\le C\eta^2,\qquad \norm{\Delta\vtheta_{k+1}}\le C\eta.
\end{equation}
The adaptive recursion is
\begin{equation}
\label{eq:corrected-v-increment-alpha}
\begin{aligned}
    \Delta\vv_{k+1}&=\lambda_\eta\bigl(\bar U(\vtheta_k^\circ)-\vv_k\bigr)+\Delta M^v_{\eta,k+1},\\
    \Delta M^v_{\eta,k+1}&:=\lambda_\eta\bigl(V(\vg_k\vg_k^\T)-\bar U(\vtheta_k^\circ)\bigr),\qquad \E_k\Delta M^v_{\eta,k+1}=\vzero.
\end{aligned}
\end{equation}
\Cref{amp:gradient-bound}, \Cref{lem:boundedness}, and \eqref{eq:corrected-v-increment-alpha} imply
\begin{equation}
\label{eq:adaptive-increment-bounds-alpha}
    \norm{\Delta M^v_{\eta,k+1}}+\norm{\Delta\vv_{k+1}}\le C\lambda_\eta.
\end{equation}

\begin{lemma}
\label{lem:projection-taylor-alpha}
For $k<N_\eta(\tau_\eta)$, the corrected projected increments satisfy
\begin{equation}
\label{eq:projected-increment-bounds-alpha}
    \norm{\E_k\Delta\vzeta_{k+1}}\le C(\eta^2+\lambda_\eta\norm{\vr_k}),\qquad \norm{\Delta\vzeta_{k+1}}\le C\eta.
\end{equation}
\end{lemma}

\begin{proof}
Write $\partial^j\Psi_k:=\partial^j\Psi(\vtheta_k,\vv_k)$. The identities \eqref{eq:projection-kills-drift-alpha} and \eqref{eq:DvPhi-small-alpha} give
\[
    \partial_\vtheta\Psi_k[S(\vv_k)\nabla\cL(\vtheta_k)]=\vzero,\qquad \norm{\partial_\vv\Psi_k}\le C\norm{\vr_k}.
\]
Insert \eqref{eq:corrected-increment-alpha} and \eqref{eq:corrected-v-increment-alpha} into the Taylor formula \eqref{eq:zeta-taylor-alpha}. The result is
\begin{equation}
\label{eq:projected-increment-first-order-alpha}
\begin{aligned}
    \Delta\vzeta_{k+1}&=-\eta\partial_\vtheta\Psi_k[S(\vv_k)\vz_k]+\partial_\vv\Psi_k[\Delta M^v_{\eta,k+1}]\\
    &\quad+\lambda_\eta\partial_\vv\Psi_k[\bar U(\vtheta_k^\circ)-\vv_k]+\partial_\vtheta\Psi_k[d^m_{\eta,k+1}]+\mathcal T^\Psi_{\eta,k+1}.
\end{aligned}
\end{equation}
Here $\mathcal T^\Psi_{\eta,k+1}$ is the sum of the three quadratic terms and the cubic remainder in \eqref{eq:zeta-taylor-alpha}. Equations~\eqref{eq:momentum-mismatch-bound-alpha}, \eqref{eq:adaptive-increment-bounds-alpha}, and \eqref{eq:zeta-taylor-remainder-alpha} imply
\[
    \norm{\mathcal T^\Psi_{\eta,k+1}}\le C\bigl(\eta^2+\eta\lambda_\eta+\lambda_\eta^2+(\eta+\lambda_\eta)^3\bigr)\le C\eta^2.
\]
Since the derivatives at $(\vtheta_k,\vv_k)$ are $\cF_k$-measurable, $\E_k\vz_k=\vzero$ and $\E_k\Delta M^v_{\eta,k+1}=\vzero$ make the first two terms on the right of \eqref{eq:projected-increment-first-order-alpha} have conditional mean zero. The remaining terms satisfy
\[
    \lambda_\eta\norm{\partial_\vv\Psi_k[\bar U(\vtheta_k^\circ)-\vv_k]}\le C\lambda_\eta\norm{\vr_k},\qquad \norm{\partial_\vtheta\Psi_k[d^m_{\eta,k+1}]}\le C\eta^2.
\]
Taking conditional expectations proves the first bound in \eqref{eq:projected-increment-bounds-alpha}. Equations~\eqref{eq:projection-derivative-bounds-alpha}, \eqref{eq:momentum-mismatch-bound-alpha}, and \eqref{eq:adaptive-increment-bounds-alpha} also give
\[
    \norm{\Delta\vzeta_{k+1}}\le C\bigl(\norm{\Delta\vtheta_{k+1}}+\norm{\Delta\vv_{k+1}}\bigr)\le C\eta,\qquad \E_k\norm{\Delta\vzeta_{k+1}}^2\le C\eta^2,
\]
which proves the second bound.
\end{proof}

\begin{lemma}
\label{lem:adaptive-error-energy-alpha}
For the corrected coordinates in \eqref{eq:corrected-coordinate-definitions-alpha},
\begin{equation}
\label{eq:adaptive-error-energy-alpha}
    \sum_{k<N_\eta(\tau_\eta)}\lambda_\eta\norm{\vv_k-U(\vzeta_k)}^2=\cO_{\sP}(1).
\end{equation}
\end{lemma}

\begin{proof}
Let $\ve_k:=\vv_k-U(\vzeta_k)$ and $\Delta\ve_{k+1}:=\ve_{k+1}-\ve_k$. \Cref{lem:boundedness} and compactness of $\Gamma$ give $\norm{\ve_k}\le\sqrt D R_1+\sup_{\vzeta\in\Gamma}\norm{U(\vzeta)}\le C$. Since $U$ is the restriction of $\bar U$ to $\Gamma$, the bounded derivative of $\bar U$ and \eqref{eq:momentum-corrected-coordinate-close-alpha} give
\begin{equation}
\label{eq:adaptive-target-distance-alpha}
    \norm{\bar U(\vtheta_k^\circ)-U(\vzeta_k)}\le C\norm{\vtheta_k^\circ-\vzeta_k}\le C(\norm{\vr_k}+\eta).
\end{equation}
Taylor expansion of $\bar U$ at $\vzeta_k$, followed by \eqref{eq:projected-increment-bounds-alpha}, gives
\[
\begin{aligned}
    \norm{\E_k[U(\vzeta_{k+1})-U(\vzeta_k)]}
    &\le\norm{\partial\bar U(\vzeta_k)\E_k\Delta\vzeta_{k+1}}+C\E_k\norm{\Delta\vzeta_{k+1}}^2\\
    &\le C(\eta^2+\lambda_\eta\norm{\vr_k}).
\end{aligned}
\]
Subtracting $U(\vzeta_{k+1})-U(\vzeta_k)$ from \eqref{eq:corrected-v-increment-alpha}, and using \eqref{eq:adaptive-target-distance-alpha} and $\lambda_\eta\eta\le C\eta^2$, gives
\begin{equation}
\label{eq:adaptive-error-increment-alpha}
    \E_k\Delta\ve_{k+1}=-\lambda_\eta\ve_k+\varepsilon_{\eta,k},\quad \norm{\varepsilon_{\eta,k}}\le C(\lambda_\eta\norm{\vr_k}+\eta^2),\quad
    \E_k\norm{\Delta\ve_{k+1}}^2\le C\eta^2.
\end{equation}
For the last inequality, use $\norm{\Delta\ve_{k+1}}\le\norm{\Delta\vv_{k+1}}+C\norm{\Delta\vzeta_{k+1}}\le C\eta$. Expanding the square in \eqref{eq:adaptive-error-increment-alpha} yields
\begin{align}
    \E_k[\norm{\ve_{k+1}}^2-\norm{\ve_k}^2]
    &=2\ve_k^\T\E_k\Delta\ve_{k+1}+\E_k\norm{\Delta\ve_{k+1}}^2\notag\\
    &\le-2\lambda_\eta\norm{\ve_k}^2+C\lambda_\eta\norm{\ve_k}\norm{\vr_k}+C\eta^2\norm{\ve_k}+C\eta^2\notag\\
    &\le-\lambda_\eta\norm{\ve_k}^2+C\lambda_\eta\norm{\vr_k}^2+C\eta^2.
    \label{eq:adaptive-error-descent-alpha}
\end{align}
The last inequality uses $C\norm{\ve_k}\norm{\vr_k}\le\norm{\ve_k}^2+(C^2/4)\norm{\vr_k}^2$ and $\norm{\ve_k}\le C$.

To sum \eqref{eq:adaptive-error-descent-alpha}, we first stop when the accumulated normal square exceeds a fixed $L>0$. Define
\[
    \sigma_L:=N_\eta(\tau_\eta)\wedge\inf\left\{n\ge0:\sum_{k<n}\eta\norm{\vr_k}^2\ge L\right\}.
\]
Since $\norm{\vr_k}\le C$, the final summand can exceed the threshold by at most $C\eta$. Thus
\[
    \sum_{k<\sigma_L}\eta\norm{\vr_k}^2\le L+C\eta,\qquad \sigma_L\eta^2\le T.
\]
The event $\{k<\sigma_L\}$ is $\cF_k$-measurable. Multiply \eqref{eq:adaptive-error-descent-alpha} by its indicator, take expectations, and sum over $k<N_\eta(T)$. The squared errors telescope, giving
\[
\begin{aligned}
    \E\sum_{k<\sigma_L}\lambda_\eta\norm{\ve_k}^2
    &\le\E\bigl[\norm{\ve_0}^2-\norm{\ve_{\sigma_L}}^2\bigr]+C\E\sum_{k<\sigma_L}\lambda_\eta\norm{\vr_k}^2+C\eta^2\E\sigma_L\\
    &\le C(1+T)+C\frac{\lambda_\eta}{\eta}(L+C\eta).
\end{aligned}
\]
For any $K>0$, Markov's inequality therefore implies
\[
\begin{aligned}
    \sP\left(\sum_{k<N_\eta(\tau_\eta)}\lambda_\eta\norm{\ve_k}^2>K\right)
    &\le\sP\left(\sum_{k<N_\eta(\tau_\eta)}\eta\norm{\vr_k}^2\ge L\right)+\frac{C_T+C\lambda_\eta L/\eta}{K}.
\end{aligned}
\]
By \eqref{eq:corrected-normal-energy-alpha}, the first probability can be made arbitrarily small by taking $L$ large. For this fixed $L$, $\lambda_\eta/\eta\to0$, and the second term can then be made arbitrarily small by taking $K$ large. This proves \eqref{eq:adaptive-error-energy-alpha}. The inequality $\sP(A)\le\sP(E_\eta^c)+\sP(A\mid E_\eta)$ in \eqref{eq:alpha-conditioning-comparison}, together with $\sP(E_\eta^c)\to0$, transfers this bound to the unconditional law.

Finally, \eqref{eq:momentum-corrected-coordinate-close-alpha} gives $\norm{U(\vzeta_k)-U(\vzeta_k^\circ)}\le C\eta$. Therefore \eqref{eq:adaptive-error-energy-alpha} also holds for the original projected coordinates:
\[
    \sum_{k<N_\eta(\tau_\eta)}\lambda_\eta\norm{\vv_k-U(\vzeta_k^\circ)}^2\le2\sum_{k<N_\eta(\tau_\eta)}\lambda_\eta\norm{\ve_k}^2+CT\lambda_\eta=\cO_{\sP}(1).
\]
\end{proof}

\subsection{Projection reduction and fast tracking of the preconditioner}
\label{sec:alpha-projection-v-terms}

We continue with the corrected coordinates in \eqref{eq:corrected-coordinate-definitions-alpha}. Thus
\[
    \vtheta_k=\vtheta_k^\circ-\mQ_{\eta,k},\qquad \vzeta_k=\Psi(\vtheta_k,\vv_k),\qquad \vr_k=\vtheta_k-\vzeta_k,\qquad \vz_k=\vz_k(\vtheta_k^\circ),
\]
where the superscript $\circ$ denotes the original coordinates and $\E_k\vz_k=\vzero$. \Cref{eq:corrected-increment-alpha} and \eqref{eq:momentum-mismatch-bound-alpha} give
\[
    \Delta\vtheta_{k+1}=-\eta S(\vv_k)\bigl(\nabla\cL(\vtheta_k)+\vz_k\bigr)+d^m_{\eta,k+1},\qquad \norm{d^m_{\eta,k+1}}\le C\eta^2.
\]
All constants below are deterministic on the stopped working zone. We first estimate the terms that will be removed from the Taylor expansion \eqref{eq:zeta-taylor-alpha}.

\begin{lemma}
\label{lem:projected-momentum-mismatch-alpha}
Let $\delta\vtheta_{k+1}:=-\eta S(\vv_k)(\nabla\cL(\vtheta_k)+\vz_k)$. Then
\begin{equation}
\label{eq:momentum-linear-small-alpha}
    \sup_{n\le N_\eta(\tau_\eta)}\bignorm{\sum_{k=0}^{n-1}\partial_\vtheta\Psi_k[d^m_{\eta,k+1}]}=o_{\sP}(1),
\end{equation}
and
\begin{equation}
\label{eq:momentum-quadratic-small-alpha}
    \sum_{k<N_\eta(\tau_\eta)}\bignorm{\partial^2_{\vtheta\vtheta}\Psi_k[\Delta\vtheta_{k+1},\Delta\vtheta_{k+1}]-\partial^2_{\vtheta\vtheta}\Psi_k[\delta\vtheta_{k+1},\delta\vtheta_{k+1}]}=o_{\sP}(1).
\end{equation}
\end{lemma}

\begin{proof}
By \eqref{eq:corrected-increment-alpha}, \Cref{lem:momentum-corrector}, and $N_\eta(T)\le T\eta^{-2}$,
\[
    d^m_{\eta,k+1}=-\eta S(\vv_k)\bigl(\nabla\cL(\vtheta_k+\mQ_{\eta,k})-\nabla\cL(\vtheta_k)\bigr)+e_{\eta,k+1},\qquad \sum_{k<N_\eta(\tau_\eta)}\norm{e_{\eta,k+1}}\le C\eta^{\alpha-1}.
\]
Recall \Cref{eq:projection-hessian-annihilation-alpha}, namely $\partial_\vtheta\Psi(\vzeta,\vv)S(\vv)\nabla^2\cL(\vzeta)=0$. The mean value formula, \eqref{eq:projection-derivative-bounds-alpha}, and the bounded third derivative of $\cL$ on the compact neighborhood therefore imply
\[
\begin{aligned}
    &\partial_\vtheta\Psi_k S(\vv_k)\bigl(\nabla\cL(\vtheta_k+\mQ_{\eta,k})-\nabla\cL(\vtheta_k)\bigr)=\int_0^1\partial_\vtheta\Psi_k S(\vv_k)\nabla^2\cL(\vtheta_k+s\mQ_{\eta,k})\mQ_{\eta,k}\dd s,\\
    &\bignorm{\partial_\vtheta\Psi_k S(\vv_k)\bigl(\nabla\cL(\vtheta_k+\mQ_{\eta,k})-\nabla\cL(\vtheta_k)\bigr)}\le C\bigl(\norm{\vr_k}+\norm{\mQ_{\eta,k}}\bigr)\norm{\mQ_{\eta,k}}.
\end{aligned}
\]
Using $\norm{\mQ_{\eta,k}}\le C\eta$ from \Cref{lem:momentum-corrector} and \eqref{eq:corrected-normal-energy-alpha}, we obtain
\[
    \sup_{n\le N_\eta(\tau_\eta)}\bignorm{\sum_{k=0}^{n-1}\partial_\vtheta\Psi_k[d^m_{\eta,k+1}]}\le C\eta^{\alpha-1}+CT\sup_{k\le N_\eta(\tau_\eta)}\norm{\vr_k}+CT\eta=o_{\sP}(1).
\]
To prove \eqref{eq:momentum-quadratic-small-alpha}, substitute $\Delta\vtheta_{k+1}=\delta\vtheta_{k+1}+d^m_{\eta,k+1}$ into its bilinear expression. The difference is
\[
    2\partial^2_{\vtheta\vtheta}\Psi_k[\delta\vtheta_{k+1},d^m_{\eta,k+1}]+\partial^2_{\vtheta\vtheta}\Psi_k[d^m_{\eta,k+1},d^m_{\eta,k+1}].
\]
Since $\norm{\delta\vtheta_{k+1}}\le C\eta$ and $\norm{d^m_{\eta,k+1}}\le C\eta^2$, the sum of its norms is at most $CT\eta^{-2}(\eta^3+\eta^4)=o(1)$.
\end{proof}

The next estimate uses the squared error bound \eqref{eq:adaptive-error-energy-alpha}.

\begin{lemma}
\label{lem:DvPhi-Dv-vanishes-alpha}
\begin{equation}
\label{eq:DvPhi-Dv-vanishes-alpha}
    \sup_{n\le N_\eta(\tau_\eta)}\bignorm{\sum_{k=0}^{n-1}\partial_\vv\Psi_k[\Delta\vv_{k+1}]}=o_{\sP}(1).
\end{equation}
\end{lemma}

\begin{proof}
\Cref{eq:corrected-v-increment-alpha} gives
\[
    \partial_\vv\Psi_k[\Delta\vv_{k+1}]=\lambda_\eta\partial_\vv\Psi_k[\bar U(\vtheta_k^\circ)-\vv_k]+\partial_\vv\Psi_k[\Delta M^v_{\eta,k+1}].
\]
Write $\ve_k:=\vv_k-U(\vzeta_k)$. \Cref{eq:DvPhi-small-alpha} and \eqref{eq:adaptive-target-distance-alpha} give
\[
    \norm{\partial_\vv\Psi_k}\le C\norm{\vr_k},\qquad \norm{\bar U(\vtheta_k^\circ)-\vv_k}\le\norm{\ve_k}+C\norm{\vr_k}+C\eta.
\]
Apply Cauchy--Schwarz to the first product. \Cref{eq:corrected-normal-energy-alpha} and \eqref{eq:adaptive-error-energy-alpha} imply
\[
\begin{aligned}
    &\sum_{k<N_\eta(\tau_\eta)}\lambda_\eta\norm{\partial_\vv\Psi_k[\bar U(\vtheta_k^\circ)-\vv_k]}\\
    &\quad\le C\left(\sum_{k<N_\eta(\tau_\eta)}\lambda_\eta\norm{\vr_k}^2\right)^{1/2}\left(\sum_{k<N_\eta(\tau_\eta)}\lambda_\eta\norm{\ve_k}^2\right)^{1/2}\\
    &\qquad+C\sum_{k<N_\eta(\tau_\eta)}\lambda_\eta\norm{\vr_k}^2+CT\frac{\lambda_\eta}{\eta}=o_{\sP}(1).
\end{aligned}
\]
Here the last term uses the deterministic bound on $\norm{\vr_k}$.

For the martingale part, \eqref{eq:corrected-v-increment-alpha} gives $\E_k\Delta M^v_{\eta,k+1}=0$, and \eqref{eq:adaptive-increment-bounds-alpha} gives $\norm{\Delta M^v_{\eta,k+1}}\le C\lambda_\eta$. The indicator $\mathbf1_{\{k<N_\eta(\tau_\eta)\}}$ is $\cF_k$-measurable, so the stopped sum is a martingale. Its increments are orthogonal in $L^2$, and Doob's inequality gives
\[
\begin{aligned}
    \E\sup_{n\le N_\eta(\tau_\eta)}\bignorm{\sum_{k=0}^{n-1}\partial_\vv\Psi_k[\Delta M^v_{\eta,k+1}]}^2
    &\le4\E\sum_{k<N_\eta(\tau_\eta)}\norm{\partial_\vv\Psi_k[\Delta M^v_{\eta,k+1}]}^2\\
    &\le CT\eta^{-2}\lambda_\eta^2=C_T\eta^{2\alpha-2}\to0.
\end{aligned}
\]
The drift sum is $o_{\sP}(1)$ by \eqref{eq:corrected-normal-energy-alpha} and \eqref{eq:adaptive-error-energy-alpha}, and the martingale sum tends to zero in $L^2$. Their sum proves \eqref{eq:DvPhi-Dv-vanishes-alpha}.
\end{proof}

\begin{lemma}
\label{lem:mixed-v-terms-vanish-alpha}
The mixed and quadratic adaptive terms satisfy
\[
    \sum_{k<N_\eta(\tau_\eta)}\bignorm{\partial^2_{\vtheta\vv}\Psi_k[\Delta\vtheta_{k+1},\Delta\vv_{k+1}]}+\sum_{k<N_\eta(\tau_\eta)}\bignorm{\partial^2_{\vv\vv}\Psi_k[\Delta\vv_{k+1},\Delta\vv_{k+1}]}=o_{\sP}(1).
\]
\end{lemma}

\begin{proof}
This follows immediately from \Cref{eq:momentum-mismatch-bound-alpha}, \eqref{eq:adaptive-increment-bounds-alpha}, and \eqref{eq:projection-derivative-bounds-alpha} which give
\[
\begin{aligned}
    \sum_{k<N_\eta(\tau_\eta)}\bignorm{\partial^2_{\vtheta\vv}\Psi_k[\Delta\vtheta_{k+1},\Delta\vv_{k+1}]}&\le CT\eta^{-2}\eta\lambda_\eta=C_T\eta^{\alpha-1}\to 0,\\
    \sum_{k<N_\eta(\tau_\eta)}\bignorm{\partial^2_{\vv\vv}\Psi_k[\Delta\vv_{k+1},\Delta\vv_{k+1}]}&\le CT\eta^{-2}\lambda_\eta^2=C_T\eta^{2\alpha-2}\to0.
\end{aligned}
\]
\end{proof}

\begin{lemma}
\label{lem:zeta-reduced-increment-alpha}
For $k<N_\eta(\tau_\eta)$, the corrected projection satisfies
\begin{equation}
\label{eq:zeta-reduced-increment-alpha}
\begin{aligned}
    \Delta\vzeta_{k+1}&=\Delta\mathcal M^\zeta_{\eta,k+1}+\mathcal Q^\zeta_{\eta,k+1}+\Delta\mathcal E^\zeta_{\eta,k+1},\\
    \Delta\mathcal M^\zeta_{\eta,k+1}&=-\eta\partial_\vtheta\Psi_k[S(\vv_k)\vz_k],\\
    \mathcal Q^\zeta_{\eta,k+1}&=\frac12\partial^2_{\vtheta\vtheta}\Psi_k[\delta\vtheta_{k+1},\delta\vtheta_{k+1}],\qquad \delta\vtheta_{k+1}=-\eta S(\vv_k)(\nabla\cL(\vtheta_k)+\vz_k),
\end{aligned}
\end{equation}
where
\begin{equation}
\label{eq:zeta-reduced-error-alpha}
    \sup_{n\le N_\eta(\tau_\eta)}\bignorm{\sum_{k=0}^{n-1}\Delta\mathcal E^\zeta_{\eta,k+1}}=o_{\sP}(1).
\end{equation}
\Cref{eq:zeta-reduced-increment-alpha}--\eqref{eq:zeta-reduced-error-alpha} also hold for the original coordinates after evaluating the coefficients at $(\vtheta_k^\circ,\vv_k)$.
\end{lemma}

\begin{proof}
Substitute $\Delta\vtheta_{k+1}=\delta\vtheta_{k+1}+d^m_{\eta,k+1}$ from \eqref{eq:corrected-increment-alpha} into \eqref{eq:zeta-taylor-alpha}. \Cref{eq:projection-kills-drift-alpha} gives the linear term $\Delta\mathcal M^\zeta_{\eta,k+1}$. The remaining increment is explicitly
\[
\begin{aligned}
    \Delta\mathcal E^\zeta_{\eta,k+1}
    &=\partial_\vtheta\Psi_k[d^m_{\eta,k+1}]+\partial_\vv\Psi_k[\Delta\vv_{k+1}]\\
    &\quad+\frac12\bigl(\partial^2_{\vtheta\vtheta}\Psi_k[\Delta\vtheta_{k+1},\Delta\vtheta_{k+1}]-\partial^2_{\vtheta\vtheta}\Psi_k[\delta\vtheta_{k+1},\delta\vtheta_{k+1}]\bigr)\\
    &\quad+\partial^2_{\vtheta\vv}\Psi_k[\Delta\vtheta_{k+1},\Delta\vv_{k+1}]+\frac12\partial^2_{\vv\vv}\Psi_k[\Delta\vv_{k+1},\Delta\vv_{k+1}]+\mathcal R^\Psi_{\eta,k+1}.
\end{aligned}
\]
The first three terms have uniformly vanishing partial sums by \eqref{eq:momentum-linear-small-alpha}, \eqref{eq:DvPhi-Dv-vanishes-alpha}, and \eqref{eq:momentum-quadratic-small-alpha}. \Cref{lem:mixed-v-terms-vanish-alpha} bounds the next two terms. Finally, \eqref{eq:zeta-taylor-remainder-alpha} and $\lambda_\eta\le C\eta$ give
\[
    \sum_{k<N_\eta(\tau_\eta)}\norm{\mathcal R^\Psi_{\eta,k+1}}\le CT\eta^{-2}(\eta+\lambda_\eta)^3\le C_T\eta\to0.
\]
This proves \eqref{eq:zeta-reduced-error-alpha} for the corrected coordinates.

For the original coordinates, write $\partial^j\Psi_k^\circ:=\partial^j\Psi(\vtheta_k^\circ,\vv_k)$ and define $\mathcal Q^{\zeta,\circ}_{\eta,k+1}$ by \eqref{eq:zeta-reduced-increment-alpha} with $\vtheta_k^\circ$ in place of $\vtheta_k$. \Cref{eq:projection-derivative-bounds-alpha} and \eqref{eq:momentum-corrected-coordinate-close-alpha} imply
\[
    \norm{\partial_\vtheta\Psi_k^\circ-\partial_\vtheta\Psi_k}\le C\eta,\qquad \norm{\mathcal Q^{\zeta,\circ}_{\eta,k+1}-\mathcal Q^\zeta_{\eta,k+1}}\le C\eta^3.
\]
Since $\E_k\vz_k=0$, Doob's inequality gives
\[
    \E\sup_{n\le N_\eta(\tau_\eta)}\bignorm{\sum_{k=0}^{n-1}\eta(\partial_\vtheta\Psi_k^\circ-\partial_\vtheta\Psi_k)[S(\vv_k)\vz_k]}^2\le C\sum_{k<N_\eta(T)}\eta^4\le C_T\eta^2.
\]
The quadratic differences sum to at most $C_T\eta$, and the differences of projection increments telescope:
\[
    \sup_{n\le N_\eta(\tau_\eta)}\bignorm{\sum_{k=0}^{n-1}(\Delta\vzeta_{k+1}^\circ-\Delta\vzeta_{k+1})}\le2\sup_{k\le N_\eta(\tau_\eta)}\norm{\vzeta_k^\circ-\vzeta_k}\le C\eta.
\]
Adding these three differences to the error proves \eqref{eq:zeta-reduced-increment-alpha} and \eqref{eq:zeta-reduced-error-alpha} for the original coordinates.
\end{proof}

Fix $q_0>0$ and define
\begin{equation}
\label{eq:R-delta-def-alpha}
    R_\eta:=\left\lceil q_0\lambda_\eta^{-1}\log(1/\eta)\right\rceil,\qquad \delta_\eta:=R_\eta\eta^2=\cO\bigl(\eta^{2-\alpha}\log(1/\eta)\bigr).
\end{equation}
Since $1<\alpha<2$, we have $\delta_\eta\to0$. We now prove that $\vzeta_\eta$ changes little during a period of $\delta_\eta$.

\begin{lemma}
\label{lem:zeta-small-window-proof-alpha}
For both the corrected and original projections,
\begin{equation}
\label{eq:zeta-small-window-alpha}
    \omega_\eta(\delta_\eta):=\sup_{\substack{0\le s\le t\le\tau_\eta\\t-s\le\delta_\eta}}\norm{\vzeta_\eta(t)-\vzeta_\eta(s)}=o_{\sP}(1).
\end{equation}
\end{lemma}

\begin{proof}
Use the stopped martingale with increments $\mathbf1_{\{k<N_\eta(\tau_\eta)\}}\Delta\mathcal M^\zeta_{\eta,k+1}$ from \eqref{eq:zeta-reduced-increment-alpha}. \Cref{amp:gradient-bound} and \eqref{eq:projection-derivative-bounds-alpha} bound every jump by $C\eta$. For a real martingale $M_0=0$ with $|M_j-M_{j-1}|\le b$, the maximal Azuma inequality gives that
\begin{equation}
\label{eq:azuma-maximal-alpha}
    \sP\left(\max_{0\le j\le m}|M_j|>a\right)\le2\exp\left(-\frac{a^2}{2mb^2}\right),\qquad a>0.
\end{equation}
Every interval of length at most $\delta_\eta$ lies in some $[j\delta_\eta,(j+2)\delta_\eta]\cap[0,T]$, and there are at most $2+T/\delta_\eta$ such intervals. Each contains at most $2\delta_\eta\eta^{-2}+2$ jumps, and its oscillation is at most twice the maximum displacement from its left endpoint. Apply \eqref{eq:azuma-maximal-alpha} to every scalar component on each interval, with $b=C\eta$ and $a=\varepsilon/(2\sqrt d)$, and sum the probability bounds. For every fixed $\varepsilon>0$,
\begin{equation*}
    \sP\left(\sup_{\substack{0\le s\le t\le T\\t-s\le\delta_\eta}}\norm{\mathcal M^\zeta_\eta(t)-\mathcal M^\zeta_\eta(s)}>\varepsilon\right)\le C(1+T/\delta_\eta)\exp\left(-\frac{c\varepsilon^2}{\delta_\eta+\eta^2}\right)\to0.
\end{equation*}
The limit follows from $\eta^2\le\delta_\eta\to0$ and $\delta_\eta^{-1}e^{-c\varepsilon^2/(2\delta_\eta)}\to0$. \Cref{eq:zeta-reduced-increment-alpha} and \eqref{eq:projection-derivative-bounds-alpha} give $\norm{\mathcal Q^\zeta_{\eta,k+1}}\le C\eta^2$, hence
\[
    \sup_{\substack{0\le s\le t\le\tau_\eta\\t-s\le\delta_\eta}}\bignorm{\sum_{k=N_\eta(s)}^{N_\eta(t)-1}\mathcal Q^\zeta_{\eta,k+1}}\le C(\delta_\eta+\eta^2)\to0.
\]
The oscillation of the accumulated error is at most twice the supremum in \eqref{eq:zeta-reduced-error-alpha}. This proves \eqref{eq:zeta-small-window-alpha} for the corrected process. \Cref{eq:momentum-corrected-coordinate-close-alpha} gives the bound $\omega_\eta(\delta_\eta)+C\eta$ for the original process.
\end{proof}

From this point onward, $(\vtheta,\vzeta,\vr)$ denote the original AGM coordinates and the superscript $\circ$ is dropped.

\subsubsection{Fast tracking of the preconditioner}
\label{sec:alpha-v-fast-tracking}

We prove that $\vv_\eta$ stays close to $U(\vzeta_\eta)$ on $[0,\tau_\eta]$. The following elementary estimate will be used for the martingale term in the adaptive recursion.

\begin{lemma}
\label{lem:exp-smoothing-alpha}
Let $0\le\rho<1$, and let $\{\va_k\}_{k\ge0}$ be a sequence in a finite-dimensional normed space. With $\cS_n:=\sum_{k=0}^{n-1}\va_k$ and $\cS_0:=\vzero$, for every $N\ge1$,
\[
    \sup_{n\le N}\bignorm{\sum_{k=0}^{n-1}\rho^{n-1-k}\va_k}\le2\sup_{n\le N}\norm{\cS_n}.
\]
\end{lemma}

\begin{proof}
Substitute $\va_k=\cS_{k+1}-\cS_k$ and collect the coefficients of each $\cS_j$:
\[
    \sum_{k=0}^{n-1}\rho^{n-1-k}\va_k=\cS_n-(1-\rho)\sum_{j=1}^{n-1}\rho^{n-1-j}\cS_j.
\]
Since $(1-\rho)\sum_{j=1}^{n-1}\rho^{n-1-j}=1-\rho^{n-1}\le1$, the triangle inequality gives the result.
\end{proof}

\begin{lemma}
\label{lem:v-fast-tracking-alpha}
If
\begin{equation}
\label{eq:v-initial-matched-alpha}
    \vv_\eta(0)-U(\vzeta_\eta(0))=o_{\sP}(1),
\end{equation}
then
\begin{equation}
\label{eq:v-fast-tracking-stopped-alpha}
    \sup_{0\le t\le\tau_\eta}\norm{\vv_\eta(t)-U(\vzeta_\eta(t))}=o_{\sP}(1).
\end{equation}
\end{lemma}

\begin{proof}
Subtract $U(\vzeta_{k+1})-U(\vzeta_k)$ from \eqref{eq:corrected-v-increment-alpha}, now in the original coordinates. Recall that $\ve_k:=\vv_k-U(\vzeta_k)$, we have
\[
    \ve_{k+1}=\beta_2\ve_k+\lambda_\eta\bigl(\bar U(\vtheta_k)-U(\vzeta_k)\bigr)-\bigl(U(\vzeta_{k+1})-U(\vzeta_k)\bigr)+\Delta M^v_{\eta,k+1}.
\]
Iterating it for $n\le N_\eta(\tau_\eta)$,
\begin{equation}
\label{eq:e-variation-constants-alpha}
\begin{aligned}
    \ve_n&=\beta_2^n\ve_0+\sum_{k=0}^{n-1}\beta_2^{n-1-k}\lambda_\eta\bigl(\bar U(\vtheta_k)-U(\vzeta_k)\bigr)\\
    &\quad-\sum_{k=0}^{n-1}\beta_2^{n-1-k}\bigl(U(\vzeta_{k+1})-U(\vzeta_k)\bigr)+\sum_{k=0}^{n-1}\beta_2^{n-1-k}\Delta M^v_{\eta,k+1}.
\end{aligned}
\end{equation}
The initial condition \eqref{eq:v-initial-matched-alpha} gives $\sup_n\beta_2^n\norm{\ve_0}\le\norm{\ve_0}=o_{\sP}(1)$.

For the target error, the nonnegative weights sum to $\lambda_\eta\sum_{k=0}^{n-1}\beta_2^{n-1-k}=1-\beta_2^n\le1$. Since $\bar U(\vzeta_k)=U(\vzeta_k)$ and $\vtheta_k-\vzeta_k=\vr_k$, \Cref{eq:r-dist-equivalent-alpha} and \eqref{eq:sup-dist-to-Gamma-alpha} give
\[
    \sup_{n\le N_\eta(\tau_\eta)}\bignorm{\sum_{k=0}^{n-1}\beta_2^{n-1-k}\lambda_\eta\bigl(\bar U(\vtheta_k)-U(\vzeta_k)\bigr)}\le C\sup_{k\le N_\eta(\tau_\eta)}\norm{\vr_k}=o_{\sP}(1).
\]
For the martingale term, \Cref{lem:exp-smoothing-alpha} and \eqref{eq:v-martingale-vanishes-alpha} give
\[
    \sup_{n\le N_\eta(\tau_\eta)}\bignorm{\sum_{k=0}^{n-1}\beta_2^{n-1-k}\Delta M^v_{\eta,k+1}}\le2\sup_{n\le N_\eta(\tau_\eta)}\bignorm{\sum_{k=0}^{n-1}\Delta M^v_{\eta,k+1}}=o_{\sP}(1).
\]

It remains to control the motion of $U(\vzeta_k)$. Since $\bar U$ is smooth and $\bar U|_\Gamma=U$, let $L_U$ bound $\norm{\partial\bar U}$ on $\bar \cU_\Psi$ where $\cU_\Psi$ is the neighborhood defined in \Cref{lem:smooth-adaptive-projection-alpha}. The mean value formula gives
\[
    \norm{U(\vzeta)-U(\vzeta')}\le L_U\norm{\vzeta-\vzeta'},\qquad C_U:=\sup_{\vzeta\in\Gamma}\norm{U(\vzeta)}<\infty.
\]
For $n\ge1$, collecting the coefficients of $U(\vzeta_j)$ yields 
\[
    \sum_{k=0}^{n-1}\beta_2^{n-1-k}\bigl(U(\vzeta_{k+1})-U(\vzeta_k)\bigr)=\beta_2^{n-1}\bigl(U(\vzeta_n)-U(\vzeta_0)\bigr)+\lambda_\eta\sum_{j=1}^{n-1}\beta_2^{n-1-j}\bigl(U(\vzeta_n)-U(\vzeta_j)\bigr).
\]
The coefficients on the right are nonnegative and sum to one. Those with $n-j>R_\eta$ have total weight at most $\beta_2^{R_\eta}$, while the other differences are bounded by $L_U\omega_\eta(\delta_\eta)$. Therefore
\[
    \sup_{n\le N_\eta(\tau_\eta)}\bignorm{\sum_{k=0}^{n-1}\beta_2^{n-1-k}\bigl(U(\vzeta_{k+1})-U(\vzeta_k)\bigr)}\le L_U\omega_\eta(\delta_\eta)+2C_U\eta^{q_0}=o_{\sP}(1).
\]
The last step uses \eqref{eq:zeta-small-window-alpha} and $(1-\lambda_\eta)^{R_\eta}\le e^{-\lambda_\eta R_\eta}\le\eta^{q_0}$, with $R_\eta$ defined in \eqref{eq:R-delta-def-alpha}. Substituting the bounds on the initial, target, martingale, and projected motion terms into \eqref{eq:e-variation-constants-alpha} proves \eqref{eq:v-fast-tracking-stopped-alpha}.
\end{proof}

\paragraph{Remark.}
Recall that \eqref{eq:burn-in-v-matching-alpha} gives the prerequisites of \eqref{eq:v-fast-tracking-stopped-alpha}. For every $\varepsilon>0$, \Cref{cor:vanishing-exit-probability-alpha} then gives
\[
    \sP\left(\sup_{0\le t\le T}\norm{\vv_\eta(t)-U(\vzeta_\eta(t))}>\varepsilon\right)\le\sP(\tau_\eta<T)+\sP\left(\sup_{0\le t\le\tau_\eta}\norm{\vv_\eta(t)-U(\vzeta_\eta(t))}>\varepsilon\right)\to0.
\]
If both estimates in \Cref{lem:A-clock-collapse-alpha} remain valid but only $\ve_0=\cO_{\sP}(1)$ is assumed, the bounds on the last three terms of \eqref{eq:e-variation-constants-alpha} are unchanged. For the initial term, every fixed $t_0>0$ gives
\[
    \sup_{n\ge\lfloor t_0/\eta^2\rfloor}\beta_2^n\norm{\ve_0}\le e^{-\lambda_\eta\lfloor t_0/\eta^2\rfloor}\norm{\ve_0}=o_{\sP}(1).
\]
Consequently, \eqref{eq:e-variation-constants-alpha} and \Cref{cor:vanishing-exit-probability-alpha} give
\[
    \sup_{t_0\le t\le T}\norm{\vv_\eta(t)-U(\vzeta_\eta(t))}=o_{\sP}(1),\qquad t_0>0.
\]

\subsection{Local characteristics and identification of the limiting SDE}
\label{sec:alpha-limiting-SDE}

We compute the conditional drift and covariance from \eqref{eq:zeta-reduced-increment-alpha} in Lemma~\ref{lem:zeta-reduced-increment-alpha}. All unadorned variables denote the original AGM coordinates. Let $\partial^j\Psi_k:=\partial^j\Psi(\vtheta_k,\vv_k)$ and $\vz_k:=\nabla\ell_k(\vtheta_k)-\nabla\cL(\vtheta_k)$. To remove the accumulated error, let
\begin{equation}
\label{eq:clean-process-definition-alpha}
    \mathcal R_{\eta,n} := \sum_{k=0}^{n-1}\Delta\mathcal E^\zeta_{\eta,k+1},
    \quad \widetilde\vzeta_n := \vzeta_n-\mathcal R_{\eta,n},
    \quad \widetilde\vzeta_\eta(t):=\widetilde\vzeta_{N_\eta(t\wedge\tau_\eta)}.
\end{equation}
Recall that \eqref{eq:zeta-reduced-error-alpha} gives
\begin{equation}
\label{eq:clean-process-close-alpha}
    \sup_{n\le N_\eta(\tau_\eta)}\norm{\widetilde\vzeta_n-\vzeta_n}
    =\sup_{n\le N_\eta(\tau_\eta)}\norm{\mathcal R_{\eta,n}}=o_{\sP}(1).
\end{equation}

Let $\cU_\Psi$ be the neighborhood of the working zone on which Lemma~\ref{lem:smooth-adaptive-projection-alpha} supplies the $C^4$ flow projection. On this neighborhood, write $\mS_\vv:=S(\vv)$ and define
\begin{equation}
\label{eq:a-zeta-v-alpha}
    \mathfrak a(\vtheta,\vv):=\partial_\vtheta\Psi(\vtheta,\vv)\mS_\vv\mSigma(\vtheta)\mS_\vv\partial_\vtheta\Psi(\vtheta,\vv)^\T,
\end{equation}
\begin{equation}
\label{eq:b-zeta-v-alpha}
    \mathfrak b(\vtheta,\vv):=\tfrac12\partial^2_{\vtheta\vtheta}\Psi(\vtheta,\vv)[\mS_\vv\mSigma(\vtheta)\mS_\vv].
\end{equation}
Choose a smooth function with compact support in $\cU_\Psi$, vanishing near $\{\vtheta_{\mathrm{null}}\}\times\R^D$, that equals one on a neighborhood of the closed working zone. Multiply the two coefficients by this function and set them to zero outside $\cU_\Psi$. We keep the same symbols for these global $C^2$ extensions. Also extend $U$ to a smooth function of compact support on $\R^d$ agreeing with $V(\mSigma)$ near $\Gamma\cup\{\vtheta_{\mathrm{null}}\}$. Define, for every $\vx\in\R^d$,
\begin{equation}
\label{eq:a-star-b-star-alpha}
    \mathfrak a_*(\vx):=\mathfrak a(\vx,U(\vx)),\qquad \mathfrak b_*(\vx):=\mathfrak b(\vx,U(\vx)).
\end{equation}
All four coefficients are bounded and globally Lipschitz. These extensions allow evaluation at $\widetilde\vzeta_k$, which need not lie in the working zone. On $\Gamma$ their values are still given by \eqref{eq:a-zeta-v-alpha}--\eqref{eq:a-star-b-star-alpha}.

\begin{lemma}[Coefficient replacement]
\label{lem:coefficient-replacement-alpha}
Under condition \eqref{eq:v-initial-matched-alpha},
\begin{equation}
\label{eq:a-coeff-replacement-alpha}
    \int_0^{\tau_\eta} \norm{\mathfrak a(\widetilde\vzeta_\eta(s),\vv_\eta(s)) - \mathfrak a_*(\widetilde\vzeta_\eta(s))}\dd s = o_{\sP}(1),
\end{equation}
and
\begin{equation}
\label{eq:b-coeff-replacement-alpha}
    \int_0^{\tau_\eta}\norm{\mathfrak b(\widetilde\vzeta_\eta(s),\vv_\eta(s)) - \mathfrak b_*(\widetilde\vzeta_\eta(s))}\dd s = o_{\sP}(1).
\end{equation}
\end{lemma}

\begin{proof}
Equations \eqref{eq:v-fast-tracking-stopped-alpha} and \eqref{eq:clean-process-close-alpha}, together with $\norm{U(\vx)-U(\vy)}\le C\norm{\vx-\vy}$, give
\[
\sup_{s\le\tau_\eta}\norm{\vv_\eta(s)-U(\widetilde\vzeta_\eta(s))}
\le\sup_{s\le\tau_\eta}\norm{\vv_\eta(s)-U(\vzeta_\eta(s))}+C\sup_{s\le\tau_\eta}\norm{\widetilde\vzeta_\eta(s)-\vzeta_\eta(s)}=o_{\sP}(1).
\]
For either coefficient $\mathfrak c\in\{\mathfrak a,\mathfrak b\}$, boundedness and the Lipschitz bound imply
\[
\int_0^{\tau_\eta}\norm{\mathfrak c(\widetilde\vzeta_\eta(s),\vv_\eta(s))-\mathfrak c(\widetilde\vzeta_\eta(s),U(\widetilde\vzeta_\eta(s)))}\dd s
\le CT\left(1\wedge\sup_{s\le\tau_\eta}\norm{\vv_\eta(s)-U(\widetilde\vzeta_\eta(s))}\right)=o_{\sP}(1).
\]
This proves \eqref{eq:a-coeff-replacement-alpha} and \eqref{eq:b-coeff-replacement-alpha}. Their left sides are bounded by $CT$, so convergence in probability also implies convergence in $L^1$.
\end{proof}

Recall from \eqref{eq:zeta-reduced-increment-alpha} that
\[
\Delta\mathcal M^\zeta_{\eta,k+1} = \partial_\vtheta\Psi_k[-\eta S(\vv_k)\vz_k],
\]
\[
\mathcal Q^\zeta_{\eta,k+1} = \frac12\partial^2_{\vtheta\vtheta}\Psi_k[-\eta S(\vv_k)(\nabla\cL(\vtheta_k)+\vz_k), -\eta S(\vv_k)(\nabla\cL(\vtheta_k)+\vz_k)],
\]
and hence
\begin{equation}
\label{eq:clean-increment-alpha}
    \Delta\widetilde\vzeta_{k+1} = \Delta\mathcal M^\zeta_{\eta,k+1} + \mathcal Q^\zeta_{\eta,k+1}.
\end{equation}
Define
\begin{equation}
\label{eq:clean-martingale-increment-alpha}
    b_{\eta,k}:=\E_k[\mathcal Q^\zeta_{\eta,k+1}], \qquad \Delta M_{\eta,k+1} := \Delta\mathcal M^\zeta_{\eta,k+1} + \mathcal Q^\zeta_{\eta,k+1} - b_{\eta,k}.
\end{equation}
The identities $\E_k\vz_k=\vzero$ and $\E_k\mathcal Q^\zeta_{\eta,k+1}=b_{\eta,k}$ give $\E_k\Delta M_{\eta,k+1}=\vzero$. Assumption~\ref{amp:gradient-bound} and the derivative bounds in Lemma~\ref{lem:smooth-adaptive-projection-alpha} give
\begin{equation}
\label{eq:clean-increment-bounds-alpha}
    \norm{b_{\eta,k}}\le C\eta^2, \qquad \norm{\Delta M_{\eta,k+1}}\le C\eta,\qquad k<N_\eta(\tau_\eta).
\end{equation}

\begin{lemma}[Convergence of the local characteristics]
\label{lem:local-characteristics-alpha}
Uniformly for $n\le N_\eta(\tau_\eta)$,
\begin{align}
\label{eq:drift-characteristic-alpha}
    \sum_{k=0}^{n-1}b_{\eta,k} - \sum_{k=0}^{n-1}\eta^2 \mathfrak b(\widetilde\vzeta_k,\vv_k) & = o_{\sP}(1), \\
\label{eq:qv-characteristic-alpha}
    \sum_{k=0}^{n-1}\E_k[\Delta M_{\eta,k+1}\Delta M_{\eta,k+1}^\T] - \sum_{k=0}^{n-1}\eta^2 \mathfrak a(\widetilde\vzeta_k,\vv_k) & = o_{\sP}(1).
\end{align}
In fact, the sums of the norms of the corresponding one-step errors converge to zero in probability.  Moreover,
\[
    \sum_{k<N_\eta(\tau_\eta)} \E_k\norm{\Delta M_{\eta,k+1}}^3 =\cO(\eta).
\]
\end{lemma}

\begin{proof}
Since $\xi_k$ is independent of $\cF_k$ and $\vtheta_k$ is $\cF_k$ measurable, we have $\E_k\vz_k=\vzero$ and $\E_k[\vz_k\vz_k^\T]=\mSigma(\vtheta_k)$. Expanding $\E_k[(\nabla\cL(\vtheta_k)+\vz_k)(\nabla\cL(\vtheta_k)+\vz_k)^\T]$ and using these two identities in \eqref{eq:clean-martingale-increment-alpha} gives
\begin{equation*}
    b_{\eta,k} = \frac{\eta^2}{2} \partial^2_{\vtheta\vtheta}\Psi_k
    \bigl[S(\vv_k)\{\nabla\cL(\vtheta_k)\nabla\cL(\vtheta_k)^\T + \mSigma(\vtheta_k)\}S(\vv_k)\bigr].
\end{equation*}
Because $\nabla\cL(\vzeta_k)=\vzero$ and $\vr_k=\vtheta_k-\vzeta_k$, Assumption~\ref{amp:basic} gives $\norm{\nabla\cL(\vtheta_k)}\le\rho\norm{\vr_k}$. Equations \eqref{eq:alpha-clock-sums} and \eqref{eq:A-integral-r-alpha} therefore imply
\begin{equation*}
\sum_{k<N_\eta(\tau_\eta)}\eta^2\norm{\nabla\cL(\vtheta_k)}^2\le\rho^2\eta\int_0^{\tau_\eta}\norm{\vr_\eta(s-)}^2\dd A_\eta(s)=\cO_{\sP}(\eta)=o_{\sP}(1).
\end{equation*}
Since $\vtheta_k=\vzeta_k+\vr_k$, the global Lipschitz bound for $\mathfrak b$ gives
\[
\begin{aligned}
\sum_{k<N_\eta(\tau_\eta)}\norm{b_{\eta,k}-\eta^2\mathfrak b(\widetilde\vzeta_k,\vv_k)}
&\le C\sum_{k<N_\eta(\tau_\eta)}\eta^2\norm{\nabla\cL(\vtheta_k)}^2
+C\sum_{k<N_\eta(\tau_\eta)}\eta^2\bigl(\norm{\vr_k}+\norm{\widetilde\vzeta_k-\vzeta_k}\bigr)\\
&\le o_{\sP}(1)+CT\left(\sup_{k\le N_\eta(\tau_\eta)}\norm{\vr_k}+\sup_{k\le N_\eta(\tau_\eta)}\norm{\widetilde\vzeta_k-\vzeta_k}\right)=o_{\sP}(1).
\end{aligned}
\]
Here the two suprema tend to zero by \eqref{eq:sup-dist-to-Gamma-alpha}, \eqref{eq:r-dist-equivalent-alpha}, and \eqref{eq:clean-process-close-alpha}, which proves \eqref{eq:drift-characteristic-alpha}.

Let $\mG_k:=\partial_\vtheta\Psi_kS(\vv_k)$ and let $\vq_{\eta,k+1}:=\mathcal Q^\zeta_{\eta,k+1}-b_{\eta,k}$. By \eqref{eq:clean-martingale-increment-alpha}, we have $\E_k[\vq_{\eta,k+1}]=\vzero$. Moreover, the boundedness of the noisy gradients and the second derivatives of $\Psi$ on the stopped working zone gives $\norm{\vq_{\eta,k+1}}\le C\eta^2$.
Since $\Delta\mathcal M^\zeta_{\eta,k+1}=-\eta\mG_k\vz_k$, the martingale increment can be written as
\[
    \Delta M_{\eta,k+1}=-\eta\mG_k\vz_k+\vq_{\eta,k+1}.
\]
Expanding its conditional second moment yields
\begin{align*}
    \E_k[\Delta M_{\eta,k+1}\Delta M_{\eta,k+1}^\T]
    &=\eta^2\mG_k\E_k[\vz_k\vz_k^\T]\mG_k^\T -\eta\mG_k\E_k[\vz_k\vq_{\eta,k+1}^\T] \\
    &\quad -\eta\E_k[\vq_{\eta,k+1}\vz_k^\T]\mG_k^\T
    +\E_k[\vq_{\eta,k+1}\vq_{\eta,k+1}^\T].
\end{align*}
The identity $\E_k[\vz_k\vz_k^\T]=\mSigma(\vtheta_k)$ and the bounds $\norm{\vz_k}\le2R$ and $\norm{\vq_{\eta,k+1}}\le C\eta^2$ give
\[
    \norm{\E_k[\vz_k\vq_{\eta,k+1}^\T]}+\norm{\E_k[\vq_{\eta,k+1}\vz_k^\T]}\le C\eta^2,
    \qquad \norm{\E_k[\vq_{\eta,k+1}\vq_{\eta,k+1}^\T]}\le C\eta^4.
\]
Therefore, uniformly for $k<N_\eta(\tau_\eta)$,
\[
    \E_k[\Delta M_{\eta,k+1}\Delta M_{\eta,k+1}^\T]
    =\eta^2\mG_k\mSigma(\vtheta_k)\mG_k^\T+\cO(\eta^3).
\]
The sum of the $\cO(\eta^3)$ terms is $\cO(\eta)$. Replacing $\vtheta_k$ by $\widetilde\vzeta_k$ in the remaining term has total error bounded by
\[
    C\sum_{k<N_\eta(\tau_\eta)}\eta^2 \bigl(\norm{\vr_k}+\norm{\widetilde\vzeta_k-\vzeta_k}\bigr) = o_{\sP}(1).
\]
This proves \eqref{eq:qv-characteristic-alpha}.  Finally, $\E_k\norm{\Delta M_{\eta,k+1}}^3\le C\eta^3$, and there are $\cO(\eta^{-2})$ stopped steps, which proves the third-moment assertion.
\end{proof}

\subsubsection{Martingale problem and identification of the limiting SDE}
\label{sec:alpha-martingale-problem}

We now identify the weak limit of the projected process. In this subsection it is important to distinguish the stopped projected process from the process $\widetilde\vzeta_\eta$. Following Definition~\ref{def:slow-interpolation-projected-coordinates}, let
\[
    \vzeta_\eta^\tau(t):=\vzeta_\eta(t\wedge\tau_\eta)=\Psi\bigl(\vtheta_\eta(t\wedge\tau_\eta),\vv_\eta(t\wedge\tau_\eta)\bigr),\qquad 0\le t\le T,
\]
be the original-coordinate projected interpolation, stopped and then held constant at $\tau_\eta$. For $\widetilde\vzeta_\eta$ from \eqref{eq:clean-process-definition-alpha}, equation~\eqref{eq:clean-process-close-alpha} gives
\begin{equation}
\label{eq:clean-projected-close-alpha}
    \sup_{0\le t\le T}\norm{\widetilde\vzeta_\eta(t)-\vzeta_\eta^\tau(t)} = o_{\sP}(1).
\end{equation}
The semimartingale calculation is performed for $\widetilde\vzeta_\eta$, and all path-space conclusions are then transferred to $\vzeta_\eta^\tau$ using \eqref{eq:clean-projected-close-alpha}.

For $f\in C^3(\Gamma)$, choose a $C^3$ extension to a neighborhood of $\Gamma$ and multiply it by a smooth function of compact support equal to one near $\Gamma$. The resulting global extension, still denoted by $f$, and its derivatives through order three are bounded.  Define
\begin{equation}
\label{eq:two-variable-generator-alpha}
    \mathcal A f(\vzeta,\vv) := \nabla f(\vzeta)^\T\mathfrak b(\vzeta,\vv) + \frac12\Tr\left(\mathfrak a(\vzeta,\vv)\nabla^2f(\vzeta)\right),
\end{equation}
and the limiting generator
\begin{equation*}
    \mathcal A_*f(\vzeta) := \mathcal A f(\vzeta,U(\vzeta)).
\end{equation*}
The definition on $\Gamma$ does not depend on the chosen extension. Indeed, if $h$ is the difference of two extensions, then $h\circ\Psi(\cdot,\vv)=0$. The second derivative chain rule gives, at $(\vzeta,\vv)$ with $\vzeta\in\Gamma$,
\[
0=\tfrac12\partial_\vtheta^2(h\circ\Psi)(\vzeta,\vv)[\mS_\vv\mSigma(\vzeta)\mS_\vv]
=\partial h(\vzeta)\mathfrak b(\vzeta,\vv)+\tfrac12\partial^2h(\vzeta)[\mathfrak a(\vzeta,\vv)]=\mathcal A h(\vzeta,\vv).
\]
Taking $\vv=U(\vzeta)$ yields $\mathcal A_*h=0$.

\begin{lemma}[One-step martingale decomposition]
\label{lem:one-step-martingale-alpha}
Let $n\le N_\eta(\tau_\eta)$, with $b_{\eta,k}$ and $\Delta M_{\eta,k+1}$ as in \eqref{eq:clean-martingale-increment-alpha}. There is a martingale $\mathcal N^f_{\eta,n}$ such that
\begin{equation*}
    f(\widetilde\vzeta_n)-f(\widetilde\vzeta_0) = \mathcal N^f_{\eta,n} + \sum_{k=0}^{n-1}\eta^2\mathcal A f(\widetilde\vzeta_k,\vv_k) + \rho^f_{\eta,n},
\end{equation*}
where $\sup_{n\le N_\eta(\tau_\eta)}|\rho^f_{\eta,n}| = o_{\sP}(1)$. Moreover,
\begin{equation}
\label{eq:test-function-remainder-L1-alpha}
    \E\left[\sup_{n\le N_\eta(\tau_\eta)}|\rho^f_{\eta,n}|\right] = o(1).
\end{equation}
\end{lemma}

\begin{proof}
Let $C_{\eta,k} := \E_k[\Delta M_{\eta,k+1}\Delta M_{\eta,k+1}^\T]$. Equations \eqref{eq:clean-increment-alpha} and \eqref{eq:clean-martingale-increment-alpha} give $\Delta\widetilde\vzeta_{k+1} = \Delta M_{\eta,k+1}+b_{\eta,k}$. Taylor expansion of $f$ over one step gives
\[
    f(\widetilde\vzeta_{k+1})-f(\widetilde\vzeta_k)
    = \nabla f(\widetilde\vzeta_k)^\T\Delta M_{\eta,k+1} + \nabla f(\widetilde\vzeta_k)^\T b_{\eta,k}
    + \frac12 \Delta M_{\eta,k+1}^\T\nabla^2f(\widetilde\vzeta_k) \Delta M_{\eta,k+1} + r^f_{\eta,k+1}.
\]
The terms involving $b_{\eta,k}$ in the quadratic part are included in $r^f_{\eta,k+1}$. Bounded derivatives of $f$ and \eqref{eq:clean-increment-bounds-alpha} give $|r^f_{\eta,k+1}|\le C(\norm{\Delta M_{\eta,k+1}}^3+\norm{b_{\eta,k}}\norm{\Delta M_{\eta,k+1}}+\norm{b_{\eta,k}}^2)\le C\eta^3$, so
\[
    \sum_{k<N_\eta(\tau_\eta)} |r^f_{\eta,k+1}| \le C N_\eta(\tau_\eta)\eta^3 = \cO(\eta).
\]
Define
\begin{align*}
    \Delta\mathcal N^f_{\eta,k+1} := \nabla f(\widetilde\vzeta_k)^\T \Delta M_{\eta,k+1}
    + \frac12\left\{\Delta M_{\eta,k+1}^\T\nabla^2f(\widetilde\vzeta_k)\Delta M_{\eta,k+1} - \Tr\bigl(C_{\eta,k}\nabla^2f(\widetilde\vzeta_k)\bigr)\right\}.
\end{align*}
Because $\widetilde\vzeta_k$ is $\cF_k$ measurable, the conditional expectation of this increment is zero. The remainder after summation is
\[
\begin{aligned}
\rho^f_{\eta,n}:={}&\sum_{k<n}\partial f(\widetilde\vzeta_k)\bigl(b_{\eta,k}-\eta^2\mathfrak b(\widetilde\vzeta_k,\vv_k)\bigr)\\
&+\tfrac12\sum_{k<n}\partial^2 f(\widetilde\vzeta_k)[C_{\eta,k}-\eta^2\mathfrak a(\widetilde\vzeta_k,\vv_k)]+\sum_{k<n}r^f_{\eta,k+1}.
\end{aligned}
\]
Lemma~\ref{lem:local-characteristics-alpha} and bounded derivatives of $f$ show that $\sup_n|\rho^f_{\eta,n}|=o_{\sP}(1)$. To justify convergence in expectation, use the deterministic bounds
\[
\norm{b_{\eta,k}}+\norm{C_{\eta,k}}\le C\eta^2,\qquad
\norm{\mathfrak a}+\norm{\mathfrak b}\le C,\qquad
\sup_{n\le N_\eta(\tau_\eta)}|\rho^f_{\eta,n}|\le C_{f,T}.
\]
For every $\varepsilon>0$,
\[
\E\sup_{n\le N_\eta(\tau_\eta)}|\rho^f_{\eta,n}|
\le\varepsilon+C_{f,T}\sP\left(\sup_{n\le N_\eta(\tau_\eta)}|\rho^f_{\eta,n}|>\varepsilon\right).
\]
Let $\eta\to0$ and then $\varepsilon\downarrow0$ proves the assetion.
\end{proof}

\begin{lemma}[Asymptotic martingale problem]
\label{lem:asymptotic-martingale-problem-alpha}
Under condition \eqref{eq:v-initial-matched-alpha}, for every $f\in C^3(\Gamma)$, let
\[
    \mathcal M^f_\eta(t) := f(\vzeta_\eta^\tau(t)) - f(\vzeta_\eta^\tau(0)) - \int_0^{t\wedge\tau_\eta}\mathcal A_*f(\vzeta_\eta^\tau(s))\dd s, \qquad t\in[0,T].
\]
For every $0\le s<t\le T$, every $0\le t_1<\cdots<t_q\le s$, and every bounded continuous $g:(\R^d)^q\to\R$,
\begin{equation}
\label{eq:asymptotic-martingale-test-alpha}
    \E\left[\bigl(\mathcal M^f_\eta(t)-\mathcal M^f_\eta(s)\bigr)g\bigl(\vzeta_\eta^\tau(t_1), \ldots, \vzeta_\eta^\tau(t_q)\bigr)\right] = o(1).
\end{equation}
\end{lemma}

\begin{proof}
Set $n_r:=N_\eta(r\wedge\tau_\eta)$. Since the interpolations are constant on each interval $[k\eta^2,(k+1)\eta^2)$, boundedness of $\mathcal A f$ gives
\begin{equation}
\label{eq:generator-sum-integral-alpha}
\left|\sum_{k=n_s}^{n_t-1}\eta^2\mathcal A f(\widetilde\vzeta_k,\vv_k)-\int_{s\wedge\tau_\eta}^{t\wedge\tau_\eta}\mathcal A f(\widetilde\vzeta_\eta(u),\vv_\eta(u))\dd u\right|\le2\eta^2\norm{\mathcal A f}_\infty.
\end{equation}
Equations \eqref{eq:a-coeff-replacement-alpha}, \eqref{eq:b-coeff-replacement-alpha}, and \eqref{eq:clean-projected-close-alpha}, applied to the generator in \eqref{eq:two-variable-generator-alpha}, give
\begin{equation}
\label{eq:generator-replacement-alpha}
    \int_{s\wedge\tau_\eta}^{t\wedge\tau_\eta}\left|\mathcal A f(\widetilde\vzeta_\eta(u),\vv_\eta(u)) - \mathcal A_*f(\vzeta_\eta^\tau(u))\right|\dd u = o_{\sP}(1).
\end{equation}
The integrand is bounded, so this convergence also holds in $L^1$. Likewise, \eqref{eq:clean-projected-close-alpha} and the bounded derivatives of $f$ allow $\widetilde\vzeta_\eta$ to be replaced by $\vzeta_\eta^\tau$ in the endpoint terms. Set
\[
    G_\eta:=g\bigl(\vzeta_\eta^\tau(t_1),\ldots,\vzeta_\eta^\tau(t_q)\bigr).
\]
Lemma~\ref{lem:one-step-martingale-alpha} implies
\[
    f(\widetilde\vzeta_{n_t})-f(\widetilde\vzeta_{n_s})
    =\mathcal N^f_{\eta,n_t}-\mathcal N^f_{\eta,n_s}
    +\sum_{k=n_s}^{n_t-1}\eta^2\mathcal A f(\widetilde\vzeta_k,\vv_k)
    +\rho^f_{\eta,n_t}-\rho^f_{\eta,n_s}.
\]
Consequently,
\[
    \mathcal M^f_\eta(t)-\mathcal M^f_\eta(s)
    =\mathcal N^f_{\eta,n_t}-\mathcal N^f_{\eta,n_s}+\varepsilon^f_{\eta;s,t},
\]
where
\begin{align*}
    \varepsilon^f_{\eta;s,t}
    &:={}
    \bigl[f(\vzeta_\eta^\tau(t))-f(\widetilde\vzeta_{n_t})\bigr]
    -\bigl[f(\vzeta_\eta^\tau(s))-f(\widetilde\vzeta_{n_s})\bigr]
    +\rho^f_{\eta,n_t}-\rho^f_{\eta,n_s} \\
    &\quad+
    \sum_{k=n_s}^{n_t-1}\eta^2\mathcal A f(\widetilde\vzeta_k,\vv_k)
    -\int_{s\wedge\tau_\eta}^{t\wedge\tau_\eta}\mathcal A_*f(\vzeta_\eta^\tau(u))\dd u.
\end{align*}
Equations \eqref{eq:clean-projected-close-alpha}, \eqref{eq:test-function-remainder-L1-alpha}, \eqref{eq:generator-replacement-alpha}, and \eqref{eq:generator-sum-integral-alpha} give
\begin{align*}
    \E|\varepsilon^f_{\eta;s,t}|
    &\le C\E\left[1\wedge\sup_{0\le r\le T}\norm{\widetilde\vzeta_\eta(r)-\vzeta_\eta^\tau(r)}\right]
    +2\E\left[\sup_{n\le N_\eta(\tau_\eta)}|\rho^f_{\eta,n}|\right] \\
    &\quad+\E\int_{s\wedge\tau_\eta}^{t\wedge\tau_\eta}
    \left|\mathcal A f(\widetilde\vzeta_\eta(u),\vv_\eta(u))
    -\mathcal A_*f(\vzeta_\eta^\tau(u))\right|\dd u+C\eta^2=o(1).
\end{align*}
Since $t_q\le s$, $G_\eta$ is $\mathcal F_{n_s}$-measurable. Optional sampling for the discrete martingale $\mathcal N^f_{\eta,n}$ therefore yields
\[
    \E\left[(\mathcal N^f_{\eta,n_t}-\mathcal N^f_{\eta,n_s})G_\eta\right]=0.
\]
It follows that
\[
    \left|\E\left[(\mathcal M^f_\eta(t)-\mathcal M^f_\eta(s))G_\eta\right]\right|
    \le\norm{g}_\infty\E|\varepsilon^f_{\eta;s,t}|=o(1),
\]
which proves \eqref{eq:asymptotic-martingale-test-alpha}.
\end{proof}

\begin{lemma}[Tightness of the projected process]
\label{lem:zeta-tightness-alpha}
The sequence $\{\vzeta_\eta^\tau\}_\eta$ is tight in $D([0,T],\Gamma)$, and every limit point has continuous paths.
\end{lemma}

\begin{proof}
We first prove tightness of $\widetilde\vzeta_\eta$ in $D([0,T],\R^d)$ and continuity of every limit. Equations \eqref{eq:clean-increment-alpha} and \eqref{eq:clean-martingale-increment-alpha} give
\[
    \widetilde\vzeta_n-\widetilde\vzeta_0 = \sum_{k=0}^{n-1}\Delta M_{\eta,k+1} + \sum_{k=0}^{n-1}b_{\eta,k}.
\]
Let $\kappa_\eta\le\ell_\eta\le N_\eta(\tau_\eta)$ be bounded grid-valued stopping times such that $(\ell_\eta-\kappa_\eta)\eta^2\le\delta+\eta^2$. The bound on $b_{\eta,k}$ in \eqref{eq:clean-increment-bounds-alpha} gives
\[
    \bignorm{\sum_{k=\kappa_\eta}^{\ell_\eta-1}b_{\eta,k}} \le C(\delta+\eta^2).
\]
For $j<k$, conditioning on $\cF_k$ gives $\E[\mathbf1_{\{\kappa_\eta\le j<k<\ell_\eta\}}\langle\Delta M_{\eta,j+1},\Delta M_{\eta,k+1}\rangle]=0$. Thus \eqref{eq:clean-increment-bounds-alpha} implies
\[
\begin{aligned}
\E\left\|\sum_{k=\kappa_\eta}^{\ell_\eta-1}\Delta M_{\eta,k+1}\right\|^2&=\E\sum_{k=\kappa_\eta}^{\ell_\eta-1}\E_k\norm{\Delta M_{\eta,k+1}}^2\\
&\le C\eta^2\E(\ell_\eta-\kappa_\eta)\le C(\delta+\eta^2).
\end{aligned}
\]
Fix $\varepsilon>0$. For all sufficiently small $\delta$ and $\eta$, the drift bound is at most $\varepsilon/2$, and Chebyshev's inequality gives
\[
\begin{aligned}
    \sP\left(\norm{\widetilde\vzeta_{\ell_\eta}-\widetilde\vzeta_{\kappa_\eta}}>\varepsilon\right)
    &\le \sP\left(\bignorm{\sum_{k=\kappa_\eta}^{\ell_\eta-1}\Delta M_{\eta,k+1}}>\frac{\varepsilon}{2}\right) \\
    &\le \frac{4}{\varepsilon^2}\E\left[\bignorm{\sum_{k=\kappa_\eta}^{\ell_\eta-1}\Delta M_{\eta,k+1}}^2\right] \\
    &\le \frac{C}{\varepsilon^2}(\delta+\eta^2).
\end{aligned}
\]
Therefore
\[
    \lim_{\delta\downarrow0}\limsup_{\eta\to0}\sup_{\substack{\kappa_\eta\le\ell_\eta\le N_\eta(\tau_\eta)\\(\ell_\eta-\kappa_\eta)\eta^2\le\delta+\eta^2}}
    \sP\left(\norm{\widetilde\vzeta_{\ell_\eta}-\widetilde\vzeta_{\kappa_\eta}}>\varepsilon\right)=0,
\]
which is the stopping-time modulus condition in Theorem~\ref{thm:aldous-tightness-criterion}. Also,
\[
    \sup_{k<N_\eta(\tau_\eta)} \norm{\Delta\widetilde\vzeta_{k+1}} \le C\eta\to0.
\]
For every $R>0$, equation~\eqref{eq:clean-projected-close-alpha} gives
\[
\sP\left(\sup_{t\le T}\operatorname{dist}(\widetilde\vzeta_\eta(t),\Gamma)>R\right)\le\sP\left(\sup_{t\le T}\norm{\widetilde\vzeta_\eta(t)-\vzeta_\eta^\tau(t)}>R\right)\to0.
\]
The set $\{\vx:\operatorname{dist}(\vx,\Gamma)\le R\}$ is compact. Theorem~\ref{thm:aldous-tightness-criterion} therefore gives tightness and continuous limits for $\widetilde\vzeta_\eta$.

Finally, \eqref{eq:clean-projected-close-alpha} transfers $C$-tightness to $\vzeta_\eta^\tau$. Since $\vzeta_\eta^\tau$ takes values in the compact manifold $\Gamma$, this is tightness in $D([0,T],\Gamma)$, and all limit points are continuous. Corollary~\ref{cor:vanishing-exit-probability-alpha} transfers the same conclusion to the unstopped projected interpolation.
\end{proof}

\begin{proposition}[Identification of the limit]
\label{prop:identify-limit-alpha}
Consider the restart satisfying \eqref{eq:alpha-restarted-initial-state} and suppose
\[
\operatorname{Law}(\vzeta_\eta^\tau(0))\Rightarrow\mu,\qquad \mu(\Gamma)=1,
\]
where $\operatorname{Law}(X)(A):=\sP(X\in A)$ for a random variable $X$ and a measurable set $A$. Then every subsequential limit solves the $\cA_*$ martingale problem with initial distribution $\mu$, and hence is a weak solution of \eqref{eq:AGMs-SDE}.
\end{proposition}

\begin{proof}
The event $E_\eta$ in \eqref{eq:alpha-initial-event} satisfies $\sP(E_\eta^c)=o(1)$. For every bounded random variable $Y$,
\[
|\E[Y\mid E_\eta]-\E Y|\le2\norm{Y}_\infty\sP(E_\eta^c)=o(1).
\]
Thus conditioning on $E_\eta$ preserves bounded expectation limits and the limiting initial distribution. Lemma~\ref{lem:zeta-tightness-alpha} gives, along a subsequence,
\[
\vzeta_\eta^\tau\Rightarrow\vzeta,\qquad \vzeta\in C([0,T],\Gamma),\qquad \operatorname{Law}(\vzeta(0))=\mu.
\]
For $f\in C^3(\Gamma)$, Corollary~\ref{cor:vanishing-exit-probability-alpha} gives
\[
\E\left|\int_{t\wedge\tau_\eta}^t\cA_*f(\vzeta_\eta^\tau(u))\dd u\right|
\le T\norm{\cA_*f}_\infty\sP(\tau_\eta<T)=o(1).
\]
Thus Lemma~\ref{lem:asymptotic-martingale-problem-alpha} and continuity of the limiting paths imply, with
\[
\mathcal M^f(t):=f(\vzeta(t))-f(\vzeta(0))-\int_0^t\cA_*f(\vzeta(u))\dd u,
\]
that, for $0\le t_1<\cdots<t_q\le s<t\le T$ and bounded continuous $g$,
\[
\E\left[(\mathcal M^f(t)-\mathcal M^f(s))g(\vzeta(t_1),\ldots,\vzeta(t_q))\right]=0.
\]
Boundedness of $f$, $\cA_*f$, and $g$ justifies passage to expectations. A monotone class argument extends this identity from continuous functions of finitely many past values to every bounded random variable measurable with respect to the past of $\vzeta$. Writing $\cF_s^\vzeta:=\sigma(\vzeta(u):0\le u\le s)$, this gives $\E[\mathcal M^f(t)\mid\cF_s^\vzeta]=\mathcal M^f(s)$, so $\mathcal M^f$ is a martingale. In particular, applying the martingale identity to $f(\vx)=x_i$ and $f(\vx)=x_ix_j$ on $\Gamma$ gives
\begin{equation}
\label{eq:limiting-martingale-covariance-alpha}
\vn(t):=\vzeta(t)-\vzeta(0)-\int_0^t\mathfrak b_*(\vzeta(s))\dd s,\qquad
[\vn]_t=\int_0^t\mathfrak a_*(\vzeta(s))\dd s.
\end{equation}
Define $\mA_*(\vzeta):=\partial_\vtheta\Psi(\vzeta,U(\vzeta))\mS_*(\vzeta)\mSigma^{1/2}(\vzeta)$. Then $\mathfrak a_*=\mA_*\mA_*^\T$ on $\Gamma$. Apply the martingale representation in Lemma~\ref{lem:one-scheme-generator-uniqueness}, with \eqref{eq:limiting-martingale-covariance-alpha} replacing \eqref{eq:one-scheme-martingale-covariation}. On an enlarged probability space if necessary, it gives
\[
\vn(t)=\int_0^t\mA_*(\vzeta(s))\dd\vW_s,\qquad
\vzeta(t)=\vzeta(0)+\int_0^t\mathfrak b_*(\vzeta(s))\dd s+\int_0^t\mA_*(\vzeta(s))\dd\vW_s.
\]
\end{proof}

\subsection{Completion of the proof of the main theorem}
\label{sec:alpha-completion}

\begin{proof}[Proof of \cref{thm:weak-approximation-prelim}]
Use the restart at $K_0$ in \eqref{eq:alpha-restarted-initial-state}. Equations \eqref{eq:burn-in-distance-alpha} and \eqref{eq:burn-in-v-matching-alpha} give
\[
\operatorname{dist}(\vtheta_\eta(0),\Gamma)=o_{\sP}(1),\qquad
\vv_\eta(0)-U(\vzeta_\eta(0))=o_{\sP}(1).
\]
Write $\mA_*(\vzeta):=\partial_\vtheta\Psi(\vzeta,U(\vzeta))\mS_*(\vzeta)\mSigma^{1/2}(\vzeta)$. Assumption~\ref{amp:basic} and Lemma~\ref{lem:smooth-adaptive-projection-alpha} give bounded globally Lipschitz extensions of the coefficients $\mathfrak b_*$ and $\mA_*$ in \eqref{eq:AGMs-SDE}. To verify that its solution stays on $\Gamma$, take local coordinates $\chi=(\vu,\vw)$ with $\Gamma\cap O=\{\vx\in O:\vw(\vx)=0\}$. For fixed $\vv$, differentiating $\vw\circ\Psi(\cdot,\vv)=0$ once and twice, then setting $\vv=U(\vzeta)$ and using \eqref{eq:a-zeta-v-alpha}--\eqref{eq:a-star-b-star-alpha}, gives
\begin{equation}
\label{eq:alpha-normal-coefficient-identities}
\partial\vw(\vzeta)\mA_*(\vzeta)=0,\qquad
\partial\vw(\vzeta)\mathfrak b_*(\vzeta)+\tfrac12\partial^2\vw(\vzeta)[\mA_*(\vzeta)\mA_*(\vzeta)^\T]=0.
\end{equation}
The It\^o calculation in \eqref{eq:one-scheme-normal-coordinate-estimate} applies with \eqref{eq:alpha-normal-coefficient-identities}. If $\sigma$ is the exit time from the coordinate neighborhood, it gives
\[
\E\norm{\vw(\vzeta(t\wedge\sigma))}^2\le C\int_0^t\E\norm{\vw(\vzeta(s\wedge\sigma))}^2\dd s,
\qquad \vw(\vzeta(0))=0,
\]
Gronwall's inequality gives
\begin{equation}
\label{eq:alpha-normal-coordinate-zero}
0\le\E\norm{\vw(\vzeta(t\wedge\sigma))}^2\le e^{Ct}\E\norm{\vw(\vzeta(0))}^2=0.
\end{equation}
To extend this to $[0,T]$, use the coordinate neighborhoods $V_i\Subset O_i$ from Lemma~\ref{lem:one-scheme-generator-uniqueness}, with $\Gamma\subset\bigcup_iV_i$ and $\delta:=\min_i\operatorname{dist}(\overline V_i,O_i^c)>0$. After each exit from $O_i$, apply \eqref{eq:alpha-normal-coordinate-zero} in a neighborhood containing the new point. Each exit requires displacement at least $\delta$, so path continuity on $[0,T]$ permits only finitely many exits. Therefore
\[
\sP(\vzeta(t)\in\Gamma\text{ for every }t\in[0,T])=1.
\]
Global Lipschitz continuity gives pathwise uniqueness, and therefore uniqueness in law. Choose the extensions to vanish near $\vtheta_{\mathrm{null}}$, and take the value $U(\vtheta_{\mathrm{null}})=V(\mSigma(\vtheta_{\mathrm{null}}))$. Since $\mathfrak b_*(\vtheta_{\mathrm{null}})=\vzero$ and $\mA_*(\vtheta_{\mathrm{null}})=\mO$, the comparison solution then satisfies $\vzeta(t)=\vtheta_{\mathrm{null}}$ whenever $\vzeta(0)=\vtheta_{\mathrm{null}}$. Equation~\eqref{eq:alpha-initial-event} gives $\sP(\vzeta_\eta(0)=\vtheta_{\mathrm{null}})\le\sP(E_\eta^c)=o(1)$.

We will also use continuity with respect to the initial distribution. For two solutions driven by the same Brownian motion and starting at $\vx,\vy\in\Gamma$, equation~\eqref{eq:AGMs-SDE} gives
\[
\vzeta^\vx(t)-\vzeta^\vy(t)=\vx-\vy+\int_0^t[\mathfrak b_*(\vzeta^\vx(s))-\mathfrak b_*(\vzeta^\vy(s))]\dd s+\int_0^t[\mA_*(\vzeta^\vx(s))-\mA_*(\vzeta^\vy(s))]\dd\vW_s.
\]
Use $\norm{\va+\vb+\vc}^2\le3(\norm{\va}^2+\norm{\vb}^2+\norm{\vc}^2)$ and Doob's bound $\E\sup_{s\le t}\norm{M_s}^2\le4\E\norm{M_t}^2$. With a common Lipschitz constant $L$, this gives
\[
\E\sup_{s\le t}\norm{\vzeta^\vx(s)-\vzeta^\vy(s)}^2
\le3\norm{\vx-\vy}^2+(3T+12)L^2\int_0^t\E\sup_{r\le s}\norm{\vzeta^\vx(r)-\vzeta^\vy(r)}^2\dd s.
\]
Here $3T$ comes from Cauchy--Schwarz for the drift integral, and $12=3\cdot4$ uses Doob's constant $4$ for the martingale integral. Gronwall's inequality then gives
\begin{equation}
\label{eq:alpha-sde-initial-stability}
\E\sup_{s\le t}\norm{\vzeta^\vx(s)-\vzeta^\vy(s)}^2\le3e^{(3T+12)L^2t}\norm{\vx-\vy}^2.
\end{equation}
By \eqref{eq:alpha-sde-initial-stability}, for every bounded continuous function $H$ on $C([0,T],\R^d)$, $\vx\mapsto\E H(\vzeta^\vx)$ is bounded and continuous. Thus $\mu_n\Rightarrow\mu$ implies
\begin{equation}
\label{eq:alpha-sde-initial-law-continuity}
\E H(\vzeta^{\mu_n})=\int\E H(\vzeta^\vx)\mu_n(\dd\vx)
\to\int\E H(\vzeta^\vx)\mu(\dd\vx)=\E H(\vzeta^\mu).
\end{equation}

Since $\vzeta_\eta(0)\in\Gamma\cup\{\vtheta_{\mathrm{null}}\}$ and $\sP(\vzeta_\eta(0)=\vtheta_{\mathrm{null}})=o(1)$, compactness of $\Gamma$ gives, from every sequence $\eta_n\to0$, a subsequence such that
\begin{equation}
\label{eq:alpha-initial-law-subsequence}
\operatorname{Law}(\vzeta_{\eta_n}(0))\Rightarrow\mu,\qquad \mu(\Gamma)=1.
\end{equation}
Let $\vzeta^\mu$ solve \eqref{eq:AGMs-SDE} with initial distribution $\mu$ and set $\mX^\mu=(\vzeta^\mu,U(\vzeta^\mu))$. Lemma~\ref{lem:zeta-tightness-alpha}, Proposition~\ref{prop:identify-limit-alpha}, and uniqueness in law give
\[
\vzeta_{\eta_n}^\tau\Rightarrow\vzeta^\mu\quad\text{in }D([0,T],\Gamma).
\]
Corollary~\ref{cor:vanishing-exit-probability-alpha} and \eqref{eq:v-fast-tracking-stopped-alpha} give
\[
\sP(\tau_{\eta_n}<T)=o(1),\qquad
\sup_{0\le t\le T}\norm{\vv_{\eta_n}(t)-U(\vzeta_{\eta_n}(t))}=o_{\sP}(1).
\]
Since $\bar\mX_k=(\vzeta_k,\vv_k)$ in Theorem~\ref{thm:weak-approximation-prelim},
\begin{equation}
\label{eq:alpha-discrete-path-limit}
\bar\mX_{N_{\eta_n}(\cdot)}\Rightarrow\mX^\mu
\quad\text{in }D([0,T],\R^{d+D}).
\end{equation}
Take the comparison Brownian motion independent of the information at $K_0$. The comparison SDE has initial distribution $\operatorname{Law}(\vzeta_{\eta_n}(0))$. Equations \eqref{eq:alpha-sde-initial-law-continuity} and \eqref{eq:alpha-initial-law-subsequence} therefore give
\begin{equation}
\label{eq:alpha-comparison-path-limit}
\mX(\cdot)\Rightarrow\mX^\mu(\cdot)\quad\text{in }C([0,T],\R^{d+D}),
\end{equation}
where $\mX$ corresponds to $\eta_n$. Both processes lie in $(\Gamma\cup\{\vtheta_{\mathrm{null}}\})\times[0,R_1]^D$, so $g$ is bounded on their ranges.

If the claimed maximum does not tend to zero, there exist $\varepsilon>0$ and indices $0\le k_n\le K_{\eta_n}$ such that
\[
\left|\E[g(\bar\mX_{k_n})]-\E[g(\mX(k_n\eta_n^2))]\right|\ge\varepsilon.
\]
Pass to a further subsequence satisfying \eqref{eq:alpha-initial-law-subsequence} and $k_n\eta_n^2\to t\in[0,T]$. If $\vx_n\to\vx$ in the Skorokhod $J_1$ topology and $\vx$ is continuous, then $\sup_{s\le T}\norm{\vx_n(s)-\vx(s)}\to0$, so $\vx_n(k_n\eta_n^2)\to\vx(t)$. Applying this fact to \eqref{eq:alpha-discrete-path-limit} and \eqref{eq:alpha-comparison-path-limit}, and then using boundedness of $g$, gives
\[
\E[g(\bar\mX_{k_n})]\to\E[g(\mX^\mu(t))],\qquad
\E[g(\mX(k_n\eta_n^2))]\to\E[g(\mX^\mu(t))].
\]
This contradiction proves the approximation uniformly over the time grid.
\end{proof}

\section{Implicit bias under label noise}
\label{sec:label-noise-implicit-bias}

In this section, we present Adam’s implicit bias under the corresponding regimes and label noise conditions, following the label noise setting of \citet{li2025adam}.  All points on $\Gamma$ minimize the training loss, but they can have different curvatures and different noise statistics. Implicit bias describes how the remaining slow motion distinguishes between these minima. We first recall the definition of the \emph{label noise} condition in \citet{blanc2020implicit} and \citet{li2025adam}.

\paragraph{Label Noise Condition.} For all $\vtheta\in \Gamma$, the covariance matrix $\mSigma$ satisfies $\mSigma(\vtheta) = \tau \nabla^2\cL(\vtheta)$ for some constant $\tau>0$.

Let $\mH_{\vzeta}:= \nabla^2\cL(\vzeta)$ and
    \[
    \cR_{\epsilon,\tau}(\vzeta):=\begin{cases}
    \operatorname{tr}\!\left(\Diag(\mH_{\vzeta})^{1/2}-\frac{\epsilon}{\sqrt\tau}\log\!\left(\frac{\sqrt\tau}{\epsilon}\Diag(\mH_{\vzeta})^{1/2}+\mI\right)\right), &\epsilon>0,\\
    \operatorname{tr}\!\left(\Diag(\mH_{\vzeta})^{1/2}\right), &\epsilon = 0.
    \end{cases}
    \]
The quantity $\cR_{\epsilon,\tau}(\vzeta)$ measures a form of sharpness relevant to Adam’s diagonal preconditioner. For the case $\epsilon=0$, it sums the square roots of diagonal Hessian entries. 

For the Adam specialization used below, we let
\[
    V(\mM)=\diag(\mM), \qquad S(\vv)=\Diag\left(\frac{1}{\sqrt{\vv}+\epsilon\vone}\right), \qquad \epsilon\geq0,
\]
where $\diag(\mM)$ denotes the vector consisting of its diagonal entries for a square matrix $\mM$ and $\Diag(\mM):=\Diag(\diag(\mM))$ where $\Diag(\vv)$ denotes the diagonal matrix with $\vv$ on its diagonal for a vector $\vv$.

\subsection{The \texorpdfstring{$1$}{1}-scheme}
Assume that $1-\beta_2=c_\beta\eta$. The next definition collects the quantities needed to describe the joint effect of $(\vtheta, \vv)$.

\begin{definition}
\label{def:one-scheme-implicit-bias-preliminaries}
For every $\vzeta\in\Gamma$, define
\[
\mJ_\vzeta:=\partial_\vtheta\pi(\iota(\vzeta))=\lim_{s\to\infty}\exp\left(-s\mS_*(\vzeta)\mH_\vzeta\right)
\]
and
\[
    \mM_\vzeta:=\E_{\xi\sim\cS}\left[\nabla\ell(\vzeta;\xi)\bigl(\vh(\vzeta,\xi)-U(\vzeta)\bigr)^\T\right].
\]
Define $\mY_\vzeta$ by
\begin{equation}
\label{eq:one-scheme-bias-Y}
    (\mH_\vzeta\mS_*(\vzeta)+c_\beta\mI)\mY_\vzeta
    =c_\beta^2\mM_\vzeta
    +\frac{\tau c_\beta}{2}\mH_\vzeta\mS_*(\vzeta)\partial\bar U(\vzeta)^\T,
\end{equation}
where $\mH_\vzeta\mS_*(\vzeta)+c_\beta\mI$ is invertible because
$\mH_\vzeta\mS_*(\vzeta)$ has nonnegative real eigenvalues.
\end{definition}

$\mJ_\vzeta$ describes which parameter displacements survive the flow toward the manifold. If we perturb the parameter slightly near $\vzeta$, the attracting flow removes the stable component of that perturbation. Applying $\mJ_\vzeta$ gives the remaining displacement tangent to $\Gamma$. $\mM_\vzeta$ measures the correlation between the noise of $\vtheta$ and the noise of $\vv$. For Adam, it involves third moments of the gradient noise, so it contains information beyond the covariance specified by the label-noise condition. $\mY_\vzeta$ collects the effective part of the joint correlation that contributes to the additional drift in the $1$-scheme. Now we give the following formulated result of the ODE and implicit bias of Adam under the label noise condition.

\begin{theorem}
\label{thm:one-scheme-label-noise}
Under the label noise condition, the Slow SDE for AGMs in equation \eqref{eq:one-scheme-sde-prelim} becomes the following ODE:
\begin{equation}
\label{eq:one-scheme-label-noise-ode}
    \dot\vzeta(t)=-\frac{\tau}{4}\mJ_{\vzeta(t)}\mS_*(\vzeta(t))\nabla^3\cL(\vzeta(t))[\mS_*(\vzeta(t))]-\mJ_{\vzeta(t)}\sum_{i=1}^D\partial S(U(\vzeta(t)))[\ve_i](\mY_{\vzeta(t)})_{\cdot i}.
\end{equation}
\end{theorem}

\begin{lemma}
\label{lem:one-scheme-label-noise}
Under the label noise condition and the sample smoothness assumption of \Cref{thm:one-scheme-weak-approximation-prelim}, write $\Gamma_+:=\{\vzeta\in\Gamma:U_i(\vzeta)>0,i=1,\ldots,d\}$. For $\epsilon>0$ and $\vzeta\in\Gamma$, or $\epsilon=0$ and $\vzeta\in\Gamma_+$, let $\vdelta_{\epsilon,\vzeta}$ such that
\[
(\vdelta_{\epsilon,\vzeta})_i:=\begin{cases} \frac{(\mY_\vzeta)_{ii}}
    {\sqrt{U_i(\vzeta)}\bigl(\sqrt{U_i(\vzeta)}+\epsilon\bigr)}, &U_i(\vzeta)>0,\\
    0, &U_i(\vzeta)=0\text{ and }\epsilon>0.
    \end{cases}
\]
Then the Adam specialization of \eqref{eq:one-scheme-label-noise-ode} agrees on $\Gamma_+$ with the following ODE, which extends continuously to $\Gamma$ when $\epsilon>0$:
\begin{equation}
\label{eq:one-scheme-adam-extended-ODE}
\dot\vzeta=-\frac{\tau}{4}\mJ_\vzeta\mS_*(\vzeta)\nabla^3\cL(\vzeta)[\mS_*(\vzeta)]+\frac12\mJ_\vzeta\mS_*(\vzeta)\vdelta_{\epsilon,\vzeta}.
\end{equation}
At zero coordinates, $\mJ_\vzeta$ is defined by the matrix limit in \Cref{def:one-scheme-implicit-bias-preliminaries}. Every fixed point $\vzeta^*$ of \Cref{eq:one-scheme-adam-extended-ODE} satisfies $\nabla_\Gamma\cR_{\epsilon,\tau}(\vzeta^*) = \frac{1}{\sqrt\tau}\operatorname{proj}_{T_{\vzeta^*}\Gamma}\vdelta_{\epsilon,\vzeta^*}$, where $\nabla_{\Gamma}$ denotes the orthogonal projection of the gradient onto $T_\vzeta\Gamma$ and $\operatorname{proj}_{T_{\vzeta^*}\Gamma}$ denotes the orthogonal projection onto $T_{\vzeta^*}\Gamma$. For $\epsilon=0$, this statement is restricted to $\Gamma_+$.
\end{lemma}

\subsection{Proof for The \texorpdfstring{$1$}{1}-scheme}

\begin{proof}[Proof of \Cref{thm:one-scheme-label-noise}]
Fix $\vzeta\in\Gamma$. For simplicity, let
\[
c:=c_\beta,\quad \mH:=\mH_\vzeta,\quad \mS:=\mS_*(\vzeta),\quad \mC:=\mC_\vzeta,\quad \mJ:=\mJ_\vzeta,\quad \mM:=\mM_\vzeta,\quad \mY:=\mY_\vzeta.
\]
Recall that by \Cref{cor:one-scheme-projection-derivatives-2}, $\partial\pi(\iota(\vzeta))[\vu,\vw]=\mJ\vu$. Therefore the covariance matrix of the Brownian term in \eqref{eq:one-scheme-sde-prelim} is $\mJ\mS\mSigma(\vzeta)\mS\mJ^\T$.
If $\vu\in T_\vzeta\Gamma=\ker \mH$, then
\[
\E[(\vu^\T\nabla\ell(\vzeta;\xi))^2]
    =\vu^\T\mSigma(\vzeta)\vu=\tau\vu^\T\mH\vu=0.
\]
Hence $\nabla\ell(\vzeta;\xi)\in\operatorname{Ran}(\mH)$ almost surely. Since
\[
\mJ\mS\mH=\lim_{s\to\infty}\exp(-s\mS\mH)\mS\mH=\mO,
\]
this gives $\mJ\mS\nabla\ell(\vzeta;\xi)=\vzero$ almost surely. Since $\mSigma(\vzeta)=\sigma(\vzeta)\sigma(\vzeta)^\T$, we have 
\[
\label{eq:one-scheme-label-noise-diffusion-zero}
    \bigl(\mJ\mS\sigma(\vzeta)\bigr)\bigl(\mJ\mS\sigma(\vzeta)\bigr)^\T=\mJ\mS\mSigma(\vzeta)\mS\mJ^\T=\mO.
\]
Thus the Brownian term in \eqref{eq:one-scheme-sde-prelim} vanishes.

It remains to identify the deterministic drift. By \Cref{lem:one-scheme-linearization}, the joint linearization at $\iota(\vzeta)$ is
\[
    \mA=\begin{pmatrix}-\mS\mH&\mO\\ c\partial\bar U(\vzeta)&-c\mI\end{pmatrix}.
\]
Let $\mQ$ be a symmetric matrix such that $\mA\mQ+\mQ\mA^\T=-\mC$. In fact, we can let
\[
    \mQ:=\begin{pmatrix}
        \mQ_{\vtheta\vtheta} & \mQ_{\theta v}\\[0.4em]
        \mQ_{\theta v}^\T & \mQ_{\vv\vv}
    \end{pmatrix}
\]
with
\[
\mQ_{\vtheta\vtheta}=\dfrac{\tau}{2}\mS,\qquad \mQ_{\theta v}:=c(\mS\mH+c\mI)^{-1}\mS
    \left(\frac{\tau}{2}\partial\bar U(\vzeta)^\T-\mM\right),
\]
\[
\mQ_{\vv\vv} := \dfrac{1}{2c}(\mC_\vzeta)_{vv}
        +\dfrac12\left(\partial\bar U(\vzeta)\mQ_{\theta v}
        +\mQ_{\theta v}^\T\partial\bar U(\vzeta)^\T\right).
\]
To verify the matrix equation, use the blocks of $\mC$ in \Cref{def:one-scheme-sde-prelim} and calculate
\begin{align*}
(\mA\mQ+\mQ\mA^\T)_{\theta\theta}&=-\mS\mH\mQ_{\theta\theta}-\mQ_{\theta\theta}\mH\mS=-\tau\mS\mH\mS=-\mC_{\theta\theta},\\
(\mA\mQ+\mQ\mA^\T)_{\theta v}&=-(\mS\mH+c\mI)\mQ_{\theta v}+c\mQ_{\theta\theta}\partial\bar U(\vzeta)^\T=c\mS\mM=-\mC_{\theta v},\\
(\mA\mQ+\mQ\mA^\T)_{vv}&=c\partial\bar U(\vzeta)\mQ_{\theta v}+c\mQ_{\theta v}^\T\partial\bar U(\vzeta)^\T-2c\mQ_{vv}=-\mC_{vv}.
\end{align*}
The remaining block is the transpose of the second one. Recall that $\varphi(\vx, s)$ is the joint deterministic flow with $\pi(\varphi(\vx, s))=\pi(\vx)$. Differentiating first in $s$ at $s=0$ gives $\partial\pi(\vx)\vf(\vx)=\vzero$. Differentiating twice in $\vx$ at $\iota(\vzeta)$ gives, for $\vu,\vw\in\R^{d+D}$,
\[
\partial^2\pi(\iota(\vzeta))[\vu,\mA\vw]+\partial^2\pi(\iota(\vzeta))[\vw,\mA\vu]+\partial\pi(\iota(\vzeta))\partial^2\vf(\iota(\vzeta))[\vu,\vw]=\vzero.
\]
Here $\vf(\iota(\vzeta))=\vzero$ removes the term containing $\partial^3\pi$. Taking $\vu=\ve_a$, $\vw=\ve_b$, multiplying by $Q_{ab}$, and summing over $a,b$ yields
\[
\partial^2\pi(\iota(\vzeta))[\mA\mQ+\mQ\mA^\T]+\partial\pi(\iota(\vzeta))\partial^2\vf(\iota(\vzeta))[\mQ]=\vzero,
\]
where we recall that $\vf(\vtheta,\vv):=
    \begin{pmatrix}
        -S(\vv)\nabla\cL(\vtheta)\\
        c_\beta\bigl(\bar U(\vtheta)-\vv\bigr)
    \end{pmatrix}$ is defined in \Cref{def:joint-flow}. Since $\partial\pi(\iota(\vzeta))[\vu,\vw]=\mJ\vu$, 
\begin{align*}
\partial^2\pi(\iota(\vzeta))[\mC]&=\partial\pi(\iota(\vzeta))\partial^2\vf(\iota(\vzeta))[\mQ]\\
&=\partial\pi(\iota(\vzeta))\left[\sum_{r=1}^{d+D}\ve_r\sum_{a,b=1}^{d+D}\frac{\partial^2\vf_r}{\partial\vx_a\partial\vx_b}(\iota(\vzeta))\mQ_{ab}\right]\\
&= -\mJ\left(\mS\nabla^3\cL(\vzeta)[\mQ_{\theta\theta}]
    +2\sum_{i=1}^D\partial S(U(\vzeta))[\ve_i]\mH(\mQ_{\theta v})_{\cdot i}\right)
\end{align*}

For the last equality, the parameter component $\vf^\theta=-S(\vv)\nabla\cL(\vtheta)$ satisfies, at $\iota(\vzeta)$,
\[
\partial_{\theta_a\theta_b}\vf^\theta=-\mS\partial_{ab}\nabla\cL(\vzeta),\qquad \partial_{v_i\theta_a}\vf^\theta=-\partial S(U(\vzeta))[\ve_i]\mH\ve_a,\qquad \partial_{v_i v_j}\vf^\theta=\vzero.
\]
The last identity uses $\nabla\cL(\vzeta)=\vzero$, and the two equal mixed blocks give the factor $2$.

Then we compute $\partial\pi(\iota(\vzeta))\vb_{\vzeta}$.
\begin{align*}
\partial\pi(\iota(\vzeta))\vb_{\vzeta}=\mJ\vb_\vzeta^\vtheta&=-c\mJ\sum_{i=1}^D\partial S(U(\vzeta))[\ve_i]\E\left[\nabla\ell(\vzeta;\xi)(h_i(\vzeta,\xi)-U_i(\vzeta))\right]\\
&=-c\mJ\sum_{i=1}^D\partial S(U(\vzeta))[\ve_i]\mM_{\cdot i},
\end{align*}

where we recall that $\mM_\vzeta:=\E\left[\nabla\ell(\vzeta;\xi)\bigl(\vh(\vzeta,\xi)-U(\vzeta)\bigr)^\T\right]$ defined in \Cref{def:one-scheme-implicit-bias-preliminaries}. Therefore the drift in \eqref{eq:one-scheme-sde-prelim} is
\begin{align*}
&\partial\pi(\iota(\vzeta))\vb_{\vzeta}+\frac12\partial^2\pi(\iota(\vzeta))[\mC]\\
=&-\frac12\mJ\mS\nabla^3\cL(\vzeta)[\mQ_{\theta\theta}]-\mJ\sum_{i=1}^D\partial S(U(\vzeta))[\ve_i]\left(c\mM+\mH\mQ_{\theta v}\right)_{\cdot i}\\
=&-\frac\tau 4\mJ\mS\nabla^3\cL(\vzeta)[\mS]-\mJ\sum_{i=1}^D\partial S(U(\vzeta))[\ve_i]\left(c\mM+\mH\mQ_{\theta v}\right)_{\cdot i}
\end{align*}

In fact, we claim that $\mY:=c\mM+\mH\mQ_{\theta v}$. Since $\mH(\mS\mH+c\mI_d)^{-1}=(\mH\mS+c\mI_d)^{-1}\mH$, we have
\begin{align*}
    (\mH\mS+c\mI_d)\mY&=c\mH\mS\mM+c^2\mM+c(\mH\mS+c\mI_d)\mH(\mS\mH+c\mI)^{-1}\mS
    \left(\frac{\tau}{2}\partial\bar U(\vzeta)^\T-\mM\right)\\
    &=c\mH\mS\mM+c^2\mM+c\mH\mS
    \left(\frac{\tau}{2}\partial\bar U(\vzeta)^\T-\mM\right)\\
    &=c^2\mM
    +\frac{\tau c}{2}\mH\mS\partial\bar U(\vzeta)^\T,
\end{align*}
which is precisely \eqref{eq:one-scheme-bias-Y}, and therefore \eqref{eq:one-scheme-label-noise-ode} holds.
\end{proof}

\begin{proof}[Proof of \Cref{lem:one-scheme-label-noise}]
We continue to use the abbreviations in the previous proof and first fix $\vzeta\in\Gamma_+$. For Adam, since
\[
    V(\mM)=\diag(\mM), \qquad
    S(\vv)=\Diag\left(\frac{1}{\sqrt{\vv}+\epsilon\vone}\right),
\]
together with the label noise condition we have
    \[
    U(\vzeta)=\tau\diag(\mH),\qquad
    \mS=\Diag\left(
    \frac{1}{\sqrt{\tau\diag(\mH)}+\epsilon\vone}
    \right).
    \]
Direct differentiation gives
\[
\partial S(U(\vzeta))[\ve_i]
    =-\frac{\ve_i\ve_i^\T}{2\sqrt{U_i(\vzeta)}(\sqrt{U_i(\vzeta)}+\epsilon)^2}
\]
and
\[
    \nabla\cR_{\epsilon,\tau}(\vzeta)=\frac{\sqrt\tau}{2}\sum_{i=1}^d\frac{\nabla H_{ii}(\vzeta)}{\sqrt{\tau H_{ii}(\vzeta)}+\epsilon}
    =\frac{\sqrt\tau}{2}\nabla^3\cL(\vzeta)[\mS].
\]
When $\epsilon>0$, the scalar summand defining $\cR_{\epsilon,\tau}$ satisfies
\[
\frac{\dd}{\dd h}\left(\sqrt h-\frac{\epsilon}{\sqrt\tau}\log\left(1+\frac{\sqrt{\tau h}}{\epsilon}\right)\right)=\frac{\sqrt\tau}{2(\sqrt{\tau h}+\epsilon)}\to\frac{\sqrt\tau}{2\epsilon}\quad\text{as }h\downarrow0.
\]
Define this scalar function to be $h\sqrt\tau/(2\epsilon)$ for $h<0$. This gives a $C^1$ extension, so the displayed gradient formula also holds at zero diagonal entries. Here $\nabla\cR_{\epsilon,\tau}$ denotes the gradient of this extension, and $\nabla_\Gamma\cR_{\epsilon,\tau}=\operatorname{proj}_{T_\vzeta\Gamma}\nabla\cR_{\epsilon,\tau}$.

Recall that
\[
(\vdelta_{\epsilon,\vzeta})_i:=\frac{(\mY_\vzeta)_{ii}}
    {\sqrt{U_i(\vzeta)}\bigl(\sqrt{U_i(\vzeta)}+\epsilon\bigr)}.
\]
Since $\ve_i^\T\mY_{\cdot i}=\mY_{ii}$ and $\mS\ve_i=(\sqrt{U_i(\vzeta)}+\epsilon)^{-1}\ve_i$, we obtain
\[
\sum_{i=1}^d\partial S(U(\vzeta))[\ve_i]\mY_{\cdot i}=-\frac12\sum_{i=1}^d\frac{\mY_{ii}\ve_i}{\sqrt{U_i(\vzeta)}(\sqrt{U_i(\vzeta)}+\epsilon)^2}=-\frac12\mS\vdelta_{\epsilon,\vzeta}.
\]
Under label noise, by \eqref{eq:one-scheme-label-noise-ode} we have
\begin{align*}
\dot\vzeta&=-\frac{\tau}{4}\mJ\mS\nabla^3\cL(\vzeta)[\mS]-\mJ\sum_{i=1}^d\partial S(U(\vzeta))[\ve_i]\mY_{\cdot i}\\
&=-\frac{\tau}{4}\mJ\mS\nabla^3\cL(\vzeta)[\mS]+\frac12\mJ\mS\vdelta_{\epsilon,\vzeta}\\
&=-\frac{\sqrt\tau}{2}\mJ\mS\left(\nabla\cR_{\epsilon,\tau}(\vzeta)-\frac{1}{\sqrt\tau}\vdelta_{\epsilon,\vzeta}\right).
\end{align*}
It remains to justify the extension to zero coordinates when $\epsilon>0$. Fix $\epsilon>0$ and now let $\vzeta\in\Gamma$. The constants below are uniform over $\Gamma$. Set $\vg:=\nabla\ell(\vzeta;\xi)$. Since $\E\vg=\vzero$, $\E g_i^2=U_i(\vzeta)$, and $\norm{\vg}\le R$, we have
\[
\mM_{\cdot i}=\E[\vg g_i^2],\qquad \norm{\mM_{\cdot i}}\le R U_i(\vzeta).
\]
For Adam, $\bar U_i=\Sigma_{ii}+(\partial_i\cL)^2$. With the smooth square root $\sigma:=\mSigma^{1/2}$ from \Cref{amp:basic}, evaluation on $\Gamma$ gives
\[
U_i=\sum_j\sigma_{ij}^2,\qquad \nabla\bar U_i=2\sum_j\sigma_{ij}\nabla\sigma_{ij},\qquad \norm{\nabla\bar U_i}\le2\sqrt{U_i}\left(\sum_j\norm{\nabla\sigma_{ij}}^2\right)^{1/2}\le C\sqrt{U_i}.
\]
Also, $\mH\succeq\mO$ implies
\[
\norm{\ve_i^\T\mH}^2=\ve_i^\T\mH^2\ve_i\le\norm{\mH}H_{ii}=\frac{\norm{\mH}}{\tau}U_i\le C U_i.
\]
Since $\epsilon>0$, the matrices $\mS$, $(\mH\mS+c\mI)^{-1}$, and $(\mS\mH+c\mI)^{-1}$ are continuous and bounded on the compact manifold $\Gamma$. Using $(\mH\mS+c\mI)^{-1}\mH=\mH(\mS\mH+c\mI)^{-1}$, equation \eqref{eq:one-scheme-bias-Y} gives
\begin{align*}
\mY_{ii}&=c^2\ve_i^\T(\mH\mS+c\mI)^{-1}\mM_{\cdot i}+\frac{\tau c}{2}\ve_i^\T\mH(\mS\mH+c\mI)^{-1}\mS\nabla\bar U_i,\\
|\mY_{ii}|&\le C U_i+C\sqrt{U_i}\sqrt{U_i}\le C U_i.
\end{align*}
Thus $\mY_{ii}=0$ when $U_i=0$, and for $U_i>0$,
\[
|(\vdelta_{\epsilon,\vzeta})_i|\le\frac{C\sqrt{U_i(\vzeta)}}{\sqrt{U_i(\vzeta)}+\epsilon}\le\frac{C}{\epsilon}\sqrt{U_i(\vzeta)}\to0\quad\text{as }U_i(\vzeta)\to0.
\]
This proves continuity at zero coordinates. At positive coordinates, continuity follows from \eqref{eq:one-scheme-bias-Y} and the sample smoothness assumed in \Cref{thm:one-scheme-weak-approximation-prelim}.

To check continuity of $\mJ$, note that $\mH$ has constant rank on $\Gamma$. The positive eigenvalues of $\mS^{1/2}\mH\mS^{1/2}$ therefore have a uniform lower bound $\gamma>0$. The similarity $\mS\mH=\mS^{1/2}(\mS^{1/2}\mH\mS^{1/2})\mS^{-1/2}$ gives
\[
\norm{e^{-s\mS\mH}-\mJ}\le\norm{\mS^{1/2}}\norm{\mS^{-1/2}}e^{-\gamma s}\le C e^{-\gamma s}.
\]
Hence $\mJ_\vzeta$ is a uniform limit of continuous matrix functions of $\vzeta$, so the vector field in \eqref{eq:one-scheme-adam-extended-ODE} is continuous on $\Gamma$.

Finally, the spectral projection satisfies $\ker\mJ=\operatorname{Ran}(\mS\mH)$. Since $\mS$ is invertible,
\[
    \ker(\mJ\mS)=\operatorname{Ran}(\mH)=N_\vzeta\Gamma.
\]
Therefore $\dot\vzeta$ vanishes exactly when the tangent component of the vector inside parentheses vanishes, as desired.
The extension concerns the ODE vector field only. Since $\partial_{v_i}S_{ii}(\vv)=-[2\sqrt{v_i}(\sqrt{v_i}+\epsilon)^2]^{-1}$ is unbounded as $v_i\downarrow0$, this argument does not extend the weak approximation theorem to zero coordinates.
\end{proof}

\subsection{\texorpdfstring{Schemes $(1,2)$}{Schemes (1,2)}}

Assume that $1-\beta_2=c_\beta\eta^{\alpha}$ with constants $c_\beta>0$ and $1<\alpha<2$ for any $\eta>0$. Note that the impact of $\vv$ can be replaced by $U(\vzeta)$. Therefore the joint correlation in the $1$-scheme cancels out and absent from the resulting slow ODE. We give the following formulated result of the ODE and implicit bias of Adam under the label noise condition.

\begin{theorem}\label{thm:alpha-scheme-label-noise}
    Under the label noise condition, the Slow SDE for AGMs in equation~\eqref{eq:AGMs-SDE} becomes the following ODE:
    \begin{equation}
    \dd\vzeta(t)=-\frac{\tau}{4}
    \partial\Phi_{\mS_*(\vzeta(t))}(\vzeta(t))\mS_*(\vzeta(t))
    \nabla^3\cL(\vzeta(t))[\mS_*(\vzeta(t))]\,\dd t.
    \label{eq:alpha-label-noise-slow-ode}
\end{equation}
\end{theorem}

\begin{lemma}\label{lem:alpha-adam-label-noise}
    Under the label noise condition and the specialization to Adam, every fixed point $\vzeta^*$ of \Cref{eq:alpha-label-noise-slow-ode} for Adam satisfies $\nabla_\Gamma\cR_{\epsilon,\tau}(\vzeta^*) = \vzero.$ Here the vector field is extended continuously to $\Gamma$ when $\epsilon>0$, and the statement is restricted to $\Gamma_+$ when $\epsilon=0$.
\end{lemma}

\subsection{Proof for \texorpdfstring{Schemes $(1,2)$}{Schemes (1,2)}}
\begin{lemma}\label{lem:projection-curvature-label-noise}
    Fix $\vzeta\in \Gamma$ and a positive definite matrix $\mS$. Let $\mH:=\nabla^2\cL(\vzeta)$ and $\mP:=\partial\Phi_{\mS}(\vzeta)$. Then
    \begin{equation}\label{eq:projection-curvature-label-noise}
    \partial^2\Phi_{\mS}(\vzeta)[\mS\mH\mS] = -\frac12\mP\mS\nabla^3\cL(\vzeta)[\mS].
    \end{equation}
\end{lemma}

\begin{proof}
    Use the linear change of variables $\vtheta=\mS^{1/2}\vx$ and define
    \[
    \widetilde\cL(\vx):=\cL(\mS^{1/2}\vx),
    \qquad \widetilde\Phi(\vx):=\mS^{-1/2}\Phi_{\mS}(\mS^{1/2}\vx).
    \]
    Then
    \[
    \dot{\vx}(t)=\mS^{-1/2}\dot{\vtheta}(t)
    = -\mS^{1/2}\nabla\cL(\mS^{1/2}\vx(t))
    = -\nabla\widetilde\cL(\vx(t)).
    \]
    At $\widetilde\vzeta:=\mS^{-1/2}\vzeta$, let $\widetilde\mH:=\nabla^2\widetilde\cL(\widetilde\vzeta) = \mS^{1/2}\mH\mS^{1/2}$ and $\widetilde\mP:=\partial\widetilde\Phi(\widetilde\vzeta)$. The projection is constant along the gradient flow, so $\partial\widetilde\Phi(\vx)\nabla\widetilde\cL(\vx)=\vzero$ near $\widetilde\vzeta$. Let $\{\ve_i\}_{i=1}^d$ be an orthonormal eigenbasis of $\widetilde\mH$, with eigenvalues $\lambda_i\ge0$. Differentiating $\partial\widetilde\Phi(\vx)\nabla\widetilde\cL(\vx)=\vzero$ twice at $\widetilde\vzeta$ gives that
    \[
    0=\left.\frac{\dd^2}{\dd s^2}
    \left\{\partial\widetilde\Phi(\widetilde\vzeta+s\ve_i)
    \nabla\widetilde\cL(\widetilde\vzeta+s\ve_i)\right\}\right|_{s=0}
    =2\lambda_i\partial^2\widetilde\Phi(\widetilde\vzeta)[\ve_i,\ve_i]
    +\widetilde\mP\nabla^3\widetilde\cL(\widetilde\vzeta)[\ve_i,\ve_i].
    \]
    Summing this equation over all $i$ implies
    \[
    \partial^2\widetilde\Phi(\widetilde\vzeta)[\widetilde\mH] = -\frac12\widetilde\mP\nabla^3\widetilde\cL(\widetilde\vzeta)[\mI].
    \]
    The chain rule gives the following identities in the original variables:
    \[
    \begin{gathered}
    \widetilde\mP=\mS^{-1/2}\mP\mS^{1/2},\qquad \partial^2\widetilde\Phi(\widetilde\vzeta)[\widetilde\mH]=\mS^{-1/2}\partial^2\Phi_\mS(\vzeta)[\mS\mH\mS],\\
    \nabla^3\widetilde\cL(\widetilde\vzeta)[\mI]=\mS^{1/2}\nabla^3\cL(\vzeta)[\mS].
    \end{gathered}
    \]
    Substituting these identities into the preceding equation and multiplying by $\mS^{1/2}$ proves \eqref{eq:projection-curvature-label-noise}.
\end{proof}

\begin{proof}[Proof of \Cref{thm:alpha-scheme-label-noise}]
    Fix $\vzeta\in\Gamma$ and abbreviate $\mH:=\mH_{\vzeta}$, $\mS:=\mS_*(\vzeta)$ and $\mP:=\partial\Phi_{\mS}(\vzeta)$. Recall that in \Cref{lem:projection-tangent-normal-alpha} we have \eqref{eq:projection-hessian-annihilation-alpha}, namely
    \[
    \partial_\vtheta\Psi(\vzeta,\vv)S(\vv)\mH=\mO.
    \]
    Since $\mSigma(\vzeta) = \tau\mH$, we have
    \[
    \mP\mS\mSigma(\vzeta)\mS\mP^\T =\tau\mP\mS\mH\mS\mP^\T=\mO.
    \]
    Hence the $\dd\vW_t$ term in \eqref{eq:AGMs-SDE} vanishes. Applying \Cref{lem:projection-curvature-label-noise} to the remaining $\dd t$ term gives
    \[
    \frac12\partial^2\Phi_{\mS}(\vzeta)
    [\mS\mSigma(\vzeta)\mS]
    =-\frac{\tau}{4}\mP\mS\nabla^3\cL(\vzeta)[\mS],
    \]
    which proves \eqref{eq:alpha-label-noise-slow-ode}.
\end{proof}

\begin{proof}[Proof of \Cref{lem:alpha-adam-label-noise}]
    We continue to use the previous notation. For Adam, recall that $V(\mM) = \diag(\mM)$ and $S(\vv) = \Diag\left(\frac{1}{\sqrt{\vv}+\epsilon\vone}\right)$. Together with the label noise condition we have
    \[
    U(\vzeta)=\tau\diag(\mH),\qquad
    \mS=\Diag\left(
    \frac{1}{\sqrt{\tau\diag(\mH)}+\epsilon\vone}
    \right).
    \]
    At zero diagonal entries when $\epsilon>0$, use the $C^1$ extension constructed in the proof of \Cref{lem:one-scheme-label-noise}. Because $\mS$ is diagonal, direct differentiation gives
    \[
    \nabla\cR_{\epsilon,\tau}(\vzeta)
    =\frac{\sqrt\tau}{2}\sum_{i=1}^d\frac{\nabla H_{ii}(\vzeta)}{\sqrt{\tau H_{ii}(\vzeta)}+\epsilon}
    =\frac{\sqrt\tau}{2}\nabla^3\cL(\vzeta)[\mS].
    \]
    Therefore the Adam slow ODE can be written as
    \[
    \dd\vzeta(t) = -\frac{\sqrt\tau}{2}\mP\mS\nabla\cR_{\epsilon,\tau}(\vzeta(t))\dd t.
    \]
    It remains to identify the zero set of this vector field. For any $\vw\in \R^d$, write $\vw = \vw_T+\vw_N$, where $\vw_T\in T_\vzeta\Gamma$ and $\vw_N\in N_\vzeta\Gamma$. By \Cref{lem:projection-tangent-normal-alpha}, $\mP\mS\vw_N = \vzero$. Moreover, $\ker \mP = \mS N_\vzeta\Gamma$ since both spaces have dimension $m$. If $\vw_{\mathrm T}\in T_{\vzeta}\Gamma$ and $\mP\mS\vw_{\mathrm T}=\vzero$, then $\mS\vw_{\mathrm T}\in\mS N_{\vzeta}\Gamma$, so $\vw_{\mathrm T}\in T_{\vzeta}\Gamma\cap N_{\vzeta}\Gamma=\{\vzero\}$. Therefore $\mP\mS\vw = \vzero\Leftrightarrow \vw_T = \vzero$. At a fixed point $\vzeta^*$, by the Adam slow ODE and the equivalence with $\vw = \nabla\cR_{\epsilon,\tau}(\vzeta^*)$ completes the proof.
    Finally, $\mP$ is the identity on $T_\vzeta\Gamma$ and has kernel $\mS N_\vzeta\Gamma$, so $\mP=\mJ_\vzeta$. For $\epsilon>0$, the uniform limit estimate in the proof of \Cref{lem:one-scheme-label-noise} therefore proves continuity of the vector field on all of $\Gamma$.
\end{proof}

\end{document}